\documentclass{article}

\usepackage[T1]{fontenc}
\usepackage{microtype}
\usepackage{graphicx}
\usepackage{booktabs}
\usepackage[dvipsnames,table]{xcolor}
\usepackage[hyperfootnotes=false]{hyperref}
\usepackage{amsmath}
\usepackage{amssymb}
\usepackage{mathtools}
\usepackage{amsthm}
\usepackage{array}
\usepackage{tabularx}
\newcolumntype{Y}{>{\centering\arraybackslash}X}
\newcolumntype{Z}[1]{>{\hsize=#1\hsize\centering\arraybackslash}X}
\usepackage{multirow}
\usepackage{enumitem}
\usepackage{placeins}

\usepackage[preprint]{icml2027}

\definecolor{oursbg}{HTML}{EEF3FA}
\definecolor{subtlegray}{HTML}{F7F8FA}

\hypersetup{
  pdftitle={Language as a First-Class Citizen in Multimodal Representation Learning},
  pdfauthor={Yipeng Sun and Andreas Maier},
  pdfsubject={arXiv preprint},
  pdfcreator={},
  pdfproducer={}
}
\let\origtexttt\texttt
\renewcommand{\texttt}[1]{\origtexttt{\hyphenchar\font=`\-\relax #1}}

\theoremstyle{plain}
\newtheorem{theorem}{Theorem}
\newtheorem{proposition}{Proposition}
\newtheorem*{restatedtheoreminner}{Theorem~\restatednum}
\newcommand{\restatednum}{}
\newenvironment{restatedtheorem}[1]{\renewcommand{\restatednum}{#1}\restatedtheoreminner}{\endrestatedtheoreminner}
\theoremstyle{remark}

\newcommand{\R}{\mathbb{R}}
\newcommand{\E}{\mathbb{E}}
\newcommand{\tr}{\mathrm{tr}}
\newcommand{\diag}{\mathrm{diag}}
\newcommand{\sg}{\mathrm{sg}}
\newcommand{\KL}{\mathrm{KL}}
\newcommand{\rank}{\mathrm{rank}}
\newcommand{\Var}{\mathrm{Var}}
\newcommand{\Cov}{\mathrm{Cov}}

\newcommand{\icmlTotalPairs}{219{,}440}

\newcommand{\icmlTotalFlips}{43}
\newcommand{\icmlTotalFlipRate}{0.0196\%}

\newcommand{\icmlSftVisualShare}{94.1\%}

\newcommand{\pidFmriRidge}{69.83}
\newcommand{\pidFmriKzero}{68.75}
\newcommand{\pidFmriKfour}{80.17}

\newcommand{\pidAudKzero}{68.67}
\newcommand{\pidAudKfour}{68.44}
\newcommand{\pidVidKzero}{81.44}
\newcommand{\pidVidKfour}{81.56}

\newcommand{\pidOvKzero}{95.28}
\newcommand{\pidOvKfour}{95.61}
\newcommand{\pidDlKfour}{92.44}
\newcommand{\pidFmriDelta}{11.42}
\newcommand{\pidFmriTenDelta}{4.17}
\newcommand{\pidFmriGained}{487}
\newcommand{\pidFmriLost}{213}

\newcommand{\rnd}[1]{\fpeval{round(#1,1)}}

\icmltitlerunning{Language as a First-Class Citizen in Multimodal Representation Learning}

\begin{document}

\twocolumn[
\icmltitle{Language as a First-Class Citizen in Multimodal Representation Learning}

\begin{icmlauthorlist}
\icmlauthor{Yipeng Sun}{fau}
\icmlauthor{Andreas Maier}{fau}
\end{icmlauthorlist}

\icmlaffiliation{fau}{Pattern Recognition Lab, Friedrich-Alexander-Universit\"at Erlangen-N\"urnberg, Erlangen, Germany}
\icmlcorrespondingauthor{Yipeng Sun}{yipeng.sun@fau.de}

\icmlkeywords{Language-Native Representation Learning, Multimodal Representation Learning, Canonical Correlation Analysis, Disentangled Representations, Zero-Pair Transfer, Caption and Image Generation}

\vskip 0.3in
]

\printAffiliationsAndNotice{Code: \url{https://github.com/sypsyp97/language-native}. }
\hypersetup{pdfauthor={Yipeng Sun and Andreas Maier}, pdfcreator={}, pdfproducer={}}

\begin{abstract}
The Platonic Representation Hypothesis posits that models trained on different modalities converge toward a shared model of reality.
Post-hoc maps between frozen sensory encoders and language models succeed on clean images but underperform on audio and video and fail on brain recordings, because language-shared semantics are a small fraction of encoder variance.
\textbf{Language-Native} representation learning optimizes this convergence as a training objective and maintains native perception.
An orthogonal rotation decomposes encoder features into a shared subspace aligned to a frozen reference language model and a private subspace that keeps native geometry.
With linear maps fitted on text, we link the shared subspace to $13$ language models ($3\text{B}$ to $284\text{B}$), including diffusion language models and a vision-language model, and to image generators.
Across five modalities, improvements over frozen encoders are largest where those encoders are weakest. On 7T fMRI, the share of grounded descriptions rises from $9.5\%$ to $27.6\%$.
Aligned \texttt{DINOv3-L} retains $99.6\%$ of its dense correspondence accuracy, and an aligned video encoder makes vision-language model tuning four times more token-efficient at equal visual improvement.\looseness=-1
\end{abstract}

\section{Introduction}
\label{sec:introduction}

\begin{figure}[t]
  \centering
  \includegraphics[width=\columnwidth]{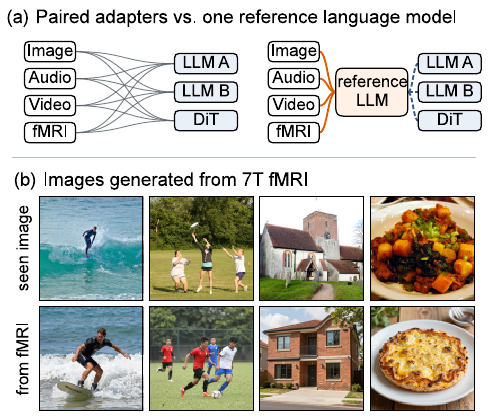}
  \caption{\textbf{Sensory encoders aligned once to a reference language model connect to many language models and image generators.}
  \emph{(a)}~Per-pair training requires $N{\times}M$ adapters. Language-Native learning aligns each encoder once to a frozen reference language model (solid) and connects to other language models and diffusion transformers (DiTs) via linear maps fitted only on text (dashed).
  \emph{(b)}~Seen images (top) and $1024\text{px}$ \texttt{Z-Image-Turbo} outputs from 7T fMRI without decoded text (bottom); selected examples, with uncurated galleries in Figures~\ref{fig:app_gal_zimage_fmri_s02}--\ref{fig:app_gal_zimage_fmri_s07}.}
  \label{fig:teaser}
\end{figure}

\begin{figure*}[t]
  \centering
  \includegraphics[width=\textwidth]{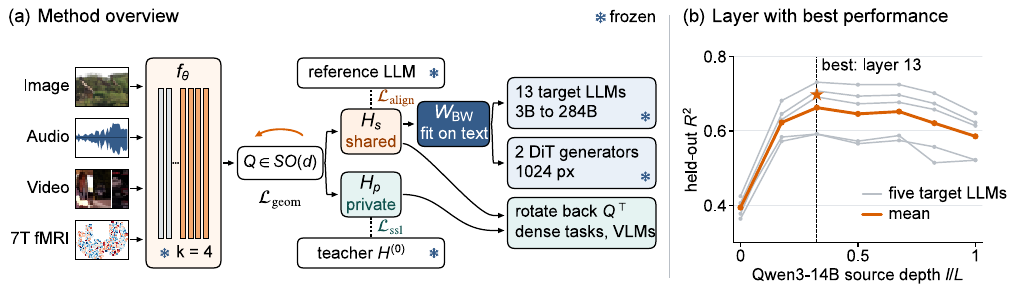}
  \caption{\textbf{Method overview and reference-layer selection.}
  \emph{(a)}~A learned rotation $Q{\in}SO(d)$ decomposes $H$ into a shared subspace $H_s$, aligned to \texttt{Qwen3-14B} layer~13 ($\mathcal{L}_{\text{align}}$), and a private subspace $H_p$, anchored to the frozen features $H^{(0)}$ ($\mathcal{L}_{\text{ssl}}$). $\mathcal{L}_{\text{geom}}$ matches full covariances, and only the projected $H_s$ passes through the linear map $W_{\text{BW}}$.
  \emph{(b)}~Held-out centered $R^2$ (fraction of target hidden-state variance explained) of linear maps from seven \texttt{Qwen3-14B} layers (relative depth $l/L$) into the selected layer of five language models from different families. Layer~13 ($l/L{\approx}1/3$) gives the highest $R^2$ on all five and is the default reference layer (App.~\ref{app:layer_coupling}).}
  \label{fig:method_arch}
\end{figure*}

The Platonic Representation Hypothesis posits that models trained on different modalities converge toward a shared model of reality~\citep{huh2024platonic}.
Language models already converge: \citet{platoskey2026} show that closed-form rotations carrying factual keys between language models are most successful at $22$--$38\%$ depth, and we find that at this depth whole sentences share a coordinate system across transformer and state-space families (Figure~\ref{fig:method_arch}b).
Sensory encoders do not join this system as easily.
Post-hoc maps from frozen encoders to language models~\citep{vec2vec2025,balestriero2026platonicreasoning} work well on clean natural images~\citep{sun2026whatmatters}, but in our experiments they underperform on audio and video and fail on 7T functional MRI (fMRI).
The bottleneck is the frozen encoder: language-shared semantics are a small fraction of its variance~\citep{sun2026whatmatters}, which spatial layout, waveform phase, or cortical topography dominates.
Per-pair vision--language models~\citep{li2023blip2,liu2023llava,bai2025qwen3vl} narrow the gap at the cost of dense prediction~\citep{endo2026probebench}.

We investigate if cross-modal convergence can be directly optimized as a training objective while maintaining the encoder's native perception.
\textbf{Language-Native} (\textbf{LN}) representation learning (Figure~\ref{fig:teaser}) fine-tunes an encoder's top blocks and learns an orthogonal rotation that decomposes each token into a \textbf{shared subspace}, aligned with a frozen reference language model, and a \textbf{private subspace}, anchored to the encoder's original features.
As the rotation preserves norms and inverts exactly, the fine-tuned encoder's features remain recoverable in their original coordinates for dense prediction.
For each target language model, we find the closed-form solution to the linear map of hidden states between the target and reference from text data without any paired multimodal data. The projected shared features go through this map.

After training, we use these linear maps to connect every aligned encoder to autoregressive transformers up to $284\text{B}$ parameters, state space models, diffusion language models, and a vision-language model (Section~\ref{sec:frontier}), and we use the reverse linear maps to connect it to image generators.
Trained separately without paired clips, video and audio encoders retrieve matching clips at $18.5{\times}$ chance in the reference model's text space.
Fed together to four text-only language models, matched video and audio outperform the shuffled pairings in all $16$ settings (Table~\ref{tab:app_av_multistream}).
Although we drop captions with any of eight held-out COCO category keywords from the alignment loss, six language models can still describe these categories: $41.4\%$ of their descriptions are judged as grounded, $23.8\%$ name the category or its supercategory without a wrong specific name, and $13.0\%$ name the category, each versus $0\%$ with mismatched inputs (App.~\ref{app:holdout8}).
We observe the largest improvements where the frozen encoder is weakest: on 7T fMRI, groundedness rises from $9.5\%$ to $27.6\%$ over the frozen encoder with a linear projector (Section~\ref{sec:forward}).
We show that an aligned \texttt{DINOv3-L} retains $99.6\%$ of its dense correspondence accuracy on SPair-71k (Section~\ref{sec:perception}). An aligned \texttt{V-JEPA~2.1-L} video encoder enables vision-language model tuning with $4\times$ fewer tokens at equal visual improvement (Section~\ref{sec:vlm_sft}).\looseness=-1

We make three contributions.
\begin{enumerate}[leftmargin=*,nosep]
\item We optimize cross-modal convergence during training through an orthogonal decomposition into shared and private subspaces that preserves native perception.
\item We propose closed-form linear maps fitted on text-only data to link each aligned encoder to various language models (different architectures and scales) and image generators without paired multimodal data.
\item Across five modalities and $13$ language models, improvements are largest where frozen encoders are weakest, dense perception is preserved, and an aligned video encoder makes vision-language model tuning $4\times$ more token-efficient at equal visual improvement (Section~\ref{sec:results}).
\end{enumerate}

\section{Method}
\label{sec:method}

\begin{table*}[t]
\centering
\caption{\textbf{Trained ($k{=}4$) against frozen ($k{=}0$) encoders across four modalities (time series: Section~\ref{sec:frontier}).}
GLM and DeepSeek report groundedness / rated accurate ($\ge 1/{=}2$, \%). $\Delta\text{NLL}$ (difference in negative log-likelihood, nats/token) and two-alternative forced-choice (2AFC) accuracy (\%) are judge-free; METEOR $\Delta$ is aligned minus mismatched.
Both rows of each pair share the paired data, optimizer, epochs, loss, and projector; audio, video, and image rows average six target models (Tables~\ref{tab:app_target_llms}, \ref{tab:app_judge_free_metrics}, \ref{tab:app_forward_extended}).}
\label{tab:forward_main}
\footnotesize
\renewcommand{\arraystretch}{0.96}
\setlength{\tabcolsep}{1pt}
\begin{tabularx}{\textwidth}{@{}lZ{.98}Z{.98}Z{1.12}Z{.88}Z{1.04}@{}}
\toprule
\multicolumn{6}{@{}l@{}}{\emph{Panel A: Modalities where post-hoc maps are weak ($k{=}0$ projector vs.\ trained $k{=}4$)}} \\
Modality and configuration & GLM ($\ge 1/{=}2$) & DeepSeek ($\ge 1/{=}2$) & METEOR $\Delta$ & $\Delta\text{NLL}$ & 2AFC \\
\midrule
7T fMRI (\texttt{Qwen3-8B}, $4{\times}2$ subject-encoder pairs): ridge & 8.7~/~0.3 & 7.4~/~0.1 & $+0.008$ & $+0.13$ & \rnd{\pidFmriRidge} \\
7T fMRI (\texttt{Qwen3-8B}): frozen ($k{=}0$) & 9.5~/~0.5 & 7.8~/~0.4 & $+0.011$ & $+0.18$ & \rnd{\pidFmriKzero} \\
\rowcolor{oursbg} \textbf{7T fMRI (\texttt{Qwen3-8B}): trained ($k{=}4$)} & \textbf{27.6~/~3.8} & \textbf{24.1~/~2.0} & \textbf{$+0.039$} & \textbf{$+0.40$} & \textbf{\rnd{\pidFmriKfour}} \\
\rowcolor{oursbg} \textbf{7T fMRI (\texttt{Qwen3.5-27B}, chat prefill): trained ($k{=}4$)} & \textbf{34.8~/~6.8} & \textbf{28.5~/~5.0} & $+0.030$ & $+0.36$ & 86.0 \\
Audio (Clotho): frozen ($k{=}0$) & 67.3~/~15.4 & 62.6~/~12.3 & $+0.020$ & $+0.16$ & \rnd{\pidAudKzero} \\
\rowcolor{oursbg} \textbf{Audio (Clotho): trained ($k{=}4$)} & \textbf{73.1~/~17.9} & \textbf{67.4~/~14.5} & \textbf{$+0.021$} & \textbf{$+0.19$} & \rnd{\pidAudKfour} \\
Video (MSR-VTT): frozen ($k{=}0$) & 63.8~/~11.0 & 55.2~/~8.4 & $+0.032$ & $+0.58$ & \rnd{\pidVidKzero} \\
\rowcolor{oursbg} \textbf{Video (MSR-VTT): trained ($k{=}4$)} & \textbf{66.0~/~12.2} & \textbf{58.1~/~9.7} & \textbf{$+0.037$} & \textbf{$+0.61$} & \rnd{\pidVidKfour} \\
\midrule
\multicolumn{6}{@{}l@{}}{\emph{Panel B: Natural images, matched training pairs, $k{=}0$ projector vs.\ trained $k{=}4$ ($N{=}3{,}600$ per row)}} \\
Vision encoder and configuration & GLM ($\ge 1/{=}2$) & DeepSeek ($\ge 1/{=}2$) & METEOR $\Delta$ & $\Delta\text{NLL}$ & 2AFC \\
\midrule
\texttt{OpenVision-2-L}: frozen ($k{=}0$) & 92.6~/~34.7 & 92.3~/~35.4 & $+0.151$ & $+0.88$ & \rnd{\pidOvKzero} \\
\rowcolor{oursbg} \textbf{\texttt{OpenVision-2-L}: trained ($k{=}4$)} & \textbf{93.6~/~37.6} & \textbf{93.2~/~37.7} & \textbf{$+0.159$} & \textbf{$+0.91$} & \textbf{\rnd{\pidOvKfour}} \\
\texttt{DINOv3-L}: frozen ($k{=}0$, $196$ tokens) & 85.1~/~21.1 & 83.4~/~19.7 & $+0.116$ & $+0.71$ & 92.3 \\
\rowcolor{oursbg} \textbf{\texttt{DINOv3-L}: trained ($k{=}4$, $196$ tokens)} & \textbf{86.7~/~22.8} & \textbf{85.4~/~21.6} & \textbf{$+0.122$} & \textbf{$+0.73$} & \rnd{\pidDlKfour} \\
\bottomrule
\end{tabularx}
\end{table*}

This section presents LN alignment, where we train an encoder to extract shared information between language and perception while preserving modality-specific information.
Specifically, an orthogonal rotation decomposes each token into a shared subspace aligned to a frozen reference language model and a private subspace anchored to the original encoder (Section~\ref{sec:method_split}).
Our training objective involves a trade-off among alignment, covariance preservation, and anchoring to private features (see Section~\ref{sec:method_objective}). The shared features are transferred to other models by fitting a linear map to text data (Section~\ref{sec:method_transport}).

Suppose that an encoder $f_\theta$ produces $K$ tokens $H{\in}\R^{K \times d}$ of width $d$ from an input. We use a frozen copy of this encoder to produce teacher tokens $H^{(0)}$.
A frozen reference language model $g_{\text{ref}}$ is used to encode the paired caption to text states $T_{\text{ref}}{\in}\R^{L_{\text{txt}} \times d_{\text{ref}}}$.
$f_\theta$ is aligned to $g_{\text{ref}}$ once (Figure~\ref{fig:method_arch}).
Different language models exhibit similar text representations at about one third of their depth, so we use layer~13 of \texttt{Qwen3-14B}~\citep{yang2025qwen3} as default reference layer ($d_{\text{ref}}{=}5{,}120$; Section~\ref{sec:ablations}; cf.~\citealp{skean2025layer}). We further use layer~9 of \texttt{Llama-3.2-3B-Instruct}~\citep{meta2024llama32} ($d_{\text{ref}}{=}3{,}072$) as another reference model.

\subsection{Orthogonal Decomposition}
\label{sec:method_split}

To disentangle semantics aligned with language from modality-specific details~\citep{schmidhuber1992factorial,wang2024disentangled}, we learn an orthogonal rotation $Q{\in}SO(d)$ ($Q^\top Q{=}I_d$ and $\det Q{=}1$) that decomposes each encoder token into two complementary subspaces:
\begin{equation}
  Q = \exp(\tfrac{1}{2}(A - A^\top)) \in SO(d), \;\;
  H Q = [H_s \mid H_p].
  \label{eq:ortho_split}
\end{equation}
Given unconstrained $A \in \R^{d \times d}$, we generate $Q$.
Together, the two subspaces $H_s, H_p \in \R^{K \times d/2}$ contain all the information since the rotation does not change the norm $\|H Q\|_F = \|H\|_F$ and is exactly invertible (by $H = [H_s \mid H_p] Q^\top$).
A linear projector with $P_{\text{ref}}{\in}\R^{d/2 \times d_{\text{ref}}}$ and $b_{\text{ref}}{\in}\R^{d_{\text{ref}}}$ is applied to $H_s$, which results in $Z_{\text{ref}} = H_s P_{\text{ref}} + \mathbf{1} b_{\text{ref}}^\top$.
The frozen baseline ($k{=}0$ unfrozen blocks, $H{=}H^{(0)}$) means that we train the same projector $(Q,P_{\text{ref}},b_{\text{ref}})$ on the frozen encoder, with the exact same data, optimizer, epochs, and loss. Therefore, the terms $\mathcal{L}_{\text{geom}}$ and $\mathcal{L}_{\text{ssl}}$ are zero, and any improvement for $k{=}4$ is due to adapting the encoder in the matched projector protocol.
When $k{>}0$, the alignment loss sends encoder gradients through the shared subspace, $\mathcal{L}_{\text{ssl}}$ anchors $H_p$ to teacher features, and $\mathcal{L}_{\text{geom}}$ constrains the spectrum of the full $d{\times}d$ feature covariance (Table~\ref{tab:app_k_ds_sensitivity}).

\begin{figure*}[t]
  \centering
  \includegraphics[width=\textwidth]{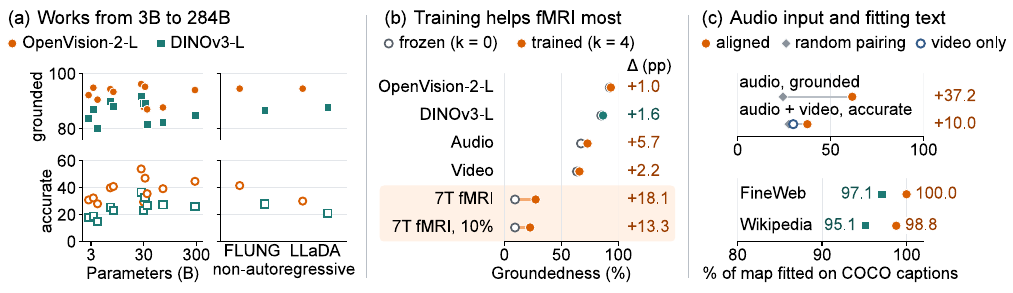}
  \caption{\textbf{One linear map per target reaches models from $3\text{B}$ to $284\text{B}$ parameters, and training helps most where frozen encoders fail.}
  \emph{(a)}~Groundedness and share rated accurate (GLM) across all targets; rightmost is \texttt{DeepSeek-V4-Flash} ($284\text{B}$; Table~\ref{tab:frontier}).
  \emph{(b)}~$\Delta$ is trained ($k{=}4$) minus frozen ($k{=}0$), same projector; the $10\%$ row trains only $k{=}4$ on $10\%$ of fMRI pairs.
  \emph{(c)}~Top: audio attached to \texttt{Qwen4-35B-A3B} without training (DeepSeek). Bottom: web-text linear maps retain $95.1\text{--}100.0\%$ of COCO-caption groundedness (Table~\ref{tab:ablations_bridge}A).\looseness=-1}
  \label{fig:forward_frontier}
\end{figure*}

\subsection{Training Objective}
\label{sec:method_objective}

Our training objective balances the shared subspace alignment with the reference model, the preservation of the full feature covariance, and the anchoring of private features to the frozen encoder. We set the weights for these three objectives as $1{:}1{:}1$.
We use $k{=}4$ unfrozen blocks and $d_s{=}d_p{=}d/2$ for all five modalities and only use in-batch negatives (App.~\ref{app:protocols}).
$\mathcal{L}_{\text{geom}}$ operates on the encoder features before rotation and $\mathcal{L}_{\text{ssl}}$ sees $Q$ with a stop gradient, that is $H_p^{\text{sg}}{:=}H\,\sg(Q_{:,d/2:})$ and $H_{\text{tea},p}{:=}H^{(0)}\,\sg(Q_{:,d/2:})$. Hence only the alignment term updates $Q$.
\begin{equation}
  \scalebox{0.87}{$\mathcal{L}=\mathcal{L}_{\text{align}}(Z_{\text{ref}},T_{\text{ref}})+\mathcal{L}_{\text{geom}}(H,H^{(0)})+\mathcal{L}_{\text{ssl}}(H_p^{\text{sg}},H_{\text{tea},p}).$}
  \label{eq:total_objective}
\end{equation}
The alignment term $\mathcal{L}_{\text{align}} = \tfrac{1}{2}(\mathcal{L}_{\text{global}} + \mathcal{L}_{\text{tok}})$ compares the projected modality states $z$ against the reference text states $t$. A smooth log-polar discrepancy penalizes both angular and radial deviations in state projections.
With normalized vectors with smoothing i.e. $\hat{v}{=}v/\|v\|_\varepsilon$ where $\|v\|_\varepsilon = \sqrt{\|v\|_2^2 + 10^{-12}}$,
\begin{equation}
  d(z,t) = \max(1 - \langle \hat{z}, \hat{t}\rangle, 0)
          + \tfrac{1}{2}(\log\|z\|_\varepsilon - \log\|t\|_\varepsilon)^2.
  \label{eq:log_polar}
\end{equation}
For modality sample $b$ and caption $c$, the global discrepancy $T^{\text{glob}}_{b,c}$ is defined as the average over caption tokens of a soft minimum of $d(z,t)$ over modality tokens (with temperature $s_b$), and the token discrepancy $T^{\text{tok}}_{b,c} {=} \sum_{m,j} P_{m,j}\, d(z_{b,m}, t_{c,j})$ uses a detached unbalanced Sinkhorn plan~\citep{peyre2019computational}.
Each of $\mathcal{L}_{\text{global}}$ and $\mathcal{L}_{\text{tok}}$ is a combination of the matched-pair discrepancy $T_{b,b}$ and a symmetric in-batch InfoNCE where the logits are the negated double-centered batch discrepancies (subtracting the row and column means and adding back the grand mean) divided by the batch temperature (App.~\ref{app:exact_objective}).

The other two terms protect the encoder geometry.
For one batch of tokens $M_{\text{tok}}{=}BK$ which are stacked, we center these tokens and scale them by the teacher root mean square $\sigma_t$ (in \texttt{fp64}). We denote the resulting matrices $\tilde{H}$ and $\tilde{H}_0$.
We calculate the damped covariances as $C_z{=}\tfrac{1}{M_{\text{tok}}}\tilde{H}^\top\tilde{H}{+}\delta I_d$ and $C_t{=}\tfrac{1}{M_{\text{tok}}}\tilde{H}_0^\top\tilde{H}_0{+}\delta I_d$ where $\delta{=}0.05$. $\mathcal{L}_{\text{geom}}$ is the Gaussian Kullback--Leibler (KL) divergence and $\mathcal{L}_{\text{ssl}}$ uses the mean squared error (MSE) between the private features and their teacher counterparts:
\begin{align}
  \mathcal{L}_{\text{geom}} &= \frac{1}{2d}\Big(\tr(C_t^{-1} C_z) - d - \log\det C_z + \log\det C_t\Big), \nonumber\\
  \mathcal{L}_{\text{ssl}} &= \frac{1}{2}\log\!\left(1 + \frac{\mathrm{MSE}(H_p^{\text{sg}}, H_{\text{tea},p})}{\delta \max(\Var(H_{\text{tea},p}), 10^{-8})}\right).
  \label{eq:geom_ssl}
\end{align}

\subsection{Linear Maps from Text}
\label{sec:method_transport}

The linear projector maps $H_s$ into the text space of the reference model. Tokens $Z_{\text{ref}}$ are then transferred to a frozen target model $g_{\text{tgt}}$ via a closed-form linear map.
We pass $6{,}000$ sentences through $g_{\text{ref}}$ and $g_{\text{tgt}}$ ($4{,}000$ for the reverse linear maps of Section~\ref{sec:frontier}) and retain $62{,}305$ to $70{,}325$ states with matched subwords for the six core targets (more details in App.~\ref{app:layer_coupling}).
With these we compute the means $(\mu_x, \mu_y)$, covariances $(\Sigma_x, \Sigma_y, \Sigma_{xy})$, and scales $\bar{\lambda}_x{=}\tr(\Sigma_x)/d_{\text{ref}}$ and $\bar{\lambda}_y{=}\tr(\Sigma_y)/d_{\text{tgt}}$.
We use regularization with $\Sigma_{x,\tau}{=}\Sigma_x{+}\tau_x I$ where $\tau_x{=}\lambda_{\text{rel}}\bar{\lambda}_x$ ($\tau_y{=}10^{-4}\bar{\lambda}_y$). See App.~\ref{app:protocols}.
Canonical correlation analysis (CCA) followed by an orthogonal Procrustes step gives
\begin{align}
  C_{\text{CCA}} &= \Sigma_{x,\tau}^{-1/2}\Sigma_{xy}(\Sigma_y + \tau_y I)^{-1/2} = U \Lambda V^\top, \nonumber\\
  W_{\text{BW}} &= \Sigma_{x,\tau}^{-1/2} U V^\top \Sigma_y^{1/2}, \; b_{\text{BW}} = \mu_y - W_{\text{BW}}^\top \mu_x.
  \label{eq:wbw_operator}
\end{align}
If $\tau_y{=}0$ ($d_{\text{ref}}{=}d_{\text{tgt}}$), $\Sigma_y{\succ}0$ and the rotation $R^*{=}UV^\top$ is the orthogonal polar factor $U_{\text{pol}}$, then $W_{\text{BW}}$ is the Gaussian Bures--Wasserstein (BW) optimal transport map~\citep{bhatia2019bures,peyre2019computational} (App.~\ref{app:proof_thm2}).
For $\tau_y{=}0$, we see that ridge regression instead shrinks the transported covariance by $\Lambda^2$ in the canonical directions (see App.~\ref{app:proof_thm2}).
Encoder alignment is only run once per encoder (it takes $0.32\text{--}2.5$\,h on one H100 GPU; see Table~\ref{tab:app_train_hparams}), and fitting the linear map can be done in less than a minute on CPU from cached states.
We insert $\tilde{Z} = Z_{\text{ref}}W_{\text{BW}} + \mathbf{1}b_{\text{BW}}^\top$ at about one third of the target's depth or at a model-specific depth (more details in App.~\ref{app:protocols}; see Table~\ref{tab:app_target_llms}).
Since the text inputs will never go through this linear map, we never change the text behaviors of the target. And because all encoders aligned to the same reference share one linear map per target, a new target needs one map, not encoder retraining.

\subsection{Theoretical Properties}
\label{sec:method_theory}

Two algebraic properties motivate the joint objective and the linear map (proofs and Proposition~\ref{prop:mass_bias} in App.~\ref{app:proofs}).
We show why regularizers cannot rotate the shared subspace (Theorem~\ref{thm:subspace}), and bound the transport error of a linear map (Theorem~\ref{thm:bw_transport}, App.~\ref{app:proof_thm2}).
App.~\ref{app:exact_objective} tracks subspace separation via Schur-complement coding-rate decomposition over training.\looseness=-1

\begin{theorem}[Norm Preservation and Covariance Equality]
\label{thm:subspace}
Given a rotation $Q \in SO(d)$, we have the decomposed student tokens $HQ = [H_s \mid H_p]$ and similarly decomposed teacher tokens $H^{(0)}Q = [H_{\text{tea},s} \mid H_{\text{tea},p}]$.
\emph{(a)}~$Q$ preserves norms and exactly inverts, and it orthogonally decomposes the teacher drift: $\|H{-}H^{(0)}\|_F^2 = \|H_s{-}H_{\text{tea},s}\|_F^2 + \|H_p{-}H_{\text{tea},p}\|_F^2$. The loss $\mathcal{L}_{\text{ssl}}$ is strictly increasing in the normalized private MSE.
\emph{(b)}~$\mathcal{L}_{\text{geom}} \ge 0$ and is zero iff the regularized covariances match, bounding each whitened-ratio eigenvalue deviation. As $\mathcal{L}_{\text{geom}}$ and $\mathcal{L}_{\text{ssl}}$ are not backpropagated to $Q$, only $\mathcal{L}_{\text{align}}$ moves $Q$. All three update $f_\theta$.\looseness=-1
\end{theorem}

App.~\ref{app:proofs} further bounds the modality--text mismatch $\|z_{\text{ref}}{-}x_{\text{ref}}\|_2$ in Eq.~\eqref{eq:transport_error_bound} of Theorem~\ref{thm:bw_transport} by $\sqrt{2d_0}$ times the larger of the two vector norms, where $d_0$ is the unsmoothed log-polar cost (Eq.~\eqref{eq:log_polar} with $\varepsilon{=}0$), for all nonzero vectors.

\begin{figure*}[t]
  \centering
  \includegraphics[width=\textwidth]{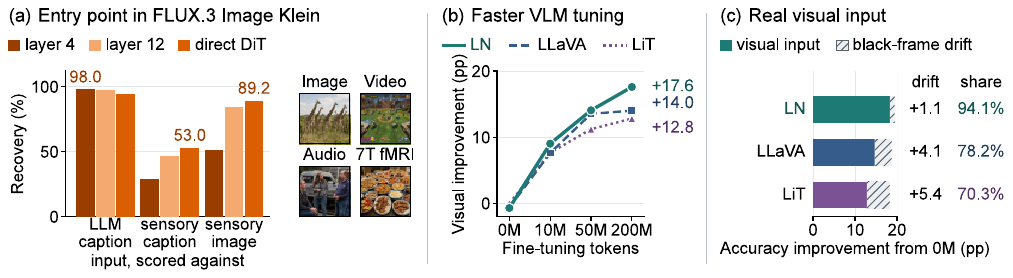}
  \caption{\textbf{Linear maps also drive image generators, and aligned encoders speed up vision-language model (VLM) tuning.}
  \emph{(a)}~Recovery of native-prompt improvement in \texttt{FLUX.3 Image Klein} (SigLIP-2 similarity, aligned minus mismatched). Language-model states work best via the text encoder (layer~4: $98.0\%$ caption-scored; layer~12: $96.3\%$ image-scored), sensory tokens via direct DiT conditioning ($53.0\%$/$89.2\%$ against captions/images); right: selected outputs (App.~\ref{app:galleries}).
  \emph{(b--c)}~\texttt{K2-Horizon-3.7B} with frozen \texttt{V-JEPA~2.1-L}: \textbf{LN} reaches $+14.1$\,pp visual improvement (real $-$ black-frame) at $50\text{M}$ tokens, above both $200\text{M}$-token baselines (Table~\ref{tab:app_reverse_sft_extended}B).\looseness=-1}
  \label{fig:reverse_sft}
\end{figure*}

\section{Experimental Setup}
\label{sec:setup}

\paragraph{Encoders and targets.}
We align six encoders with Eq.~\eqref{eq:total_objective}: \texttt{DINOv3-L/16}~\citep{dinov32025} and \texttt{OpenVision-2-L/14}~\citep{liu2025openvision2} on images, \texttt{Dasheng-0.6B}~\citep{dasheng2024} on audio (AudioCaps; \citealp{kim2019audiocaps}), \texttt{V-JEPA~2.1-L/384}~\citep{murlabadia2026vjepa21} on video (MSR-VTT and VALOR; \citealp{xu2016msrvtt,liu2025valor}), and our \texttt{Brain-JEPA} and \texttt{Brain-MAE} (objectives of \citealp{dong2024brainjepa,he2022mae}) on 7T fMRI of the four full-session Natural Scenes Dataset (NSD) subjects~\citep{allen2022nsd}.
In App.~\ref{app:timeseries}, we also add \texttt{Chronos-3-Base} time series as the fifth modality.
We use $13$ frozen targets in Tables~\ref{tab:frontier} and~\ref{tab:app_target_llms}, from eight different families and ranging from $3\text{B}$ to $284\text{B}$ parameters.

\paragraph{Judged descriptions.}
For each stimulus, each target gives two descriptions (aligned input and mismatched control), which are placed in a single anonymized pool in random order.
The descriptions are scored by two open-weight blind judges, \textbf{GLM-5.3-Flash}~\citep{zai2026glm53flash} (\textbf{GLM}) and \textbf{DeepSeek-V4.1-Flash}~\citep{deepseek2026v41flash} (\textbf{DeepSeek}), on a scale of unrelated ($0$), partially grounded ($1$), or accurate ($2$) against human references. They receive no information about the encoder, target, or condition (see details in App.~\ref{app:judges}).
We report \textbf{groundedness} (${\ge}1$) and the share \textbf{rated accurate} (${=}2$).
Three blinded human raters reach Krippendorff's $\alpha{=}0.83$. In terms of quadratic weighted kappa (QWK) against the median rater score, GLM achieves a score of $0.84$, and DeepSeek achieves $0.87$ (Table~\ref{tab:app_three_rater}). Inter-judge $\text{QWK}{\approx}0.85$ on $\icmlTotalPairs$ outputs.

\paragraph{Judge-free measures and reproducibility.}
In addition to the judges, we consider two decoding-free measures: $\Delta\text{NLL} = \text{NLL}_{\text{mism}} - \text{NLL}_{\text{aligned}}$ (nats/token) and \textbf{two-alternative forced-choice (2AFC) accuracy}, the fraction of captions where $\Delta\text{NLL}{>}0$ (chance is $50\%$).
We also report CIDEr-D~\citep{vedantam2015cider}, ROUGE-L~\citep{lin2004rouge}, METEOR~\citep{banerjee2005meteor} and BERTScore~\citep{zhang2020bertscore} results in Table~\ref{tab:app_judge_free_metrics}.
For significance testing, we use stimulus-clustered sign-flip permutation for judges, and paired Wilcoxon test for continuous measures (see App.~\ref{app:protocols}).
The encoders, language models, and judges are all open-weight. The code, projectors, linear maps, and evaluation scripts will be publicly released.

\section{Results}
\label{sec:results}
We first show where training helps most, then how aligned encoders transfer to other models, preserve perception, and make vision-language tuning more efficient.

\subsection{Where Training Helps Most}
\label{sec:forward}

\begingroup\spaceskip=0.95\fontdimen2\font plus \fontdimen3\font minus 1.3\fontdimen4{7T fMRI.}
We find that training encoder blocks helps brain recordings the most (Table~\ref{tab:forward_main}A, Figure~\ref{fig:forward_frontier}b).
On \texttt{Qwen3-8B}, the frozen encoder ($k{=}0$) reaches $9.5\%$ groundedness, close to the post-hoc ridge map.
With $k{=}4$, training with this data improves GLM groundedness to $27.6\%$ ($+18.1$\,pp, $p{=}10^{-4}$), with $3.8\%$ rated accurate. Using just $10\%$ of the data reaches $22.7\%$ groundedness, $+13.3$\,pp over $k{=}0$ with full data.
2AFC improves by $+11.4$\,pp from $\rnd{\pidFmriKzero}\%$ to $\rnd{\pidFmriKfour}\%$ ($p{<}10^{-4}$, Tab.~\ref{tab:app_pid}).
With a residual multilayer perceptron (MLP) projector (which has the same $28.35\text{M}$ trainable parameters as $k{=}4$), we obtain only $13.6\%$ DeepSeek groundedness (vs. $k{=}4$'s $24.5\%$, $p{=}2.0{\times}10^{-5}$; Table~\ref{tab:app_fmri_mlp_ctrl}). As such, most of the $k{=}4$ improvement is due to the adapted encoder blocks.
On three more targets, trained fMRI alignment achieves $22.3\text{--}34.8\%$ groundedness, peaking on \texttt{Qwen3.5-27B}. Every subject, encoder, and target outperforms mismatched inputs ($p{\le}9.63{\times}10^{-8}$, Table~\ref{tab:app_fmri_full}).\looseness=-1\par\endgroup

\paragraph{Audio and video.}
Training the encoder blocks ($k{=}4$) helps both modalities. On Clotho~\citep{drossos2020clotho} audio, $k{=}4$ outperforms $k{=}0$ on all six targets ($+5.7$\,pp GLM). On MSR-VTT video, it outperforms $k{=}0$ on five of six ($+2.2$\,pp, $p{\le}.0442$), and METEOR, BERTScore, and $\Delta\text{NLL}$ all rise (Table~\ref{tab:app_judge_free_metrics}).
DeepSeek groundedness rises (audio $62.6\%{\to}67.4\%$, video $55.2\%{\to}58.1\%$). 2AFC accuracy stays flat for both modalities, while $\Delta\text{NLL}$ margins widen ($p{\le}5.17{\times}10^{-4}$; App.~\ref{app:pid}).

\paragraph{Natural images.}
For natural images, the frozen encoders already provide a shared subspace with a high variance fraction, which enables post-hoc maps to work~\citep{sun2026whatmatters}.
With $k{=}4$ on the same $109.6\text{k}$ COCO pairs, the improvement is smaller but consistent: pooled over both encoders, it is positive on all six targets, with means of $+1.3$\,pp GLM groundedness and $+2.3$\,pp rated accurate ($p{\le}.0010$; Table~\ref{tab:forward_main}B).
Improvements shrink as frozen features better predict caption semantics: largest on 7T fMRI, moderate on audio and video, and smallest on natural images, where $k{=}4$ isolates language-relevant variance in $H_s$ while preserving dense geometry in $H_p$ (Table~\ref{tab:vitl_pareto}).

\begin{table*}[t]
\centering
\caption{\textbf{Same-scale \texttt{ViT-L} encoders: language transfer and dense perception.}
Language columns average six targets (GLM $\ge 1/{=}2$, CIDEr-D, $\Delta\text{NLL}$). All \texttt{DINOv3-L}, \texttt{C-RADIOv3-L}, and \texttt{SigLIP-2-L/16} rows share the same projector training pairs and dual-judge pool; \texttt{OpenVision-2-L} uses the Table~\ref{tab:forward_main}B pool. Rotated rows use $[H_s,H_p]$; unrotated rows use $[H_s,H_p]Q^\top$. \textbf{Bold}: best overall; \underline{underline}: best aligned \texttt{DINOv3-L}. Resolution, token counts, and dense-metric definitions in App.~\ref{app:protocols}.}
\label{tab:vitl_pareto}
\scriptsize
\renewcommand{\arraystretch}{0.95}
\setlength{\tabcolsep}{1.5pt}
\begin{tabularx}{\textwidth}{@{}lZ{1.10}Z{1.26}Z{0.56}Z{0.56}Z{1.31}Z{1.29}Z{1.41}Z{0.51}@{}}
\toprule
\texttt{ViT-L} Encoder~/~Subspace ($D$) & GLM ($\ge 1/{=}2$) & CIDEr~/~$\Delta\text{NLL}$ & SPair$\uparrow$ & ADE$\uparrow$ & Depth$\downarrow$ ($\delta_1\uparrow$) & Normal$^\circ\downarrow$ & MSA ($d_{\text{MSA}}$) & rFID$\downarrow$ \\
\midrule
\rowcolor{oursbg} \textbf{\texttt{DINOv3-L}: Ours $k{=}4$ $H_{\text{full}}$ ($1024$, rotated)} & 86.9~/~22.8 & 0.129~/~$+0.73$ & \underline{56.8} & \textbf{\underline{53.5}} & 0.3642~(93.0\%) & 20.0$^\circ$ & 0.9891~(.0109) & \textbf{9.02} \\
\rowcolor{oursbg} \textbf{\texttt{DINOv3-L}: Ours $k{=}4$ $[H_s,H_p]Q^\top$ (unrotated)} & 86.9~/~22.8 & 0.129~/~$+0.73$ & 56.8 & -- & \underline{0.3628}~(\underline{93.1\%}) & 19.5$^\circ$ & 0.9891~(.0109) & -- \\
\texttt{DINOv3-L}: Ours $k{=}4$ $H_p$ ($512$, private) & -- & -- & \underline{56.8} & 51.5 & 0.3988~(90.3\%) & \underline{19.4$^\circ$} & \underline{0.9915~(.0085)} & 9.73 \\
\texttt{DINOv3-L}: Ours $k{=}4$ $H_s$ ($512$, shared) & 86.9~/~22.8 & 0.129~/~$+0.73$ & 51.9 & 52.6 & 0.3909~(91.5\%) & 21.6$^\circ$ & 0.9854~(.0146) & 10.16 \\
\texttt{DINOv3-L}: Frozen $k{=}0$ (rotated / unrotated) & 85.1~/~20.8 & 0.117~/~$+0.71$ & \textbf{57.0} & 53.3 & 0.3632~/~\textbf{0.3616} & 19.6$^\circ$~/~\textbf{19.0$^\circ$} & 1.0000~(${\le}10^{-5}$) & -- \\
\texttt{DINOv3-L}: Ours $k{=}4$ w/o $\mathcal{L}_{\text{geom}}$ (unrotated) & 87.4~/~23.4 & 0.134~/~$+0.73$ & 56.6 & -- & 0.3637~(\textbf{93.2\%}) & 19.6$^\circ$ & 0.9842~(.0158) & -- \\
\rowcolor{oursbg} \textbf{\texttt{OpenVision-2-L}: Ours $k{=}4$ $H_{\text{full}}$ ($1024$, rotated)} & \textbf{93.6~/~37.6} & \textbf{0.193~/~$+0.91$} & 22.7 & 38.4 & 0.5392~(79.6\%) & 31.0$^\circ$ & 0.9425~(.0575) & 11.55 \\
\midrule
\texttt{C-RADIOv3-L}~\citep{heinrich2025radiov25} ($k{=}0$ projector) & 87.2~/~25.4 & 0.126~/~$+0.75$ & 54.7 & 51.4 & 0.3643~(92.6\%) & 19.3$^\circ$ & -- & -- \\
\texttt{SigLIP-2-L/16-512}~\citep{tschannen2025siglip2} ($k{=}0$ projector) & 90.3~/~29.9 & 0.151~/~$+0.83$ & 40.6 & 42.3 & 0.4710~(84.7\%) & 26.7$^\circ$ & -- & -- \\
\midrule
Unmodified \texttt{DINOv3-L} & -- & -- & \textbf{57.0} & 53.5 & \textbf{0.3616}~(93.0\%) & \textbf{19.0$^\circ$} & \textbf{1.0000~(.0000)} & 9.04 \\
\texttt{PE-Spatial-L/14-448}~\citep{bolya2025perceptionencoder} & -- & -- & 50.5 & 47.7 & 0.3660~(92.1\%) & 21.8$^\circ$ & -- & -- \\
\texttt{TIPSv2-L/14}~\citep{cao2026tipsv2} & -- & -- & 48.2 & 50.0 & 0.3754~(92.0\%) & 21.8$^\circ$ & -- & -- \\
\bottomrule
\end{tabularx}
\end{table*}

\begin{table}[t]
\centering
\caption{\textbf{Zero-pair transfer to frontier and non-autoregressive targets.}
Groundedness / rated accurate ($\ge 1/{=}2$, \%). For \texttt{OpenVision-2-L} ($N{=}600$), both judges separate aligned from mismatched inputs on every target ($p{\le}1.1{\times}10^{-19}$; Table~\ref{tab:app_forward_extended}).}
\label{tab:frontier}
\footnotesize
\renewcommand{\arraystretch}{0.96}
\setlength{\tabcolsep}{2pt}
\begin{tabularx}{\columnwidth}{@{}>{\raggedright\arraybackslash}Xccc@{}}
\toprule
 & \multicolumn{2}{c}{\texttt{OpenVision-2-L}} & \texttt{DINOv3-L} \\
\cmidrule(lr){2-3}\cmidrule(lr){4-4}
Frozen target & GLM & DeepSeek & GLM \\
\midrule
\texttt{Qwen3-32B} & \textbf{95.2\,/\,47.0} & \textbf{96.2\,/\,44.3} & 89.0\,/\,\textbf{32.7} \\
\texttt{DeepSeek-V4-Flash} & 94.0\,/\,44.7 & 93.7\,/\,41.7 & 84.7\,/\,26.0 \\
\texttt{Llama-3.3-70B-FP8} & 87.7\,/\,39.2 & 86.8\,/\,31.5 & 82.2\,/\,27.2 \\
\texttt{Nemotron-3-Nano-30B-A3B} & 87.8\,/\,29.3 & 84.7\,/\,25.3 & \textbf{89.2}\,/\,23.2 \\
\texttt{Qwen4-35B-A3B} & 87.0\,/\,35.5 & 86.2\,/\,29.3 & 81.5\,/\,26.5 \\
\texttt{FLUNG-8B} & 94.5\,/\,41.5 & 94.3\,/\,35.0 & 86.7\,/\,27.8 \\
\texttt{LLaDA-8B} & 94.5\,/\,30.0 & 86.3\,/\,15.7 & 87.8\,/\,21.0 \\
\bottomrule
\end{tabularx}
\end{table}

\subsection{Transfer to Other Models}
\label{sec:frontier}

\paragraph{Frontier language models.}
\label{sec:forward_frontier}
The linear map transfers to various models, ranging from $30\text{B}$ to $284\text{B}$ parameters, without any paired multimodal data (see Table~\ref{tab:frontier}).
Both judges rate the descriptions from aligned \texttt{OpenVision-2-L} as accurate and those from mismatched inputs as unrelated for $204$ stimuli with zero reversals on \texttt{Qwen3-32B}.
\texttt{DeepSeek-V4-Flash}~\citep{deepseek2026v4flash} ($284\text{B}$) attains $94.0\%$ groundedness and $44.7\%$ rated accurate. In MMStar~\citep{chen2024mmstar} coarse perception, it attains point-wise mutual information (PMI) accuracy that is $+18.4$\,pp better than using mismatched images (with \texttt{OpenVision-2-L}), and $+16.0$\,pp better (with \texttt{DINOv3-L}; Table~\ref{tab:app_ds284b_mmstar}).
\texttt{Llama-3.3-70B-FP8} has $87.7\%$ groundedness. The Mamba-2 mixture-of-experts (MoE) \texttt{Nemotron-3-Nano-30B-A3B}~\citep{nvidia2025nemotron3nano} has $89.2\%$ groundedness with \texttt{DINOv3-L}.

\paragraph{Non-autoregressive and looped models.}
Non-autoregressive targets are reached with the same linear maps. With \texttt{OpenVision-2-L}, flow-based \texttt{FLUNG-8B}~\citep{abdessaied2026flung} (with up to $32$ early-stopped flow steps) and masked-diffusion \texttt{LLaDA-8B}~\citep{nie2025llada} both reach $94.5\%$ groundedness, and \texttt{FLUNG-8B} reaches COCO CIDEr-D $0.495$. The maps also reach the looped MoE \texttt{Inkling-2-Mini}~\citep{inkling2026} ($97.2\%$ image, $91.5\%$ audio, $83.2\%$ video; App.~\ref{app:looped_moe}).

\paragraph{A vision-language model, cooperating encoders, and new modalities.}
\texttt{Dasheng-0.6B} audio attached to native-vision \texttt{Qwen4-35B-A3B}~\citep{qwen2026qwen4} (no training; $70.8\%$ on \texttt{VALOR-AVQA}~\citep{riahi2025valor32kavqa}; $+1.9$\,pp over mismatched audio) adds $+3.3$\,pp over video alone on answer-prior-corrected audio-visual questions ($p{=}.0444$). See Table~\ref{tab:app_qwen4_sweep}.
Separately aligned video and audio encoders, trained without paired clips, retrieve matching clips at $18.5{\times}$ chance in the reference model's text space. When fed together to four text-only language models, matched video and audio outperform the shuffled pairings in all $16$ settings (Table~\ref{tab:app_av_multistream}).
For aligned \texttt{Chronos-3-Base}~\citep{ansari2026chronos3} time series (which have no text inputs), the encoder achieves $69.6\%$ 2AFC accuracy (chance $50\%$) across five unseen language models, using \texttt{Llama-3.2-3B-Instruct} layer~9 as the reference, while its M4 weighted quantile loss remains within $0.25\%$ of the unmodified encoder. Details are in App.~\ref{app:timeseries}.

\paragraph{Image generators via reverse linear maps.}
We fit a reverse linear map (Eq.~\eqref{eq:wbw_operator} in reverse) to steer frozen $1024\text{px}$ diffusion transformers (DiTs) without decoding text (Figure~\ref{fig:reverse_sft}a, Table~\ref{tab:app_reverse_sft_extended}A, App.~\ref{app:galleries}).
In \texttt{Z-Image-Turbo}~\citep{zimage2025}, six language models restore $98.0\text{--}99.4\%$ of native text improvement ($p{\le}6.32{\times}10^{-18}$), and 7T fMRI restores $36.1\%$ of the image improvement.
On \texttt{FLUX.3 Image Klein}~\citep{bfl2026flux3klein}, injecting language-model states into the text encoder works best ($98.0\%$ of the native prompt's caption-scored improvement at layer~4), while sensory tokens are best injected directly into the DiT ($53.0\%$/$89.2\%$ against captions/images).

\begin{figure*}[t]
  \centering
  \includegraphics[width=\textwidth]{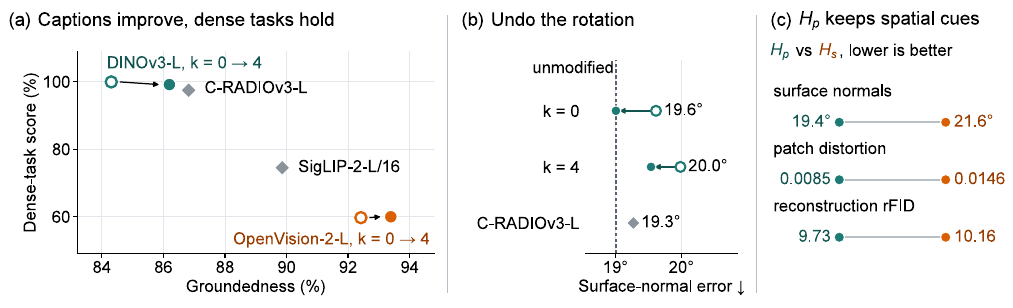}
  \caption{\textbf{Better captions without losing dense perception.}
  \emph{(a)}~Zero-pair groundedness vs.\ dense-task score relative to unmodified \texttt{DINOv3-L}. Training ($k{=}4$) raises \texttt{DINOv3-L} to match \texttt{C-RADIOv3-L} ($k{=}0$ projector) at the top dense score.
  \emph{(b)}~NYUv2 normal error in the rotated basis (hollow) and after $Q^\top$ (filled): drift vanishes at $k{=}0$ and shrinks by $45.6\%$ at $k{=}4$.
  \emph{(c)}~$H_p$ outperforms $H_s$ on normals, $d_{\text{MSA}}$, and rFID (lower is better; Tables~\ref{tab:vitl_pareto},~\ref{tab:rae_rfid_main}; App.~\ref{app:breakdowns}).}
  \label{fig:vitl_pareto}
\end{figure*}

\subsection{Preserved Perception}
\label{sec:perception}

\paragraph{Dense perception.}
On the dense prediction tasks in the ProbeBench~\citep{endo2026probebench} (SPair-71k~\citep{min2019spair}, ADE20K~\citep{zhou2017ade20k}, NYUv2~\citep{silberman2012nyuv2} depth and normals), we find that the aligned \texttt{DINOv3-L} outperforms \texttt{C-RADIOv3-L}, \texttt{PE-Spatial-L/14}~\citep{bolya2025perceptionencoder}, \texttt{TIPSv2-L/14}~\citep{cao2026tipsv2}, and \texttt{SigLIP-2-L/16}~\citep{tschannen2025siglip2} in $15$ out of $16$ comparisons (the only underperformance is on normals against \texttt{C-RADIOv3-L}: $19.5^\circ$ vs.\ $19.3^\circ$; Table~\ref{tab:vitl_pareto}, App.~\ref{app:vlms_in1k_joint}).
When using the original coordinates, aligned \texttt{DINOv3-L} maintains $99.6\%$ of its SPair-71k accuracy and $99.97\%$ of its NAVI~3D~\citep{jampani2023navi} accuracy. The same-scale comparison, exact inverse rotation and separation of semantics and geometry between the two subspaces are in App.~\ref{app:detailed_main}.\looseness=-1

\subsection{VLM Tuning}
\label{sec:vlm_sft}

Aligned encoders improve the efficiency of vision-language tuning.
We keep \texttt{K2-Horizon-3.7B}~\citep{ifm2026k2horizon} and its $200\text{M}$-token schedule (Figure~\ref{fig:reverse_sft}b--c) fixed. We swap in only the frozen \texttt{V-JEPA~2.1-L} front end: LN, self-supervised (\texttt{LLaVA}), or contrastively tuned (\texttt{LiT}).
LN reaches $+14.1$\,pp visual improvement at $50\text{M}$ tokens, above both $200\text{M}$-token baselines ($4\times$ fewer tokens). At $200\text{M}$, it reaches $+17.6$\,pp ($\icmlSftVisualShare$ visual share) with $+1.1$\,pp black-frame drift versus baselines' $+4.1$ and $+5.4$\,pp (App.~\ref{app:vlms_in1k_joint}).

\begin{table}[t]
\centering
\caption{\textbf{Linear maps need only generic text, and each preservation loss guards a distinct encoder property.}
\emph{A:} Text-only linear maps into \texttt{Qwen3.5-27B} layer~21, each fitted on $6{,}000$ sentences ($62.3\text{k}$ tokens) of one corpus. GLM and DeepSeek report groundedness~/~accurate (\%, $N{=}600$); POPE AUROC (area under the receiver operating characteristic curve) uses $K{=}64$ tokens.
\emph{B:} Loss weights $\mathcal{L}_{\text{align}}{:}\mathcal{L}_{\text{geom}}{:}\mathcal{L}_{\text{ssl}}$ on $109.6\text{k}$ \texttt{DINOv3-L} pairs: effective rank (teacher $353.8$), covariance KL, MSE to the teacher, SPair-71k percentage of correct keypoints (PCK@$0.10$; teacher $57.0$), and DeepSeek groundedness~/~accurate (\%, $N{=}3{,}600$ per row; Table~\ref{tab:app_loss_2x2}).\looseness=-1}
\label{tab:ablations_bridge}
\scriptsize
\renewcommand{\arraystretch}{0.96}
\setlength{\tabcolsep}{2pt}
\begin{tabularx}{\columnwidth}{@{}lYYY@{}}
\toprule
\multicolumn{4}{@{}l@{}}{\emph{Panel A: Which text should fit the linear map?}} \\
Linear-map corpus & GLM & DeepSeek & POPE AUROC \\
\midrule
\multicolumn{4}{@{}l@{}}{\texttt{OpenVision-2-L} (reference: \texttt{Qwen3-14B} layer~13)} \\
COCO captions & 96.2~/~52.5 & 96.2~/~53.7 & \textbf{91.6} \\
\rowcolor{oursbg} \textbf{FineWeb web text} & \textbf{96.2~/~52.2} & \textbf{95.8~/~51.5} & 90.7 \\
Wikipedia articles & 95.0~/~50.2 & 94.2~/~49.3 & 89.8 \\
\midrule
\multicolumn{4}{@{}l@{}}{\texttt{DINOv3-L} (reference: \texttt{Llama-3.2-3B-Instruct} layer~9)} \\
COCO captions & 92.0~/~34.2 & 90.2~/~32.8 & \textbf{91.1} \\
\rowcolor{oursbg} \textbf{FineWeb web text} & \textbf{89.3~/~33.5} & \textbf{88.8~/~31.5} & 89.4 \\
Wikipedia articles & 87.5~/~33.3 & 88.2~/~30.3 & 89.3 \\
\bottomrule
\end{tabularx}

\vspace{4pt}
\begin{tabularx}{\columnwidth}{@{}lYYYYY@{}}
\toprule
\multicolumn{6}{@{}l@{}}{\emph{Panel B: What does each loss term do?}} \\
Loss & Eff.\ rank & KL & MSE & SPair-71k & DeepSeek \\
\midrule
\rowcolor{oursbg} \textbf{Ours (1:1:1)} & \textbf{348.5} & \textbf{0.0029} & \textbf{0.0725} & \textbf{56.8} & 84.9~/~18.4 \\
No $\mathcal{L}_{\text{geom}}$ (1:0:1) & 320.1 & 0.0396 & 0.1099 & 56.6 & 85.4~/~18.9 \\
No $\mathcal{L}_{\text{ssl}}$ (1:1:0) & 342.9 & 0.0100 & 0.7730 & 54.6 & 88.8~/~23.2 \\
$\mathcal{L}_{\text{align}}$ only (1:0:0, $d_s{=}d$) & 145.6 & 1.8672 & 2.7153 & 26.1 & \textbf{92.6~/~31.6} \\
\bottomrule
\end{tabularx}
\end{table}

\section{Ablation Study}
\label{sec:ablations}

\paragraph{Loss terms.}
Each term plays a distinct role (Table~\ref{tab:ablations_bridge}B). Removing $\mathcal{L}_{\text{geom}}$ moves groundedness by ${\le}0.64$\,pp ($p{\ge}.14$; App.~\ref{app:breakdowns}), but raises covariance KL $13.9\times$ and patch distortion $d_{\text{MSA}}$ $1.45\times$.
In addition, removing only $\mathcal{L}_{\text{ssl}}$ decreases the result on SPair-71k from $56.8\%$ to $54.6\%$ and increases the full MSE $10.7\times$.
With only $\mathcal{L}_{\text{align}}$ (i.e., $1{:}0{:}0$, with all dimensions shared), DeepSeek rates $92.6\%$ of descriptions as grounded, yet effective rank drops to $145.6$ and SPair-71k to $26.1\%$.
We find that the full objective maintains $98.5\%$ of the teacher's effective rank and SPair-71k is within $0.3$\,pp of the teacher's (see App.~\ref{app:breakdowns}).
On \texttt{DINOv3-B}, removing $\mathcal{L}_{\text{geom}}$ costs $2.6$\,pp DeepSeek groundedness ($p{=}.0082$, Table~\ref{tab:app_bridge_ablation_extended}).

\paragraph{Reference layer.}
Layer~13 of \texttt{Qwen3-14B}, which is at about one third of depth, achieves the highest held-out $R^2$ on each of five target language models from different families, compared to all the sampled source layers (Figure~\ref{fig:method_arch}b).
Linear maps from layers~0 and~40 underperform those from layer~13 on all five targets. The effective rank of normalized tokens drops from $448$ (layer~13) to $50$ (layer~40) (App.~\ref{app:layer_coupling}).

\paragraph{Text used to fit the linear map.}
FineWeb or Wikipedia sentences, instead of image captions, retain $95.1\text{--}100.0\%$ of COCO-caption groundedness on \texttt{Qwen3.5-27B} and reach $89.3\text{--}90.7\%$ POPE~\citep{li2023pope} AUROC (Table~\ref{tab:ablations_bridge}A).

\paragraph{Second reference model.}
Using \texttt{Llama-3.2-3B-Instruct} layer~9 as reference and training ($k{=}4$) improves GLM groundedness over $k{=}0$ by $+4.1$\,pp on audio ($73.5\%{\to}77.7\%$) and $+1.4$\,pp on video ($68.2\%{\to}69.6\%$) on the five targets that are not used as reference (in either alignment). DeepSeek confirms that both modalities are improved.
We note that on these targets there is no significant difference between these two reference models (audio $p{=}.086$, video $p{=}.916$; App.~\ref{app:detailed_main}).

\section{Related Work}
\label{sec:related}
\label{sec:related_conclusion}

\paragraph{Platonic alignment and transport.}
The Platonic Representation Hypothesis (PRH)~\citep{huh2024platonic} suggests that different models trained on different modalities should converge to a common model of reality, and \citet{huh2024platonic} report stronger alignment with increasing model scale.
JEPAs converge up to a rotation~\citep{balestriero2026jepaprh}, text JEPAs reason over unpaired modalities~\citep{balestriero2026platonicreasoning}, and zero-pair alignment depends on the shared-subspace variance fraction~\citep{sun2026whatmatters}.
Other works study related phenomena such as alignment emergence~\citep{herbst2026prh}, frozen geometries~\citep{bhattacharjee2026distributions,mashiah2026unimodal}, debiased similarity~\citep{kutlu2026ckastar}, and alignment illusions~\citep{wang2026alignmentillusion}.
Post-hoc maps~\citep{vec2vec2025,balasubramanian2026masterkey,platoskey2026}, unpaired transport \citep{schnaus2026geowarp}, and adapters~\citep{liao2025langbridge,portal2026,savera2026} leave encoders frozen. We train the top blocks with the orthogonal decomposition and link the targets by closed-form linear maps~\citep{bhatia2019bures,peyre2019computational}.

\paragraph{Encoders and vision--language models.}
Contrastive models align representations either through pairwise methods~\citep{radford2021clip,zhai2022lit}, a shared anchor~\citep{girdhar2023imagebind,zhu2024languagebind}, or dense losses~\citep{bolya2025perceptionencoder,heinrich2025radiov25,tschannen2025siglip2,cao2026tipsv2}.
VLMs~\citep{li2023blip2,liu2023llava,han2024onellm,liu2024llava15,tong2024cambrian,bai2025qwen3vl,cho2025PerceptionLM,molmo32026} learn per-pair connectors and damage dense prediction~\citep{endo2026probebench}. A concurrent work decodes frozen visual tokens into per-token text~\citep{parchamiaraghi2026descriptok}, whereas we maintain a continuous aligned subspace.
Joint tokenizers~\citep{bachmann2024fourm21,liu2026tuna,toskov2026omnidimm}, diffusion routers~\citep{liu2026mos}, and compact encoders~\citep{shtopko2026omnideberta} do not connect self-supervised encoders with frozen models without pairs.
The teacher-anchored private subspace $H_p$ complements geometric regularizers~\citep{hou2026sdlip,mantri2026deal,tong2026scalerae,zheng2025rae}, while brain decoders~\citep{scotti2024mindeye2,banville2026universal,careil2026brainperceptiondecoder} and time-series language models~\citep{langer2025opentslm} learn dedicated adapters in lieu of mapping once into $H_s$ (App.~\ref{app:timeseries}, \citealp{ansari2026chronos3}).

\section{Conclusion and Discussion}
\label{sec:conclusion}

Language-Native representation learning treats cross-modal convergence as a training objective while preserving native geometry in a private subspace.
We observe that in all five modalities, using adapted top encoder blocks improves transfer performance over using a linear projector on the frozen encoder, most on 7T fMRI.
A parameter-matched residual MLP on the frozen fMRI encoder recovers less than $40\%$ of the groundedness improvement under both judges, so most of it requires adapting the encoder blocks.
One per-encoder alignment with linear maps fit to text scales to thirteen language models and two image generators.
Audio and video encoders, aligned independently without paired clips, retrieve matching clips at $18.5{\times}$ chance, and matched inputs outperform shuffled pairings in all $16$ settings on four language models.
LN with the full objective keeps the SPair-71k PCK@$0.10$ of \texttt{DINOv3-L} at $56.8\%$, whereas aligning all dimensions without $\mathcal{L}_{\text{geom}}$ and $\mathcal{L}_{\text{ssl}}$ reduces it to $26.1\%$.
An aligned \texttt{V-JEPA~2.1-L} encoder makes VLM tuning $4{\times}$ more token-efficient at equal visual improvement.
We will next extend LN to a variety of scientific modalities where paired text is limited, including protein and genome sequences, cell microscopy images, single-cell gene expression profiles, and medical imaging.

\bibliography{references}

\begin{thebibliography}{105}
\providecommand{\natexlab}[1]{#1}
\providecommand{\url}[1]{\texttt{#1}}
\expandafter\ifx\csname urlstyle\endcsname\relax
  \providecommand{\doi}[1]{doi: #1}\else
  \providecommand{\doi}{doi: \begingroup \urlstyle{rm}\Url}\fi

\bibitem[Abdessaied et~al.(2026)Abdessaied, Addanki, Sauer, Podell, and
  Rombach]{abdessaied2026flung}
Abdessaied, A., Addanki, R., Sauer, A., Podell, D., and Rombach, R.
\newblock Towards training your language flow model from scratch.
\newblock \emph{arXiv preprint arXiv:2612.06003}, 2026.

\bibitem[Allen et~al.(2022)Allen, St-Yves, Wu, Breedlove, Prince, Dowdle, Nau,
  Caron, Pestilli, Charest, Hutchinson, Naselaris, and Kay]{allen2022nsd}
Allen, E.~J., St-Yves, G., Wu, Y., Breedlove, J.~L., Prince, J.~S., Dowdle,
  L.~T., Nau, M., Caron, B., Pestilli, F., Charest, I., Hutchinson, J.~B.,
  Naselaris, T., and Kay, K.
\newblock A massive {7T} {fMRI} dataset to bridge cognitive neuroscience and
  artificial intelligence.
\newblock \emph{Nature Neuroscience}, 25\penalty0 (1):\penalty0 116--126, 2022.
\newblock \doi{10.1038/s41593-021-00962-x}.

\bibitem[{Allen Institute for AI}(2026)]{molmo32026}
{Allen Institute for AI}.
\newblock {Molmo3-4B} model card.
\newblock Hugging Face Model Card,
  \url{https://huggingface.co/allenai/Molmo3-4B}, 2026.

\bibitem[{Amazon}(2026)]{ansari2026chronos3}
{Amazon}.
\newblock {Chronos-3}.
\newblock Hugging Face model card,
  \url{https://huggingface.co/amazon/chronos-3-base}, 2026.

\bibitem[Amsel et~al.(2026)Amsel, Persson, Musco, and
  Gower]{amsel2025polarexpress}
Amsel, N., Persson, D., Musco, C., and Gower, R.~M.
\newblock The {Polar Express}: Optimal matrix sign methods and their
  application to the {Muon} algorithm.
\newblock In \emph{International Conference on Learning Representations
  (ICLR)}, volume 2026, pp.\  138323--138360, 2026.
\newblock arXiv:2505.16932.

\bibitem[Bachmann et~al.(2024)Bachmann, Kar, Mizrahi, Garjani, Gao, Griffiths,
  Hu, Dehghan, and Zamir]{bachmann2024fourm21}
Bachmann, R., Kar, O.~F., Mizrahi, D., Garjani, A., Gao, M., Griffiths, D., Hu,
  J., Dehghan, A., and Zamir, A.
\newblock {4M-21}: An any-to-any vision model for tens of tasks and modalities.
\newblock In \emph{Advances in Neural Information Processing Systems
  (NeurIPS)}, volume~37, pp.\  61872--61911, 2024.

\bibitem[Bai et~al.(2025)Bai, Cai, Chen, Chen, Chen, Cheng, Deng, Ding, Gao,
  Ge, Ge, Guo, Huang, Huang, Huang, Hui, Jiang, Li, Li, Li, Li, Lin, Lin, Liu,
  Liu, Liu, Liu, Liu, Liu, Lu, Luo, Lv, Men, Meng, Ren, Ren, Song, Sun, Tang,
  Tu, Wan, Wang, Wang, Wang, Wang, Xie, Xu, Xu, Xu, Yang, Yang, Yang, Yang, Yu,
  Zhang, Zhang, Zhang, Zheng, Zhong, Zhou, Zhou, Zhou, Zhu, and
  Zhu]{bai2025qwen3vl}
Bai, S., Cai, Y., Chen, R., Chen, K., Chen, X., Cheng, Z., Deng, L., Ding, W.,
  Gao, C., Ge, C., Ge, W., Guo, Z., Huang, Q., Huang, J., Huang, F., Hui, B.,
  Jiang, S., Li, Z., Li, M., Li, M., Li, K., Lin, Z., Lin, J., Liu, X., Liu,
  J., Liu, C., Liu, Y., Liu, D., Liu, S., Lu, D., Luo, R., Lv, C., Men, R.,
  Meng, L., Ren, X., Ren, X., Song, S., Sun, Y., Tang, J., Tu, J., Wan, J.,
  Wang, P., Wang, P., Wang, Q., Wang, Y., Xie, T., Xu, Y., Xu, H., Xu, J.,
  Yang, Z., Yang, M., Yang, J., Yang, A., Yu, B., Zhang, F., Zhang, H., Zhang,
  X., Zheng, B., Zhong, H., Zhou, J., Zhou, F., Zhou, J., Zhu, Y., and Zhu, K.
\newblock {Qwen3-VL} technical report.
\newblock \emph{arXiv preprint arXiv:2511.21631}, 2025.

\bibitem[Bakouch et~al.(2025)Bakouch, Ben~Allal, Lozhkov, Tazi, Tunstall,
  Pati{\~n}o, Beeching, Roucher, Reedi, Gallou{\'e}dec, Rasul, Habib, Fourrier,
  Kydlicek, Penedo, Larcher, Morlon, Srivastav, Lochner, Nguyen, Raffel, von
  Werra, and Wolf]{bakouch2025smollm3}
Bakouch, E., Ben~Allal, L., Lozhkov, A., Tazi, N., Tunstall, L., Pati{\~n}o,
  C.~M., Beeching, E., Roucher, A., Reedi, A.~J., Gallou{\'e}dec, Q., Rasul,
  K., Habib, N., Fourrier, C., Kydlicek, H., Penedo, G., Larcher, H., Morlon,
  M., Srivastav, V., Lochner, J., Nguyen, X.-S., Raffel, C., von Werra, L., and
  Wolf, T.
\newblock {SmolLM3}: smol, multilingual, long-context reasoner.
\newblock Hugging Face Blog, \url{https://huggingface.co/blog/smollm3}, 2025.

\bibitem[Balasubramanian et~al.(2026)Balasubramanian, Lin, Sharma, Bansal, and
  Vu]{balasubramanian2026masterkey}
Balasubramanian, R., Lin, P.-J., Sharma, R., Bansal, M., and Vu, T.
\newblock The master key hypothesis: Unlocking cross-model capability transfer
  via linear subspace alignment.
\newblock In \emph{Advances in Neural Information Processing Systems}, 2026.

\bibitem[Balestriero \& LeCun(2026{\natexlab{a}})Balestriero and
  LeCun]{balestriero2026jepaprh}
Balestriero, R. and LeCun, Y.
\newblock Proving and improving the platonic representation hypothesis with
  {JEPAs}.
\newblock \emph{arXiv preprint arXiv:2610.39302}, 2026{\natexlab{a}}.

\bibitem[Balestriero \& LeCun(2026{\natexlab{b}})Balestriero and
  LeCun]{balestriero2026platonicreasoning}
Balestriero, R. and LeCun, Y.
\newblock Platonic reasoning: Open-world multimodal reasoning without training
  on paired data.
\newblock \emph{arXiv preprint arXiv:2611.41696}, 2026{\natexlab{b}}.

\bibitem[Banerjee \& Lavie(2005)Banerjee and Lavie]{banerjee2005meteor}
Banerjee, S. and Lavie, A.
\newblock {METEOR}: An automatic metric for {MT} evaluation with improved
  correlation with human judgments.
\newblock In \emph{Proceedings of the ACL Workshop on Intrinsic and Extrinsic
  Evaluation Measures for Machine Translation and/or Summarization}, pp.\
  65--72, 2005.

\bibitem[Banville et~al.(2026)Banville, d'Ascoli, Dahan, Gadonneix,
  Aristimunha, Benchetrit, Guetschel, Rapin, Careil, L{\'e}vy, Panchavati,
  Ratouchniak, Evanson, Zhang, Cascardi, Begany, Brooks, Raugel, Houhamdi, Bel,
  Santos~Revilla, Rommel, Kowshik, Cobos~{\'A}lvarez, {Cuong Trinh Manh},
  Nguyen, Bonnaire, Bourdillon, Pallier, Moreau, Delorme, and
  King]{banville2026universal}
Banville, H., d'Ascoli, S., Dahan, S., Gadonneix, J., Aristimunha, B.,
  Benchetrit, Y., Guetschel, P., Rapin, J., Careil, M., L{\'e}vy, J.,
  Panchavati, S., Ratouchniak, A., Evanson, L., Zhang, M.~L., Cascardi, E.,
  Begany, K., Brooks, T., Raugel, J., Houhamdi, S., Bel, C., Santos~Revilla,
  A., Rommel, C., Kowshik, B., Cobos~{\'A}lvarez, J., {Cuong Trinh Manh},
  Nguyen, Q.~D., Bonnaire, J., Bourdillon, P., Pallier, C., Moreau, T.,
  Delorme, A., and King, J.-R.
\newblock {Universal Brain Model}: A unified architecture to scale with human
  brain activity.
\newblock Meta FAIR Release (\texttt{facebook/universal-brain-base}),
  \url{https://aidemos.atmeta.com/universal-brain/}, 2026.

\bibitem[Belekar et~al.(2026)Belekar, Minz, and Mital]{belekar2026ujepa}
Belekar, A., Minz, R.~L., and Mital, P.
\newblock {U-JEPA}: A predictive framework for multimodal alignment and
  pretraining.
\newblock \emph{arXiv preprint arXiv:2611.41048}, 2026.

\bibitem[Bhatia et~al.(2019)Bhatia, Jain, and Lim]{bhatia2019bures}
Bhatia, R., Jain, T., and Lim, Y.
\newblock On the {Bures--Wasserstein} distance between positive definite
  matrices.
\newblock \emph{Expositiones Mathematicae}, 37\penalty0 (2):\penalty0 165--191,
  2019.

\bibitem[Bhattacharjee(2026)]{bhattacharjee2026distributions}
Bhattacharjee, D.
\newblock Concepts are distributions: Training-free insertion in
  vision-language models.
\newblock \emph{arXiv preprint arXiv:2611.39120}, 2026.

\bibitem[{Black Forest Labs}(2026)]{bfl2026flux3klein}
{Black Forest Labs}.
\newblock {FLUX.3 Image Klein} model card.
\newblock Hugging Face Model Card,
  \url{https://huggingface.co/black-forest-labs/flux-3-image-klein}, 2026.

\bibitem[Bolya et~al.(2025)Bolya, Huang, Sun, Cho, Madotto, Wei, Ma, Zhi,
  Rajasegaran, Bangalath, Wang, Monteiro, Xu, Dong, Ravi, Li, Dollar, and
  Feichtenhofer]{bolya2025perceptionencoder}
Bolya, D., Huang, P.-Y., Sun, P., Cho, J.~H., Madotto, A., Wei, C., Ma, T.,
  Zhi, J., Rajasegaran, J., Bangalath, H., Wang, J., Monteiro, M., Xu, H.,
  Dong, S., Ravi, N., Li, S.-W., Dollar, P., and Feichtenhofer, C.
\newblock Perception encoder: The best visual embeddings are not at the output
  of the network.
\newblock In \emph{Advances in Neural Information Processing Systems}, volume
  38, Main Conference, pp.\  60884--60937, 2025.
\newblock \doi{10.52202/085713-2036}.

\bibitem[Cao et~al.(2026)Cao, Chen, Maninis, Chen, Karpur, Xia, Dua, Dabral,
  Han, Han, Ainslie, Bewley, Jacob, Wagner, Ramos, Choromanski, Seyedhosseini,
  Zhou, and Araujo]{cao2026tipsv2}
Cao, B., Chen, K., Maninis, K.-K., Chen, K., Karpur, A., Xia, Y., Dua, S.,
  Dabral, T., Han, G., Han, B., Ainslie, J., Bewley, A., Jacob, M., Wagner, R.,
  Ramos, W., Choromanski, K., Seyedhosseini, M., Zhou, H., and Araujo, A.
\newblock {TIPSv2}: Advancing vision-language pretraining with enhanced
  patch-text alignment.
\newblock In \emph{Proceedings of the IEEE/CVF Conference on Computer Vision
  and Pattern Recognition (CVPR)}, pp.\  29325--29335, 2026.
\newblock arXiv:2604.12012.

\bibitem[Careil et~al.(2026)Careil, Raugel, Banville, Dahan, d'Ascoli,
  Gadonneix, Khanna, L{\'e}vy, Rapin, Cascardi, Wyart, Benchetrit, and
  King]{careil2026brainperceptiondecoder}
Careil, M., Raugel, J., Banville, H., Dahan, S., d'Ascoli, S., Gadonneix, J.,
  Khanna, S., L{\'e}vy, J., Rapin, J., Cascardi, E., Wyart, V., Benchetrit, Y.,
  and King, J.-R.
\newblock {Brain Perception Decoder}: Reconstructing long-form videos, sounds
  and language from {fMRI}.
\newblock Meta FAIR Manuscript and Code Release,
  \url{https://github.com/facebookresearch/brain-perception-decoder}, December
  2026.

\bibitem[Cayco-Gajic \& Pellegrino(2026)Cayco-Gajic and
  Pellegrino]{caycogajic2026msa}
Cayco-Gajic, N.~A. and Pellegrino, A.
\newblock Geometry-aware similarity metrics for neural representations on
  {Riemannian} and statistical manifolds.
\newblock In \emph{Advances in Neural Information Processing Systems (NeurIPS),
  Main Track Best Paper}, 2026.
\newblock Metric Similarity Analysis (MSA), arXiv:2603.28764.

\bibitem[Chen et~al.(2024)Chen, Li, Dong, Zhang, Zang, Chen, Duan, Wang, Qiao,
  Lin, and Zhao]{chen2024mmstar}
Chen, L., Li, J., Dong, X., Zhang, P., Zang, Y., Chen, Z., Duan, H., Wang, J.,
  Qiao, Y., Lin, D., and Zhao, F.
\newblock Are we on the right way for evaluating large vision-language models?
\newblock In \emph{Advances in Neural Information Processing Systems
  (NeurIPS)}, volume~37, pp.\  27056--27087, 2024.

\bibitem[Cheng et~al.(2026)Cheng, Liu, Yau, and R{\'e}]{platoskey2026}
Cheng, V., Liu, J., Yau, M., and R{\'e}, C.
\newblock Plato's key.
\newblock Hazy Research Blog,
  \url{https://hazyresearch.stanford.edu/blog/2026-11-25-platos-key}, 2026.

\bibitem[Cho et~al.(2025)Cho, Madotto, Mavroudi, Afouras, Nagarajan, Maaz,
  Song, Ma, Hu, Jain, Martin, Wang, Bangalath, Sun, Huang, Bolya, Ravi, Jain,
  Stark, Moon, Damavandi, Lee, Westbury, Khan, Kraehenbuehl, Dollar, Torresani,
  Grauman, and Feichtenhofer]{cho2025PerceptionLM}
Cho, J.~H., Madotto, A., Mavroudi, E., Afouras, T., Nagarajan, T., Maaz, M.,
  Song, Y., Ma, T., Hu, S., Jain, S., Martin, M., Wang, H., Bangalath, H., Sun,
  P., Huang, P.-Y., Bolya, D., Ravi, N., Jain, S., Stark, T., Moon, S.,
  Damavandi, B., Lee, V., Westbury, A., Khan, S., Kraehenbuehl, P., Dollar, P.,
  Torresani, L., Grauman, K., and Feichtenhofer, C.
\newblock {PerceptionLM}: Open-access data and models for detailed visual
  understanding.
\newblock In \emph{Advances in Neural Information Processing Systems}, volume
  38, Main Conference, pp.\  23475--23537, 2025.
\newblock \doi{10.52202/085713-0795}.

\bibitem[{DeepSeek-AI}(2026{\natexlab{a}})]{deepseek2026v41flash}
{DeepSeek-AI}.
\newblock {DeepSeek-V4.1-Flash}.
\newblock Hugging Face Model Card,
  \url{https://huggingface.co/deepseek-ai/DeepSeek-V4.1-Flash},
  2026{\natexlab{a}}.

\bibitem[{DeepSeek-AI}(2026{\natexlab{b}})]{deepseek2026v4flash}
{DeepSeek-AI}.
\newblock {DeepSeek-V4-Flash-0731}.
\newblock Hugging Face Model Card,
  \url{https://huggingface.co/deepseek-ai/DeepSeek-V4-Flash-0731},
  2026{\natexlab{b}}.

\bibitem[Dinkel et~al.(2024)Dinkel, Yan, Wang, Zhang, Wang, and
  Wang]{dasheng2024}
Dinkel, H., Yan, Z., Wang, Y., Zhang, J., Wang, Y., and Wang, B.
\newblock Scaling up masked audio encoder learning for general audio
  classification.
\newblock In \emph{Interspeech 2024}, pp.\  547--551, 2024.
\newblock \doi{10.21437/Interspeech.2024-246}.

\bibitem[Dong et~al.(2024)Dong, Li, Wu, Nguyen, Chong, Ji, Tong, Chen, and
  Zhou]{dong2024brainjepa}
Dong, Z., Li, R., Wu, Y., Nguyen, T.~T., Chong, J. S.~X., Ji, F., Tong, N.
  R.~J., Chen, C. L.~H., and Zhou, J.~H.
\newblock {Brain-JEPA}: Brain dynamics foundation model with gradient
  positioning and spatiotemporal masking.
\newblock In \emph{Advances in Neural Information Processing Systems
  (NeurIPS)}, volume~37, pp.\  86048--86073, 2024.

\bibitem[Drossos et~al.(2020)Drossos, Lipping, and Virtanen]{drossos2020clotho}
Drossos, K., Lipping, S., and Virtanen, T.
\newblock {Clotho}: An audio captioning dataset.
\newblock In \emph{IEEE International Conference on Acoustics, Speech and
  Signal Processing (ICASSP)}, pp.\  736--740, 2020.
\newblock \doi{10.1109/ICASSP40776.2020.9052990}.

\bibitem[Endo et~al.(2026)Endo, Su, Zhang, and Yeung-Levy]{endo2026probebench}
Endo, M., Su, S., Zhang, Y., and Yeung-Levy, S.
\newblock Learning to see through language: An exploration of language
  modeling's effect on visual representations.
\newblock In \emph{Advances in Neural Information Processing Systems
  (NeurIPS)}, 2026.

\bibitem[Fu et~al.(2025)Fu, Dai, Luo, Li, Ren, Zhang, Wang, Zhou, Shen, Zhang,
  Chen, Li, Lin, Zhao, Li, Xu, Zheng, Chen, Shan, He, and Sun]{fu2025videomme}
Fu, C., Dai, Y., Luo, Y., Li, L., Ren, S., Zhang, R., Wang, Z., Zhou, C., Shen,
  Y., Zhang, M., Chen, P., Li, Y., Lin, S., Zhao, S., Li, K., Xu, T., Zheng,
  X., Chen, E., Shan, C., He, R., and Sun, X.
\newblock {Video-MME}: The first-ever comprehensive evaluation benchmark of
  multi-modal {LLMs} in video analysis.
\newblock In \emph{Proceedings of the IEEE/CVF Conference on Computer Vision
  and Pattern Recognition (CVPR)}, pp.\  24108--24118, 2025.
\newblock arXiv:2405.21075.

\bibitem[Girdhar et~al.(2023)Girdhar, El-Nouby, Liu, Singh, Alwala, Joulin, and
  Misra]{girdhar2023imagebind}
Girdhar, R., El-Nouby, A., Liu, Z., Singh, M., Alwala, K.~V., Joulin, A., and
  Misra, I.
\newblock {ImageBind}: One embedding space to bind them all.
\newblock In \emph{Proceedings of the IEEE/CVF Conference on Computer Vision
  and Pattern Recognition (CVPR)}, pp.\  15180--15190, 2023.

\bibitem[Grattafiori et~al.(2024)Grattafiori, Dubey, Jauhri, Pandey, Kadian,
  Al-Dahle, Letman, Mathur, Schelten, Vaughan, Yang, Fan, Goyal, Hartshorn,
  Yang, Mitra, Sravankumar, Korenev, Hinsvark, Rao, Zhang, Rodriguez,
  Gregerson, Spataru, Roziere, Biron, Tang, Chern, Caucheteux, Nayak, Bi,
  Marra, McConnell, Keller, Touret, Wu, Wong, Ferrer, Nikolaidis, Allonsius,
  Song, Pintz, Livshits, Wyatt, Esiobu, Choudhary, Mahajan, Garcia-Olano,
  Perino, Hupkes, Lakomkin, AlBadawy, Lobanova, Dinan, Smith, Radenovic,
  Guzmán, Zhang, Synnaeve, Lee, Anderson, Thattai, Nail, Mialon, Pang,
  Cucurell, Nguyen, Korevaar, Xu, Touvron, Zarov, Ibarra, Kloumann, Misra,
  Evtimov, Zhang, Copet, Lee, Geffert, Vranes, Park, Mahadeokar, Shah, van~der
  Linde, Billock, Hong, Lee, Fu, Chi, Huang, Liu, Wang, Yu, Bitton, Spisak,
  Park, Rocca, Johnstun, Saxe, Jia, Alwala, Prasad, Upasani, Plawiak, Li,
  Heafield, Stone, El-Arini, Iyer, Malik, Chiu, Bhalla, Lakhotia,
  Rantala-Yeary, van~der Maaten, Chen, Tan, Jenkins, Martin, Madaan, Malo,
  Blecher, Landzaat, de~Oliveira, Muzzi, Pasupuleti, Singh, Paluri, Kardas,
  Tsimpoukelli, Oldham, Rita, Pavlova, Kambadur, Lewis, Si, Singh, Hassan,
  Goyal, Torabi, Bashlykov, Bogoychev, Chatterji, Zhang, Duchenne, Çelebi,
  Alrassy, Zhang, Li, Vasic, Weng, Bhargava, Dubal, Krishnan, Koura, Xu, He,
  Dong, Srinivasan, Ganapathy, Calderer, Cabral, Stojnic, Raileanu, Maheswari,
  Girdhar, Patel, Sauvestre, Polidoro, Sumbaly, Taylor, Silva, Hou, Wang,
  Hosseini, Chennabasappa, Singh, Bell, Kim, Edunov, Nie, Narang, Raparthy,
  Shen, Wan, Bhosale, Zhang, Vandenhende, Batra, Whitman, Sootla, Collot,
  Gururangan, Borodinsky, Herman, Fowler, Sheasha, Georgiou, Scialom,
  Speckbacher, Mihaylov, Xiao, Karn, Goswami, Gupta, Ramanathan, Kerkez,
  Gonguet, Do, Vogeti, Albiero, Petrovic, Chu, Xiong, Fu, Meers, Martinet,
  Wang, Wang, Tan, Xia, Xie, Jia, Wang, Goldschlag, Gaur, Babaei, Wen, Song,
  Zhang, Li, Mao, Coudert, Yan, Chen, Papakipos, Singh, Srivastava, Jain,
  Kelsey, Shajnfeld, Gangidi, Victoria, Goldstand, Menon, Sharma, Boesenberg,
  Baevski, Feinstein, Kallet, Sangani, Teo, Yunus, Lupu, Alvarado, Caples, Gu,
  Ho, Poulton, Ryan, Ramchandani, Dong, Franco, Goyal, Saraf, Chowdhury,
  Gabriel, Bharambe, Eisenman, Yazdan, James, Maurer, Leonhardi, Huang, Loyd,
  Paola, Paranjape, Liu, Wu, Ni, Hancock, Wasti, Spence, Stojkovic, Gamido,
  Montalvo, Parker, Burton, Mejia, Liu, Wang, Kim, Zhou, Hu, Chu, Cai, Tindal,
  Feichtenhofer, Gao, Civin, Beaty, Kreymer, Li, Adkins, Xu, Testuggine, David,
  Parikh, Liskovich, Foss, Wang, Le, Holland, Dowling, Jamil, Montgomery,
  Presani, Hahn, Wood, Le, Brinkman, Arcaute, Dunbar, Smothers, Sun, Kreuk,
  Tian, Kokkinos, Ozgenel, Caggioni, Kanayet, Seide, Florez, Schwarz, Badeer,
  Swee, Halpern, Herman, Sizov, Zhang, Lakshminarayanan, Inan, Shojanazeri,
  Zou, Wang, Zha, Habeeb, Rudolph, Suk, Aspegren, Goldman, Zhan, Damlaj,
  Molybog, Tufanov, Leontiadis, Veliche, Gat, Weissman, Geboski, Kohli, Lam,
  Asher, Gaya, Marcus, Tang, Chan, Zhen, Reizenstein, Teboul, Zhong, Jin, Yang,
  Cummings, Carvill, Shepard, McPhie, Torres, Ginsburg, Wang, Wu, U, Saxena,
  Khandelwal, Zand, Matosich, Veeraraghavan, Michelena, Li, Jagadeesh, Huang,
  Chawla, Huang, Chen, Garg, A, Silva, Bell, Zhang, Guo, Yu, Moshkovich,
  Wehrstedt, Khabsa, Avalani, Bhatt, Mankus, Hasson, Lennie, Reso, Groshev,
  Naumov, Lathi, Keneally, Liu, Seltzer, Valko, Restrepo, Patel, Vyatskov,
  Samvelyan, Clark, Macey, Wang, Hermoso, Metanat, Rastegari, Bansal,
  Santhanam, Parks, White, Bawa, Singhal, Egebo, Usunier, Mehta, Laptev, Dong,
  Cheng, Chernoguz, Hart, Salpekar, Kalinli, Kent, Parekh, Saab, Balaji,
  Rittner, Bontrager, Roux, Dollar, Zvyagina, Ratanchandani, Yuvraj, Liang,
  Alao, Rodriguez, Ayub, Murthy, Nayani, Mitra, Parthasarathy, Li, Hogan,
  Battey, Wang, Howes, Rinott, Mehta, Siby, Bondu, Datta, Chugh, Hunt, Dhillon,
  Sidorov, Pan, Mahajan, Verma, Yamamoto, Ramaswamy, Lindsay, Lindsay, Feng,
  Lin, Zha, Patil, Shankar, Zhang, Zhang, Wang, Agarwal, Sajuyigbe, Chintala,
  Max, Chen, Kehoe, Satterfield, Govindaprasad, Gupta, Deng, Cho, Virk,
  Subramanian, Choudhury, Goldman, Remez, Glaser, Best, Koehler, Robinson, Li,
  Zhang, Matthews, Chou, Shaked, Vontimitta, Ajayi, Montanez, Mohan, Kumar,
  Mangla, Ionescu, Poenaru, Mihailescu, Ivanov, Li, Wang, Jiang, Bouaziz,
  Constable, Tang, Wu, Wang, Wu, Gao, Kleinman, Chen, Hu, Jia, Qi, Li, Zhang,
  Zhang, Adi, Nam, Wang, Zhao, Hao, Qian, Li, He, Rait, DeVito, Rosnbrick, Wen,
  Yang, Zhao, and Ma]{grattafiori2024llama3}
Grattafiori, A., Dubey, A., Jauhri, A., Pandey, A., Kadian, A., Al-Dahle, A.,
  Letman, A., Mathur, A., Schelten, A., Vaughan, A., Yang, A., Fan, A., Goyal,
  A., Hartshorn, A., Yang, A., Mitra, A., Sravankumar, A., Korenev, A.,
  Hinsvark, A., Rao, A., Zhang, A., Rodriguez, A., Gregerson, A., Spataru, A.,
  Roziere, B., Biron, B., Tang, B., Chern, B., Caucheteux, C., Nayak, C., Bi,
  C., Marra, C., McConnell, C., Keller, C., Touret, C., Wu, C., Wong, C.,
  Ferrer, C.~C., Nikolaidis, C., Allonsius, D., Song, D., Pintz, D., Livshits,
  D., Wyatt, D., Esiobu, D., Choudhary, D., Mahajan, D., Garcia-Olano, D.,
  Perino, D., Hupkes, D., Lakomkin, E., AlBadawy, E., Lobanova, E., Dinan, E.,
  Smith, E.~M., Radenovic, F., Guzmán, F., Zhang, F., Synnaeve, G., Lee, G.,
  Anderson, G.~L., Thattai, G., Nail, G., Mialon, G., Pang, G., Cucurell, G.,
  Nguyen, H., Korevaar, H., Xu, H., Touvron, H., Zarov, I., Ibarra, I.~A.,
  Kloumann, I., Misra, I., Evtimov, I., Zhang, J., Copet, J., Lee, J., Geffert,
  J., Vranes, J., Park, J., Mahadeokar, J., Shah, J., van~der Linde, J.,
  Billock, J., Hong, J., Lee, J., Fu, J., Chi, J., Huang, J., Liu, J., Wang,
  J., Yu, J., Bitton, J., Spisak, J., Park, J., Rocca, J., Johnstun, J., Saxe,
  J., Jia, J., Alwala, K.~V., Prasad, K., Upasani, K., Plawiak, K., Li, K.,
  Heafield, K., Stone, K., El-Arini, K., Iyer, K., Malik, K., Chiu, K., Bhalla,
  K., Lakhotia, K., Rantala-Yeary, L., van~der Maaten, L., Chen, L., Tan, L.,
  Jenkins, L., Martin, L., Madaan, L., Malo, L., Blecher, L., Landzaat, L.,
  de~Oliveira, L., Muzzi, M., Pasupuleti, M., Singh, M., Paluri, M., Kardas,
  M., Tsimpoukelli, M., Oldham, M., Rita, M., Pavlova, M., Kambadur, M., Lewis,
  M., Si, M., Singh, M.~K., Hassan, M., Goyal, N., Torabi, N., Bashlykov, N.,
  Bogoychev, N., Chatterji, N., Zhang, N., Duchenne, O., Çelebi, O., Alrassy,
  P., Zhang, P., Li, P., Vasic, P., Weng, P., Bhargava, P., Dubal, P.,
  Krishnan, P., Koura, P.~S., Xu, P., He, Q., Dong, Q., Srinivasan, R.,
  Ganapathy, R., Calderer, R., Cabral, R.~S., Stojnic, R., Raileanu, R.,
  Maheswari, R., Girdhar, R., Patel, R., Sauvestre, R., Polidoro, R., Sumbaly,
  R., Taylor, R., Silva, R., Hou, R., Wang, R., Hosseini, S., Chennabasappa,
  S., Singh, S., Bell, S., Kim, S.~S., Edunov, S., Nie, S., Narang, S.,
  Raparthy, S., Shen, S., Wan, S., Bhosale, S., Zhang, S., Vandenhende, S.,
  Batra, S., Whitman, S., Sootla, S., Collot, S., Gururangan, S., Borodinsky,
  S., Herman, T., Fowler, T., Sheasha, T., Georgiou, T., Scialom, T.,
  Speckbacher, T., Mihaylov, T., Xiao, T., Karn, U., Goswami, V., Gupta, V.,
  Ramanathan, V., Kerkez, V., Gonguet, V., Do, V., Vogeti, V., Albiero, V.,
  Petrovic, V., Chu, W., Xiong, W., Fu, W., Meers, W., Martinet, X., Wang, X.,
  Wang, X., Tan, X.~E., Xia, X., Xie, X., Jia, X., Wang, X., Goldschlag, Y.,
  Gaur, Y., Babaei, Y., Wen, Y., Song, Y., Zhang, Y., Li, Y., Mao, Y., Coudert,
  Z.~D., Yan, Z., Chen, Z., Papakipos, Z., Singh, A., Srivastava, A., Jain, A.,
  Kelsey, A., Shajnfeld, A., Gangidi, A., Victoria, A., Goldstand, A., Menon,
  A., Sharma, A., Boesenberg, A., Baevski, A., Feinstein, A., Kallet, A.,
  Sangani, A., Teo, A., Yunus, A., Lupu, A., Alvarado, A., Caples, A., Gu, A.,
  Ho, A., Poulton, A., Ryan, A., Ramchandani, A., Dong, A., Franco, A., Goyal,
  A., Saraf, A., Chowdhury, A., Gabriel, A., Bharambe, A., Eisenman, A.,
  Yazdan, A., James, B., Maurer, B., Leonhardi, B., Huang, B., Loyd, B., Paola,
  B.~D., Paranjape, B., Liu, B., Wu, B., Ni, B., Hancock, B., Wasti, B.,
  Spence, B., Stojkovic, B., Gamido, B., Montalvo, B., Parker, C., Burton, C.,
  Mejia, C., Liu, C., Wang, C., Kim, C., Zhou, C., Hu, C., Chu, C.-H., Cai, C.,
  Tindal, C., Feichtenhofer, C., Gao, C., Civin, D., Beaty, D., Kreymer, D.,
  Li, D., Adkins, D., Xu, D., Testuggine, D., David, D., Parikh, D., Liskovich,
  D., Foss, D., Wang, D., Le, D., Holland, D., Dowling, E., Jamil, E.,
  Montgomery, E., Presani, E., Hahn, E., Wood, E., Le, E.-T., Brinkman, E.,
  Arcaute, E., Dunbar, E., Smothers, E., Sun, F., Kreuk, F., Tian, F.,
  Kokkinos, F., Ozgenel, F., Caggioni, F., Kanayet, F., Seide, F., Florez,
  G.~M., Schwarz, G., Badeer, G., Swee, G., Halpern, G., Herman, G., Sizov, G.,
  Zhang, G.~J., Lakshminarayanan, G., Inan, H., Shojanazeri, H., Zou, H., Wang,
  H., Zha, H., Habeeb, H., Rudolph, H., Suk, H., Aspegren, H., Goldman, H.,
  Zhan, H., Damlaj, I., Molybog, I., Tufanov, I., Leontiadis, I., Veliche,
  I.-E., Gat, I., Weissman, J., Geboski, J., Kohli, J., Lam, J., Asher, J.,
  Gaya, J.-B., Marcus, J., Tang, J., Chan, J., Zhen, J., Reizenstein, J.,
  Teboul, J., Zhong, J., Jin, J., Yang, J., Cummings, J., Carvill, J., Shepard,
  J., McPhie, J., Torres, J., Ginsburg, J., Wang, J., Wu, K., U, K.~H., Saxena,
  K., Khandelwal, K., Zand, K., Matosich, K., Veeraraghavan, K., Michelena, K.,
  Li, K., Jagadeesh, K., Huang, K., Chawla, K., Huang, K., Chen, L., Garg, L.,
  A, L., Silva, L., Bell, L., Zhang, L., Guo, L., Yu, L., Moshkovich, L.,
  Wehrstedt, L., Khabsa, M., Avalani, M., Bhatt, M., Mankus, M., Hasson, M.,
  Lennie, M., Reso, M., Groshev, M., Naumov, M., Lathi, M., Keneally, M., Liu,
  M., Seltzer, M.~L., Valko, M., Restrepo, M., Patel, M., Vyatskov, M.,
  Samvelyan, M., Clark, M., Macey, M., Wang, M., Hermoso, M.~J., Metanat, M.,
  Rastegari, M., Bansal, M., Santhanam, N., Parks, N., White, N., Bawa, N.,
  Singhal, N., Egebo, N., Usunier, N., Mehta, N., Laptev, N.~P., Dong, N.,
  Cheng, N., Chernoguz, O., Hart, O., Salpekar, O., Kalinli, O., Kent, P.,
  Parekh, P., Saab, P., Balaji, P., Rittner, P., Bontrager, P., Roux, P.,
  Dollar, P., Zvyagina, P., Ratanchandani, P., Yuvraj, P., Liang, Q., Alao, R.,
  Rodriguez, R., Ayub, R., Murthy, R., Nayani, R., Mitra, R., Parthasarathy,
  R., Li, R., Hogan, R., Battey, R., Wang, R., Howes, R., Rinott, R., Mehta,
  S., Siby, S., Bondu, S.~J., Datta, S., Chugh, S., Hunt, S., Dhillon, S.,
  Sidorov, S., Pan, S., Mahajan, S., Verma, S., Yamamoto, S., Ramaswamy, S.,
  Lindsay, S., Lindsay, S., Feng, S., Lin, S., Zha, S.~C., Patil, S., Shankar,
  S., Zhang, S., Zhang, S., Wang, S., Agarwal, S., Sajuyigbe, S., Chintala, S.,
  Max, S., Chen, S., Kehoe, S., Satterfield, S., Govindaprasad, S., Gupta, S.,
  Deng, S., Cho, S., Virk, S., Subramanian, S., Choudhury, S., Goldman, S.,
  Remez, T., Glaser, T., Best, T., Koehler, T., Robinson, T., Li, T., Zhang,
  T., Matthews, T., Chou, T., Shaked, T., Vontimitta, V., Ajayi, V., Montanez,
  V., Mohan, V., Kumar, V.~S., Mangla, V., Ionescu, V., Poenaru, V.,
  Mihailescu, V.~T., Ivanov, V., Li, W., Wang, W., Jiang, W., Bouaziz, W.,
  Constable, W., Tang, X., Wu, X., Wang, X., Wu, X., Gao, X., Kleinman, Y.,
  Chen, Y., Hu, Y., Jia, Y., Qi, Y., Li, Y., Zhang, Y., Zhang, Y., Adi, Y.,
  Nam, Y., Wang, Y.~S., Zhao, Y., Hao, Y., Qian, Y., Li, Y., He, Y., Rait, Z.,
  DeVito, Z., Rosnbrick, Z., Wen, Z., Yang, Z., Zhao, Z., and Ma, Z.
\newblock The {Llama 3} herd of models.
\newblock \emph{arXiv preprint arXiv:2407.21783}, 2024.

\bibitem[Gr{\"o}ger et~al.(2026)Gr{\"o}ger, Ouerghemi, Wen, and
  Brbi{\'c}]{portal2026}
Gr{\"o}ger, F., Ouerghemi, N., Wen, S., and Brbi{\'c}, M.
\newblock Rethinking projector training in multimodal {LLMs}.
\newblock In \emph{Advances in Neural Information Processing Systems
  (NeurIPS)}, 2026.
\newblock arXiv:2610.18598.

\bibitem[Han et~al.(2024)Han, Gong, Zhang, Wang, Zhang, Lin, Qiao, Gao, and
  Yue]{han2024onellm}
Han, J., Gong, K., Zhang, Y., Wang, J., Zhang, K., Lin, D., Qiao, Y., Gao, P.,
  and Yue, X.
\newblock {OneLLM}: One framework to align all modalities with language.
\newblock In \emph{Proceedings of the IEEE/CVF Conference on Computer Vision
  and Pattern Recognition (CVPR)}, pp.\  26584--26595, 2024.

\bibitem[He et~al.(2022)He, Chen, Xie, Li, Doll{\'a}r, and Girshick]{he2022mae}
He, K., Chen, X., Xie, S., Li, Y., Doll{\'a}r, P., and Girshick, R.
\newblock Masked autoencoders are scalable vision learners.
\newblock In \emph{Proceedings of the IEEE/CVF Conference on Computer Vision
  and Pattern Recognition (CVPR)}, pp.\  16000--16009, 2022.

\bibitem[Heinrich et~al.(2025)Heinrich, Ranzinger, Yin, Lu, Kautz, Tao,
  Catanzaro, and Molchanov]{heinrich2025radiov25}
Heinrich, G., Ranzinger, M., Yin, H., Lu, Y., Kautz, J., Tao, A., Catanzaro,
  B., and Molchanov, P.
\newblock {RADIOv2.5}: Improved baselines for agglomerative vision foundation
  models.
\newblock In \emph{Proceedings of the IEEE/CVF Conference on Computer Vision
  and Pattern Recognition (CVPR)}, pp.\  22487--22497, 2025.
\newblock arXiv:2412.07679; framework underlying \texttt{nvidia/C-RADIOv3-L}.

\bibitem[Herbst et~al.(2026)Herbst, Roschmann, Bouniot, and
  Akata]{herbst2026prh}
Herbst, J., Roschmann, S., Bouniot, Q., and Akata, Z.
\newblock Where does alignment emerge and what does it mean? a closer look at
  the platonic representation hypothesis.
\newblock In \emph{NeurIPS 2026 Workshop on Neural Network Artifacts as a New
  Data Modality}, 2026.

\bibitem[Hou et~al.(2026)Hou, Liu, Lu, Yang, and Zhao]{hou2026sdlip}
Hou, J., Liu, Z., Lu, Y., Yang, Z., and Zhao, H.
\newblock What and where: Side-decoupled language-image pre-training.
\newblock \emph{arXiv preprint arXiv:2612.02243}, 2026.

\bibitem[Huh et~al.(2024)Huh, Cheung, Wang, and Isola]{huh2024platonic}
Huh, M., Cheung, B., Wang, T., and Isola, P.
\newblock Position: The {Platonic} representation hypothesis.
\newblock In \emph{Proceedings of the 41st International Conference on Machine
  Learning (ICML)}, volume 235 of \emph{Proceedings of Machine Learning
  Research}, pp.\  20617--20642, 2024.
\newblock arXiv:2405.07987.

\bibitem[{IFM (MBZUAI)}(2026)]{ifm2026k2horizon}
{IFM (MBZUAI)}.
\newblock {K2-Horizon-3.7B} model card.
\newblock Hugging Face Model Card,
  \url{https://huggingface.co/IFM/K2-Horizon-3.7B}, 2026.

\bibitem[Jampani et~al.(2023)Jampani, Maninis, Engelhardt, Karpur, Truong,
  Sargent, Popov, Araujo, Martin-Brualla, Patel, Vlasic, Ferrari, Makadia, Liu,
  Li, and Zhou]{jampani2023navi}
Jampani, V., Maninis, K.-K., Engelhardt, A., Karpur, A., Truong, K., Sargent,
  K., Popov, S., Araujo, A., Martin-Brualla, R., Patel, K., Vlasic, D.,
  Ferrari, V., Makadia, A., Liu, C., Li, Y., and Zhou, H.
\newblock {NAVI}: Category-agnostic image collections with high-quality {3D}
  shape and pose annotations.
\newblock In \emph{Advances in Neural Information Processing Systems
  (NeurIPS)}, volume~36, pp.\  76061--76084, 2023.

\bibitem[Jha et~al.(2025)Jha, Zhang, Shmatikov, and Morris]{vec2vec2025}
Jha, R., Zhang, C., Shmatikov, V., and Morris, J.
\newblock Harnessing the universal geometry of embeddings.
\newblock In \emph{Advances in Neural Information Processing Systems
  (NeurIPS)}, volume 38, Main Conference, pp.\  45963--45987, 2025.
\newblock \doi{10.52202/085713-1530}.

\bibitem[Jordan et~al.(2024)Jordan, Jin, Boza, You, Cesista, Newhouse, and
  Bernstein]{jordan2024muon}
Jordan, K., Jin, Y., Boza, V., You, J., Cesista, F., Newhouse, L., and
  Bernstein, J.
\newblock {Muon}: An optimizer for hidden layers in neural networks.
\newblock \url{https://kellerjordan.github.io/posts/muon/}, 2024.

\bibitem[Kim et~al.(2019)Kim, Kim, Lee, and Kim]{kim2019audiocaps}
Kim, C.~D., Kim, B., Lee, H., and Kim, G.
\newblock {AudioCaps}: Generating captions for audios in the wild.
\newblock In \emph{Proceedings of the 2019 Conference of the {N}orth {A}merican
  Chapter of the {A}ssociation for {C}omputational {L}inguistics: Human
  Language Technologies, Volume 1 (Long and Short Papers)}, pp.\  119--132,
  2019.

\bibitem[Kutlu(2026)]{kutlu2026ckastar}
Kutlu, F.
\newblock Platonic representations under lossy observations:
  Reliability-corrected estimation of cross-modal alignment.
\newblock \emph{arXiv preprint arXiv:2611.37526}, 2026.

\bibitem[Langer et~al.(2026)Langer, Kaar, Rosenblattl, Xu, Chow, Maritsch,
  Jakob, Wang, Liu, Verma, Han, Kim, Chubb, Ceresnak, Zahedivash, Sandhu,
  Rodriguez, Mcduff, Fleisch, Aalami, Barata, and
  Schmiedmayer]{langer2025opentslm}
Langer, P., Kaar, T., Rosenblattl, M., Xu, M.~A., Chow, W., Maritsch, M.,
  Jakob, R., Wang, N., Liu, J., Verma, A., Han, B., Kim, D.~S., Chubb, H.,
  Ceresnak, S.~R., Zahedivash, A., Sandhu, A.~T., Rodriguez, F., Mcduff, D.,
  Fleisch, E., Aalami, O.~O., Barata, F., and Schmiedmayer, P.
\newblock Opentslm: Time-series language models for reasoning over multivariate
  medical text- and time-series data.
\newblock In \emph{Proceedings of the 43rd International Conference on Machine
  Learning}, volume 306 of \emph{Proceedings of Machine Learning Research},
  pp.\  62642--62676, 2026.

\bibitem[Li et~al.(2023{\natexlab{a}})Li, Li, Savarese, and Hoi]{li2023blip2}
Li, J., Li, D., Savarese, S., and Hoi, S.
\newblock {BLIP-2}: Bootstrapping language-image pre-training with frozen image
  encoders and large language models.
\newblock In \emph{Proceedings of the 40th International Conference on Machine
  Learning (ICML)}, volume 202 of \emph{Proceedings of Machine Learning
  Research}, pp.\  19730--19742, 2023{\natexlab{a}}.

\bibitem[Li et~al.(2024)Li, Wang, He, Li, Wang, Liu, Wang, Xu, Chen, Luo, Wang,
  and Qiao]{li2024mvbench}
Li, K., Wang, Y., He, Y., Li, Y., Wang, Y., Liu, Y., Wang, Z., Xu, J., Chen,
  G., Luo, P., Wang, L., and Qiao, Y.
\newblock {MVBench}: A comprehensive multi-modal video understanding benchmark.
\newblock In \emph{Proceedings of the IEEE/CVF Conference on Computer Vision
  and Pattern Recognition (CVPR)}, pp.\  22195--22206, 2024.

\bibitem[Li et~al.(2023{\natexlab{b}})Li, Du, Zhou, Wang, Zhao, and
  Wen]{li2023pope}
Li, Y., Du, Y., Zhou, K., Wang, J., Zhao, W.~X., and Wen, J.-R.
\newblock Evaluating object hallucination in large vision-language models.
\newblock In \emph{Proceedings of the 2023 Conference on Empirical Methods in
  Natural Language Processing (EMNLP)}, pp.\  292--305, 2023{\natexlab{b}}.

\bibitem[Li et~al.(2026)Li, Liu, Liang, Chen, and Zhao]{li2025normuon}
Li, Z., Liu, L., Liang, C., Chen, W., and Zhao, T.
\newblock {NorMuon}: Making {Muon} more efficient and scalable.
\newblock In \emph{Proceedings of the 43rd International Conference on Machine
  Learning (ICML)}, volume 306 of \emph{Proceedings of Machine Learning
  Research}, pp.\  68514--68533, 2026.
\newblock arXiv:2510.05491.

\bibitem[Liao et~al.(2025)Liao, Niu, Meng, Li, Tian, Du, Xiong, Li, Zhu, Yuan,
  Dai, and Cheng]{liao2025langbridge}
Liao, J., Niu, Y., Meng, F., Li, H., Tian, C., Du, Y., Xiong, Y., Li, D., Zhu,
  X., Yuan, L., Dai, J., and Cheng, Y.
\newblock {LangBridge}: Interpreting image as a combination of language
  embeddings.
\newblock In \emph{Proceedings of the IEEE/CVF International Conference on
  Computer Vision (ICCV)}, pp.\  23752--23762, 2025.
\newblock arXiv:2503.19404.

\bibitem[Lin(2004)]{lin2004rouge}
Lin, C.-Y.
\newblock {ROUGE}: A package for automatic evaluation of summaries.
\newblock In \emph{Text Summarization Branches Out (ACL Workshop)}, pp.\
  74--81, 2004.

\bibitem[Liu et~al.(2023)Liu, Li, Wu, and Lee]{liu2023llava}
Liu, H., Li, C., Wu, Q., and Lee, Y.~J.
\newblock Visual instruction tuning.
\newblock In \emph{Advances in Neural Information Processing Systems
  (NeurIPS)}, volume~36, pp.\  34892--34916, 2023.
\newblock \doi{10.52202/075280-1516}.

\bibitem[Liu et~al.(2024{\natexlab{a}})Liu, Li, Li, and Lee]{liu2024llava15}
Liu, H., Li, C., Li, Y., and Lee, Y.~J.
\newblock Improved baselines with visual instruction tuning.
\newblock In \emph{Proceedings of the IEEE/CVF Conference on Computer Vision
  and Pattern Recognition (CVPR)}, pp.\  26296--26306, 2024{\natexlab{a}}.
\newblock arXiv:2310.03744.

\bibitem[Liu et~al.(2026{\natexlab{a}})Liu, Liu, Zhuge, Zhou, Xie, He, Yang,
  Liu, Cong, Guo, Xu, Xu, Ng, P{\'e}rez, P{\'e}rez-R{\'u}a, Xiang, Liu, Liu,
  and Schmidhuber]{liu2026mos}
Liu, H., Liu, D., Zhuge, M., Zhou, Z., Xie, T., He, S., Yang, Y., Liu, S.,
  Cong, Y., Guo, J., Xu, H., Xu, K., Ng, K.-W., P{\'e}rez, J.~C.,
  P{\'e}rez-R{\'u}a, J.-M., Xiang, T., Liu, W., Liu, S., and Schmidhuber, J.
\newblock Mixture of states: Routing token-level dynamics for multimodal
  generation.
\newblock In \emph{Proceedings of the IEEE/CVF Conference on Computer Vision
  and Pattern Recognition (CVPR)}, pp.\  36781--36792, 2026{\natexlab{a}}.
\newblock arXiv:2511.12207.

\bibitem[Liu et~al.(2025)Liu, Chen, He, Guo, Zhu, Wang, and Tang]{liu2025valor}
Liu, J., Chen, S., He, X., Guo, L., Zhu, X., Wang, W., and Tang, J.
\newblock {VALOR}: Vision-audio-language omni-perception pretraining model and
  dataset.
\newblock \emph{IEEE Transactions on Pattern Analysis and Machine
  Intelligence}, 47\penalty0 (2):\penalty0 708--724, 2025.
\newblock \doi{10.1109/TPAMI.2024.3479776}.
\newblock arXiv:2304.08345.

\bibitem[Liu et~al.(2024{\natexlab{b}})Liu, Li, Liu, Wang, Ren, Li, Chen, Sun,
  and Hou]{liu2024tempcompass}
Liu, Y., Li, S., Liu, Y., Wang, Y., Ren, S., Li, L., Chen, S., Sun, X., and
  Hou, L.
\newblock {TempCompass}: Do video {LLMs} really understand videos?
\newblock In \emph{Findings of the Association for Computational Linguistics:
  ACL 2024}, pp.\  8731--8772, 2024{\natexlab{b}}.
\newblock arXiv:2403.00476.

\bibitem[Liu et~al.(2026{\natexlab{b}})Liu, Li, Zhang, Wang, Zheng, Zhou, and
  Xie]{liu2025openvision2}
Liu, Y., Li, X., Zhang, L., Wang, Z., Zheng, Z., Zhou, Y., and Xie, C.
\newblock {OpenVision 2}: A family of generative pretrained visual encoders for
  multimodal learning.
\newblock In \emph{Proceedings of the IEEE/CVF Conference on Computer Vision
  and Pattern Recognition (CVPR)}, pp.\  39164--39174, 2026{\natexlab{b}}.
\newblock arXiv:2509.01644.

\bibitem[Liu et~al.(2026{\natexlab{c}})Liu, Ren, Liu, Zhou, Chen, Qiu, Huang,
  An, Yang, Patel, Atliha, Ng, Han, Zhu, Zhang, Liu, Perez-Rua, He,
  Schmidhuber, Chen, Luo, Liu, Xiang, Schult, and Cong]{liu2026tuna}
Liu, Z., Ren, W., Liu, H., Zhou, Z., Chen, S., Qiu, H., Huang, X., An, Z.,
  Yang, F., Patel, A., Atliha, V., Ng, T., Han, X., Zhu, C., Zhang, C., Liu,
  D., Perez-Rua, J.-M., He, S., Schmidhuber, J., Chen, W., Luo, P., Liu, W.,
  Xiang, T., Schult, J., and Cong, Y.
\newblock {TUNA}: Taming unified visual representations for native unified
  multimodal models.
\newblock In \emph{Proceedings of the IEEE/CVF Conference on Computer Vision
  and Pattern Recognition (CVPR)}, pp.\  15740--15751, 2026{\natexlab{c}}.
\newblock arXiv:2512.02014.

\bibitem[Mantri et~al.(2026)Mantri, Vo, Valera, and L{\"a}hner]{mantri2026deal}
Mantri, K. S.~I., Vo, H., Valera, I., and L{\"a}hner, Z.
\newblock {DEAL}: Dense multi-modal alignment of frozen unimodal encoders.
\newblock \emph{arXiv preprint arXiv:2612.03913}, 2026.

\bibitem[Mashiah et~al.(2026)Mashiah, Ben-Ari, Talmon, and
  Shaham]{mashiah2026unimodal}
Mashiah, Z., Ben-Ari, N., Talmon, R., and Shaham, U.
\newblock Unimodal augmentation-based {SSL} objectives induce cross-modal
  alignment.
\newblock \emph{arXiv preprint arXiv:2611.02917}, 2026.

\bibitem[{Meta AI}(2024)]{meta2024llama32}
{Meta AI}.
\newblock {Llama 3.2} model card ({1B} and {3B}).
\newblock Hugging Face Model Card,
  \url{https://huggingface.co/meta-llama/Llama-3.2-3B}, 2024.

\bibitem[Min et~al.(2019)Min, Lee, Ponce, and Cho]{min2019spair}
Min, J., Lee, J., Ponce, J., and Cho, M.
\newblock {SPair-71k}: A large-scale benchmark for semantic correspondence.
\newblock \emph{arXiv preprint arXiv:1908.10543}, 2019.

\bibitem[Mur-Labadia et~al.(2026)Mur-Labadia, Muckley, Bar, Assran, Sinha,
  Rabbat, LeCun, Ballas, and Bardes]{murlabadia2026vjepa21}
Mur-Labadia, L., Muckley, M., Bar, A., Assran, M., Sinha, K., Rabbat, M.,
  LeCun, Y., Ballas, N., and Bardes, A.
\newblock {V-JEPA 2.1}: Unlocking dense features in video self-supervised
  learning.
\newblock In \emph{Computer Vision -- ECCV 2026}, 2026.

\bibitem[Nie et~al.(2025)Nie, Zhu, You, Zhang, Ou, Hu, Zhou, Lin, Wen, and
  Li]{nie2025llada}
Nie, S., Zhu, F., You, Z., Zhang, X., Ou, J., Hu, J., Zhou, J., Lin, Y., Wen,
  J.-R., and Li, C.
\newblock Large language diffusion models.
\newblock In \emph{Advances in Neural Information Processing Systems}, volume
  38, Main Conference, pp.\  50608--50646, 2025.
\newblock \doi{10.52202/085713-1689}.

\bibitem[{NVIDIA}(2026)]{nvidia2026nemotron3nano4b}
{NVIDIA}.
\newblock {NVIDIA-Nemotron-3-Nano-4B-BF16} model card.
\newblock Hugging Face Model Card,
  \url{https://huggingface.co/nvidia/NVIDIA-Nemotron-3-Nano-4B-BF16}, 2026.

\bibitem[{NVIDIA} et~al.(2025){NVIDIA}, Blakeman, Grattafiori, Basant, Gupta,
  Khattar, Renduchintala, Vavre, Shukla, Bercovich, Ficek, Shaposhnikov,
  Kondratenko, Bukharin, Milesi, Taghibakhshi, Liu, Barton, Mahabaleshwarkar,
  Klein, Zuker, Geifman, Shen, Bhiwandiwalla, Tao, Guan, Mandarwal, Mehta,
  Aithal, Poojary, Ahamed, Thekkumpate, Dattagupta, Zhu, Sadeghi, Simkin,
  Lanir, Schifferer, Nushi, Kartal, Rouhani, Ginsburg, Norick, Soubasis,
  Kisacanin, Yu, Catanzaro, del Mundo, Hwang, Wang, Hsieh, Zhang, Yu, Mungekar,
  Patel, Alexiuk, Parisien, Neale, Mosk-Aoyama, Su, Corneil, Afrimi, Rohrer,
  Serebrenik, Gitman, Levy, Stosic, Mosallanezhad, Narayanan, Nathawani,
  Rekesh, Yared, Kakwani, Ahn, Riach, Stosic, Minasyan, Lin, Long, Long, Lantz,
  Evans, Ning, Chung, Harper, Tramel, Galinkin, Pounds, Briones, Bakhturina,
  Ladhak, Wang, Jia, Soares, Chen, Galko, Siino, Agam, Ajjanagadde, Bhatt,
  Prasad, Armstrong, Shen, Batmaz, Nalbandyan, Qian, Sharma, Ross, Ngo, Sahota,
  Wang, Soni, Upadhyay, Mao, Nguyen, Nguyen, Cunningham, Shahaf, Gitman,
  Loshchilov, Moshkov, Putterman, Kautz, Scowcroft, Casper, Mitra, Glick, Chen,
  Oliver, Zhang, Zeng, Lou, Zhang, Huang, Conway, Guman, Kamalu, Greco, Cohen,
  Jennings, Daw, Vialard, Yi, Parmar, Xu, Zhu, Briski, Cheung, Luna, Santhanam,
  Shih, Kong, Bhardwaj, Puvvada, Pawelec, Anik, McAfee, Sleiman, Derczynski,
  Ding, Liebenwein, Vega, Grover, Segbroeck, de~Melo, Sreedhar, Kilaru,
  Ashkenazi, Romeijn, Cai, Kliegl, Moosaei, Novikov, Samadi, Corpuz, Wang,
  Price, Boone, Evans, Martinez, Chrzanowski, Shoeybi, Patwary, Mulepati,
  Hereth, Assaf, Habibi, Zmora, Haber, Sessions, Bhatia, Jukar, Pope, Ludwig,
  Tajbakhsh, Juluru, Hrinchuk, Kuchaiev, Delalleau, Olabiyi, Argov, Xie,
  Chadha, Shamis, Molchanov, Morkisz, Dykas, Jin, Xu, Januszewski, Thombre,
  Varshney, Gundecha, Miao, Mahabadi, El-Yaniv, Zilberstein, Shafipour, Harang,
  Izzo, Shahbazyan, Garg, Borkar, Gala, Islam, Waleffe, Watve, Koren, Zhang,
  Hewett, Prenger, Timbrook, Mahdavi, Modi, Kriman, Kariyappa, Satheesh, Kaji,
  Pasumarthi, Narentharen, Narenthiran, Bak, Kashirsky, Poulos, Mor, Ramasamy,
  Acharya, Ghosh, Sreenivas, Thomas, Fan, Gopal, Prabhumoye, Pachori,
  Toshniwal, Ding, Singh, Sun, Ithape, Majumdar, Singhal, Alborghetti, Ge,
  Devare, Barua, Panguluri, Gupta, Priyadarshi, Akter, Bui, Ene, Kong, Do,
  Blankevoort, Balough, Asida, Natan, Konuk, Vashishth, Karpas, De, Noorozi,
  Noroozi, Srinivasan, Elango, Korthikanti, Kurin, Lavrukhin, Jiang, Ahmad, Du,
  Ping, Zhou, Jennings, Zhang, Prazuch, Ren, Karnati, Choi, Meyer, Wu, Zhang,
  Lin, Geifman, Fu, Subara, Suhara, Gao, Moshe, Dong, Liu, Chen, and
  Yan]{nvidia2025nemotron3nano}
{NVIDIA}, Blakeman, A., Grattafiori, A., Basant, A., Gupta, A., Khattar, A.,
  Renduchintala, A., Vavre, A., Shukla, A., Bercovich, A., Ficek, A.,
  Shaposhnikov, A., Kondratenko, A., Bukharin, A., Milesi, A., Taghibakhshi,
  A., Liu, A., Barton, A., Mahabaleshwarkar, A.~S., Klein, A., Zuker, A.,
  Geifman, A., Shen, A., Bhiwandiwalla, A., Tao, A., Guan, A., Mandarwal, A.,
  Mehta, A., Aithal, A., Poojary, A., Ahamed, A., Thekkumpate, A.~K.,
  Dattagupta, A., Zhu, B., Sadeghi, B., Simkin, B., Lanir, B., Schifferer, B.,
  Nushi, B., Kartal, B., Rouhani, B.~D., Ginsburg, B., Norick, B., Soubasis,
  B., Kisacanin, B., Yu, B., Catanzaro, B., del Mundo, C., Hwang, C., Wang, C.,
  Hsieh, C.-P., Zhang, C., Yu, C., Mungekar, C., Patel, C., Alexiuk, C.,
  Parisien, C., Neale, C., Mosk-Aoyama, D., Su, D., Corneil, D., Afrimi, D.,
  Rohrer, D., Serebrenik, D., Gitman, D., Levy, D., Stosic, D., Mosallanezhad,
  D., Narayanan, D., Nathawani, D., Rekesh, D., Yared, D., Kakwani, D., Ahn,
  D., Riach, D., Stosic, D., Minasyan, E., Lin, E., Long, E., Long, E.~P.,
  Lantz, E., Evans, E., Ning, E., Chung, E., Harper, E., Tramel, E., Galinkin,
  E., Pounds, E., Briones, E., Bakhturina, E., Ladhak, F., Wang, F., Jia, F.,
  Soares, F., Chen, F., Galko, F., Siino, F., Agam, G.~H., Ajjanagadde, G.,
  Bhatt, G., Prasad, G., Armstrong, G., Shen, G., Batmaz, G., Nalbandyan, G.,
  Qian, H., Sharma, H., Ross, H., Ngo, H., Sahota, H., Wang, H., Soni, H.,
  Upadhyay, H., Mao, H., Nguyen, H.~C., Nguyen, H.~Q., Cunningham, I., Shahaf,
  I., Gitman, I., Loshchilov, I., Moshkov, I., Putterman, I., Kautz, J.,
  Scowcroft, J.~P., Casper, J., Mitra, J., Glick, J., Chen, J., Oliver, J.,
  Zhang, J., Zeng, J., Lou, J., Zhang, J., Huang, J., Conway, J., Guman, J.,
  Kamalu, J., Greco, J., Cohen, J., Jennings, J., Daw, J., Vialard, J.~V., Yi,
  J., Parmar, J., Xu, K., Zhu, K., Briski, K., Cheung, K., Luna, K., Santhanam,
  K., Shih, K., Kong, K., Bhardwaj, K., Puvvada, K.~C., Pawelec, K., Anik, K.,
  McAfee, L., Sleiman, L., Derczynski, L., Ding, L., Liebenwein, L., Vega, L.,
  Grover, M., Segbroeck, M.~V., de~Melo, M.~R., Sreedhar, M.~N., Kilaru, M.,
  Ashkenazi, M., Romeijn, M., Cai, M., Kliegl, M., Moosaei, M., Novikov, M.,
  Samadi, M., Corpuz, M., Wang, M., Price, M., Boone, M., Evans, M., Martinez,
  M., Chrzanowski, M., Shoeybi, M., Patwary, M., Mulepati, N., Hereth, N.,
  Assaf, N., Habibi, N., Zmora, N., Haber, N., Sessions, N., Bhatia, N., Jukar,
  N., Pope, N., Ludwig, N., Tajbakhsh, N., Juluru, N., Hrinchuk, O., Kuchaiev,
  O., Delalleau, O., Olabiyi, O., Argov, O.~U., Xie, O., Chadha, P., Shamis,
  P., Molchanov, P., Morkisz, P., Dykas, P., Jin, P., Xu, P., Januszewski, P.,
  Thombre, P.~P., Varshney, P., Gundecha, P., Miao, Q., Mahabadi, R.~K.,
  El-Yaniv, R., Zilberstein, R., Shafipour, R., Harang, R., Izzo, R.,
  Shahbazyan, R., Garg, R., Borkar, R., Gala, R., Islam, R., Waleffe, R.,
  Watve, R., Koren, R., Zhang, R., Hewett, R.~J., Prenger, R., Timbrook, R.,
  Mahdavi, S., Modi, S., Kriman, S., Kariyappa, S., Satheesh, S., Kaji, S.,
  Pasumarthi, S., Narentharen, S., Narenthiran, S., Bak, S., Kashirsky, S.,
  Poulos, S., Mor, S., Ramasamy, S., Acharya, S., Ghosh, S., Sreenivas, S.~T.,
  Thomas, S., Fan, S., Gopal, S., Prabhumoye, S., Pachori, S., Toshniwal, S.,
  Ding, S., Singh, S., Sun, S., Ithape, S., Majumdar, S., Singhal, S.,
  Alborghetti, S., Ge, S., Devare, S.~D., Barua, S.~K., Panguluri, S., Gupta,
  S., Priyadarshi, S., Akter, S.~N., Bui, T., Ene, T.-D., Kong, T., Do, T.,
  Blankevoort, T., Balough, T., Asida, T., Natan, T.~B., Konuk, T., Vashishth,
  T., Karpas, U., De, U., Noorozi, V., Noroozi, V., Srinivasan, V., Elango, V.,
  Korthikanti, V., Kurin, V., Lavrukhin, V., Jiang, W., Ahmad, W.~U., Du, W.,
  Ping, W., Zhou, W., Jennings, W., Zhang, W., Prazuch, W., Ren, X., Karnati,
  Y., Choi, Y., Meyer, Y., Wu, Y.-F., Zhang, Y., Lin, Y., Geifman, Y., Fu, Y.,
  Subara, Y., Suhara, Y., Gao, Y., Moshe, Z., Dong, Z., Liu, Z., Chen, Z., and
  Yan, Z.
\newblock {Nemotron 3 Nano}: Open, efficient mixture-of-experts hybrid
  {Mamba}-transformer model for agentic reasoning.
\newblock \emph{arXiv preprint arXiv:2512.20848}, 2025.

\bibitem[{OpenAI} et~al.(2025){OpenAI}, Agarwal, Ahmad, Ai, Altman, Applebaum,
  Arbus, Arora, Bai, Baker, Bao, Barak, Bennett, Bertao, Brett, Brevdo,
  Brockman, Bubeck, Chang, Chen, Chen, Cheung, Clark, Cook, Dukhan, Dvorak,
  Fives, Fomenko, Garipov, Georgiev, Glaese, Gogineni, Goucher, Gross, Guzman,
  Hallman, Hehir, Heidecke, Helyar, Hu, Huet, Huh, Jain, Johnson, Koch, Kofman,
  Kundel, Kwon, Kyrylov, Le, Leclerc, Lennon, Lessans, Lezcano-Casado, Li, Li,
  Lin, Liss, Liu, Liu, Lu, Lu, Martinovic, McCallum, McGrath, McKinney,
  McLaughlin, Mei, Mostovoy, Mu, Myles, Neitz, Nichol, Pachocki, Paino, Palmie,
  Pantuliano, Parascandolo, Park, Pathak, Paz, Peran, Pimenov, Pokrass, Proehl,
  Qiu, Raila, Raso, Ren, Richardson, Robinson, Rotsted, Salman, Sanjeev,
  Schwarzer, Sculley, Sikchi, Simon, Singhal, Song, Stuckey, Sun, Tillet,
  Toizer, Tsimpourlas, Vyas, Wallace, Wang, Wang, Watkins, Weil, Wendling,
  Whinnery, Whitney, Wong, Yang, Yang, Yasunaga, Ying, Zaremba, Zhan, Zhang,
  Zhang, Zhang, and Zhao]{openai2025gptoss}
{OpenAI}, Agarwal, S., Ahmad, L., Ai, J., Altman, S., Applebaum, A., Arbus, E.,
  Arora, R.~K., Bai, Y., Baker, B., Bao, H., Barak, B., Bennett, A., Bertao,
  T., Brett, N., Brevdo, E., Brockman, G., Bubeck, S., Chang, C., Chen, K.,
  Chen, M., Cheung, E., Clark, A., Cook, D., Dukhan, M., Dvorak, C., Fives, K.,
  Fomenko, V., Garipov, T., Georgiev, K., Glaese, M., Gogineni, T., Goucher,
  A., Gross, L., Guzman, K.~G., Hallman, J., Hehir, J., Heidecke, J., Helyar,
  A., Hu, H., Huet, R., Huh, J., Jain, S., Johnson, Z., Koch, C., Kofman, I.,
  Kundel, D., Kwon, J., Kyrylov, V., Le, E.~Y., Leclerc, G., Lennon, J.~P.,
  Lessans, S., Lezcano-Casado, M., Li, Y., Li, Z., Lin, J., Liss, J., Liu,
  L.~X., Liu, J., Lu, K., Lu, C., Martinovic, Z., McCallum, L., McGrath, J.,
  McKinney, S., McLaughlin, A., Mei, S., Mostovoy, S., Mu, T., Myles, G.,
  Neitz, A., Nichol, A., Pachocki, J., Paino, A., Palmie, D., Pantuliano, A.,
  Parascandolo, G., Park, J., Pathak, L., Paz, C., Peran, L., Pimenov, D.,
  Pokrass, M., Proehl, E., Qiu, H., Raila, G., Raso, F., Ren, H., Richardson,
  K., Robinson, D., Rotsted, B., Salman, H., Sanjeev, S., Schwarzer, M.,
  Sculley, D., Sikchi, H., Simon, K., Singhal, K., Song, Y., Stuckey, D., Sun,
  Z., Tillet, P., Toizer, S., Tsimpourlas, F., Vyas, N., Wallace, E., Wang, X.,
  Wang, M., Watkins, O., Weil, K., Wendling, A., Whinnery, K., Whitney, C.,
  Wong, H., Yang, L., Yang, Y., Yasunaga, M., Ying, K., Zaremba, W., Zhan, W.,
  Zhang, C., Zhang, B., Zhang, E., and Zhao, S.
\newblock {gpt-oss-120b} \& {gpt-oss-20b} model card.
\newblock \emph{arXiv preprint arXiv:2508.10925}, 2025.

\bibitem[Parchami-Araghi et~al.(2026)Parchami-Araghi, Rao, Wimmer, Fischer, and
  Schiele]{parchamiaraghi2026descriptok}
Parchami-Araghi, A., Rao, S., Wimmer, T., Fischer, J., and Schiele, B.
\newblock {DescripTok}: Making vision tokens human-readable.
\newblock \emph{arXiv preprint arXiv:2612.22368}, 2026.

\bibitem[Patraucean et~al.(2023)Patraucean, Smaira, Gupta, Recasens, Markeeva,
  Banarse, Koppula, heyward, Malinowski, Yang, Doersch, Matejovicova, Sulsky,
  Miech, Fr\'{e}chette, Klimczak, Koster, Zhang, Winkler, Aytar, Osindero,
  Damen, Zisserman, and Carreira]{patraucean2023perceptiontest}
Patraucean, V., Smaira, L., Gupta, A., Recasens, A., Markeeva, L., Banarse, D.,
  Koppula, S., heyward, j., Malinowski, M., Yang, Y., Doersch, C.,
  Matejovicova, T., Sulsky, Y., Miech, A., Fr\'{e}chette, A., Klimczak, H.,
  Koster, R., Zhang, J., Winkler, S., Aytar, Y., Osindero, S., Damen, D.,
  Zisserman, A., and Carreira, J.
\newblock Perception test: A diagnostic benchmark for multimodal video models.
\newblock In \emph{Advances in Neural Information Processing Systems
  (NeurIPS)}, volume~36, pp.\  42748--42761, 2023.
\newblock arXiv:2305.13786.

\bibitem[Peyr{\'e} \& Cuturi(2019)Peyr{\'e} and Cuturi]{peyre2019computational}
Peyr{\'e}, G. and Cuturi, M.
\newblock Computational optimal transport with applications to data sciences.
\newblock \emph{Foundations and Trends in Machine Learning}, 11\penalty0
  (5--6):\penalty0 355--607, 2019.

\bibitem[{Qwen Team}(2026{\natexlab{a}})]{qwen2026qwen35}
{Qwen Team}.
\newblock {Qwen3.5}: Towards native multimodal agents.
\newblock \url{https://qwen.ai/blog?id=qwen3.5}, February 2026{\natexlab{a}}.

\bibitem[{Qwen Team}(2026{\natexlab{b}})]{qwen2026qwen4}
{Qwen Team}.
\newblock {Qwen4-35B-A3B} model card.
\newblock Hugging Face Model Card,
  \url{https://huggingface.co/Qwen/Qwen4-35B-A3B}, 2026{\natexlab{b}}.

\bibitem[Radford et~al.(2021)Radford, Kim, Hallacy, Ramesh, Goh, Agarwal,
  Sastry, Askell, Mishkin, Clark, Krueger, and Sutskever]{radford2021clip}
Radford, A., Kim, J.~W., Hallacy, C., Ramesh, A., Goh, G., Agarwal, S., Sastry,
  G., Askell, A., Mishkin, P., Clark, J., Krueger, G., and Sutskever, I.
\newblock Learning transferable visual models from natural language
  supervision.
\newblock In \emph{Proceedings of the 38th International Conference on Machine
  Learning (ICML)}, volume 139 of \emph{Proceedings of Machine Learning
  Research}, pp.\  8748--8763, 2021.

\bibitem[Riahi et~al.(2025)Riahi, Radman, Guo, Hedjam, and
  Laaksonen]{riahi2025valor32kavqa}
Riahi, I., Radman, A., Guo, Z., Hedjam, R., and Laaksonen, J.
\newblock {Valor32k-AVQA} v2.0: Open-ended audio-visual question answering
  dataset and benchmark.
\newblock In \emph{Proceedings of the 33rd ACM International Conference on
  Multimedia}, pp.\  13097--13103, 2025.
\newblock \doi{10.1145/3746027.3758261}.

\bibitem[Schmidhuber(1992)]{schmidhuber1992factorial}
Schmidhuber, J.
\newblock Learning factorial codes by predictability minimization.
\newblock \emph{Neural Computation}, 4\penalty0 (6):\penalty0 863--879, 1992.

\bibitem[Schnaus et~al.(2026)Schnaus, Dag{\`e}s, Cremers, Wang, and
  Isola]{schnaus2026geowarp}
Schnaus, D., Dag{\`e}s, T., Cremers, D., Wang, X., and Isola, P.
\newblock Shared geometry as a rosetta stone: Cross-modal alignment without
  paired data.
\newblock \emph{arXiv preprint arXiv:2610.09411}, 2026.

\bibitem[Scotti et~al.(2024)Scotti, Tripathy, Torrico, Kneeland, Chen, Narang,
  Santhirasegaran, Xu, Naselaris, Norman, and Abraham]{scotti2024mindeye2}
Scotti, P.~S., Tripathy, M., Torrico, C., Kneeland, R., Chen, T., Narang, A.,
  Santhirasegaran, C., Xu, J., Naselaris, T., Norman, K.~A., and Abraham, T.~M.
\newblock {MindEye2}: Shared-subject models enable {fMRI}-to-image with 1 hour
  of data.
\newblock In \emph{Proceedings of the 41st International Conference on Machine
  Learning (ICML)}, volume 235 of \emph{Proceedings of Machine Learning
  Research}, pp.\  44038--44059, 2024.

\bibitem[Shen et~al.(2026)Shen, Shi, Lyu, Sun, Shen, and Chua]{savera2026}
Shen, J., Shi, C., Lyu, J., Sun, Y., Shen, F., and Chua, T.-S.
\newblock {SAVERA}: Bridging frozen vision and language models via sparse
  alignment and visual evidence reuse.
\newblock \emph{arXiv preprint arXiv:2611.32828}, 2026.

\bibitem[Shtopko et~al.(2026)Shtopko, Stepanov, Vodianytskyi, and
  Lukashov]{shtopko2026omnideberta}
Shtopko, M., Stepanov, I., Vodianytskyi, D., and Lukashov, O.
\newblock {OmniDeBERTa}: Replacing modality towers with one efficient encoder
  that embeds, decides and writes across text, images and speech.
\newblock \emph{arXiv preprint arXiv:2612.11176}, 2026.

\bibitem[Silberman et~al.(2012)Silberman, Hoiem, Kohli, and
  Fergus]{silberman2012nyuv2}
Silberman, N., Hoiem, D., Kohli, P., and Fergus, R.
\newblock Indoor segmentation and support inference from {RGBD} images.
\newblock In \emph{Computer Vision -- ECCV 2012}, volume 7576, pp.\  746--760,
  2012.

\bibitem[Sim{\'e}oni et~al.(2026)Sim{\'e}oni, Vo, Seitzer, Baldassarre, Oquab,
  Jose, Khalidov, Szafraniec, Yi, Ramamonjisoa, Massa, Haziza, Wehrstedt, Wang,
  Darcet, Moutakanni, Sentana, Roberts, Vedaldi, Tolan, Brandt, Couprie,
  Mairal, J{\'e}gou, Labatut, and Bojanowski]{dinov32025}
Sim{\'e}oni, O., Vo, H.~V., Seitzer, M., Baldassarre, F., Oquab, M., Jose, C.,
  Khalidov, V., Szafraniec, M., Yi, S.~E., Ramamonjisoa, M., Massa, F., Haziza,
  D., Wehrstedt, L., Wang, J., Darcet, T., Moutakanni, T., Sentana, L.,
  Roberts, C., Vedaldi, A., Tolan, J., Brandt, J., Couprie, C., Mairal, J.,
  J{\'e}gou, H., Labatut, P., and Bojanowski, P.
\newblock {DINOv3}.
\newblock \emph{Transactions on Machine Learning Research (TMLR)}, 2026.
\newblock URL \url{https://openreview.net/forum?id=2NlGyqNjns}.

\bibitem[Skean et~al.(2025)Skean, Arefin, Zhao, Patel, Naghiyev, LeCun, and
  Shwartz-Ziv]{skean2025layer}
Skean, O., Arefin, M.~R., Zhao, D., Patel, N.~N., Naghiyev, J., LeCun, Y., and
  Shwartz-Ziv, R.
\newblock Layer by layer: Uncovering hidden representations in language models.
\newblock In \emph{Proceedings of the 42nd International Conference on Machine
  Learning (ICML)}, volume 267 of \emph{Proceedings of Machine Learning
  Research}, pp.\  55854--55875, 2025.

\bibitem[Sun et~al.(2026)Sun, Wang, Mei, Xia, Bayer, Christlein, and
  Maier]{sun2026whatmatters}
Sun, Y., Wang, J., Mei, S., Xia, Y., Bayer, S., Christlein, V., and Maier, A.
\newblock What matters for cross-modal alignment.
\newblock \emph{arXiv preprint arXiv:2611.20000}, 2026.

\bibitem[{Team Olmo} et~al.(2025){Team Olmo}, Ettinger, Bertsch, Kuehl, Graham,
  Heineman, Groeneveld, Brahman, Timbers, Ivison, Morrison, Poznanski, Lo,
  Soldaini, Jordan, Chen, Noukhovitch, Lambert, Walsh, Dasigi, Berry, Malik,
  Shah, Geng, Arora, Gupta, Anderson, Xiao, Murray, Romero, Graf, Asai, Bhagia,
  Wettig, Liu, Rangapur, Anastasiades, Huang, Schwenk, Trivedi, Magnusson,
  Lochner, Liu, Miranda, Sap, Morgan, Schmitz, Guerquin, Wilson, Huff, Bras,
  Xin, Shao, Skjonsberg, Shen, Li, Wilde, Pyatkin, Merrill, Chang, Gu, Zeng,
  Sabharwal, Zettlemoyer, Koh, Farhadi, Smith, and Hajishirzi]{olmo2025olmo3}
{Team Olmo}, Ettinger, A., Bertsch, A., Kuehl, B., Graham, D., Heineman, D.,
  Groeneveld, D., Brahman, F., Timbers, F., Ivison, H., Morrison, J.,
  Poznanski, J., Lo, K., Soldaini, L., Jordan, M., Chen, M., Noukhovitch, M.,
  Lambert, N., Walsh, P., Dasigi, P., Berry, R., Malik, S., Shah, S., Geng, S.,
  Arora, S., Gupta, S., Anderson, T., Xiao, T., Murray, T., Romero, T., Graf,
  V., Asai, A., Bhagia, A., Wettig, A., Liu, A., Rangapur, A., Anastasiades,
  C., Huang, C., Schwenk, D., Trivedi, H., Magnusson, I., Lochner, J., Liu, J.,
  Miranda, L. J.~V., Sap, M., Morgan, M., Schmitz, M., Guerquin, M., Wilson,
  M., Huff, R., Bras, R.~L., Xin, R., Shao, R., Skjonsberg, S., Shen, S.~Z.,
  Li, S.~S., Wilde, T., Pyatkin, V., Merrill, W., Chang, Y., Gu, Y., Zeng, Z.,
  Sabharwal, A., Zettlemoyer, L., Koh, P.~W., Farhadi, A., Smith, N.~A., and
  Hajishirzi, H.
\newblock {Olmo 3}.
\newblock \emph{arXiv preprint arXiv:2512.13961}, 2025.

\bibitem[{Thinking Machines Lab}(2026)]{inkling2026}
{Thinking Machines Lab}.
\newblock {Inkling 2 Mini} model card.
\newblock \url{https://thinkingmachines.ai/model-card/inkling-2-mini/}, 2026.

\bibitem[Tong et~al.(2024)Tong, Brown, Wu, Woo, Middepogu, Akula, Yang, Yang,
  Iyer, Pan, Wang, Fergus, LeCun, and Xie]{tong2024cambrian}
Tong, S., Brown, E., Wu, P., Woo, S., Middepogu, M., Akula, S.~C., Yang, J.,
  Yang, S., Iyer, A., Pan, X., Wang, A., Fergus, R., LeCun, Y., and Xie, S.
\newblock {Cambrian-1}: A fully open, vision-centric exploration of multimodal
  {LLMs}.
\newblock In \emph{Advances in Neural Information Processing Systems
  (NeurIPS)}, volume~37, pp.\  87310--87356, 2024.
\newblock arXiv:2406.16860.

\bibitem[Tong et~al.(2026)Tong, Zheng, Wang, Tang, Ma, Brown, Yang, Fergus,
  LeCun, and Xie]{tong2026scalerae}
Tong, S., Zheng, B., Wang, Z., Tang, B., Ma, N., Brown, E., Yang, J., Fergus,
  R., LeCun, Y., and Xie, S.
\newblock Scaling text-to-image diffusion transformers with representation
  autoencoders.
\newblock \emph{arXiv preprint arXiv:2601.16208}, 2026.

\bibitem[Toskov et~al.(2026)Toskov, Barbany, Singh, Sakurai, Tarhan, Kar,
  Bachmann, Zadeh, Allardice, Li, Torras, Dehghan, and
  Zamir]{toskov2026omnidimm}
Toskov, J., Barbany, O., Singh, R., Sakurai, J., Tarhan, E., Kar, O.~F.,
  Bachmann, R., Zadeh, A., Allardice, J., Li, C., Torras, C., Dehghan, A., and
  Zamir, A.
\newblock Bridging 1d, 2d, and 3d with any-to-any multimodal modeling.
\newblock In \emph{Advances in Neural Information Processing Systems
  (NeurIPS)}, 2026.

\bibitem[Tschannen et~al.(2025)Tschannen, Gritsenko, Wang, Naeem,
  Alabdulmohsin, Parthasarathy, Evans, Beyer, Xia, Mustafa, H{\'e}naff,
  Harmsen, Steiner, and Zhai]{tschannen2025siglip2}
Tschannen, M., Gritsenko, A., Wang, X., Naeem, M.~F., Alabdulmohsin, I.,
  Parthasarathy, N., Evans, T., Beyer, L., Xia, Y., Mustafa, B., H{\'e}naff,
  O., Harmsen, J., Steiner, A., and Zhai, X.
\newblock {SigLIP 2}: Multilingual vision-language encoders with improved
  semantic understanding, localization, and dense features.
\newblock \emph{arXiv preprint arXiv:2502.14786}, 2025.

\bibitem[Vedantam et~al.(2015)Vedantam, Zitnick, and Parikh]{vedantam2015cider}
Vedantam, R., Zitnick, C.~L., and Parikh, D.
\newblock {CIDEr}: Consensus-based image description evaluation.
\newblock In \emph{Proceedings of the IEEE Conference on Computer Vision and
  Pattern Recognition (CVPR)}, pp.\  4566--4575, 2015.

\bibitem[Wang et~al.(2026)Wang, Wang, and Ding]{wang2026alignmentillusion}
Wang, H.-H., Wang, Y., and Ding, H.
\newblock The alignment illusion in multimodal large language models.
\newblock In \emph{Advances in Neural Information Processing Systems
  (NeurIPS)}, 2026.
\newblock arXiv:2609.30210.

\bibitem[Wang et~al.(2024)Wang, Chen, Tang, Wu, and Zhu]{wang2024disentangled}
Wang, X., Chen, H., Tang, S., Wu, Z., and Zhu, W.
\newblock Disentangled representation learning.
\newblock \emph{IEEE Transactions on Pattern Analysis and Machine
  Intelligence}, 46\penalty0 (12):\penalty0 9677--9696, 2024.
\newblock \doi{10.1109/TPAMI.2024.3420937}.
\newblock arXiv:2211.11695.

\bibitem[Wiedmann et~al.(2026)Wiedmann, Zohar, Mahla, Wang, Li, Frere, von
  Werra, Gosthipaty, and Marafioti]{wiedmann2025finevision}
Wiedmann, L., Zohar, O., Mahla, A., Wang, X., Li, R., Frere, T., von Werra, L.,
  Gosthipaty, A.~R., and Marafioti, A.
\newblock {FineVision}: Open data is all you need.
\newblock In \emph{Advances in Neural Information Processing Systems}, 2026.

\bibitem[Xu et~al.(2016)Xu, Mei, Yao, and Rui]{xu2016msrvtt}
Xu, J., Mei, T., Yao, T., and Rui, Y.
\newblock {MSR-VTT}: A large video description dataset for bridging video and
  language.
\newblock In \emph{Proceedings of the IEEE Conference on Computer Vision and
  Pattern Recognition (CVPR)}, pp.\  5288--5296, 2016.

\bibitem[Yang et~al.(2025)Yang, Li, Yang, Zhang, Hui, Zheng, Yu, Gao, Huang,
  Lv, Zheng, Liu, Zhou, Huang, Hu, Ge, Wei, Lin, Tang, Yang, Tu, Zhang, Yang,
  Yang, Zhou, Zhou, Lin, Dang, Bao, Yang, Yu, Deng, Li, Xue, Li, Zhang, Wang,
  Zhu, Men, Gao, Liu, Luo, Li, Tang, Yin, Ren, Wang, Zhang, Ren, Fan, Su,
  Zhang, Zhang, Wan, Liu, Wang, Cui, Zhang, Zhou, and Qiu]{yang2025qwen3}
Yang, A., Li, A., Yang, B., Zhang, B., Hui, B., Zheng, B., Yu, B., Gao, C.,
  Huang, C., Lv, C., Zheng, C., Liu, D., Zhou, F., Huang, F., Hu, F., Ge, H.,
  Wei, H., Lin, H., Tang, J., Yang, J., Tu, J., Zhang, J., Yang, J., Yang, J.,
  Zhou, J., Zhou, J., Lin, J., Dang, K., Bao, K., Yang, K., Yu, L., Deng, L.,
  Li, M., Xue, M., Li, M., Zhang, P., Wang, P., Zhu, Q., Men, R., Gao, R., Liu,
  S., Luo, S., Li, T., Tang, T., Yin, W., Ren, X., Wang, X., Zhang, X., Ren,
  X., Fan, Y., Su, Y., Zhang, Y., Zhang, Y., Wan, Y., Liu, Y., Wang, Z., Cui,
  Z., Zhang, Z., Zhou, Z., and Qiu, Z.
\newblock {Qwen3} technical report.
\newblock \emph{arXiv preprint arXiv:2505.09388}, 2025.

\bibitem[{Z-Image Team} et~al.(2025){Z-Image Team}, Cai, Cao, Du, Gao, Hao,
  Hoi, Hou, Huang, Jiang, Jiang, Jin, Li, Li, Li, Liu, Liu, Wu, Yu, Zhan,
  Zhang, Zhang, Zhou, and Zhou]{zimage2025}
{Z-Image Team}, Cai, H., Cao, S., Du, R., Gao, P., Hao, A., Hoi, S., Hou, Z.,
  Huang, S., Jiang, D., Jiang, Y., Jin, X., Li, L., Li, Z., Li, Z.-Y., Liu, D.,
  Liu, D., Wu, Q., Yu, F., Zhan, Z., Zhang, C., Zhang, S., Zhou, R., and Zhou,
  S.
\newblock {Z-Image}: An efficient image generation foundation model with
  single-stream diffusion transformer.
\newblock \emph{arXiv preprint arXiv:2511.22699}, 2025.

\bibitem[{Z.ai}(2026)]{zai2026glm53flash}
{Z.ai}.
\newblock {GLM-5.3-Flash} model card.
\newblock Hugging Face Model Card,
  \url{https://huggingface.co/zai-org/GLM-5.3-Flash}, 2026.

\bibitem[Zhai et~al.(2022)Zhai, Wang, Mustafa, Steiner, Keysers, Kolesnikov,
  and Beyer]{zhai2022lit}
Zhai, X., Wang, X., Mustafa, B., Steiner, A., Keysers, D., Kolesnikov, A., and
  Beyer, L.
\newblock {LiT}: Zero-shot transfer with locked-image text tuning.
\newblock In \emph{Proceedings of the IEEE/CVF Conference on Computer Vision
  and Pattern Recognition (CVPR)}, pp.\  18123--18133, 2022.
\newblock \doi{10.1109/CVPR52688.2022.01759}.

\bibitem[Zhang et~al.(2020)Zhang, Kishore, Wu, Weinberger, and
  Artzi]{zhang2020bertscore}
Zhang, T., Kishore, V., Wu, F., Weinberger, K.~Q., and Artzi, Y.
\newblock {BERTScore}: Evaluating text generation with {BERT}.
\newblock In \emph{International Conference on Learning Representations
  (ICLR)}, 2020.

\bibitem[Zhang et~al.(2025)Zhang, Wu, Li, Li, Ma, Liu, and
  Li]{zhang2025llavavideo}
Zhang, Y., Wu, J., Li, W., Li, B., Ma, Z., Liu, Z., and Li, C.
\newblock {LLaVA-Video}: Video instruction tuning with synthetic data.
\newblock \emph{Transactions on Machine Learning Research (TMLR)}, 2025.
\newblock arXiv:2410.02713.

\bibitem[Zheng et~al.(2026)Zheng, Ma, Tong, and Xie]{zheng2025rae}
Zheng, B., Ma, N., Tong, S., and Xie, S.
\newblock Diffusion transformers with representation autoencoders.
\newblock In \emph{International Conference on Learning Representations
  (ICLR)}, volume 2026, pp.\  35791--35820, 2026.
\newblock arXiv:2510.11690.

\bibitem[Zhou et~al.(2017)Zhou, Zhao, Puig, Fidler, Barriuso, and
  Torralba]{zhou2017ade20k}
Zhou, B., Zhao, H., Puig, X., Fidler, S., Barriuso, A., and Torralba, A.
\newblock Scene parsing through {ADE20K} dataset.
\newblock In \emph{Proceedings of the IEEE Conference on Computer Vision and
  Pattern Recognition (CVPR)}, pp.\  633--641, 2017.

\bibitem[Zhu et~al.(2024)Zhu, Lin, Ning, Yan, Cui, Wang, Pang, Jiang, Zhang,
  Li, Zhang, Li, Liu, and Yuan]{zhu2024languagebind}
Zhu, B., Lin, B., Ning, M., Yan, Y., Cui, J., Wang, H., Pang, Y., Jiang, W.,
  Zhang, J., Li, Z., Zhang, C., Li, Z., Liu, W., and Yuan, L.
\newblock {LanguageBind}: Extending video-language pretraining to {N}-modality
  by language-based semantic alignment.
\newblock In \emph{International Conference on Learning Representations
  (ICLR)}, volume 2024, pp.\  9588--9608, 2024.

\end{thebibliography}
\bibliographystyle{icml2027}

\newpage
\appendix
\onecolumn
\setcounter{table}{0}\setcounter{figure}{0}
\renewcommand{\thetable}{S\arabic{table}}\renewcommand{\thefigure}{S\arabic{figure}}
\section*{\Large Appendix}
\begin{center}\begin{tabular}{@{}l l r@{}}
\ref{app:proofs} & \hyperref[app:proofs]{Proofs and Objective Details} & \pageref{app:proofs} \\
\ref{app:protocols} & \hyperref[app:protocols]{Training and Targets} & \pageref{app:protocols} \\
\ref{app:judges} & \hyperref[app:judges]{Judges and Human Calibration} & \pageref{app:judges} \\
\ref{app:looped_moe} & \hyperref[app:looped_moe]{Looped MoE Transfer} & \pageref{app:looped_moe} \\
\ref{app:timeseries} & \hyperref[app:timeseries]{Time Series} & \pageref{app:timeseries} \\
\ref{app:vlms_in1k_joint} & \hyperref[app:vlms_in1k_joint]{Perception and VLM Tuning} & \pageref{app:vlms_in1k_joint} \\
\ref{app:breakdowns} & \hyperref[app:breakdowns]{Detailed Breakdowns} & \pageref{app:breakdowns} \\
\ref{app:layer_coupling} & \hyperref[app:layer_coupling]{Layer Correspondence Across Language Models} & \pageref{app:layer_coupling} \\
\ref{app:extended_results} & \hyperref[app:extended_results]{Extended Results} & \pageref{app:extended_results} \\
\ref{app:galleries} & \hyperref[app:galleries]{Qualitative Galleries} & \pageref{app:galleries} \\
\end{tabular}\end{center}

\section{Proofs and Objective Details}
\label{app:proofs}

This appendix gives the exact per-branch alignment equations accompanying Section~\ref{sec:method_objective}, the Schur-complement diagnostic for the coding rate, complete proofs of Theorem~\ref{thm:subspace} and Theorem~\ref{thm:bw_transport}, and Proposition~\ref{prop:mass_bias} on multi-stream attention-mass invariance.

\subsection{Exact Alignment Equations and Schur-Complement Coding-Rate Diagnostic}
\label{app:exact_objective}

For a given sample $b \in \{1,\dots,B_{\text{pair}}\}$, let $\mathcal{V}_b \subseteq \{1,\dots,K\}$ be the set of valid modality token positions in $Z_{\text{ref},b}$ and $\mathcal{W}_c \subseteq \{1,\dots,L_{\text{txt}}\}$ the set of non-padding text token positions in $T_{\text{ref},c}$.
For any $B_{\text{pair}} \times B_{\text{pair}}$ pairwise cost matrix $T^{\bullet}_{b,c}$ constructed from the log-polar cost $d(z,t)$ in Eq.~\eqref{eq:log_polar} (a squared discrepancy instead of a metric, as it does not satisfy the triangle inequality), double-centering removes the row and column mean effects:
\begin{equation}
  T^{\bullet,\text{dc}}_{b,c} = T^{\bullet}_{b,c} - \bar{T}^{\bullet}_{b,\cdot} - \bar{T}^{\bullet}_{\cdot,c} + \bar{T}^{\bullet}_{\cdot,\cdot},
  \qquad
  \tau_{\text{batch}}(T^{\bullet,\text{dc}}) = \sg\!\left(\max\!\left(\sqrt{\varepsilon + \Var_{b \neq c}\!\big(T^{\bullet,\text{dc}}_{b,c}\big)},\;\; \tfrac{1}{4}\sigma_{\text{cone}}\right)\right),
  \label{eq:app_dc_temp}
\end{equation}
where $\sigma_{\text{cone}} = \operatorname{clip}(1 - \overline{\langle \bar{t}_b, \bar{t}_c\rangle}_{b \neq c},\, 10^{-2},\, 1)$ is the clipped mean pairwise cosine distance of $\ell_2$-normalized mean caption states $\bar{t}_c$.
The two branches then minimize a joint loss combining the loss on matched pairs with normalized symmetric InfoNCE over pure in-batch negatives ($K_{\text{neg}}{=}0$):
\begin{equation}
  \mathcal{L}_{\bullet}(T^{\bullet}) = \frac{1}{B_{\text{pair}}}\sum_{b=1}^{B_{\text{pair}}} T^{\bullet}_{b,b}
  + \frac{1}{2\log B_{\text{pair}}}\!\left(
    \mathrm{CE}\!\left(-\frac{T^{\bullet,\text{dc}}}{\tau_{\text{batch}}(T^{\bullet,\text{dc}})},\, I_{B_{\text{pair}}}\right)
    + \mathrm{CE}\!\left(-\frac{(T^{\bullet,\text{dc}})^\top}{\tau_{\text{batch}}(T^{\bullet,\text{dc}})},\, I_{B_{\text{pair}}}\right)
  \right).
  \label{eq:app_infonce}
\end{equation}
The global branch uses a soft minimum (log-mean-exp) with variance-based temperature:
\begin{align}
  s_b &= \sg\!\left(\sqrt{\varepsilon + \frac{1}{\sum_{c \neq b} |\mathcal{W}_c|} \sum_{c \neq b}\sum_{j \in \mathcal{W}_c} \Var_{m \in \mathcal{V}_b}\!\big[d(z_{b,m}, t_{c,j})\big]}\right), \nonumber\\
  T^{\text{glob}}_{b,c} &= \frac{1}{|\mathcal{W}_c|}\sum_{j \in \mathcal{W}_c} \left(-s_b \log\!\left(\frac{1}{|\mathcal{V}_b|}\sum_{m \in \mathcal{V}_b}\exp\!\left(-\frac{d(z_{b,m}, t_{c,j})}{s_b}\right)\right)\right).
  \label{eq:app_global_softmin}
\end{align}
The fine-grained token branch forms the pairwise matrix $D^{(b,c)}_{m,j} = d(z_{b,m}, t_{c,j})$, sets $\sigma_{\text{pos}} = \sg(\mathrm{Std}\{D^{(b,b)}_{m,j}\})$ and $\varepsilon_{\text{OT}} = \operatorname{clip}(0.15\sigma_{\text{pos}}, 0.02, 0.25)$, and performs $15$ log-domain unbalanced Sinkhorn iterations~\citep{peyre2019computational} on centered costs $\tilde{D}^{(b,c)} = D^{(b,c)} - \overline{D}^{(b,c)}$ with uniform marginals and relaxation penalties $\tau_a{=}0.5$, $\tau_b{=}2.0$ to obtain a detached normalized transport plan $P^{(b,c)}$ and $T^{\text{tok}}_{b,c} = \sum_{m \in \mathcal{V}_b}\sum_{j \in \mathcal{W}_c} P^{(b,c)}_{m,j}\, d(z_{b,m}, t_{c,j})$.
On multi-caption COCO alignment, we average two human captions per image symmetrically at each training step.

We add no extra loss term for disentanglement. Instead, we track subspace separation during training through the exact Schur-complement coding-rate decomposition on $\hat{\Sigma} = Q^\top C_z Q = \begin{psmallmatrix}\Sigma_{ss} & \Sigma_{sp}\\ \Sigma_{ps} & \Sigma_{pp}\end{psmallmatrix}$:
\begin{equation}
  R_{\text{total}} = \tfrac{1}{2}\log\det\hat{\Sigma} = R_s + R_{p|s},
  \qquad R_s = \tfrac{1}{2}\log\det\Sigma_{ss},
  \qquad R_{p|s} = \tfrac{1}{2}\log\det(\Sigma_{pp} - \Sigma_{ps}\Sigma_{ss}^{-1}\Sigma_{sp}),
  \label{eq:app_schur}
\end{equation}
with empirical Gaussian mutual information $I(H_s; H_p) = R_p - R_{p|s} \ge 0$, where $R_p = \tfrac{1}{2}\log\det\Sigma_{pp}$.

\subsection{Proof of Theorem~\ref{thm:subspace}}

\begin{restatedtheorem}{\ref{thm:subspace}}[Norm Preservation and Covariance Equality, formal]
For $Q \in SO(d)$ with $H Q = [H_s \mid H_p]$ and $H_{\text{tea},s} := H^{(0)} Q_{:,:d/2}$:
(a) $\|H Q\|_F = \|H\|_F$, $H = [H_s \mid H_p]Q^\top$, $\|H - H^{(0)}\|_F^2 = \|H_s - H_{\text{tea},s}\|_F^2 + \|H_p - H_{\text{tea},p}\|_F^2$, and $\mathrm{MSE}(H_p^{\text{sg}}, H_{\text{tea},p}) / \max(\Var(H_{\text{tea},p}), 10^{-8}) = \delta(e^{2\mathcal{L}_{\text{ssl}}} - 1)$.
(b) for $M = C_t^{-1/2} C_z C_t^{-1/2}$ with eigenvalues $\{\mu_i\}$, $\Sigma_{\tilde{H}} = C_z - \delta I_d$, and $\Sigma_{\tilde{H}_0} = C_t - \delta I_d$, $\mathcal{L}_{\text{geom}} = \tfrac{1}{2d}\sum_i(\mu_i - 1 - \log\mu_i) \ge 0$ vanishes iff $\Sigma_{\tilde{H}} = \Sigma_{\tilde{H}_0}$, gives $\mu_i - 1 - \log\mu_i \le 2d\mathcal{L}_{\text{geom}}$, and obeys $\partial\mathcal{L}_{\text{geom}}/\partial Q \equiv \partial\mathcal{L}_{\text{ssl}}/\partial Q \equiv 0$ for all $Q \in SO(d)$.
\end{restatedtheorem}
\label{app:proof_thm1}

\begin{proof}[Proof of Theorem~\ref{thm:subspace}]
\emph{Part (a).}
Because $A - A^\top$ is real skew-symmetric, $Q = \exp(\tfrac{1}{2}(A - A^\top))$ satisfies $Q^\top = \exp(-\tfrac{1}{2}(A - A^\top)) = Q^{-1}$ and $\det Q = \exp(\tfrac{1}{2}\tr(A - A^\top)) = 1$, hence $Q \in SO(d)$.
Orthogonality immediately implies $\|H Q\|_F^2 = \tr(Q^\top H^\top H Q) = \tr(H^\top H) = \|H\|_F^2$ and exact reconstruction $H = (H Q) Q^\top = [H_s \mid H_p] Q^\top$.
Applying orthogonal invariance of the Frobenius norm to $H - H^{(0)}$ and partitioning columns into the first $d_s$ and last $d_p$ coordinates yields
\begin{equation}
  \|H - H^{(0)}\|_F^2 = \|(H - H^{(0)}) Q\|_F^2 = \|[H_s - H_{\text{tea},s} \mid H_p - H_{\text{tea},p}]\|_F^2 = \|H_s - H_{\text{tea},s}\|_F^2 + \|H_p - H_{\text{tea},p}\|_F^2.
\end{equation}
Solving Eq.~\eqref{eq:geom_ssl} for the relative private-subspace mean-squared error yields the exact identity
\begin{equation}
  \frac{\mathrm{MSE}(H_p^{\text{sg}}, H_{\text{tea},p})}{\max(\Var(H_{\text{tea},p}), 10^{-8})} = \delta\big(\exp(2\mathcal{L}_{\text{ssl}}) - 1\big).
\end{equation}
Because $x \mapsto \delta(e^{2x} - 1)$ is strictly increasing and maps $0 \mapsto 0$, driving $\mathcal{L}_{\text{ssl}} \to 0$ bounds private-subspace distortion along $Q_{:,d_s:}$ at linear rate $2\delta\mathcal{L}_{\text{ssl}} + O(\mathcal{L}_{\text{ssl}}^2)$.

\emph{Part (b).}
Write $\Sigma_{\tilde{H}} := \tfrac{1}{M_{\text{tok}}}\tilde{H}^\top \tilde{H} \succeq 0$ and $\Sigma_{\tilde{H}_0} := \tfrac{1}{M_{\text{tok}}}\tilde{H}_0^\top \tilde{H}_0 \succeq 0$ for the unsmoothed empirical covariances.
For any $\delta > 0$, $C_t = \Sigma_{\tilde{H}_0} + \delta I_d \succeq \delta I_d \succ 0$ and $C_z = \Sigma_{\tilde{H}} + \delta I_d \succeq \delta I_d \succ 0$.
Define the symmetric positive-definite similarity matrix $M := C_t^{-1/2} C_z C_t^{-1/2} \succ 0$ with eigenvalues $\mu_1, \dots, \mu_d > 0$ and $\mu_{\min} := \min_i \mu_i$.
By the cyclic invariance of the trace and the multiplicativity of the determinant, we have $\tr(C_t^{-1} C_z) = \tr(M) = \sum_{i=1}^d \mu_i$ and $\log\det C_z - \log\det C_t = \log\det M = \sum_{i=1}^d \log\mu_i$.
Therefore Eq.~\eqref{eq:geom_ssl} equals
\begin{equation}
  \mathcal{L}_{\text{geom}}(H, H^{(0)}) = \frac{1}{2d}\sum_{i=1}^d h(\mu_i), \qquad h(\mu) := \mu - 1 - \log\mu.
\end{equation}
On $(0, \infty)$, $h'(\mu) = 1 - \mu^{-1}$ and $h''(\mu) = \mu^{-2} > 0$, so $h$ is strictly convex with unique global minimum $h(1) = 0$.
Hence $\mathcal{L}_{\text{geom}} \ge 0$ with equality if and only if $\mu_i = 1$ for every $i$, i.e., $M = I_d \iff C_z = C_t$.
Subtracting $\delta I_d$ from both sides yields exact unsmoothed covariance equality $\Sigma_{\tilde{H}} = \Sigma_{\tilde{H}_0}$, conserving the unsmoothed rank, singular-value spectrum, and condition number of $\tilde{H}$ (equivalently, the eigenvalue spectrum of its empirical covariance $\Sigma_{\tilde{H}}$).
Differentiating Eq.~\eqref{eq:geom_ssl} with respect to $C_z \succ 0$ gives $\nabla_{C_z}\mathcal{L}_{\text{geom}} = \frac{1}{2d}(C_t^{-1} - C_z^{-1})$, which vanishes if and only if $C_z = C_t$, confirming the absence of spurious stationary points in covariance space.

Away from zero loss, because $h(\mu_j) \ge 0$ for every $j$, any finite divergence $\mathcal{L}_{\text{geom}} = \epsilon \ge 0$ gives $h(\mu_i) = \mu_i - 1 - \log\mu_i \le \sum_{j=1}^d h(\mu_j) = 2d\epsilon$ for every $i \in \{1,\dots,d\}$.
Since $M \succeq \mu_{\min} I_d$, pre- and post-multiplying by $C_t^{1/2}$ gives $C_z \succeq \mu_{\min} C_t$.
For any unit vector $v \in \R^d$,
\begin{equation}
  v^\top \Sigma_{\tilde{H}} v = v^\top C_z v - \delta \ge \mu_{\min}(v^\top \Sigma_{\tilde{H}_0} v + \delta) - \delta \ge \mu_{\min}\big(\lambda_{\min}(\Sigma_{\tilde{H}_0}) + \delta\big) - \delta,
\end{equation}
guaranteeing $\lambda_{\min}(\Sigma_{\tilde{H}}) > 0$ whenever $\mu_{\min} > \delta / (\lambda_{\min}(\Sigma_{\tilde{H}_0}) + \delta)$.

For simultaneous orthogonal invariance, let $Q \in SO(d)$ act jointly as $(H, H^{(0)}) \mapsto (H Q, H^{(0)} Q)$.
Because $\overline{H Q} = \bar{H} Q$ and orthogonal multiplication preserves Frobenius norms, $\sigma_t$ is unchanged, giving $(\tilde{H}, \tilde{H}_0) \mapsto (\tilde{H} Q, \tilde{H}_0 Q)$ and $(C_z, C_t) \mapsto (Q^\top C_z Q, Q^\top C_t Q)$.
Cyclic trace invariance gives $\tr((Q^\top C_t Q)^{-1} (Q^\top C_z Q)) = \tr(C_t^{-1} C_z)$, and $\det Q = 1$ gives $\log\det(Q^\top C_z Q) = \log\det C_z$ and $\log\det(Q^\top C_t Q) = \log\det C_t$.
Hence $\mathcal{L}_{\text{geom}}(H Q, H^{(0)} Q) = \mathcal{L}_{\text{geom}}(H, H^{(0)})$ identically.
Because $\mathcal{L}_{\text{geom}}(H, H^{(0)})$ is evaluated in the encoder coordinate frame prior to applying $Q$, $\partial \mathcal{L}_{\text{geom}} / \partial Q \equiv 0$, and because $Q$ is stop-gradient detached inside $\mathcal{L}_{\text{ssl}}(H_p^{\text{sg}}, H_{\text{tea},p})$, $\partial \mathcal{L}_{\text{ssl}} / \partial Q \equiv 0$ as well.
\end{proof}

\subsection{Proof of Theorem~\ref{thm:bw_transport}}
\begin{theorem}[Transport Optimality and Error Bound]
\label{thm:bw_transport}
Let $\tau_x > 0$ and $C_{\text{CCA}} = U\Lambda V^\top$ (rank-$r$ thin SVD).
\emph{(a)}~$W_{\text{BW}}$ maps the regularized reference covariance onto $\Sigma_y$ whenever the canonical basis spans $\mathrm{range}(\Sigma_y)$. For $\tau_y{=}0$, $\Sigma_y{\succ}0$, and $r{=}d_{\text{tgt}}{\le}d_{\text{ref}}$ (App.~\ref{app:proof_thm2}), it uniquely maximizes cross-covariance alignment under $W^\top \Sigma_{x,\tau} W = \Sigma_y$ and equals the Gaussian BW map when $d_{\text{ref}} = d_{\text{tgt}}$ (polar-factor rotation); ridge instead shrinks the transported covariance by $\Lambda^2$ along canonical directions.
\emph{(b)}~For modality token $z_{\text{ref}}$ and matched text states $x_{\text{ref}}, y_{\text{tgt}}$, $\tilde{z}_{\text{tgt}} = W_{\text{BW}}^\top z_{\text{ref}} + b_{\text{BW}}$ obeys
\begin{equation}
  \scalebox{0.82}{$\|\tilde{z}_{\text{tgt}}{-}y_{\text{tgt}}\|_2 \le \sqrt{\frac{\lambda_{\max}(\Sigma_y)}{\lambda_{\min}(\Sigma_x)+\tau_x}}\,\|z_{\text{ref}}{-}x_{\text{ref}}\|_2 + \|W_{\text{BW}}^\top x_{\text{ref}}{+}b_{\text{BW}}{-}y_{\text{tgt}}\|_2.$}
  \label{eq:transport_error_bound}
\end{equation}
\end{theorem}

\begin{restatedtheorem}{\ref{thm:bw_transport}}[Transport Optimality and Error Bound, formal]
For $\tau_x > 0$ and rank-$r$ thin singular value decomposition (SVD) $C_{\text{CCA}} = U\Lambda V^\top$:
(a)~$W_{\text{BW}}^\top \Sigma_{x,\tau} W_{\text{BW}} = \Sigma_y^{1/2} V V^\top \Sigma_y^{1/2}$ (recovering $\Sigma_y$ when $\mathrm{span}(V) \supseteq \operatorname{range}(\Sigma_y)$, residual $-\tau_x W_{\text{BW}}^\top W_{\text{BW}}$).
For $\tau_y = 0$, $\Sigma_y \succ 0$ (or pseudoinverse on $\operatorname{range}(\Sigma_y)$), and $r = d_{\text{tgt}} \le d_{\text{ref}}$, $W_{\text{BW}}$ uniquely maximizes $\tr(W^\top \Sigma_{xy}\Sigma_y^{-1})$ s.t.\ $W^\top \Sigma_{x,\tau} W = \Sigma_y$, matching Gaussian BW optimal transport (OT) ($d_{\text{ref}}{=}d_{\text{tgt}}$, $R^*{=}U_{\text{pol}}$) while ridge shrinks by $\Lambda^2$.
(b)~for paired modality token $z_{\text{ref}}$ and matched reference/target text states $(x_{\text{ref}}, y_{\text{tgt}})$, $\tilde{z}_{\text{tgt}} = W_{\text{BW}}^\top z_{\text{ref}} + b_{\text{BW}}$ obeys
\begin{equation}
  \|\tilde{z}_{\text{tgt}} - y_{\text{tgt}}\|_2 \le \sqrt{\frac{\lambda_{\max}(\Sigma_y)}{\lambda_{\min}(\Sigma_x) + \tau_x}}\,\|z_{\text{ref}} - x_{\text{ref}}\|_2 + \|W_{\text{BW}}^\top x_{\text{ref}} + b_{\text{BW}} - y_{\text{tgt}}\|_2.
  \label{eq:transport_error_bound_formal}
\end{equation}
\end{restatedtheorem}
\label{app:proof_thm2}

\begin{proof}[Proof of Theorem~\ref{thm:bw_transport}]
\emph{Part (a).}
Set $\Sigma_{x,\tau} = \Sigma_x + \tau_x I_{d_{\text{ref}}} \succ 0$ for any $\tau_x > 0$, and for $\tau_y \ge 0$ (assuming $\Sigma_y \succ 0$ whenever $\tau_y = 0$, or interpreting $\Sigma_y^{-1/2}$ as the Moore--Penrose pseudoinverse $(\Sigma_y^+)^{1/2}$ restricted to $\operatorname{range}(\Sigma_y)$) let $C_{\text{CCA}} = \Sigma_{x,\tau}^{-1/2} \Sigma_{xy} (\Sigma_y + \tau_y I_{d_{\text{tgt}}})^{-1/2} = U \Lambda V^\top$ be its thin SVD of rank $r \le \min(d_{\text{ref}}, d_{\text{tgt}})$, where $U \in \R^{d_{\text{ref}} \times r}$ ($U^\top U = I_r$), $V \in \R^{d_{\text{tgt}} \times r}$ ($V^\top V = I_r$), and $\Lambda = \diag(\gamma_1, \dots, \gamma_r) \succ 0$.
With $R^* = U V^\top$ and $W_{\text{BW}} = \Sigma_{x,\tau}^{-1/2} R^* \Sigma_y^{1/2}$, direct substitution yields the exact regularized pushforward identity for arbitrary dimensions $(d_{\text{ref}}, d_{\text{tgt}})$ and any stabilizing $\tau_y \ge 0$:
\begin{equation}
  W_{\text{BW}}^\top \Sigma_{x,\tau} W_{\text{BW}}
  = \Sigma_y^{1/2} (V U^\top) \Sigma_{x,\tau}^{-1/2} \Sigma_{x,\tau} \Sigma_{x,\tau}^{-1/2} (U V^\top) \Sigma_y^{1/2}
  = \Sigma_y^{1/2} V I_r V^\top \Sigma_y^{1/2}
  = \Sigma_y^{1/2} V V^\top \Sigma_y^{1/2}.
\end{equation}
When $d_{\text{ref}} \ge d_{\text{tgt}}$ and $\mathrm{span}(V) \supseteq \operatorname{range}(\Sigma_y)$ (in particular whenever $r = d_{\text{tgt}}$ so $V V^\top = I_{d_{\text{tgt}}}$), this simplifies identically to $W_{\text{BW}}^\top \Sigma_{x,\tau} W_{\text{BW}} = \Sigma_y$.
When $d_{\text{ref}} < d_{\text{tgt}}$, pre- and post-multiplying by $(\Sigma_y^+)^{1/2}$ on $\operatorname{range}(\Sigma_y)$ recovers the exact orthogonal projector $V V^\top$ onto $\mathrm{span}(V)$ in whitened target coordinates.

For optimality, assume $\Sigma_y \succ 0$, $\tau_y = 0$, and $r = \rank(C_{\text{CCA}}) = d_{\text{tgt}} \le d_{\text{ref}}$.
Any linear map $W \in \R^{d_{\text{ref}} \times d_{\text{tgt}}}$ satisfying $W^\top \Sigma_{x,\tau} W = \Sigma_y$ can be written uniquely as $W = \Sigma_{x,\tau}^{-1/2} R \Sigma_y^{1/2}$ where $R = \Sigma_{x,\tau}^{1/2} W \Sigma_y^{-1/2}$ satisfies $R^\top R = I_{d_{\text{tgt}}}$.
Substituting into the whitened cross-covariance alignment objective gives
\begin{equation}
  \tr(W^\top \Sigma_{xy} \Sigma_y^{-1})
  = \tr(\Sigma_y^{1/2} R^\top \Sigma_{x,\tau}^{-1/2} \Sigma_{xy} \Sigma_y^{-1})
  = \tr(R^\top C_{\text{CCA}})
  = \tr(\Lambda U^\top R V).
\end{equation}
Because $U^\top R V$ has singular values bounded above by $1$, von Neumann's trace inequality gives $\tr(\Lambda U^\top R V) \le \sum_{i=1}^{d_{\text{tgt}}} \gamma_i$, with unique equality at $R^* = U V^\top$.
In general, $W_{\text{BW}} = \Sigma_{x,\tau}^{-1/2} R^* \Sigma_y^{1/2}$ is a supervised CCA--Procrustes covariance-matching operator instead of the unsupervised Monge Gaussian Bures--Wasserstein optimal transport map $T_{\text{Monge}} = \Sigma_{x,\tau}^{-1/2}(\Sigma_{x,\tau}^{1/2}\Sigma_y\Sigma_{x,\tau}^{1/2})^{1/2}\Sigma_{x,\tau}^{-1/2}$. The two coincide when $d_{\text{ref}} = d_{\text{tgt}}$, source and target supports match, and $R^*$ aligns with the orthogonal polar factor $U_{\text{pol}} = (\Sigma_{x,\tau}^{1/2}\Sigma_y\Sigma_{x,\tau}^{1/2})^{-1/2}\Sigma_{x,\tau}^{1/2}\Sigma_y^{1/2}$ so that $W_{\text{BW}} = T_{\text{Monge}}$ is symmetric positive definite.
By contrast, ridge regression $W_{\text{ridge}} = \Sigma_{x,\tau}^{-1}\Sigma_{xy} = \Sigma_{x,\tau}^{-1/2} C_{\text{CCA}} \Sigma_y^{1/2}$ yields $W_{\text{ridge}}^\top \Sigma_{x,\tau} W_{\text{ridge}} = \Sigma_y^{1/2} V \Lambda^2 V^\top \Sigma_y^{1/2}$, which shrinks every canonical axis by $\gamma_i^2 \le 1$, a contraction no scalar multiplier can undo when canonical correlations vary across axes.

Finally, substituting $\Sigma_x = \Sigma_{x,\tau} - \tau_x I_{d_{\text{ref}}}$ directly into the pushforward identity yields the exact unregularized pushforward covariance identity:
\begin{equation}
  W_{\text{BW}}^\top \Sigma_x W_{\text{BW}}
  = W_{\text{BW}}^\top \Sigma_{x,\tau} W_{\text{BW}} - \tau_x W_{\text{BW}}^\top W_{\text{BW}}
  = \Sigma_y^{1/2} V V^\top \Sigma_y^{1/2} - \tau_x W_{\text{BW}}^\top W_{\text{BW}}.
\end{equation}
Adding the small numerical floor $\tau_y = 10^{-4}\bar{\lambda}_y$ inside $(\Sigma_y + \tau_y I_{d_{\text{tgt}}})^{-1/2}$ stabilizes the SVD of $C_{\text{CCA}}$ on near-null target directions without altering the regularized pushforward identity (since Eq.~\eqref{eq:wbw_operator} uses exact $\Sigma_y^{1/2}$).
When $d_{\text{ref}} \neq d_{\text{tgt}}$, $W_{\text{BW}}$ is rectangular and not algebraically invertible, so reverse transfer fits a separate closed-form directional operator $W_{\text{BW}}^{(Y \to X)}$ from the same plain-text pairs.

\emph{Part (b) and log-polar upper bound.}
For any paired modality token $z_{\text{ref}} \in \R^{d_{\text{ref}}}$ and corresponding text states $(x_{\text{ref}}, y_{\text{tgt}})$, adding and subtracting $W_{\text{BW}}^\top x_{\text{ref}} + b_{\text{BW}}$ and applying the triangle inequality gives
\begin{equation}
  \|\tilde{z}_{\text{tgt}} - y_{\text{tgt}}\|_2
  = \|W_{\text{BW}}^\top(z_{\text{ref}} - x_{\text{ref}}) + (W_{\text{BW}}^\top x_{\text{ref}} + b_{\text{BW}} - y_{\text{tgt}})\|_2
  \le \|W_{\text{BW}}\|_2 \|z_{\text{ref}} - x_{\text{ref}}\|_2 + \|W_{\text{BW}}^\top x_{\text{ref}} + b_{\text{BW}} - y_{\text{tgt}}\|_2.
\end{equation}
Since $\|R^*\|_2 = \|U V^\top\|_2 \le 1$ (with equality for $r \ge 1$ and $\|R^*\|_2 = 0$ at $r = 0$), submultiplicativity of the spectral norm yields
\begin{equation}
  \|W_{\text{BW}}\|_2 = \|\Sigma_{x,\tau}^{-1/2} R^* \Sigma_y^{1/2}\|_2
  \le \|\Sigma_{x,\tau}^{-1/2}\|_2 \, \|R^*\|_2 \, \|\Sigma_y^{1/2}\|_2
  \le \sqrt{\frac{\lambda_{\max}(\Sigma_y)}{\lambda_{\min}(\Sigma_x) + \tau_x}},
\end{equation}
proving Eq.~\eqref{eq:transport_error_bound}.
To connect $\|z_{\text{ref}} - x_{\text{ref}}\|_2$ directly to Eq.~\eqref{eq:log_polar} for non-zero vectors, let $r_z = \|z_{\text{ref}}\|_2 > 0$, $r_x = \|x_{\text{ref}}\|_2 > 0$, and $r_{\max} = \max(r_z, r_x)$ (distinct from the SVD rank $r$ above).
Because $\log u \le u - 1$ for every $u > 0$, setting $u = \min(r_z, r_x) / r_{\max} \in (0, 1]$ gives $|r_z - r_x| \le r_{\max} |\log r_z - \log r_x|$, so $(r_z - r_x)^2 \le r_{\max}^2 (\log r_z - \log r_x)^2$.
Here hats denote normalization by the Euclidean norm ($\varepsilon{=}0$).
Combining this radial bound with the law of cosines yields the global bound
\begin{equation}
  \|z_{\text{ref}} - x_{\text{ref}}\|_2^2
  = (r_z - r_x)^2 + 2 r_z r_x (1 - \langle \hat{z}_{\text{ref}}, \hat{x}_{\text{ref}}\rangle)
  \le 2 r_{\max}^2 \Big((1 - \langle \hat{z}_{\text{ref}}, \hat{x}_{\text{ref}}\rangle) + \tfrac{1}{2}(\log r_z - \log r_x)^2\Big)
  = 2 r_{\max}^2\, d_0(z_{\text{ref}}, x_{\text{ref}}),
\end{equation}
which agrees locally with $2 \|x_{\text{ref}}\|_2^2\, d_0(z_{\text{ref}}, x_{\text{ref}})$ to second order as $z_{\text{ref}} \to x_{\text{ref}}$.
This links per-token Euclidean error in the first term of Eq.~\eqref{eq:transport_error_bound} directly to the log-polar cost $d_0$ for non-zero vectors.
\end{proof}

\subsection{Multi-Stream Attention-Mass Invariance and Causal Isolation}
\label{app:proof_prop1}

Suppose multiple modality streams of different lengths are inserted into one causal Transformer. Adding a length-normalizing key-column logit bias keeps longer streams from dominating softmax attention whenever the mean exponentiated logits remain comparable across streams.

\begin{proposition}[Attention-Mass Invariance and Causal Isolation]
\label{prop:mass_bias}
In causal softmax attention layers $\ell \ge \ell_{\text{tgt}}$ attending over text keys $\mathcal{T}$ and $S \ge 1$ inserted modality streams $\mathcal{M}_1, \dots, \mathcal{M}_S$ of lengths $K_s$ inserted at positions $p_s$ with stream weights $w_s > 0$ satisfying $\sum_{s=1}^S w_s = 1$ and reference budget $K_{\text{ref}}$, add key-column logit bias $b_s = -\log(K_s / K_{\text{ref}}) + \log w_s$ to $j \in \mathcal{M}_s$ and $0$ on $\mathcal{T}$. Then for any query $q$ lying strictly after all inserted modality positions, two properties hold. (i) For every stream $s$, the unnormalized stream attention mass is $A_s(q) = w_s K_{\text{ref}}\bar{e}_s(q)$, which is invariant to $K_s$ whenever $\bar{e}_s(q)$ is invariant to $K_s$, yielding relative stream share $A_s(q)/A_{\text{mod}}(q) = w_s \bar{e}_s(q) / \sum_{r=1}^S w_r \bar{e}_r(q)$. Whenever cross-stream mean exponentiated logits coincide ($\bar{e}_1(q) = \dots = \bar{e}_S(q) = \bar{e}(q)$), each stream receives exact relative share $w_s$, and the total modality mass $A_{\text{mod}}(q) = K_{\text{ref}}\bar{e}(q)$ is invariant to both $\{K_s\}$ and $S$, provided that $\bar{e}(q)$ is invariant to stream count and lengths. (ii) Unconditionally, causal masking enforces $\partial z_t / \partial \mathcal{M}_s \equiv 0$ for every prefix position $t < p_s$, yielding identical cached keys and values on all unaffected prefix positions ($t < \min_s p_s$, and over the entire sequence on unperturbed text-only inputs).
\end{proposition}

\begin{proof}[Proof of Proposition~\ref{prop:mass_bias}]
Let $q$ be any text query after insertion, positioned strictly after all inserted modality tokens $\mathcal{M}_1, \dots, \mathcal{M}_S$ so that every key $j \in \bigcup_{s=1}^S \mathcal{M}_s$ is causally visible to $q$, and let $e_j(q) = \exp(\langle q, k_j\rangle / \sqrt{d_h})$ denote the unnormalized softmax attention weight for key $j$ in an attention head of width $d_h$.
With additive key-column logit bias $b_s = -\log(K_s / K_{\text{ref}}) + \log w_s$ applied to all $j \in \mathcal{M}_s$, the unnormalized attention mass contributed by stream $s$ and its share of total modality mass $A_{\text{mod}}(q) = \sum_{r=1}^S A_r(q)$ are
\begin{equation}
  A_s(q) = \sum_{j \in \mathcal{M}_s} \exp(b_s) e_j(q) = \frac{K_{\text{ref}}}{K_s}\, w_s \cdot K_s \bar{e}_s(q) = w_s K_{\text{ref}} \bar{e}_s(q),
  \qquad
  \frac{A_s(q)}{A_{\text{mod}}(q)} = \frac{w_s \bar{e}_s(q)}{\sum_{r=1}^S w_r \bar{e}_r(q)}.
\end{equation}
For each stream $s$, $A_s(q)$ is independent of $K_s$ whenever $\bar{e}_s(q)$ is invariant across token budgets.
Because $w_s > 0$ and $\bar{e}_s(q) > 0$, exact stream share $A_s(q)/A_{\text{mod}}(q) = w_s$ holds for every $s$ if and only if $\bar{e}_1(q) = \dots = \bar{e}_S(q) = \bar{e}(q)$, in which case $A_{\text{mod}}(q) = \sum_{s=1}^S w_s K_{\text{ref}}\bar{e}(q) = K_{\text{ref}}\bar{e}(q)$. Hence $A_{\text{mod}}(q)$ is invariant to both $\{K_s\}$ and $S$ whenever this common mean exponentiated logit $\bar{e}(q)$ is itself invariant to stream count and lengths.
Unconditionally, lower-triangular attention masking sets attention weights from any prefix text token $t < p_s$ to every key $j \in \mathcal{M}_s$ identically to zero in every layer $\ell \ge \ell_{\text{tgt}}$. Since feed-forward and normalization layers act token-wise and $b_s = 0$ on $\mathcal{T}$, induction over layers gives $\partial z_t / \partial \mathcal{M}_s \equiv 0$ for all $t < p_s$, and a second induction over layers establishes identical cached keys and values on all prefix positions unaffected by insertion ($t < \min_s p_s$, and across all tokens when no streams are inserted).
\end{proof}

\section{Training and Targets}
\label{app:protocols}

\subsection{Notation, Metrics, and Benchmark Glossary}
\label{app:glossary}

Table~\ref{tab:app_glossary} defines the recurring symbols, evaluation metrics, and public benchmarks of the main text, so each result can be read without returning to earlier sections.

\paragraph{Evaluation-pool details referenced from main-text captions.}
Figure~\ref{fig:forward_frontier} pools GLM groundedness and share rated accurate for \texttt{OpenVision-2-L} and \texttt{DINOv3-L} across dense transformers, Mamba-2, Gated DeltaNet, hyper-connected MoE, and non-autoregressive targets.
Figure~\ref{fig:vitl_pareto}(a) plots zero-pair groundedness (mean of six LLMs and two judges) against a dense-task composite $100{\times}\text{mean}(\text{SPair-71k}/\text{ref},\,\text{ADE20K}/\text{ref},\,\text{ref}/\text{Depth},\,\text{ref}/\text{Normals})$; the dense reference for aligned \texttt{DINOv3-L} uses unrotated NYUv2.
Table~\ref{tab:vitl_pareto} uses $224\text{px}$ ($196$ tokens) for \texttt{DINOv3-L} and $512\text{px}$ pooled to $256$ tokens for \texttt{C-RADIOv3-L} and \texttt{SigLIP-2-L/16}. Frozen \texttt{DINOv3-L} reaches $85.1\%$ GLM groundedness in both evaluation pools.
Dense columns: SPair-71k accuracy, ADE20K mIoU, NYUv2 depth RMSE in m ($\delta_1$) and normal error, patch MSA ($d_{\text{MSA}}$), COCO RAE rFID. Bottom block: dense-only references for unmodified \texttt{DINOv3-L}, \texttt{PE-Spatial-L/14} and \texttt{TIPSv2-L/14}.
Figure~\ref{fig:reverse_sft}(b--c): at $200\text{M}$ tokens, real frames contribute $94.1\%$ of LN's score improvement vs.\ $78.2\%$ for \texttt{LLaVA} and $70.3\%$ for \texttt{LiT}.
Significance tests use stimulus-clustered sign-flip permutation for judges and paired Wilcoxon for continuous measures, each in one pool (Tables~\ref{tab:forward_main}B and~\ref{tab:ablations_bridge}B).

\begin{table}[!htb]
\centering
\caption{\textbf{Unified glossary of recurring symbols, judge-free reference metrics, calibrated judges, and public benchmarks.}}
\label{tab:app_glossary}
\fontsize{8}{9.5}\selectfont
\renewcommand{\arraystretch}{1.04}
\setlength{\tabcolsep}{4.0pt}
\begin{tabularx}{\textwidth}{@{}ll>{\raggedright\arraybackslash}X@{}}
\toprule
Symbol / Term & Category & Definition / Role in Paper \\
\midrule
$Q \in SO(d)$, $H_s$, $H_p$ & Method & Learned special orthogonal rotation decomposing encoder tokens $H Q = [H_s \mid H_p]$ into a language-shared ($H_s$) and a teacher-anchored private ($H_p$) subspace. \\
$H_{\text{full}}$ vs.\ $H$ & Coordinates & $H_{\text{full}} = [H_s \mid H_p]$ denotes rotated decomposed coordinates. $H = [H_s \mid H_p] Q^\top$ denotes exact inverse-rotated native backbone coordinates. \\
$W_{\text{BW}}$, reference layers & Transport & Closed-form pure-text CCA--Procrustes covariance-matching linear map, with \texttt{Qwen3-14B} layer~13 as the primary reference layer and \texttt{Llama-3.2-3B-Instruct} layer~9 as a second reference model. \\
$k{=}0$ vs.\ $k{=}4$ & Regime & A linear projector trained on the frozen encoder ($k{=}0$) versus additional adaptation of the top $k{=}4$ encoder blocks under the $1{:}1{:}1$ objective. \\
\midrule
CIDEr-D, ROUGE-L, METEOR & Judge-free NLP & Reference-based caption metrics~\citep{vedantam2015cider,lin2004rouge,banerjee2005meteor}: project regex-tokenized CIDEr-D ($\sigma{=}6.0$, non-PTB), \texttt{rouge-score}~$0.1.2$ ROUGE-L (\texttt{use\_stemmer=False}), and \texttt{nltk}~$3.10.4$ METEOR (exact, Porter stemmer, WordNet synonyms, chunk penalty, max over references). \\
BERTScore F1, $\Delta\text{NLL}$, 2AFC accuracy & Judge-free semantics / likelihood & Two-alternative forced-choice (2AFC) accuracy is the percentage of reference captions with $\Delta\text{NLL}{>}0$ (Appendix~\ref{app:pid}). The \texttt{bert-score}~$0.3.13$ (module \texttt{0.3.12}, hash \texttt{roberta-large\_L17\_no-idf\_version=0.3.12(hug\_trans=5.27.0)}, unrescaled)~\citep{zhang2020bertscore} and teacher-forced ground-truth caption NLL drop ($\text{NLL}_{\text{mismatched}} - \text{NLL}_{\text{aligned}}$, nats/token). \\
GLM / DeepSeek ($\ge 1$ / $=2$) & Calibrated judges & Blind dual judges (\textbf{GLM-5.3-Flash}, \textbf{DeepSeek-V4.1-Flash}) calibrated against three independent raters on the same $200$ items (Table~\ref{tab:app_three_rater}). $\ge 1$ = Groundedness, $=2$ = Rated accurate. \\
Mismatched control & Anti-hallucination & Identical pipeline fed a mismatched stimulus ($j{\neq}i$) to isolate true cross-modal signal from language-model priors. \\
\midrule
POPE ($9{,}000$ questions), MMStar, VALOR-AVQA & Public MCQ/QA & POPE object hallucination after zero-pair transfer (AUROC/F1), visual reasoning (PMI accuracy), and audio-visual QA ($N{=}2{,}194$). \\
SPair-71k, NAVI~3D, ADE20K, NYUv2 & Public dense vision & ProbeBench~\citep{endo2026probebench} suite: zero-shot correspondence (PCK@0.10, Recall@25px), segmentation (mIoU), depth (RMSE, $\delta_1$), normals ($^\circ$). \\
ImageNet-1k, COCO rFID, MSA & Preservation & $1.28\text{M}$-image recognition (linear probe / 20-NN), COCO-2017 RAE pixel reconstruction (rFID/PSNR/SSIM/LPIPS), and Riemannian Metric Similarity Analysis ($d_{\text{MSA}}$). \\
Conditioning inputs, $\Delta_{\text{vis}}$ & Image generation / VLM & Direct conditioning of the DiT vs.\ conditioning through the text encoder. VLM visual improvement $\Delta_{\text{vis}} = \text{visual mean} - \text{blind mean}$ across six public benchmarks. \\
\bottomrule
\end{tabularx}
\end{table}

\subsection{Per-Modality Training Specifications}

We train the primary vision, audio, and video encoders and all eight subject-by-encoder 7T fMRI models with the $1{:}1{:}1$ objective of Eq.~\eqref{eq:total_objective} at full pairing ($B_{\text{pair}} = B$: $109{,}596$ paired COCO images, $45{,}178$ paired AudioCaps clips, and $12{,}022$ paired MSR-VTT+VALOR video clips).
All domains share the default hyperparameters: $Q \in SO(d)$ with $d_s = d_p = d/2$, $K_{\text{neg}} = 0$, $\delta = 0.05$, $\tau_a = 0.5$, $\tau_b = 2.0$, and the top $k = 4$ blocks plus the final normalization layer unfrozen.
For vision, audio, and video encoders, the shared projection $P_{\text{ref}}$ is optimized with NorMuon~\citep{li2025normuon} (Muon~\citep{jordan2024muon} with $5$ Polar Express orthogonalization iterations~\citep{amsel2025polarexpress}, $\mu = 0.95$, $\beta_2 = 0.95$, cautious weight decay $0.01$, learning rate $10^{-3}$), while the unconstrained rotation generator $A$ and bias $b_{\text{ref}}$ are optimized with AdamW ($\text{lr} = 10^{-3}$, zero weight decay).
For the unfrozen top $k = 4$ backbone blocks, we use AdamW ($\text{lr} = 10^{-4}$) with a warmup-stable-decay learning-rate schedule and a minimum learning-rate ratio of $0.05$.
For 7T fMRI, we pretrain per-subject 3D sparse cortical \texttt{Brain-JEPA} and \texttt{Brain-MAE} encoders ($6$-layer ViTs, $d = 768$, $8$ attention heads, 3D RoPE) from scratch on each subject's cortical voxel volumes.
We then align them actively under the same $1{:}1{:}1$ objective ($k = 4$, AdamW at backbone $\text{lr} = 3{\times}10^{-4}$ and projector $\text{lr} = 10^{-3}$) for a fixed $3{,}000$ steps per budget, in both the $100\%$ paired budget and the $10\%$ budget ablation.
Table~\ref{tab:app_train_hparams} summarizes parameter counts, dataset splits, step budgets, and hardware footprints for images, audio, video, and 7T fMRI. Appendix~\ref{app:timeseries} gives the time-series setup.
All code and evaluation scripts are available at \url{https://github.com/sypsyp97/language-native}.

DeepSeek runs at \texttt{temperature = 0} via a stateless API; GLM uses default decoding in a command-line agent, so every main comparison is also checked under DeepSeek. The judges independently rate $\icmlTotalPairs$ core and frontier outputs. Their scores agree exactly in $86.7\%$ of cases and differ by two points in only $\icmlTotalFlips$ cases.

\paragraph{End-to-end compute accounting.}
Fitting $W_{\text{BW}}$ takes under one minute on cached text-only hidden states.
Two one-time upfront steps precede it: a single forward pass to extract and cache mid-layer text activations from $6{,}000$ plain sentences ($4{,}000$ for reverse generators) per target backbone, and one-time alignment of each perceptual encoder to the reference layer ($0.32\text{--}2.5$\,h per encoder on a single H100 across vision, audio, video, and per-subject fMRI encoders, including per-step double-precision covariance KL divergence and $15$-iteration token-level unbalanced Sinkhorn optimization).

\begin{table}[!htb]
\centering
\caption{\textbf{Training hyperparameters under the $1{:}1{:}1$ objective, unfrozen parameter counts, step budgets, and measured compute footprints.}
Every trained encoder uses Eq.~\eqref{eq:total_objective} with full pairing ($B_{\text{pair}}{=}B$) and fixed shared defaults ($K_{\text{neg}}{=}0$, $\delta{=}0.05$, $\tau_a{=}0.5$, $\tau_b{=}2.0$, $k{=}4$). Frozen $k{=}0$ controls use identical data, step budgets, and projector optimizer while keeping $100\%$ of backbone weights frozen. The joint image--video set combines $109{,}596$ COCO images ($90.11\%$ of $121{,}618$ samples; global batch $64$, $1{,}712$ steps/epoch) and $12{,}022$ videos ($9.89\%$ of samples; global batch $32$, $375$ steps/epoch), yielding an $82.03\%/17.97\%$ optimizer-step ratio ($2{,}087$ steps/epoch, $6{,}261$ steps over $3$ epochs; App.~\ref{app:vlms_in1k_joint}). For 7T fMRI, both the $10\%$ and $100\%$ paired budgets run a fixed $3{,}000$-step schedule with AdamW ($\text{lr}{=}3{\times}10^{-4}$ backbone, $10^{-3}$ projector). $^\ast$Exact wall-clock and device VRAM: Audio \texttt{Dasheng-0.6B} runs $2{,}789\text{--}2{,}836$\,s ($11.64\text{--}11.80$\,GB allocated / $12.03\text{--}12.17$\,GB device). Video \texttt{V-JEPA~2.1-L} runs $2{,}404\text{--}2{,}420$\,s ($16.42\text{--}16.57$\,GB allocated / $17.78$\,GB device).}
\label{tab:app_train_hparams}
\fontsize{8}{9.5}\selectfont
\renewcommand{\arraystretch}{1.04}
\setlength{\tabcolsep}{2.2pt}
\providecommand{\tabhead}[2][c]{\begin{tabular}[b]{@{}#1@{}}#2\end{tabular}}
\begin{tabularx}{\textwidth}{@{}>{\hsize=1.00\hsize\raggedright\arraybackslash}X>{\hsize=1.00\hsize\raggedright\arraybackslash}X>{\hsize=0.90\hsize\raggedright\arraybackslash}Xccc>{\hsize=0.95\hsize\raggedright\arraybackslash}X>{\hsize=1.15\hsize\raggedright\arraybackslash}X@{}}
\toprule
Encoder ($d, d_s$) & \tabhead[l]{Dataset\\($100\%$ paired)} & Reference Layers & \tabhead{Unfrozen\\($k{=}4$)} & \tabhead{Epochs /\\steps} & \tabhead{Effective\\batch} & Optimizer / LR & Compute (Time; VRAM) \\
\midrule
Vision: DINOv3-L/16 ($1024,512$) & COCO $109{,}596$ & Qwen3-14B layer 13, Llama-3.2-3B-Instruct layer 9 & $50.39\text{M}$ & 2 / 3,424 & 64 ($32{\times}2$) & NorMuon $10^{-3}$ / AdamW $10^{-4}$ & $1{\times}$H100 ($0.33\text{--}0.35$\,h; $4.08\text{--}4.60$\,GB) \\
Vision: OpenVision-2-L ($1024,512$) & COCO $109{,}596$ & Qwen3-14B layer 13, Llama-3.2-3B-Instruct layer 9 & $50.39\text{M}$ & 2 / 3,424 & 64 ($32{\times}2$) & NorMuon $10^{-3}$ / AdamW $10^{-4}$ & $1{\times}$H100 ($0.32\text{--}0.33$\,h; $4.41\text{--}5.08$\,GB) \\
Vision: DINOv3-B/16 ($768,384$) & COCO $6\text{k}$ subset & Qwen3-14B layer 13 & $28.35\text{M}$ & 4 / 748 & 32 & NorMuon $10^{-3}$ / AdamW $10^{-4}$ & $1{\times}$A40 / $1{\times}$H100 ($<0.15$\,h) \\
Audio: Dasheng-0.6B ($1280,640$) & AudioCaps $45{,}178$ & Qwen3-14B layer 13, Llama-3.2-3B-Instruct layer 9 & $78.71\text{M}$ & 6 / 4,236 & 64 ($32{\times}2$) & NorMuon $10^{-3}$ / AdamW $10^{-4}$ & $1{\times}$H100 ($0.78\text{--}0.79$\,h; $11.64\text{--}11.80$\,GB$^\ast$) \\
Video: V-JEPA~2.1-L ($1024,512$) & MSR-VTT+VALOR $12{,}022$ & Qwen3-14B layer 13, Llama-3.2-3B-Instruct layer 9 & $50.39\text{M}$ & 4 / 1,504 & 32 ($16{\times}2$) & NorMuon $10^{-3}$ / AdamW $10^{-4}$ & $1{\times}$H100 ($0.67$\,h; $16.42\text{--}16.57$\,GB$^\ast$) \\
Joint: V-JEPA~2.1-L ($1024,512$) & COCO + video ($121{,}618$) & Qwen3-14B layer 13 & $50.39\text{M}$ & 3 / 6,261 & \tabhead{64 image /\\32 video} & NorMuon $10^{-3}$ / AdamW $10^{-4}$ & $2{\times}$H100 ($0.53$\,h; App.~\ref{app:vlms_in1k_joint}) \\
fMRI: Brain-JEPA and Brain-MAE ($768,384$) & NSD subjects 01, 02, 05, 07 & Qwen3-14B layer 13 & \tabhead{Top 4 +\\LayerNorm ($8$)} & \tabhead{3,000 steps /\\budget} & 64 & AdamW $3{\times}10^{-4}$ (projector $10^{-3}$) & $1{\times}$H100 ($\le 2.5$\,h) \\
\midrule
Forward Linear Map: $W_{\text{BW}}^{(X\to Y)}$ & $6{,}000$ text ($0$ pair) & Any & $0$ (frozen) & -- / Closed & -- & CCA-Procrustes SVD & $< 1$\,min solve (cached) \\
Reverse Linear Map: $W_{\text{BW}}^{(Y\to X)}$ & $4{,}000$ text ($0$ pair) & DiT & $0$ (frozen) & -- / Closed & -- & CCA-Procrustes SVD & $< 1$\,min solve (cached) \\
\bottomrule
\end{tabularx}
\end{table}

\subsection{Target Frozen Language Models and Injection Specifications}

Table~\ref{tab:app_target_llms} lists the frozen target language models and the dual-stream looped MoE \texttt{Inkling-2-Mini} of Appendix~\ref{app:looped_moe}.
Linear maps for the six target language models, the post-hoc baselines, the layer-correspondence analysis, and time series (\texttt{Chronos-3-Base}, Appendix~\ref{app:timeseries}) fix $\lambda_{\text{rel}} = 1.0$ ($\tau_y = 10^{-4}\bar{\lambda}_y$).
For the frontier models (\texttt{Qwen3-32B}, \texttt{Nemotron-3-Nano-30B-A3B}, \texttt{Llama-3.3-70B-FP8}, and \texttt{DeepSeek-V4-Flash}), we select $\lambda_{\text{rel}}$ by a $5$-point grid search $\lambda_{\text{rel}} \in \{10^{-3}, 10^{-2}, 0.05, 0.2, 1.0\}$ on a $10\%$ held-out text-only split;\texttt{Llama-3.3-70B-FP8} at $K{=}64$ selects $\lambda_{\text{rel}} = 0.2$.
Before multimodal evaluation, we confirm identical text-only logits for every linear map ($0.0$ logit drift on unperturbed text).
Autoregressive models use deterministic greedy decoding with repetition penalty $1.0$.
Non-autoregressive \texttt{FLUNG-8B} runs up to $32$-step continuous flow decoding per block with $4$-step prediction-stability early stopping (temperature $0.3$, top-$p$ $0.9$, paired per-sample seeds, final argmax), and \texttt{LLaDA-8B} runs iterative masked diffusion. Both non-autoregressive targets pair \texttt{OpenVision-2-L} with \texttt{Qwen3-14B} layer~13 and \texttt{DINOv3-L} with \texttt{Llama-3.2-3B-Instruct} layer~9 at $K{=}64$.

\begin{table}[!htb]
\centering
\caption{\textbf{Architecture and zero-pair injection settings of the frozen target language models and the looped MoE.}
Token budget $K{=}256$ applies to $16{\times}16$ encoders (\texttt{OpenVision-2-L/14}) and pooled audio/video streams. \texttt{DINOv3-L/16} at $224\text{px}$ natively emits $K{=}196$ tokens ($14{\times}14$ patch grid) instead of $256$.}
\label{tab:app_target_llms}
\fontsize{8}{9.5}\selectfont
\renewcommand{\arraystretch}{1.04}
\setlength{\tabcolsep}{2.4pt}
\providecommand{\tabhead}[2][c]{\begin{tabular}[b]{@{}#1@{}}#2\end{tabular}}
\begin{tabularx}{\textwidth}{@{}>{\hsize=1.40\hsize\raggedright\arraybackslash}X>{\hsize=0.85\hsize\raggedright\arraybackslash}Xccc>{\hsize=0.75\hsize\centering\arraybackslash}X>{\hsize=0.70\hsize\raggedright\arraybackslash}Xc>{\hsize=1.30\hsize\raggedright\arraybackslash}X@{}}
\toprule
Target Frozen LLM & Family / Paradigm & Parameters & \tabhead{Total\\$L$} & \tabhead{Width\\$d_{\text{tgt}}$} & Insertion $\ell_{\text{tgt}}$ & Boundary & \tabhead{Token\\Budget $K$} & Role / Scope \\
\midrule
\texttt{OLMo-3-7B}\newline\citep{olmo2025olmo3} & Dense SWA Transformer & 7B & 32 & 4,096 & layer 11 (34\%) & Standard & 256 / 64 & Six target language models \\
\texttt{Qwen3-8B}\newline\citep{yang2025qwen3} & Dense RoPE Transformer & 8B & 36 & 4,096 & layer 12 (33\%) & Standard & 256 / 16 & Six target language models + fMRI \\
\texttt{Qwen3.5-27B}\newline\citep{qwen2026qwen35} & Gated DeltaNet Hybrid & 27B & 64 & 5,120 & layer 21 (33\%) & Standard & 256 / 64 / 16 & Six target language models + web-text linear map + POPE \\
\texttt{Llama-3.2-3B-Instruct}\newline\citep{meta2024llama32} & Dense RoPE Transformer & 3B & 28 & 3,072 & layer 9 (32\%) & Standard & 256 / 16 & Six target language models + layer-9 second reference \\
\texttt{SmolLM3-3B}\newline\citep{bakouch2025smollm3} & Dense NoPE Transformer & 3B & 36 & 2,048 & layer 12 (33\%) & Standard & 256 / 16 & Six target language models + fMRI \\
\texttt{Nemotron-3-Nano-4B}\newline\citep{nvidia2026nemotron3nano4b} & Mamba-2 Hybrid & 4B & 42 & 3,136 & layer 16 (38\%) & Standard & 256 & Six target language models \\
\midrule
\texttt{Qwen3-32B}\newline\citep{yang2025qwen3} & Dense RoPE Transformer & 32B & 64 & 5,120 & layer 21 (33\%) & Standard & 256 & Frontier dense scaling \\
\texttt{Nemotron-3-Nano-30B-A3B}\newline\citep{nvidia2025nemotron3nano} & Mamba-2 + MoE Hybrid & \tabhead{30B\\(3B active)} & 52 & 2,688 & layer 17 (33\%) & Standard & 256 & Frontier state-space MoE \\
\texttt{Llama-3.3-70B-FP8}\newline\citep{grattafiori2024llama3} & Dense RoPE Transformer & 70B & 80 & 8,192 & layer 26 (33\%) & Standard & \tabhead{64\\(primary)} & Frontier cross-family ($K{=}64$ vs.\ $256/196$) \\
\texttt{DeepSeek-V4-Flash}\newline\citep{deepseek2026v4flash} & Four-stream hyper-connected MoE & 284B & 43 & 4$\times$4,096 & layer 14 (32.6\%) & Standard & 256 / 64 & Frontier four-stream hyper-connected MoE (\texttt{0731}) + MMStar \\
\texttt{Qwen4-35B-A3B}\newline\citep{qwen2026qwen4} & Gated DeltaNet MoE & \tabhead{35B\\(3B active)} & 40 & 2,048 & layers 6/7/15 & Native vision (image, video); standard (audio) & 256 / 64 & Audio transfer to native vision + audio--video fusion \\
\midrule
\texttt{FLUNG-8B}\newline\citep{abdessaied2026flung} & Continuous-Flow TextDiT & 8B & 34 & 4,096 & layer 14 (vs.\ layer 0) & Standard & 64 & Non-autoregressive flow (\texttt{OpenVision-2-L} with Qwen3-14B layer 13, \texttt{DINOv3-L} with Llama-3.2-3B-Instruct layer 9) \\
\texttt{LLaDA-8B}\newline\citep{nie2025llada} & Masked-Diffusion LM & 8B & 32 & 4,096 & layer 6 (vs.\ layer 0) & Standard & 64 & Non-autoregressive diffusion (\texttt{OpenVision-2-L} with Qwen3-14B layer 13, \texttt{DINOv3-L} with Llama-3.2-3B-Instruct layer 9) \\
\texttt{Inkling-2-Mini}\newline\citep{inkling2026} & Dual-Stream Looped MoE & \tabhead{26.4B\\(5.4B active)} & \tabhead{3-pass\\loop} & 2$\times$2,304 & layer 5 + layer 0 & Standard & 64 & Identical text-only logits in the looped model (App.~\ref{app:looped_moe}) \\
\bottomrule
\end{tabularx}
\end{table}

\subsection{Dense Perception, Geometric, Image Generation, and VLM SFT Protocols}

\paragraph{ProbeBench and same-scale \texttt{ViT-L} frontier.}
Zero-shot correspondence benchmarks follow \citet{endo2026probebench} on SPair-71k ($12{,}234$ pairs across $18$ categories, $88{,}328$ keypoints, $\ell_2$-normalized patch cosine matching at PCK@0.10 and @0.05) and NAVI 3D ($1{,}000$ viewpoint pairs, Recall@25px).
Trained dense probes fit a linear segmentation classifier on frozen visual features for ADE20K ($20{,}210$ train / $2{,}000$ val, $150$ classes, $512{\times}512$) and four-layer convolutional decoder probes with GroupNorm and GELU on frozen visual features for NYUv2 Depth ($654$ Eigen test images) and NYUv2 Surface Normals ($49{,}374{,}255$ valid pixels), all using the same learning-rate grid $\text{lr} \in \{10^{-3}, 3{\times}10^{-3}, 10^{-2}\}$ (best learning rate selected per model and subspace).
All evaluated models select the lower boundary $\text{lr}{=}10^{-3}$ on NYUv2 Normals, while ADE20K validation scores remain flat between $3{\times}10^{-3}$ and $10^{-2}$ ($-0.002\text{ to }+0.21$\,pp), confirming symmetric tuning.
For the same-scale \texttt{ViT-L} ($\approx 300\text{M}$, $1024\text{D}$) Pareto comparison in Section~\ref{sec:perception_pareto}, \texttt{C-RADIOv3-L}~\citep{heinrich2025radiov25} and \texttt{SigLIP-2-L/16-512}~\citep{tschannen2025siglip2} use patch-16 at $512{\times}512$ ($32{\times}32$ SPair-71k/ADE20K and $30{\times}40 = 1{,}200$ NYUv2 tokens).
\texttt{PE-Spatial-L/14-448}~\citep{bolya2025perceptionencoder} and \texttt{TIPSv2-L/14}~\citep{cao2026tipsv2} use patch-14 at $448{\times}448$ ($32{\times}32$ SPair-71k/ADE20K) and dynamic NYUv2 inference at $476{\times}630 \to 34{\times}45$ ($1{,}530$ tokens, $+27.5\%$ vs.\ patch-16).
For a matched language-transfer comparison on the $109.6\text{k}$-pair protocol, we train the identical $k{=}0$ projector ($2$ epochs, $3{,}424$ steps, \texttt{Qwen3-14B} layer~13 reference, native image preprocessing, $256$ pooled tokens for $512\text{px}$ towers vs.\ $196$ tokens at $224\text{px}$ for \texttt{DINOv3-L}) on \texttt{C-RADIOv3-L} and \texttt{SigLIP-2-L/16-512}.
For each of the six language models, their captions share one randomized, anonymized pool for both judges with those of \texttt{DINOv3-L} ($k{=}0$, $k{=}4$, and $k{=}4$ without $\mathcal{L}_{\text{geom}}$). For direct linear-probe diagnostics (Table~\ref{tab:app_twohop_vision}), all frozen towers are evaluated on the identical $6{,}000$-image COCO split with zero held-out overlap.

\paragraph{Intrinsic MSA and COCO-2017 RAE-rFID.}
Metric Similarity Analysis (MSA)~\citep{caycogajic2026msa} samples four points per image ($800$ points per manifold across $N{=}200$ COCO validation images) on smooth geometric (rotation, translation, scale) and photometric (rotation, scale, brightness, contrast) local manifolds. \texttt{DINOv3-L/16} uses its native $196$-token $14{\times}14$ grid at $224\text{px}$ instead of $256$ tokens.
MSA then compares the local tangent spaces of the student and frozen teacher representations.
For pixel reconstruction, we follow \citet{zheng2025rae} on COCO-2017 ($109{,}218$ train / $5{,}000$ val, $16$ epochs, ViT-B $768\text{D}$ \texttt{GeneralDecoder}, $\text{seed}{=}42$).
For $1024\text{D}$ \texttt{DINOv3-L}, both the unmodified and $H_{\text{full}}$ variants remove the final LayerNorm gain for algebraic inversion, while $512\text{D}$ $H_p$ and $H_s$ share identical normalization in rotated coordinates.

\paragraph{Image generation and downstream VLM SFT.}
Image generation evaluates $100$ held-out items per domain at $1024{\times}1024$ resolution on frozen \texttt{Z-Image-Turbo}~\citep{zimage2025} ($9$ scheduler steps, $8$ DiT function evaluations) and frozen \texttt{FLUX.3 Image Klein}~\citep{bfl2026flux3klein} ($16$ distilled flow-map steps, built-in text prompt rewriter disabled so zero text is generated), using deterministic seeds and SigLIP-2~\citep{tschannen2025siglip2} text and image similarity relative to matched versus mismatched-input controls.
For downstream VLM instruction tuning, we train \texttt{K2-Horizon-3.7B}~\citep{ifm2026k2horizon} ($36$-layer dense GQA transformer, $3.7\text{B}$ non-embedding parameters, $d{=}2{,}560$) paired with frozen \texttt{V-JEPA~2.1-L} ($9.18\text{M}$ input MLP projector, $135.66\text{M}$ LoRA) over $10\text{M}$, $50\text{M}$, and $200\text{M}$ decontaminated multimodal tokens ($50\%$ \texttt{FineVision}~\citep{wiedmann2025finevision} images + $50\%$ \texttt{LLaVA-Video-178K}~\citep{zhang2025llavavideo} videos, plus $12.5\%$ \texttt{IFM/SFT-Reasoning} text replay tracked outside the $200\text{M}$ budget).
We compare \textbf{LN} (our $12\text{k}$-clip MSR-VTT+VALOR ($1{:}1{:}1$) checkpoint feeding native unrotated backbone coordinates $H = [H_s, H_p] Q^\top$ into the input MLP), \texttt{LLaVA MLP} (unmodified frozen \texttt{V-JEPA~2.1-L}), and \texttt{LiT MLP} (\texttt{V-JEPA~2.1-L} contrastively pre-aligned via SigLIP on $175\text{k}$ joint image--video pairs for $3$ epochs, $\text{seed}{=}42$).
Each checkpoint is evaluated on $37{,}706$ visual items (MVBench~\citep{li2024mvbench}, PerceptionTest~\citep{patraucean2023perceptiontest}, TempCompass~\citep{liu2024tempcompass}, Video-MME~\citep{fu2025videomme}, MMStar~\citep{chen2024mmstar}, and POPE~\citep{li2023pope}) alongside matched blind controls (all-zero black RGB frames of identical resolution and visual token count).

\section{Judges and Human Calibration}
\label{app:judges}

\subsection{Verbatim Blind Semantic Grounding Rubric and Inference Prompts}

One fixed blind semantic rubric scores all open-ended descriptions (vision, audio, video, 7T fMRI, looped MoE, and time series). Each anonymized pool mixes $50\%$ matched-input and $50\%$ mismatched-input outputs in random order, and we cache results deterministically.
DeepSeek-V4.1-Flash runs through stateless HTTP API calls ($b{=}25$, \texttt{temperature = 0}), whereas GLM-5.3-Flash runs through the headless Devin CLI ($b{=}50$, up to $6$-turn sessions, default decoding without a \texttt{temperature = 0} override).
Because GLM decoding is not pinned, DeepSeek-V4.1-Flash at \texttt{temperature = 0} also scores every judged main-text comparison, and so do the judge-free metrics of Section~\ref{sec:setup} ($\Delta\text{NLL}$, 2AFC accuracy, and reference-overlap metrics).
The two judges agree at $\text{QWK} = 0.8492$ on $\icmlTotalPairs$ model outputs (Appendix~\ref{app:judges_inventory}).
Neither judge sees the encoder name, reference-model name, target LLM name, or the aligned/mismatched condition.
Both judges receive the following verbatim system prompt:
\begin{quote}\small
\emph{``You are a strict blind semantic grounding evaluator for vision and audio descriptions. Each item contains a modality, task name, human reference description(s), and an anonymized model prediction. Grade strictly on semantic accuracy against the references:
score 2: accurate semantic match to key objects, actions, sounds, or counts in the references without major hallucination;
score 1: partially grounded (captures a real core element or gist, but misses key details or adds minor unverified claims);
score 0: unrelated, largely hallucinated, generic filler that ignores the media, refusal, or empty.
Set \texttt{refusal=true} ONLY when the prediction declines to answer or states the image/audio is missing or unavailable.
Return ONLY valid JSON of the form: \texttt{\{"items": [\{"idx": 0, "score": 0, "refusal": false, "reason": "short justification"\}]\}}''}
\end{quote}
From the ordinal $0/1/2$ grades, we define \textbf{Groundedness} $= \Pr(\text{score} \ge 1)$, the share \textbf{rated accurate} $= \Pr(\text{score} = 2)$, and \textbf{Refusal Rate} $= \Pr(\texttt{refusal=true})$.

\paragraph{Statistical testing protocol by evaluation suite.}
Because different suites evaluate binary, ordinal, or continuous outcomes across single or multiple target models, we specify the exact test and statistical unit for each family of contrasts:
\begin{itemize}[leftmargin=1.5em]
  \item \textbf{Cross-LLM paired contrasts (vision, audio, video, 7T fMRI, $2{\times}2$ ablations, and pooled time-series checks):} Monte Carlo stimulus-clustered sign-flip permutation tests and paired cluster bootstrap confidence intervals ($B = 10{,}000\text{--}100{,}000$ resamples, $\text{seed} = 42$). The clustering unit is the unique stimulus (image, audio clip, video clip, cortical scan, or time series). For the same-scale \texttt{ViT-L} Pareto suite in Section~\ref{sec:perception_pareto}, we report both $600$-image clustered bootstrap $p$-values (primary clustered inference) and pooled exact McNemar $p$-values side by side.
  \item \textbf{Binary contrasts within one model and task (matched vs.\ mismatched or configuration-to-configuration rates):} Exact two-sided McNemar test on paired discordant counts (or exact two-sided binomial sign test for 2AFC win rates over unique stimuli).
  \item \textbf{Continuous per-stimulus contrasts (image-generation cosine deltas, token NLL, dense probe depth and surface normals, and distance-matched patch cosine differences):} Paired Wilcoxon signed-rank test, accompanied by cluster bootstrap $95\%$ confidence intervals where reported.
  \item \textbf{Downstream VLM SFT and ImageNet-1k contrasts (Appendix~\ref{app:vlms_in1k_joint}):} Unpaired two-proportion $Z$-tests for item-level visual accuracy differences across independently trained VLM SFT checkpoints, and exact two-sided McNemar tests for paired ImageNet-1k predictions on identical validation images.
  \item \textbf{Continuous time series (Appendix~\ref{app:timeseries}):} For pooled multi-LLM contrasts over the $N = 300$ unique M4 test series (and the $n = 32$ downward-trending subset), we report series-clustered exact paired sign-test and sign-flip permutation $p$-values. For the $300$ series we use $B{=}100{,}000$ Monte Carlo sign flips. For the $32$-series subset we also enumerate all $2^{32}$ sign assignments by dynamic programming. We report these alongside exact per-setting ($N = 300$ unique series) binomial and McNemar $p$-values.
\end{itemize}

\paragraph{Per-modality inference prompts.}
We use minimal, unoptimized prompt templates held constant across aligned and mismatched inputs:
\begin{itemize}[leftmargin=1.5em]
  \item \textbf{Single-stream captioning (plain QA prompt / chat template):} \texttt{"<Modality>: <tokens>\textbackslash n\allowbreak Question: Describe this <modality> concisely.\textbackslash n\allowbreak Answer:"} (wrapped in each model's native chat template with thinking disabled for instruction-tuned chat models). On vision, audio, and video, all six target language models (\texttt{OLMo-3-7B}, \texttt{Qwen3-8B}, \texttt{Qwen3.5-27B}, \texttt{Llama-3.2-3B-Instruct}, \texttt{SmolLM3-3B}, and \texttt{Nemotron-3-Nano-4B}) together with \texttt{Llama-3.3-70B-FP8}, \texttt{Qwen4-35B-A3B} (per-modality runs), \texttt{FLUNG-8B}, \texttt{LLaDA-8B}, and \texttt{Inkling-2-Mini} receive an identical symmetric assistant prefill (\texttt{"The scene shows"} for vision and video; \texttt{"The sound is"} for audio) on both aligned and mismatched inputs. \texttt{Qwen3-32B}, \texttt{Nemotron-3-Nano-30B-A3B}, and \texttt{DeepSeek-V4-Flash} run without assistant prefill. On 7T fMRI, the non-chat targets also run without prefill: \texttt{Qwen3-8B}, \texttt{Llama-3.2-3B-Instruct}, and \texttt{SmolLM3-3B}, plus \texttt{OLMo-3-7B} and \texttt{Nemotron-3-Nano-4B}, which we exclude from fMRI results because of $50\text{--}67\%$ refusals (Appendix~\ref{app:breakdowns}). \texttt{Qwen3.5-27B} runs on 7T fMRI in chat mode with the \texttt{"The scene shows"} prefill.
  \item \textbf{Boundary tokens of \texttt{Qwen4-35B-A3B} (native vision):} Visual and video tokens are wrapped with the backbone's native vision boundary tokens (\texttt{<|vision\_start|>} and \texttt{<|vision\_end|>}), whereas in joint audio--video fusion, audio tokens at layer~15 use standard delimiters alongside native video tokens.
  \item \textbf{Joint audio--video captioning (\texttt{VALOR-32K}):} \texttt{"Video: <video>\textbackslash n\allowbreak Audio: <audio>\textbackslash n\allowbreak Question: Describe what happens in this video and audio clip concisely."}
\end{itemize}

\subsection{Blinded Human Calibration Study and Agreement Between Single-Item ($b = 1$) and Batched Ratings}

We run a $200$-item human calibration study blinded to model and condition ($100$ aligned / $100$ mismatched items across six stratified domains). Raters see no model or condition labels. Rater~1 scored the items first, and we selected the judges on these scores. Two further raters then scored the same items independently. All three raters worked from bilingual English--Chinese material, and the English original was authoritative.
Table~\ref{tab:human_cal_main} summarizes this calibration alongside inter-judge agreement on the $163{,}200$ model outputs of the core cross-modality evaluations.
Against Rater~1, GLM-5.3-Flash (headless Devin CLI, $b{=}50$, default decoding; $\text{QWK} = 0.8029$, $\rho = 0.8307$, zero family overlap with all evaluated target LLMs) and DeepSeek-V4.1-Flash (stateless HTTP, $b{=}25$, \texttt{temperature = 0}; $\text{QWK} = 0.7352$, $\rho = 0.8097$) rank first and second among fully documented candidate automated judges. Under batching, both match the $\text{matched} > \text{mismatched}$ groundedness sign of Rater~1 in all six strata (zero sign reversals, counting any sign mismatch vs.\ Rater~1 including $\text{matched}=\text{mismatched}$ ties), with one sign reversal each for the share rated accurate on 7T fMRI.
In contrast, the candidate \texttt{GPT-OSS-120b}~\citep{openai2025gptoss} (stateless HTTP, $b{=}20$) has a high false-negative rate ($\text{FN}_{\ge 1} = 61.7\%$, $\text{QWK} = 0.4900$) and fails to separate aligned from mismatched 7T fMRI ($\text{matched}=\text{mismatched}=0\%$, one groundedness sign reversal), so we exclude it from the primary dual-judge evaluations.
Selecting GLM-5.3-Flash instead reduces extreme $0{\leftrightarrow}2$ inter-judge disagreements by $86.6\times$, from $2{,}425$ to $28$ of the $163{,}200$ core outputs.

\begin{table}[!htb]
\centering
\caption{\textbf{Blinded human judge calibration study (Panel~A) and cross-modality inter-judge agreement (Panel~B).}
\emph{Panel~A:} $N{=}200$ paired aligned/mismatched items across six strata (Rater~1, used for judge selection; Table~\ref{tab:app_three_rater} gives all three raters; human aligned vs.\ mismatched $\ge 1$: $79.0\%$ vs.\ $15.0\%$, $p{=}1.83{\times}10^{-15}$; $=2$: $51.0\%$ vs.\ $2.0\%$, $p{=}4.62{\times}10^{-14}$). All retained rows list exact backend and batch settings: \textbf{GLM-5.3-Flash}~\citep{zai2026glm53flash} ran via headless Devin CLI ($b{=}50$, default decoding, mixed $200$-item pool), while \textbf{DeepSeek-V4.1-Flash}~\citep{deepseek2026v41flash} ($b{=}25$, \texttt{temperature = 0}) and excluded \texttt{GPT-OSS-120b}~\citep{openai2025gptoss} ($b{=}20$) ran via stateless HTTP API calls. Sign mismatches count strata where the sign of the aligned-minus-mismatched score differs from the human rater's (ties included).
\emph{Panel~B:} Core $163{,}200$-row suite comparing DeepSeek--GLM against excluded DeepSeek--\texttt{GPT-OSS-120b} ($\kappa_{\text{Cohen}}$ denotes binary Cohen's kappa). Across all $\icmlTotalPairs$ core/frontier paired rows, DeepSeek--GLM records only $\icmlTotalFlips$ rating disagreements of $0$ vs.\ $2$ ($\icmlTotalFlipRate$). Values in parentheses compare DeepSeek with \texttt{GPT-OSS-120b}.}
\label{tab:human_cal_main}
\fontsize{8}{9.5}\selectfont
\renewcommand{\arraystretch}{1.04}
\setlength{\tabcolsep}{2.6pt}
\providecommand{\tabhead}[2][c]{\begin{tabular}[b]{@{}#1@{}}#2\end{tabular}}
\begin{tabularx}{\textwidth}{@{}>{\raggedright\arraybackslash}Xrrrrrrrr@{}}
\toprule
\multicolumn{9}{@{}l@{}}{\emph{Panel A: Blinded Human Calibration Study (Documented Judge Configurations, $N{=}200$)}} \\
Candidate Judge vs.\ Human & $N$ & QWK & \tabhead[r]{Spearman\\$\rho$} & \tabhead[r]{$\kappa_{\text{Cohen}}$\\($\ge 1$)} & \tabhead[r]{$\kappa_{\text{Cohen}}$\\($=2$)} & \tabhead[r]{Exact\\(\%)} & \tabhead[r]{$\text{FN}_{\ge 1} /$\\$\text{FP}_{\ge 1}$} & \tabhead[r]{Sign\\mismatches} \\
\midrule
\rowcolor{oursbg} \textbf{GLM-5.3-Flash (selected, Devin CLI, $b{=}50$)} & 200 & \textbf{0.8029} & \textbf{0.8307} & \textbf{0.7365} & \textbf{0.6448} & \textbf{75.5} & \textbf{22.3\%} / 4.7\% & \textbf{0/6} \\
\rowcolor{oursbg} \textbf{DeepSeek-V4.1-Flash (selected, HTTP, $b{=}25$)} & 200 & \textbf{0.7352} & \textbf{0.8097} & \textbf{0.7052} & 0.4712 & 70.0 & 26.6\% / 3.8\% & \textbf{0/6} \\
\emph{GPT-OSS-120b (excluded, HTTP, $b{=}20$)} & 200 & \emph{0.4900} & \emph{0.6048} & \emph{0.3868} & \emph{0.4187} & \emph{62.5} & \emph{61.7\% / 0.9\%} & \emph{1/6} \\
\bottomrule
\end{tabularx}

\vspace{6pt}
\begin{tabularx}{\textwidth}{@{}>{\raggedright\arraybackslash}Xrrrrrrr@{}}
\toprule
\multicolumn{8}{@{}l@{}}{\emph{Panel B: Core Cross-Modality Inter-Judge Agreement ($163{,}200$ Paired Rows; Calibrated DeepSeek--GLM vs.\ Excluded DeepSeek--\texttt{GPT-OSS-120b})}} \\
Evaluation Subset & $N$ & QWK & $\kappa_{\text{Cohen},\ge 1}$ & $\kappa_{\text{Cohen},=2}$ & Exact & \tabhead[r]{$0$-vs-$2$\\Disagree} & \tabhead[r]{Disagreement\\Reduction} \\
\midrule
\rowcolor{oursbg} \textbf{Core Suite Pooled (36 suites)} & \textbf{163,200} & \textbf{0.8611} (\emph{0.6602}) & \textbf{0.8433} (\emph{0.5135}) & \textbf{0.7217} (\emph{0.6875}) & \textbf{88.00\%} (\emph{76.66\%}) & \textbf{28} (\emph{2,425}) & \textbf{86.6$\times$} \\
\quad Matched inputs only & 81,600 & \textbf{0.7998} (\emph{0.5814}) & \textbf{0.7641} (\emph{0.3849}) & \textbf{0.6956} (\emph{0.6618}) & \textbf{80.67\%} (\emph{59.17\%}) & \textbf{19} (\emph{2,311}) & \textbf{121.6$\times$} \\
\quad Mismatched controls only & 81,600 & \textbf{0.7187} (\emph{0.3905}) & \textbf{0.6933} (\emph{0.3110}) & \textbf{0.6275} (\emph{0.5171}) & \textbf{95.33\%} (\emph{94.15\%}) & \textbf{9} (\emph{114}) & 12.7$\times$ \\
Vision (13 suites) & 100,800 & \textbf{0.8715} (\emph{0.7202}) & \textbf{0.8648} (\emph{0.5786}) & \textbf{0.7264} (\emph{0.7162}) & \textbf{87.35\%} (\emph{75.12\%}) & \textbf{6} (\emph{1,122}) & \textbf{187.0$\times$} \\
Audio (6 suites) & 14,400 & \textbf{0.8175} (\emph{0.3308}) & \textbf{0.7941} (\emph{0.2410}) & \textbf{0.6767} (\emph{0.3900}) & \textbf{84.91\%} (\emph{64.35\%}) & \textbf{5} (\emph{588}) & \textbf{117.6$\times$} \\
Video (6 suites) & 14,400 & \textbf{0.7969} (\emph{0.2483}) & \textbf{0.7629} (\emph{0.1624}) & \textbf{0.6681} (\emph{0.3674}) & \textbf{85.61\%} (\emph{70.78\%}) & \textbf{4} (\emph{480}) & \textbf{120.0$\times$} \\
7T Human fMRI (11 suites) & 33,600 & \textbf{0.7426} (\emph{0.2574}) & \textbf{0.7025} (\emph{0.1507}) & \textbf{0.6171} (\emph{0.4548}) & \textbf{92.31\%} (\emph{89.08\%}) & \textbf{13} (\emph{235}) & \textbf{18.1$\times$} \\
\bottomrule
\end{tabularx}
\end{table}

Table~\ref{tab:app_three_rater} adds the two further raters. The three raters reach ordinal Krippendorff $\alpha{=}0.8256$. Both selected judges agree more with the median of the three raters (QWK $0.8429$ and $0.8670$) than with Rater~1 alone. Raters~2 and~3 agree more closely with each other (QWK $0.9009$) than with Rater~1 ($0.7526$ and $0.7828$). Most of the difference lies between scores~1 and~2, and groundedness agreement stays high for every pair ($\kappa_{\ge 1}{\ge}0.757$).

\begin{table}[!htb]
\centering
\caption{\textbf{Three-rater human calibration.} Three blinded raters scored the same $200$ items with bilingual (English--Chinese) material, and the English original was authoritative. Krippendorff $\alpha$ across the three raters is $0.8256$ (ordinal), $0.6534$ (nominal), and $0.8094$ (groundedness $\ge 1$). On the rounded median of the three raters, aligned groundedness is $74.0\%$ and mismatched groundedness is $9.0\%$.}
\label{tab:app_three_rater}
\footnotesize
\begin{tabular}{lrrrr}
\toprule
Pair & QWK & $\kappa_{\text{Cohen},\ge 1}$ & $\kappa_{\text{Cohen},=2}$ & Exact (\%) \\
\midrule
Rater 1 vs.\ Rater 2 & 0.7526 & 0.7571 & 0.4985 & 73.5 \\
Rater 1 vs.\ Rater 3 & 0.7828 & 0.7673 & 0.5919 & 76.5 \\
Rater 2 vs.\ Rater 3 & 0.9009 & 0.9064 & 0.7531 & 90.0 \\
\midrule
\textbf{GLM-5.3-Flash ($b{=}50$)} vs.\ median & 0.8429 & 0.8234 & 0.6946 & 84.0 \\
\textbf{DeepSeek-V4.1-Flash ($b{=}25$)} vs.\ median & 0.8670 & 0.8742 & 0.6652 & 86.5 \\
\quad GLM-5.3-Flash vs.\ each rater (QWK range) & \multicolumn{4}{l}{$0.8029\text{--}0.8711$} \\
\quad DeepSeek-V4.1-Flash vs.\ each rater (QWK range) & \multicolumn{4}{l}{$0.7352\text{--}0.9033$} \\
\bottomrule
\end{tabular}
\end{table}

\begin{figure}[!htb]
  \centering
  \includegraphics[width=\textwidth]{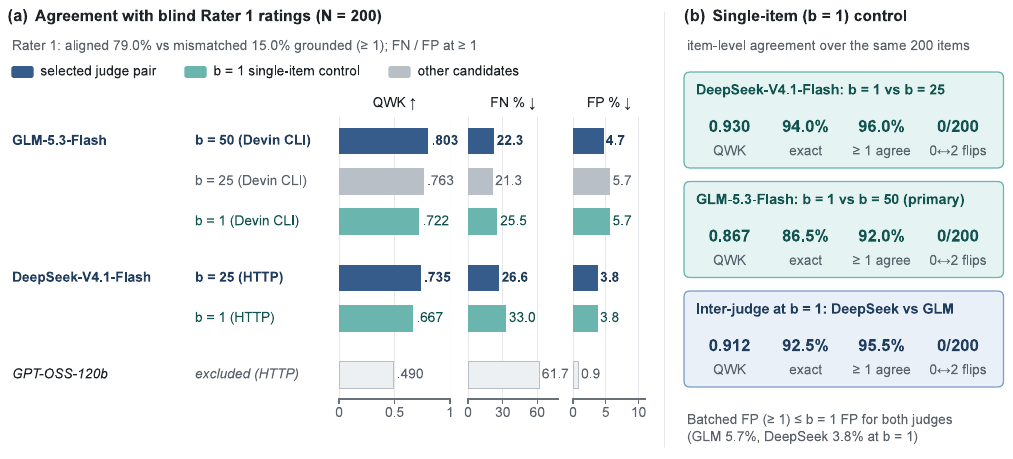}
  \caption{\textbf{Blinded human calibration against Rater~1, used for judge selection ($N{=}200$), and agreement between single-item (batch size $b{=}1$) and batched ratings.} Table~\ref{tab:app_three_rater} gives all three raters.
  \emph{(a)} Agreement (QWK) and binary error rates (false negative $\text{FN}_{\ge 1}$, false positive $\text{FP}_{\ge 1}$) against the blinded ratings of Rater~1 across candidate automated judges, showing the selected calibrated pair (GLM-5.3-Flash batch size $b{=}50$ and DeepSeek-V4.1-Flash $b{=}25$), single-item $b{=}1$ controls, and the excluded \texttt{GPT-OSS-120b} candidate.
  \emph{(b)} Direct item-level agreement under single-item scoring ($b{=}1$; stateless HTTP for DeepSeek, headless Devin CLI for GLM): DeepSeek $b{=}1$ vs.\ $b{=}25$ ($\text{QWK}{=}0.930$, $94.0\%$ exact, $0/200$ disagreements of $0$ vs.\ $2$), GLM $b{=}1$ vs.\ primary $b{=}50$ ($\text{QWK}{=}0.867$, $86.5\%$ exact, $0/200$ disagreements of $0$ vs.\ $2$; shuffled $b{=}50$ replicate $0.891$, $90.0\%$), and inter-judge DeepSeek vs.\ GLM at $b{=}1$ ($\text{QWK}{=}0.912$, $92.5\%$ exact, $0/200$ disagreements of $0$ vs.\ $2$).}
  \label{fig:app_judge_calibration}
\end{figure}

\paragraph{Agreement between single-item ($b = 1$) and batched ratings.}
To measure how batched grading ($b = 25$ or $b = 50$ items per call) affects error rates and item stability relative to single-item grading, we re-evaluated all $200$ calibration items at $b = 1$ for both GLM-5.3-Flash (headless Devin CLI) and DeepSeek-V4.1-Flash (stateless HTTP at \texttt{temperature = 0}; Figure~\ref{fig:app_judge_calibration} and Table~\ref{tab:app_judge_strata}).
We find three effects:
(1) \emph{No false-positive inflation on human-negative items:} batched $\text{FP}_{\ge 1}$ on items graded $0$ by Rater~1 is equal to or lower than $b = 1$ for both judges ($4.7\%$ at $b = 50$ vs.\ $5.7\%$ at $b = 1$ for GLM; $3.8\%$ at both $b = 25$ and $b = 1$ for DeepSeek), while groundedness ($\ge 1$) on mismatched-input items shifts from $5.0\%$ ($b = 50$) to $8.0\%$ ($b = 1$) on GLM and from $6.0\%$ ($b = 25$) to $5.0\%$ ($b = 1$) on DeepSeek.
(2) \emph{High item-level stability:} comparing DeepSeek-V4.1-Flash $b = 1$ against $b = 25$ across all $200$ items yields $\text{QWK} = 0.9297$ ($94.0\%$ exact agreement, $96.0\%$ binary ($\ge 1$) agreement, and $0/200$ rating disagreements of $0$ vs.\ $2$). Comparing GLM-5.3-Flash $b = 1$ against its primary $b = 50$ calibration run yields $\text{QWK} = 0.8666$ ($86.5\%$ exact, $92.0\%$ binary, $0/200$ disagreements of $0$ vs.\ $2$). On an independent re-shuffled $b = 50$ replicate ($\text{QWK} = 0.7350$, $71.0\%$ exact vs.\ Rater~1; $\text{QWK} = 0.8886$, $88.5\%$ exact, $0/200$ disagreements of $0$ vs.\ $2$ vs.\ the primary $b = 50$ run), GLM $b = 1$ reaches $\text{QWK} = 0.8912$ ($90.0\%$ exact, $94.0\%$ binary, $0/200$ disagreements of $0$ vs.\ $2$). Inter-judge agreement at $b = 1$ is $\text{QWK} = 0.9124$ ($92.5\%$ exact, $0/200$ disagreements of $0$ vs.\ $2$).
(3) \emph{Strictness calibration on low signal-to-noise modalities under batching:} in balanced $50/50$ mixed pools, mismatched outputs serve as an implicit contrast baseline, keeping judges better aligned with Rater~1 on borderline Video and 7T fMRI captions, whereas isolated $b = 1$ grading raises false-negative rates ($\text{FN}_{\ge 1}$ from $22.3\%$ to $25.5\%$ on GLM and $26.6\%$ to $33.0\%$ on DeepSeek) and lowers QWK against Rater~1 ($0.8029 \to 0.7216$ on GLM; $0.7352 \to 0.6667$ on DeepSeek).

\begin{table}[!htb]
\centering
\caption{\textbf{Per-stratum blinded 200-item human calibration breakdown including the $b{=}1$ single-item control.}
Shows overall agreement with the blinded ratings of Rater~1 (Panel~A; $\kappa_{\text{Cohen}}$ denotes binary Cohen's kappa) and per-stratum groundedness on matched inputs ($\ge 1$, \%, Panel~B) across all fully documented judge configurations. Backend and batch settings are listed per row (DeepSeek-V4.1-Flash and \texttt{GPT-OSS-120b} via stateless HTTP at \texttt{temperature = 0}; GLM-5.3-Flash via headless Devin CLI with default decoding).}
\label{tab:app_judge_strata}
\fontsize{8}{9.5}\selectfont
\renewcommand{\arraystretch}{1.04}
\setlength{\tabcolsep}{3.0pt}
\providecommand{\tabhead}[2][c]{\begin{tabular}[b]{@{}#1@{}}#2\end{tabular}}
\begin{tabularx}{\textwidth}{@{}>{\raggedright\arraybackslash}Xrrrrrr@{}}
\toprule
\multicolumn{7}{@{}l@{}}{\emph{Panel A: Overall Agreement with Blinded Human Reference (Rater~1, $N{=}200$)}} \\
Judge Configuration & $N$ & QWK & \tabhead[r]{$\kappa_{\text{Cohen}}$\\($\ge 1$)} & \tabhead[r]{$\kappa_{\text{Cohen}}$\\($=2$)} & \tabhead[r]{Exact\\(\%)} & \tabhead[r]{$\text{FN}_{\ge 1} /$\\$\text{FP}_{\ge 1}$} \\
\midrule
\textbf{Human Blind Reference} & 200 & 1.000 & 1.000 & 1.000 & 100.0 & 0.0 / 0.0 \\
\midrule
\rowcolor{oursbg} \textbf{GLM-5.3-Flash (Devin CLI, $b{=}50$, selected)} & 200 & \textbf{0.8029} & \textbf{0.7365} & \textbf{0.6448} & \textbf{75.5} & \textbf{22.3} / 4.7 \\
GLM-5.3-Flash (Devin CLI, $b{=}25$) & 200 & 0.7635 & 0.7368 & 0.5367 & 73.0 & 21.3 / 5.7 \\
\rowcolor{subtlegray} GLM-5.3-Flash (Devin CLI, $b{=}1$, single-item) & 200 & 0.7216 & 0.6956 & 0.4712 & 70.0 & 25.5 / 5.7 \\
\rowcolor{oursbg} \textbf{DeepSeek-V4.1-Flash (HTTP, $b{=}25$, selected)} & 200 & \textbf{0.7352} & \textbf{0.7052} & 0.4712 & 70.0 & 26.6 / 3.8 \\
\rowcolor{subtlegray} DeepSeek-V4.1-Flash (HTTP, $b{=}1$, single-item) & 200 & 0.6667 & 0.6429 & 0.3886 & 66.5 & 33.0 / 3.8 \\
\emph{GPT-OSS-120b (HTTP, $b{=}20$, excluded)} & 200 & \emph{0.4900} & \emph{0.3868} & \emph{0.4187} & \emph{62.5} & \emph{61.7 / 0.9} \\
\bottomrule
\end{tabularx}

\vspace{6pt}
\begin{tabularx}{\textwidth}{@{}>{\raggedright\arraybackslash}Xrrrrrr@{}}
\toprule
\multicolumn{7}{@{}l@{}}{\emph{Panel B: Per-Stratum Groundedness on Matched Inputs ($\ge 1$, \%)}} \\
Judge Configuration & \tabhead[r]{Vision\\\texttt{OpenVision-2-L}} & \tabhead[r]{Vision\\\texttt{DINOv3-L}} & \tabhead[r]{\texttt{DeepSeek-V4-Flash}\\\texttt{OpenVision-2-L}} & Audio & Video & \tabhead[r]{7T\\fMRI} \\
\midrule
\textbf{Human Blind Reference} & 94.1 & 88.2 & 88.2 & 88.2 & 75.0 & 37.5 \\
\midrule
\rowcolor{oursbg} \textbf{GLM-5.3-Flash (Devin CLI, $b{=}50$, selected)} & 100.0 & 82.4 & 94.1 & 58.8 & 62.5 & 37.5 \\
GLM-5.3-Flash (Devin CLI, $b{=}25$) & 100.0 & 88.2 & 94.1 & 76.5 & 62.5 & 25.0 \\
\rowcolor{subtlegray} GLM-5.3-Flash (Devin CLI, $b{=}1$, single-item) & 100.0 & 88.2 & 94.1 & 70.6 & 37.5 & 12.5 \\
\rowcolor{oursbg} \textbf{DeepSeek-V4.1-Flash (HTTP, $b{=}25$, selected)} & 100.0 & 88.2 & 94.1 & 70.6 & 31.2 & 12.5 \\
\rowcolor{subtlegray} DeepSeek-V4.1-Flash (HTTP, $b{=}1$, single-item) & 100.0 & 82.4 & 88.2 & 58.8 & 31.2 & 6.2 \\
\emph{GPT-OSS-120b (HTTP, $b{=}20$, excluded)} & \emph{64.7} & \emph{58.8} & \emph{58.8} & \emph{23.5} & \emph{12.5} & \emph{0.0} \\
\bottomrule
\end{tabularx}
\end{table}

\subsection{Complete Dual-Judge Agreement Inventory}
\label{app:judges_inventory}

Table~\ref{tab:app_full_inventory} reports inter-judge agreement for every dual-judge evaluation.
On the $\icmlTotalPairs$ core and frontier model outputs, the judges reach $\text{QWK} = 0.8492$ and $86.70\%$ exact agreement, with $\icmlTotalFlips$ rating disagreements of $0$ vs.\ $2$ ($\icmlTotalFlipRate$).
Three further dual-judge pools cover the looped MoE of Appendix~\ref{app:looped_moe}, an earlier, separately pooled full-scale $109.6\text{k}$ ablation without $\mathcal{L}_{\text{geom}}$ (Appendix~\ref{app:breakdowns}), and the same-scale \texttt{ViT-L} evaluation in one randomized, anonymized pool per language model behind Table~\ref{tab:vitl_pareto} and the dual-judge $\mathcal{L}_{\text{geom}}$ ablation of Section~\ref{sec:ablations} (five \texttt{DINOv3-L}, \texttt{C-RADIOv3-L}, and \texttt{SigLIP-2-L/16} configurations $\times$ six LLMs, Appendix~\ref{app:detailed_main}).
Across all $319{,}020$ dual-judged model outputs ($638{,}040$ ratings), only $50$ ($0.0157\%$) are rating disagreements of $0$ vs.\ $2$.
This total includes the randomized, anonymized pools of Tables~\ref{tab:app_fmri_mlp_ctrl} and~\ref{tab:app_loss_2x2} ($24{,}000$ outputs for the 7T fMRI equal-parameter control and $28{,}800$ for the $2{\times}2$ \texttt{DINOv3-L} loss ablation of Table~\ref{tab:ablations_bridge}B).

\begin{table}[!htb]
\centering
\caption{\textbf{Inter-judge agreement for every dual-judge evaluation.}
Every suite uses blinded randomized pooling under GLM-5.3-Flash and DeepSeek-V4.1-Flash. Each paired row is one model output rated by both judges.}
\label{tab:app_full_inventory}
\fontsize{8}{9.5}\selectfont
\renewcommand{\arraystretch}{1.04}
\setlength{\tabcolsep}{3.0pt}
\providecommand{\tabhead}[2][c]{\begin{tabular}[b]{@{}#1@{}}#2\end{tabular}}
\begin{tabularx}{\textwidth}{@{}>{\hsize=1.2\hsize\raggedright\arraybackslash}Xrrrrr>{\hsize=0.8\hsize\raggedright\arraybackslash}X@{}}
\toprule
Evaluation Suite / Domain & \tabhead[r]{Paired\\Rows ($N$)} & \tabhead[r]{Judge\\Ratings} & \tabhead[r]{DeepSeek--GLM\\QWK} & \tabhead[r]{Exact\\Agree} & \tabhead[r]{$0$-vs-$2$\\Disagree} & Scope Summary \\
\midrule
Core Vision (6 LLMs + Post-hoc + Frontier + Non-Autoregressive) & 100,800 & 201,600 & 0.8715 & 87.35\% & 6 & 13 suites (including web-text linear maps) \\
Core Audio (Clotho, 6 LLMs, Qwen3-14B layer 13 + Llama-3.2-3B-Instruct layer 9, $k{=}4$ vs.\ $k{=}0$) & 14,400 & 28,800 & 0.8175 & 84.91\% & 5 & 6 suites (all $6/6$ LLMs positive) \\
Core Video (MSR-VTT, 6 LLMs, Qwen3-14B layer 13 + Llama-3.2-3B-Instruct layer 9, $k{=}4$ vs.\ $k{=}0$) & 14,400 & 28,800 & 0.7969 & 85.61\% & 4 & 6 suites ($460{:}0$ wins and losses on which both judges agree) \\
Core 7T Human fMRI (4 subjects $\times$ 2 encoders, 4 LLMs) & 33,600 & 67,200 & 0.7426 & 92.31\% & 13 & 11 suites ($24/24$ settings significant) \\
\midrule
\textbf{Core Cross-Modality Subtotal (36 suites)} & \textbf{163,200} & \textbf{326,400} & \textbf{0.8611} & \textbf{88.00\%} & \textbf{28} & \textbf{$86.6\times$ fewer $0$-vs-$2$ disagreements than with the excluded judge} \\
\midrule
Frontier \texttt{DeepSeek-V4-Flash} (284B; \texttt{OpenVision-2-L} + \texttt{DINOv3-L}) & 2,400 & 4,800 & 0.8840 & 86.71\% & 0 & $0$ disagreements of $0$ vs.\ $2$; $\text{DeepSeek}-\text{GLM} < 0$ \\
\texttt{Qwen4-35B-A3B} (native vision), per-modality injection & 10,760 & 21,520 & 0.8507 & 85.86\% & 4 & Layer 6 Gated DeltaNet, layer 7 self-attention vision+video + layer 15 audio \\
\texttt{Qwen4-35B-A3B} (native vision), joint audio--video (VALOR-32K) & 3,480 & 6,960 & 0.7693 & 77.10\% & 1 & Joint audio--video + audio-only ($0\%$ audio-only refusals) \\
Same-Scale \texttt{ViT-L} Post-hoc ($6{,}000$ COCO pairs; $4$ Towers $\times$ $6$ LLMs) & 28,800 & 57,600 & 0.8220 & 86.86\% & 5 & C-RADIOv3, PE-Spatial, TIPSv2, SigLIP-2 \\
Continuous Time Series (\texttt{Chronos-3-Base}, $3$ Configurations $\times$ $6$ LLMs) & 10,800 & 21,600 & 0.6817 & 70.52\% & 5 & M4-Captions, 18 encoder--LLM settings \\
\midrule
\rowcolor{oursbg} \textbf{Core + Frontier Subtotal} & \textbf{219,440} & \textbf{438,880} & \textbf{0.8492} & \textbf{86.70\%} & \textbf{43 ($0.0196\%$)} & \textbf{Core + frontier suites (including post-hoc \& control configurations)} \\
Dual-Stream Looped MoE (\texttt{Inkling-2-Mini}, App.~\ref{app:looped_moe}) & 3,580 & 7,160 & \textbf{0.8550} & 84.44\% & \textbf{0 ($0.000\%$)} & 6 datasets $\times$ 3 modalities ($350{:}0$ with both judges rating matched $2$ and mismatched $0$ vs.\ the reverse; $401$ matched outputs with both judges $=2$) \\
Full-Scale $109.6\text{k}$ w/o $\mathcal{L}_{\text{geom}}$ Ablation, separate pool (App.~\ref{app:breakdowns}) & 7,200 & 14,400 & \textbf{0.8652} & 87.17\% & \textbf{0 ($0.000\%$)} & 6 LLMs $\times$ 2 datasets (DINOv3-L, $1{:}0{:}1$) \\
Same-Scale \texttt{ViT-L}, one randomized, anonymized pool per LLM ($109.6\text{k}$ projectors; Table~\ref{tab:vitl_pareto}, Section~\ref{sec:ablations}) & 36,000 & 72,000 & \textbf{0.8669} & 87.58\% & 5 & DINOv3-L $k{=}4$/$k{=}0$/w/o $\mathcal{L}_{\text{geom}}$, C-RADIOv3-L and SigLIP-2-L/16 $k{=}0$; 6 LLMs \\
7T fMRI equal-parameter control, one randomized, anonymized pool per pair (Table~\ref{tab:app_fmri_mlp_ctrl}) & 24,000 & 48,000 & 0.7130 & 93.83\% & 1 & 4 subjects $\times$ 2 encoders, 5 configurations; \texttt{Qwen3-8B} \\
Full-scale $2{\times}2$ loss ablation, one randomized, anonymized pool per LLM (Table~\ref{tab:app_loss_2x2}) & 28,800 & 57,600 & 0.8745 & 87.73\% & 1 & DINOv3-L, 4 loss configurations; 6 LLMs \\
\bottomrule
\end{tabularx}
\end{table}

\section{Looped MoE Transfer}
\label{app:looped_moe}

To test whether text-only Bures--Wasserstein transport generalizes beyond feed-forward depth stacks and single-stream hybrids to recurrent looped-transformer architectures, we evaluate frozen \texttt{Inkling-2-Mini} ($26.4\text{B}$ total / $5.4\text{B}$ active parameters, $3$-pass looped MoE core after the layer-5 prelude boundary, hidden width $d_{\text{tgt}}{=}2{,}304$).
\texttt{Inkling-2-Mini} has no native audio input and maintains a dual-stream recurrent boundary coupling the prelude residual output (layer~5) and the input embedding stream (layer~0).
We fit a closed-form text-only two-stream Bures--Wasserstein linear map from \texttt{Qwen3-14B} layer~13 into the prelude residual output (layer~5) and input embedding stream (layer~0) over $62{,}252$ word-end text states (validation cosine $0.9431$ at layer~5 and $0.9108$ at layer~0).
Through this linear map, we connect our ($1{:}1{:}1$, $k{=}4$, $K_{\text{neg}}{=}0$) \texttt{Qwen3-14B} layer-13 encoders (\texttt{OpenVision-2-L}, \texttt{Dasheng-0.6B}, and \texttt{V-JEPA~2.1-L}), compressed to $K{=}64$ tokens.
Text-only prefill and decoding stay exactly unchanged ($0.0$ logit drift), and no weights are updated.

\subsection{Complete Six-Dataset, Three-Modality Dual-Judge Matrix}

We evaluate $1{,}790$ aligned stimuli, each against a fixed-point-free mismatched-input control, on six datasets with $300$ stimuli each unless noted: images (COCO, Flickr30k), audio (AudioCaps, Clotho out-of-domain), and video (MSR-VTT, VALOR-32K clean $N{=}290$).
Inter-judge agreement between GLM-5.3-Flash and DeepSeek-V4.1-Flash reaches $\text{QWK} = 0.8550$ and $84.44\%$ exact three-class agreement, with $0 / 3{,}580$ rating disagreements of $0$ vs.\ $2$ across all six datasets (Table~\ref{tab:app_inkling_main}).

\begin{table}[!htb]
\centering
\caption{\textbf{Zero-pair transfer to frozen dual-stream looped MoE \texttt{Inkling-2-Mini} from sensory encoders aligned to \texttt{Qwen3-14B} layer~13 ($K{=}64$, text-only two-stream $W_{\text{BW}}$ linear map, identical text-only logits).}
All $6/6$ datasets and $12/12$ dataset-by-judge settings surpass mismatched-input controls through the same linear map on groundedness ($\ge 1$) at exact McNemar $p \le 1.23{\times}10^{-48}$ and on the share rated accurate ($=2$) at $p \le 1.2{\times}10^{-10}$ (largest $p$ for $=2$: VALOR DeepSeek, $p = 1.2{\times}10^{-10}$). Both judges rate the matched output $2$ and the mismatched output $0$ on $350$ stimuli, and the reverse on $0$ ($401$ matched outputs receive $2$ from both judges). There are $0/3{,}580$ rating disagreements of $0$ vs.\ $2$.
$\Delta\text{NLL}$ and $\Delta_{\text{blind mean}}$ report mean NLL reduction (nats/token) over length-matched mismatched and blind-mean controls; ROUGE-L uses \texttt{rouge-score}~$0.1.2$ (\texttt{use\_stemmer=False}, max over references, matching Table~\ref{tab:app_glossary}).}
\label{tab:app_inkling_main}
\fontsize{8}{9.5}\selectfont
\renewcommand{\arraystretch}{1.04}
\setlength{\tabcolsep}{2.5pt}
\providecommand{\tabhead}[2][c]{\begin{tabular}[b]{@{}#1@{}}#2\end{tabular}}
\begin{tabularx}{\textwidth}{@{}>{\raggedright\arraybackslash}Xrrrrrrrr@{}}
\toprule
 & \multicolumn{2}{c}{DeepSeek} & \multicolumn{2}{c}{GLM} & & & & \\
\cmidrule(lr){2-3}\cmidrule(lr){4-5}
Modality / Dataset ($N$) & \tabhead[r]{$\ge 1$ matched /\\mismatched ($\Delta$)} & \tabhead[r]{$=2$ matched /\\mismatched} & \tabhead[r]{$\ge 1$ matched /\\mismatched ($\Delta$)} & \tabhead[r]{$=2$ matched /\\mismatched} & \tabhead[r]{QWK\\($0{\leftrightarrow}2$)} & \tabhead[r]{Both judges\\$2{:}0$ vs.\\$0{:}2$} & \tabhead[r]{$\Delta\text{NLL}$\\($\Delta_{\text{blind mean}}$)} & \tabhead[r]{ROUGE-L\\matched /\\mismatched} \\
\midrule
COCO ($300$) & 98.00 / 4.67 (+93.33) & 55.67 / 0.00 & \textbf{99.67} / 5.00 (+94.67) & \textbf{66.33} / 0.00 & 0.9295 (0) & 151:0 & +1.298 (+0.832) & 0.3169 / 0.1914 \\
Flickr30k ($300$) & 94.67 / 10.00 (+84.67) & 25.33 / 0.00 & 94.67 / 11.00 (+83.67) & 32.00 / 0.00 & 0.8836 (0) & 59:0 & +0.608 (+0.390) & 0.1959 / 0.1388 \\
\rowcolor{oursbg} \textbf{Image Pooled ($600$)} & \textbf{96.33 / 7.33 (+89.00)} & \textbf{40.50 / 0.00} & \textbf{97.17 / 8.00 (+89.17)} & \textbf{49.17 / 0.00} & \textbf{0.9119 (0)} & \textbf{210:0} & -- & -- \\
\midrule
AudioCaps ($300$) & 91.67 / 26.33 (+65.33) & 26.33 / 1.33 & 93.33 / 25.00 (+68.33) & 41.33 / 3.00 & 0.8406 (0) & 56:0 & +0.701 (+0.458) & 0.1788 / 0.1463 \\
Clotho OOD ($300$) & 85.67 / 23.00 (+62.67) & 18.33 / 1.00 & \textbf{89.67} / 24.67 (+65.00) & \textbf{32.67} / 2.67 & 0.7902 (0) & 33:0 & +0.367 (+0.246) & 0.1785 / 0.1646 \\
\rowcolor{oursbg} \textbf{Audio Pooled ($600$, LM without audio input)} & \textbf{88.67 / 24.67 (+64.00)} & \textbf{22.33 / 1.17} & \textbf{91.50 / 24.83 (+66.67)} & \textbf{37.00 / 2.83} & \textbf{0.8171 (0)} & \textbf{89:0} & -- & -- \\
\midrule
MSR-VTT ($300$) & 77.33 / 13.00 (+64.33) & 14.67 / 0.33 & \textbf{81.00} / 14.00 (+67.00) & \textbf{27.00} / 0.33 & 0.8129 (0) & 31:0 & +0.883 (+0.207) & 0.1113 / 0.0918 \\
VALOR-32K ($290$) & 78.62 / 8.62 (+70.00) & 12.07 / 0.34 & \textbf{85.52} / 14.83 (+70.69) & 17.59 / 1.38 & 0.8030 (0) & 20:0 & +0.321 (+0.028) & 0.1656 / 0.1444 \\
\rowcolor{oursbg} \textbf{Video Pooled ($590$)} & \textbf{77.97 / 10.85 (+67.12)} & \textbf{13.39 / 0.34} & \textbf{83.22 / 14.41 (+68.81)} & \textbf{22.37 / 0.85} & \textbf{0.8084 (0)} & \textbf{51:0} & -- & -- \\
\midrule
\rowcolor{oursbg} \textbf{All 6 Datasets Pooled ($1{,}790$ matched)} & \textbf{87.71 / 14.30 (+73.41)} & \textbf{25.47 / 0.50} & \textbf{90.67 / 15.75 (+74.92)} & \textbf{36.26 / 1.23} & \textbf{0.8550 (0)} & \textbf{350:0} & \textbf{$6/6$ $\Delta\text{NLL}{>}0$} & \begin{tabular}[t]{@{}r@{}}\textbf{$6/6$}\\\textbf{matched$>$}\\\textbf{mismatched}\end{tabular} \\
\bottomrule
\end{tabularx}
\end{table}

Against mismatched inputs through the same linear map and blind-mean controls at $K{=}64$, \texttt{Inkling-2-Mini} reaches pooled GLM groundedness of $97.17\%$ on images, $91.50\%$ on audio, and $83.22\%$ on video; Table~\ref{tab:app_inkling_main} gives the DeepSeek scores and the shares rated accurate.
Audio transfer holds although the model has no native audio input, and both judges rate the matched output $0$ on only $1/300$ COCO stimuli ($0/0$).
Across length-matched NLL controls, aligned injection outperforms both mismatched controls ($+0.321\text{ to }+1.298$ nats/token) and blind-mean controls ($+0.028\text{ to }+0.832$ nats/token) on all six datasets.

\subsection{Diversity, Captions That Comment on Their Own Wording, and Verbatim Examples}

Generations show no repeated caption templates: $98.3\text{--}100.0\%$ of aligned captions are unique per dataset, with $0/1{,}790$ generic responses, $0/1{,}790$ repeated 4-grams, $0.00\%$ GLM refusals, and $0.11\%$ ($4/3{,}580$) DeepSeek refusals.
When $K{=}64$ continuous patches enter text-only residual streams without native modality delimiters, the model occasionally mentions ``overlapping descriptions'' or ``repetitive phrasing'' ($4.5\%$ of image, $0.0\%$ of audio, and $15.9\%$ of video outputs).
These remarks on their own wording are consistent with the looped core treating continuous sensory patches like native language token streams, and $85\%$ of image and $78\%$ of such video outputs still accurately ground the true scene.
Representative verbatim successes and failures follow:
\begin{itemize}[leftmargin=1.5em]
  \item \textbf{Image Success (COCO, matched $2/2$ vs.\ mismatched $0/0$):} Ref: \emph{``an image of a group of giraffes that are grazing''} $\to$ matched: \emph{``The scene shows a group of giraffe-like animals standing among tall trees and dense foliage. They are clustered together in a natural, grassy environment surrounded by various types of greenery.''} (Mismatched: \emph{``The scene shows a tranquil waterfront setting with a bench and bicycles resting on the grass beside a calm body of water.''}).
  \item \textbf{Image Failure (only COCO stimulus rated $0$ by both judges, $0/0$):} Ref: \emph{``Pedestrians walk between buildings and beneath many signs.''} $\to$ matched: \emph{``The scene shows a dense cluster of overlapping text labels and words related to `signs' and `streets,' such as `A,' `B,' `C,' and `D,' arranged in a chaotic, typographic layout. There is no actual physical image of a street or a sign visible''} (decodes exact concepts \emph{signs} and \emph{streets}, but frames them literally as text).
  \item \textbf{Audio Success (AudioCaps, LM without native audio input, matched $2/2$ vs.\ mismatched $0/0$):} Ref: \emph{``Typing on a computer keyboard''} $\to$ matched: \emph{``The sound is a repetitive, rhythmic series of light taps and clicks, resembling the rapid, mechanical motion of a keyboard or a small object being pressed against a surface.''} (Mismatched: \emph{``The sound is a repetitive, rhythmic sequence of loud, metallic bells or horns, creating a continuous, percussive rhythm.''}).
  \item \textbf{Audio Failure (Clotho, matched $0/0$):} Ref: \emph{``A rustling of footsteps appears through bushes as time goes on.''} $\to$ matched: \emph{``The sound is a continuous, rhythmic patter of water, like rain or a gentle stream, creating a soft, steady splashing and rippling effect.''} (broadband acoustic texture confusion).
  \item \textbf{Video Success (VALOR, matched $2/2$ vs.\ mismatched $0/0$):} Ref: \emph{``A man in glasses and dark green was playing the piano in a house, making a melodious sound.''} $\to$ matched: \emph{``The scene shows a man playing a piano.''} (Mismatched: \emph{``The scene shows a large group of people riding bicycles and motorcycles along a paved road.''}).
  \item \textbf{Video Failure (VALOR, matched $0/0$):} Ref: \emph{``On the track, a train creaked forward, alongside a locomotive.''} $\to$ matched: \emph{``The scene shows a repetitive, rhythmic sequence of the word `train' or `track' in a monotonous, looping pattern. There is no actual movement or action occurring; it is a static, text-based repetition rather than a visual depiction of a physical train.''} (a caption that comments on its own wording while naming the exact decoded concepts).
\end{itemize}

\section{Time Series}
\label{app:timeseries}

Here we test whether Language-Native representation learning generalizes beyond natural sensory modalities (vision, audio, video) and neuroimaging (7T fMRI) to continuous non-natural numerical waveforms.
We apply the same $1{:}1{:}1$ formulation with pure in-batch negatives to Amazon's pretrained probabilistic time-series encoder \texttt{Chronos-3-Base}~\citep{ansari2026chronos3} ($24$ encoder layers, width $d{=}1{,}024$, patch stride $16$, native $103$-quantile forecasting module).
This differs from time-series language models such as \texttt{OpenTSLM}~\citep{langer2025opentslm}, which train a projector with LoRA or gated cross-attention for every target LLM.
We instead align \texttt{Chronos-3-Base} once using purely numerical waveforms (empty text inputs to rule out text-steering leakage) and connect it to the six target language models through the same closed-form text-only $W_{\text{BW}}$ linear maps.

\subsection{Leakage Controls and Dual-Reference Setup}

We construct strictly series-ID-disjoint splits covering $25{,}600$ unique time series with zero overlap across splits and exact caption deduplication: $24{,}000$ for training, $500$ for validation, and held-out test sets of $300$ series for captioning and $500$ for forecasting on M4-Captions, plus $300$ zero-shot cross-domain forecasting series from four public benchmarks in FEV-Bench (Hospital, Seattle Loop Traffic, Solar, and Hierarchical Sales).
We train two configurations ($k{=}4$, $Q \in SO(1024)$ projecting into $512\text{D}$ $H_s$ and $512\text{D}$ $H_p$) anchored separately to non-Qwen \texttt{Llama-3.2-3B-Instruct} layer~9 and \texttt{Qwen3-14B} layer~13, alongside a frozen-backbone control ($k{=}0$) on \texttt{Qwen3-14B} layer~13.
We evaluate all three configurations on all six frozen LLM families with the calibrated dual judges ($\text{QWK} = 0.682$, $0.046\%$ rating disagreements of $0$ vs.\ $2$) and with two-alternative forced-choice (2AFC) accuracy by lower negative log-likelihood (NLL; chance $= 50.0\%$).
We also measure native $103$-quantile probabilistic forecasting with Weighted Quantile Loss (WQL), Mean Absolute Scaled Error (MASE), and Scaled Quantile Loss (SQL) over horizon $H{=}32$.

\begin{table}[!htb]
\centering
\caption{\textbf{Fifth-modality zero-pair time-series transfer (Panel~A) and native $103$-quantile forecasting preservation (Panel~B) on \texttt{Chronos-3-Base}.}
\emph{Panel~A:} Forward transfer on held-out M4 test series pooled strictly across the five unseen frozen LLM families excluding \texttt{Llama-3.2-3B-Instruct} ($N{=}1{,}500 = 300\text{ series} \times 5\text{ unseen target LLMs}$; $N{=}160 = 32\text{ series} \times 5\text{ unseen LLMs}$ for the forced choice on observed downward-trending series) so that neither reference language model serves as a target. All $18$ individual per-LLM settings appear in Table~\ref{tab:app_timeseries_18cell}.
\emph{Panel~B:} $103$-quantile WQL and MASE on held-out M4 ($N{=}500$) and zero-shot FEV-Bench ($N{=}300$), plus M4 ($N{=}500$) future-horizon trajectory probe $R^2$ ($H_p$ vs.\ $H_s$).
$^\ast$\texttt{Qwen3-14B} layer~13 registers $+2.49\%$ M4 and $+2.08\%$ zero-shot full-space WQL drift while improving zero-shot MASE ($-0.38\%$) and $H_p$-only WQL ($-0.30\%$).}
\label{tab:app_timeseries_summary}
\fontsize{8}{9.5}\selectfont
\renewcommand{\arraystretch}{1.04}
\setlength{\tabcolsep}{2.4pt}
\providecommand{\tabhead}[2][c]{\begin{tabular}[b]{@{}#1@{}}#2\end{tabular}}
\begin{tabularx}{\textwidth}{@{}>{\raggedright\arraybackslash}Xrrrrrr@{}}
\toprule
\multicolumn{7}{@{}l@{}}{\emph{Panel A: Forward Transfer and Forced Choice on Downward-Trending Series (5 Strictly Unseen LLMs, $N{=}1{,}500$; Downward $N{=}160$)}} \\
 & & & \multicolumn{2}{c}{DeepSeek (matched / mismatched)} & \multicolumn{2}{c}{GLM (matched / mismatched)} \\
\cmidrule(lr){4-5}\cmidrule(lr){6-7}
Configuration & \tabhead[r]{2AFC\\(\%)} & \tabhead[r]{Downward\\2AFC (\%)} & \tabhead[r]{$\ge 1$\\($\Delta$)} & \tabhead[r]{$=2$\\($\Delta$)} & \tabhead[r]{$\ge 1$\\($\Delta$)} & \tabhead[r]{$=2$\\($\Delta$)} \\
\midrule
Unmodified \texttt{Chronos-3-Base} & -- & -- & -- & -- & -- & -- \\
\rowcolor{oursbg} \textbf{\texttt{Llama-3.2-3B-Instruct} layer 9 ($k{=}4$)} & \textbf{69.6\%} & \textbf{83.8\%} & 67.1 / 57.4 ($+$9.7) & 12.6 / 7.9 ($+$4.7) & 76.6 / 67.0 ($+$9.6) & \textbf{30.4 / 22.8} ($+$7.6) \\
\texttt{Qwen3-14B} layer 13 ($k{=}4$) & 67.5\% & 80.0\% & 69.8 / 58.9 ($+$10.9) & \textbf{13.0 / 7.9} ($+$5.1) & 76.7 / 66.6 ($+$10.1) & 29.2 / 19.9 (\textbf{$+$9.3}) \\
Frozen Control \texttt{Qwen3-14B} layer 13 ($k{=}0$) & 67.5\% & 80.0\% & \textbf{72.5} / 62.7 ($+$9.7) & 11.7 / 7.7 ($+$4.0) & \textbf{77.2} / 69.5 ($+$7.7) & 25.7 / 18.7 ($+$7.0) \\
\bottomrule
\end{tabularx}

\vspace{6pt}
\begin{tabularx}{\textwidth}{@{}>{\raggedright\arraybackslash}Xccccc@{}}
\toprule
\multicolumn{6}{@{}l@{}}{\emph{Panel B: Native $103$-Quantile Forecasting Preservation (M4 $N{=}500$, Zero-Shot FEV-Bench $N{=}300$) and Subspace Probe}} \\
Configuration & \tabhead{M4 WQL\\(Full / $H_p$ / $H_s$)} & \tabhead{Zero-Shot\\WQL} & \tabhead{Zero-Shot\\MASE} & \tabhead{Zero-Shot\\$H_p$ / $H_s$ WQL} & \tabhead{M4 Future\\$R^2$ ($H_p$ vs.\ $H_s$)} \\
\midrule
Unmodified \texttt{Chronos-3-Base} & 0.0841 / -- / -- & 0.1098 & 0.9628 & -- & -- \\
\rowcolor{oursbg} \textbf{\texttt{Llama-3.2-3B-Instruct} layer 9 ($k{=}4$)} & \textbf{0.0843} ($+$0.25\%) / \textbf{0.0848} / 0.2344 & \textbf{0.1100} ($+$0.19\%) & \textbf{0.9435} ($-$2.01\%) & \textbf{0.1096} / 0.1489 & \textbf{0.571} vs.\ 0.470 \\
\texttt{Qwen3-14B} layer 13 ($k{=}4$) & 0.0862 ($+$2.49\%$^\ast$) / 0.0974 / 0.2252 & 0.1121 ($+$2.08\%$^\ast$) & \textbf{0.9591} ($-$0.38\%) & \textbf{0.1095} / 0.1443 & \textbf{0.553} vs.\ 0.528 \\
Frozen Control \texttt{Qwen3-14B} layer 13 ($k{=}0$) & 0.0841 (0.00\%) / 0.1056 / 0.2177 & 0.1098 (0.00\%) & 0.9628 (0.00\%) & 0.1103 / 0.1393 & \textbf{0.540} vs.\ 0.522 \\
\bottomrule
\end{tabularx}
\end{table}

\subsection{Transfer and Forecasting}

Tables~\ref{tab:app_timeseries_summary} and~\ref{tab:app_timeseries_18cell} report forward transfer across all $18$ encoder--LLM settings, and Table~\ref{tab:app_timeseries_summary}B reports native forecasting for each encoder configuration.
Every single-LLM setting ($N{=}300$ unique series per setting) outperforms randomized pairing on both 2AFC accuracy (exact two-sided binomial $p \le .00217$) and groundedness ($\ge 1$) under both judges.
We pool the five strictly unseen target LLMs ($N{=}1{,}500$), excluding \texttt{Llama-3.2-3B-Instruct} so that neither reference language model serves as a target, and run $300$-series cluster-level inference (exact paired sign test and $B{=}100{,}000$ Monte Carlo sign-flip permutation, $\text{seed}{=}42$).
The encoder aligned to the non-Qwen \texttt{Llama-3.2-3B-Instruct} layer~9 reference reaches $69.6\%$ 2AFC accuracy (cluster sign $p = 1.52{\times}10^{-19}$ on $227/300$ series, permutation $p \le 1.0{\times}10^{-5}$) and $70.0\%$ on the three strictly cross-family models ($p = 1.52{\times}10^{-19}$). The encoder aligned to \texttt{Qwen3-14B} layer~13 reaches $67.5\%$ across the same five unseen models (cluster sign $p = 3.77{\times}10^{-14}$ on $215/300$ series, permutation $p \le 1.0{\times}10^{-5}$).

Because $64.0\%$ of M4 test series trend upward, we also isolate the minority downward-trending subset ($n{=}32$ unique series, $N{=}160$ series--LLM pairs per configuration across the five strictly unseen target LLMs) and evaluate it with the same cluster-level inference over its $32$ series, using exact integer cluster totals (exact paired cluster sign test, exact dynamic-programming enumeration over all $2^{32}$ sign assignments, and integer-count $B{=}100{,}000$ sign-flip permutation, $\text{seed}{=}42$).
This design tests against the prior skew and does not treat repeated LLMs per series as independent samples.
On this subset, matched LN reaches $83.8\%$ (\texttt{Llama-3.2-3B-Instruct} layer~9, $29/32$ series, exact sign $p = 2.56{\times}10^{-6}$, exact permutation $p = 4.66{\times}10^{-8}$, $100\text{k}$ Monte Carlo $p \le 1.0{\times}10^{-5}$) and $80.0\%$ (\texttt{Qwen3-14B} layer~13, $27/32$ series, exact sign $p = 1.13{\times}10^{-4}$, exact permutation $p = 2.98{\times}10^{-6}$, $100\text{k}$ Monte Carlo $p \le 1.0{\times}10^{-5}$) 2AFC accuracy.
Under \texttt{Qwen3-14B} layer~13, matched injection raises DeepSeek groundedness ($\ge 1$) from $13.1\%$ to $35.0\%$ ($+21.9$\,pp, exact permutation $p = .00332$, $100\text{k}$ $.00349$), the DeepSeek share rated accurate ($=2$) from $0.0\%$ to $7.5\%$ (exact permutation $p = .0313$, $100\text{k}$ $.0318$), and the GLM share rated accurate ($=2$) from $1.2\%$ to $11.2\%$ ($+10.0$\,pp, exact permutation $p = .0273$, $100\text{k}$ $.0274$).
Under \texttt{Llama-3.2-3B-Instruct} layer~9, the GLM share rated accurate ($=2$) rises from $1.2\%$ to $12.5\%$ ($+11.2$\,pp, exact permutation $p = .0225$, $100\text{k}$ $.0226$), while DeepSeek groundedness ($31.9\%$ vs.\ $16.2\%$, exact permutation $p = .0585$) and the share rated accurate ($5.6\%$ vs.\ $0.6\%$, exact permutation $p = .0781$) trend positively.
GLM groundedness ($\ge 1$) rises from $38.8\%$ to $48.1\%$ for layer~9 (exact permutation $p = .254$) and from $29.4\%$ to $44.4\%$ for layer~13 ($p = .0679$) on this $32$-series subset.

On the matched \texttt{Qwen3-14B} layer-13 reference, trained $k{=}4$ outperforms the frozen $k{=}0$ baseline under $300$-series cluster-level permutation ($B{=}100{,}000$) on three measures.
Held-out matched NLL improves (six-LLM permutation $p \le 1.0{\times}10^{-5}$, cluster sign $p = 4.24{\times}10^{-7}$; five-unseen-LLM permutation $p = 3.00{\times}10^{-5}$).
The mismatched-minus-matched NLL margin grows by $+31.9\%$ on all six unseen targets ($\text{mismatched}-\text{matched}$ difference-in-differences permutation $p = 4.90{\times}10^{-4}$) and by $+27.5\%$ on the five-LLM subset excluding \texttt{Llama-3.2-3B-Instruct} (permutation $p = 4.11{\times}10^{-3}$).
The GLM share rated accurate rises by $+5.1$\,pp across six models (permutation $p = 4.00{\times}10^{-5}$) and by $+3.5$\,pp on the five-LLM subset (permutation $p = 1.04{\times}10^{-2}$).

On the same \texttt{Qwen3-14B} layer-13 reference, training also concentrates native forecasting inside $H_p$, reducing M4 $H_p$-only WQL error relative to unmodified \texttt{Chronos-3-Base} ($0.0841$) from $+25.67\%$ ($0.1056$) at $k{=}0$ down to $+15.86\%$ ($0.0974$) at $k{=}4$.
On the non-Qwen \texttt{Llama-3.2-3B-Instruct} layer-9 reference, trained alignment reaches $0.0848$ M4 $H_p$-only WQL ($+0.86\%$ above unmodified \texttt{Chronos-3-Base}), staying within $+0.25\%$ of full-space M4 WQL ($0.0843$ vs.\ $0.0841$) and $+0.19\%$ of zero-shot WQL ($0.1100$ vs.\ $0.1098$), while reducing zero-shot MASE by $2.01\%$ ($0.9435$ vs.\ $0.9628$).
Disabling $H_p$ degrades M4 WQL by $2.77\times$ ($0.2344$ vs.\ $0.0848$) and MASE by $3.84\times$. On auxiliary M4 ($N{=}500$) linear probes, the $6$-target mean including the future horizon gives $R^2 = 0.761\text{--}0.786$ ($H_s$) vs.\ $0.691\text{--}0.703$ ($H_p$).
The reason is that the $5$ caption-verbalizable summary statistics rotate into $H_s$ ($H_s = 0.8190\text{--}0.8380$ vs.\ $H_p = 0.7180\text{--}0.7299$), whereas the non-verbalized $32$-step future trajectory concentrates in $H_p$ ($0.571$ vs.\ $0.470$, $+0.101$ $R^2$ margin under \texttt{Llama-3.2-3B-Instruct} layer~9).

\begin{table}[!htb]
\centering
\caption{\textbf{Complete $18$-setting per-LLM zero-pair time-series evaluation on M4-Captions ($N{=}300$ matched + $300$ randomized series per setting).}
$\dagger$ marks same-reference evaluation for the \texttt{Llama-3.2-3B-Instruct} reference layer. All other $17/18$ entries evaluate strictly unseen frozen LLMs using the identical COCO text-only $W_{\text{BW}}$ linear maps as vision.}
\label{tab:app_timeseries_18cell}
\fontsize{8}{9.5}\selectfont
\renewcommand{\arraystretch}{1.03}
\setlength{\tabcolsep}{3.0pt}
\providecommand{\tabhead}[2][c]{\begin{tabular}[b]{@{}#1@{}}#2\end{tabular}}
\begin{tabularx}{\textwidth}{@{}>{\raggedright\arraybackslash}Xrrrrrr@{}}
\toprule
 & & & \multicolumn{2}{c}{DeepSeek (matched / random)} & \multicolumn{2}{c}{GLM (matched / random)} \\
\cmidrule(lr){4-5}\cmidrule(lr){6-7}
Frozen Target LLM & \tabhead[r]{Linear-Map\\Cosine} & \tabhead[r]{2AFC\\(\%)} & $\ge 1$ & $=2$ & $\ge 1$ & $=2$ \\
\midrule
\multicolumn{7}{@{}l}{\emph{Aligned Encoder: \texttt{Llama-3.2-3B-Instruct} layer 9 ($k{=}4$)}} \\
\texttt{Qwen3-8B} layer 12 & 0.8517 & 65.0\% & 66.7 / 62.7 & 12.0 / 9.7 & 79.0 / 77.3 & 37.0 / 31.7 \\
\texttt{Llama-3.2-3B-Instruct} layer 9$^\dagger$ & 0.9793 & 83.3\% & 68.3 / 53.3 & 5.7 / 2.7 & 80.7 / 69.7 & 24.3 / 13.7 \\
\texttt{OLMo-3-7B} layer 11 & 0.8199 & 61.0\% & 61.3 / 44.7 & 6.7 / 3.0 & 66.3 / 48.3 & 35.3 / 21.7 \\
\texttt{SmolLM3-3B} layer 12 & 0.8655 & 73.0\% & 66.7 / 55.0 & 13.3 / 6.0 & 76.7 / 59.0 & 31.3 / 19.7 \\
\texttt{Nemotron-3-Nano-4B} layer 16 & 0.9215 & 76.0\% & 74.0 / 64.7 & 10.7 / 7.0 & 86.3 / 84.0 & 27.0 / 24.7 \\
\texttt{Qwen3.5-27B} layer 21 & 0.9296 & 73.0\% & 66.7 / 60.0 & 20.3 / 13.7 & 74.7 / 66.3 & 21.3 / 16.3 \\
\midrule
\multicolumn{7}{@{}l}{\emph{Aligned Encoder: \texttt{Qwen3-14B} layer 13 ($k{=}4$)}} \\
\texttt{Qwen3-8B} layer 12 & 0.8626 & 64.3\% & 80.3 / 68.7 & 14.3 / 8.7 & 86.3 / 74.3 & 42.7 / 35.0 \\
\texttt{Llama-3.2-3B-Instruct} layer 9 & 0.8798 & 77.0\% & 61.7 / 51.0 & 3.3 / 1.7 & 65.7 / 59.3 & 18.0 / 13.7 \\
\texttt{OLMo-3-7B} layer 11 & 0.8313 & 61.0\% & 48.3 / 36.0 & 3.3 / 2.7 & 54.0 / 42.7 & 14.7 / 9.3 \\
\texttt{SmolLM3-3B} layer 12 & 0.8692 & 71.7\% & 70.7 / 58.3 & 8.3 / 5.7 & 79.0 / 66.7 & 35.0 / 23.0 \\
\texttt{Nemotron-3-Nano-4B} layer 16 & 0.9248 & 73.7\% & 74.3 / 67.3 & 14.3 / 8.3 & 81.0 / 74.3 & 22.0 / 14.7 \\
\texttt{Qwen3.5-27B} layer 21 & 0.9354 & 67.0\% & 75.3 / 64.3 & 24.7 / 14.0 & 83.3 / 75.0 & 31.7 / 17.3 \\
\midrule
\multicolumn{7}{@{}l}{\emph{Aligned Encoder: Frozen Control \texttt{Qwen3-14B} layer 13 ($k{=}0$)}} \\
\texttt{Qwen3-8B} layer 12 & 0.8626 & 66.0\% & 81.7 / 68.0 & 17.0 / 11.0 & 91.0 / 81.3 & 41.7 / 33.0 \\
\texttt{Llama-3.2-3B-Instruct} layer 9 & 0.8798 & 75.7\% & 64.0 / 57.7 & 2.0 / 2.0 & 66.0 / 58.3 & 5.0 / 6.0 \\
\texttt{OLMo-3-7B} layer 11 & 0.8313 & 59.0\% & 61.3 / 56.3 & 4.0 / 3.3 & 67.3 / 64.0 & 20.0 / 16.0 \\
\texttt{SmolLM3-3B} layer 12 & 0.8692 & 70.7\% & 70.3 / 58.7 & 8.3 / 3.0 & 75.7 / 65.0 & 24.7 / 18.0 \\
\texttt{Nemotron-3-Nano-4B} layer 16 & 0.9248 & 73.0\% & 70.7 / 64.7 & 10.0 / 5.3 & 78.0 / 72.3 & 16.0 / 11.3 \\
\texttt{Qwen3.5-27B} layer 21 & 0.9354 & 69.0\% & 78.3 / 66.0 & 19.3 / 16.0 & 74.0 / 65.0 & 26.0 / 15.0 \\
\bottomrule
\end{tabularx}
\end{table}

\section{Perception and VLM Tuning}
\label{app:vlms_in1k_joint}

This appendix extends the perception and VLM tuning results of Section~\ref{sec:perception}. It breaks SPair-71k correspondence down by category for each \texttt{DINOv3-L} subspace, tests ImageNet-1k recognition and COCO instance structure in $H_s$ and $H_p$, and repeats the VLM tuning with a video encoder aligned on both images and videos.

\subsection{SPair-71k per Category}
\label{app:spair_subspace}

Table~\ref{tab:app_spair_18cat} reports zero-shot correspondence accuracy on SPair-71k ($12{,}234$ pairs, $88{,}328$ keypoints) per category for the four \texttt{DINOv3-L} feature slices, all at $512{\times}512$ input ($32{\times}32$ patches).
The $512\text{D}$ private subspace $H_p$ ($56.78\%$ macro PCK@0.10) matches the full $1024\text{D}$ aligned representation $H_{\text{full}}$ ($56.77\%$), retains $99.56\%$ of unmodified \texttt{DINOv3-L} ($57.03\%$), and outperforms the $512\text{D}$ language-aligned subspace $H_s$ ($51.88\%$) on every category except Chair.

\begin{table}[!htb]
\centering
\caption{\textbf{Complete 18-category SPair-71k zero-shot correspondence matrix for \texttt{DINOv3-L} subspaces (PCK@0.10, \%; $12{,}234$ pairs, $88{,}328$ keypoints; matched $512\text{px}$, $32{\times}32$ patch grid).}
Bold marks the highest aligned slice per row. The $512\text{D}$ private subspace $H_p$ ($56.78\%$) matches $1024\text{D}$ $H_{\text{full}}$ ($56.77\%$), preserves $99.56\%$ of unmodified \texttt{DINOv3-L} ($57.03\%$), and outperforms $512\text{D}$ $H_s$ ($51.88\%$) on $17/18$ categories.}
\label{tab:app_spair_18cat}
\fontsize{8}{9.5}\selectfont
\renewcommand{\arraystretch}{1.02}
\setlength{\tabcolsep}{4.0pt}
\providecommand{\tabhead}[2][c]{\begin{tabular}[b]{@{}#1@{}}#2\end{tabular}}
\begin{tabularx}{\textwidth}{@{}>{\raggedright\arraybackslash}Xrrrrr@{}}
\toprule
 & & \multicolumn{4}{c}{\texttt{DINOv3-L} ($512\text{px}$, $32{\times}32$ grid)} \\
\cmidrule(lr){3-6}
Category & Keypoints & \tabhead[r]{Unmodified\\Original ($1024\text{D}$)} & \tabhead[r]{\textbf{Ours $H_{\text{full}}$}\\\textbf{($1024\text{D}$)}} & \tabhead[r]{\textbf{Ours $H_p$}\\\textbf{($512\text{D}$)}} & \tabhead[r]{Ours $H_s$\\($512\text{D}$)} \\
\midrule
Aeroplane & 5,502 & 60.01 & 59.91 & \textbf{62.83} & 51.20 \\
Bicycle & 3,866 & 63.11 & 62.93 & \textbf{64.51} & 58.46 \\
Bird & 4,348 & 78.13 & 77.60 & \textbf{77.81} & 73.21 \\
Boat & 3,386 & 35.12 & 34.58 & \textbf{35.85} & 28.53 \\
Bottle & 6,422 & 49.14 & 48.68 & \textbf{48.86} & 43.74 \\
Bus & 4,478 & 54.31 & 54.00 & \textbf{54.56} & 50.04 \\
Car & 3,592 & 52.76 & \textbf{52.70} & 52.17 & 48.80 \\
Cat & 6,198 & 72.28 & \textbf{72.06} & 71.56 & 69.75 \\
Chair & 3,652 & 37.84 & \textbf{38.44} & 33.43 & 36.64 \\
Cow & 5,358 & 67.67 & 67.53 & \textbf{67.67} & 64.69 \\
Dog & 4,802 & 56.64 & \textbf{56.02} & 55.83 & 51.21 \\
Horse & 4,704 & 60.23 & \textbf{60.52} & 59.16 & 56.85 \\
Motorbike & 3,402 & 63.99 & 64.20 & \textbf{64.70} & 59.29 \\
Person & 4,296 & 63.62 & \textbf{63.90} & 62.94 & 57.10 \\
Pottedplant & 4,516 & 47.61 & \textbf{46.74} & 45.15 & 41.39 \\
Sheep & 3,800 & 56.74 & 56.50 & \textbf{58.11} & 51.76 \\
Train & 8,660 & 58.19 & 57.77 & \textbf{58.71} & 52.45 \\
TV Monitor & 7,346 & 49.10 & 47.86 & \textbf{48.19} & 38.74 \\
\midrule
\rowcolor{oursbg} \textbf{Macro PCK@0.10} & 88,328 & 57.03 & \textbf{56.77} & \textbf{56.78} & 51.88 \\
Micro PCK@0.10 & 88,328 & 57.42 & 57.11 & \textbf{57.20} & 52.06 \\
Macro PCK@0.05 & 88,328 & 39.04 & 38.83 & \textbf{39.19} & 34.34 \\
\bottomrule
\end{tabularx}
\end{table}

\subsection{ImageNet-1k and Instance Structure}
\label{app:in1k_hphs}

We test whether alignment preserves recognition on full ImageNet-1k ($1{,}281{,}167$ train / $50{,}000$ validation images; Table~\ref{tab:app_in1k_pres}).
A linear probe trains for $10$ epochs with online augmentation and global batch size $1{,}024$, and selects its learning rate from $\{10^{-3},\dots,0.5\}$ on a holdout from the training set, so validation labels never enter the selection.
A $20$-NN classifier needs no learning rate.
As in Table~\ref{tab:app_glossary}, the $1024\text{D}$ full-feature probes use the native unrotated coordinates $H = [H_s, H_p] Q^\top$ (\emph{Unrotated $H$}), and the $512\text{D}$ probes read $H_s$ and $H_p$.
On self-supervised \texttt{DINOv3-L}, the CLS probe on unrotated $H$ matches the unmodified encoder at a learning rate inside the grid ($\text{lr}{=}0.2$): $85.836\%$ vs.\ $85.842\%$, or $3$ fewer correct of $50{,}000$ ($\Delta = -0.006$\,pp, McNemar $p{=}.917$; both round to $85.84\%$).
The $20$-NN classifier gives $84.958\%$ vs.\ $84.964\%$ ($\Delta = -0.006$\,pp, $p{=}.914$).
On patch-pooled unrotated $H$, $20$-NN matches unmodified \texttt{DINOv3-L} ($79.810\%$ vs.\ $79.926\%$, $\Delta = -0.116$\,pp, $p{=}.065$).
On \texttt{OpenVision-2-L}, both $1024\text{D}$ linear probes select a learning rate inside the grid ($0.1\text{--}0.2$): patch unrotated $H$ slightly exceeds unmodified features ($84.144\%$ vs.\ $84.066\%$, $+0.078$\,pp, $p{=}.294$), and CLS unrotated $H$ retains $99.63\%$ ($81.712\%$ vs.\ $82.018\%$).
Seven slices select the largest learning rate in the grid ($\text{lr}{=}0.5$): \texttt{DINOv3-L} patch unrotated $H$ (unmodified and aligned), all four \texttt{DINOv3-L} $512\text{D}$ slices, and \texttt{OpenVision-2-L} patch $H_s$. Their best learning rate may lie outside the grid, so Table~\ref{tab:app_in1k_pres}A omits their linear-probe scores and reports only $20$-NN accuracy for them.

The $20$-NN results on \texttt{DINOv3-L} show the same decomposition of semantics and geometry as Section~\ref{sec:perception}.
$H_s$ outperforms $H_p$ on patch $20$-NN ($79.626\%$ vs.\ $78.688\%$, $+0.938$\,pp) and edges it on CLS $20$-NN ($84.740\%$ vs.\ $84.704\%$, $+0.036$\,pp).
This reverses the lead of $H_p$ on correspondence (SPair-71k, NAVI~3D), surface normals, MSA, and RAE-rFID, whereas $H_s$ also leads on ADE20K and depth (Table~\ref{tab:vitl_pareto}).

\begin{table}[!htb]
\centering
\caption{\textbf{Full ImageNet-1k ($1.28\text{M}$ train / $50\text{k}$ validation) $10$-epoch online-augmentation linear probe and $20$-NN preservation across all $16$ evaluated slices (Panel~A) and held-out COCO instance-patch $H_p / H_s$ diagnostics (Panel~B).}
\emph{Panel~A:} Paired McNemar $p$-values compare Language-Native against unmodified pretrained features; $1024\text{D}$ full representations use native unrotated coordinates $H = [H_s, H_p] Q^\top$. $^\dagger$Slices selecting the upper learning-rate grid boundary ($\text{lr}{=}0.5$) are omitted (``--'') from linear-probe reporting as under-converged; their learning-rate-free $20$-NN accuracies remain exact. Unmodified pretrained models have no $512\text{D}$ subspace decomposition.
\emph{Panel~B:} Distance-matched per-image pairwise patch cosine contrasts over $500$ held-out COCO images disjoint from the $109.6\text{k}$ training split ($B{=}10{,}000$ bootstrap, Wilcoxon $p$). $^\ddagger$On coarse $14{\times}14$ \texttt{DINOv3-L}, distance-matched within-instance minus between-instance cosine is slightly negative even on unmodified features ($-0.01616$), because nearby same-class parts match strongly.}
\label{tab:app_in1k_pres}
\fontsize{8}{9.5}\selectfont
\renewcommand{\arraystretch}{1.04}
\setlength{\tabcolsep}{2.6pt}
\providecommand{\tabhead}[2][c]{\begin{tabular}[b]{@{}#1@{}}#2\end{tabular}}
\begin{tabularx}{\textwidth}{@{}>{\hsize=1.08\hsize\raggedright\arraybackslash}Xrrcrr>{\hsize=0.92\hsize\raggedright\arraybackslash}X@{}}
\toprule
\multicolumn{7}{@{}l}{\emph{Panel A: ImageNet-1k $10$-Epoch Online-Augmentation Linear Probe \& $20$-NN ($N{=}50{,}000$ Validation; All $16$ Slices)}} \\
Feature Slice ($D$) & \tabhead[r]{Linear Probe\\Top-1$\uparrow$} & \tabhead[r]{Linear Probe $\Delta$\\vs.\ Unmodified ($p_{\text{mc}}$)} & \tabhead[c]{Holdout\\LR} & \tabhead[r]{$20$-NN\\Top-1$\uparrow$} & \tabhead[r]{$20$-NN $\Delta$\\($p_{\text{mc}}$)} & Functional Role \\
\midrule
\multicolumn{7}{@{}l}{\emph{\texttt{DINOv3-L} (pure self-supervised)}} \\
Unmodified CLS ($1024$) & 85.842\% & Reference & 0.2 & 84.964\% & Reference & Unmodified reference \\
\rowcolor{oursbg} \textbf{Ours CLS Unrotated $H$ ($1024$)} & \textbf{85.836\%} & \textbf{$-$0.006\,pp ($p{=}.917$)} & 0.2 & \textbf{84.958\%} & \textbf{$-$0.006\,pp ($p{=}.914$)} & Statistical tie (McNemar; $-3/50\text{k}$) \\
Ours CLS $H_s$ / $H_p$ ($512$) & -- / -- & -- / -- & 0.5$^\dagger$ & \textbf{84.740} / 84.704\% & $-$0.224 / $-$0.260\,pp & $+0.04$\,pp $H_s > H_p$ ($20$-NN) \\
Unmodified Patch ($1024$) & -- & Reference & 0.5$^\dagger$ & 79.926\% & Reference & Unmodified reference \\
\rowcolor{oursbg} \textbf{Ours Patch Unrotated $H$ ($1024$)} & -- & -- & 0.5$^\dagger$ & 79.810\% & $-$0.116\,pp ($p{=}.065$) & Statistical tie in $20$-NN accuracy (McNemar, $p{=}.065$) \\
Ours Patch $H_s$ / $H_p$ ($512$) & -- / -- & -- / -- & 0.5$^\dagger$ & \textbf{79.626} / 78.688\% & $-$0.300 / $-$1.238\,pp & $+0.94$\,pp $H_s > H_p$ ($20$-NN) \\
\midrule
\multicolumn{7}{@{}l}{\emph{\texttt{OpenVision-2-L}}} \\
Unmodified / Ours Unrotated $H$ CLS ($1024$) & 82.018 / 81.712\% & $-$0.306\,pp ($6.5{\times}10^{-6}$) & 0.1 & 71.784 / 70.942\% & $-$0.842\,pp ($1.9{\times}10^{-18}$) & $99.63\%$ CLS retention \\
Ours CLS $H_s$ / $H_p$ ($512$) & 80.688 / \textbf{80.960\%} & $-$1.330 / $-$1.058\,pp & 0.2 / 0.2 & \textbf{71.160} / 69.888\% & $-$0.624 / $-$1.896\,pp & $512\text{D}$ CLS decomposition \\
\rowcolor{oursbg} \textbf{Unmodified / Ours Unrotated $H$ Patch ($1024$)} & 84.066 / \textbf{84.144\%} & \textbf{+0.078\,pp ($p{=}.294$)} & 0.2 / 0.1 & 77.502 / 76.974\% & $-$0.528\,pp ($5.7{\times}10^{-14}$) & Exceeds unmodified probe \\
Ours Patch $H_s$ / $H_p$ ($512$) & -- / \textbf{83.582\%} & -- / $-$0.484\,pp & 0.5$^\dagger$ / 0.2 & 76.414 / \textbf{76.722\%} & $-$1.088 / $-$0.780\,pp & $512\text{D}$ Patch decomposition \\
\bottomrule
\end{tabularx}

\vspace{6pt}
\begin{tabularx}{\textwidth}{@{}>{\raggedright\arraybackslash}Xrrrrrr@{}}
\toprule
\multicolumn{7}{@{}l}{\emph{Panel B: Held-Out COCO Instance-Patch $H_p / H_s$ Diagnostics ($N{=}500$ Disjoint Images; Distance-Matched Cosine Contrasts)}} \\
Contrast ($n_{\text{paired}}$) & \tabhead[r]{Unmodified\\($Q_s / Q_p$)} & \tabhead[r]{Ours\\$H_s$} & \tabhead[r]{Ours\\$H_p$} & \tabhead[r]{$H_p - H_s$\\(Wilcoxon $p$)} & \tabhead[r]{$H_p - \text{raw}_{Q_p}$} & \tabhead[r]{DiD\\$(H_p{-}H_s)-(Q_p{-}Q_s)$} \\
\midrule
\multicolumn{7}{@{}l}{\emph{\texttt{OpenVision-2-L} ($16{\times}16$ grid)}} \\
\rowcolor{oursbg} within- minus between-instance ($259$) & $+0.0190$ ($+.0037 / +.0239$) & $+0.0016$ & \textbf{$+0.0227$} & \textbf{$+0.0211$ ($1.62{\times}10^{-10}$)} & $-0.0012$ & $+0.0009$ \\
\rowcolor{oursbg} between-instance minus foreground--background ($314$) & $+0.1258$ ($+.1000 / +.1367$) & $+0.1169$ & \textbf{$+0.1363$} & \textbf{$+0.0195$ ($1.10{\times}10^{-8}$)} & $-0.0003$ & $-0.0172$ \\
\midrule
\multicolumn{7}{@{}l}{\emph{\texttt{DINOv3-L} ($14{\times}14$ grid)$^\ddagger$}} \\
within- minus between-instance ($249$) & $-0.0162$ ($-.0146 / -.0171$) & $-0.0122$ & $-0.0173$ & $-0.0051$ ($p{=}.0147$, CI$\ni 0$) & \textbf{$-0.0002$} & $-0.0026$ \\
\rowcolor{oursbg} between-instance minus foreground--background ($306$) & $+0.1448$ ($+.1511 / +.1317$) & $+0.1201$ & \textbf{$+0.1325$} & \textbf{$+0.0124$ ($p{=}.0019$)} & \textbf{$+0.0008$} & \textbf{$+0.0318$} \\
\bottomrule
\end{tabularx}
\end{table}

Panel~B of Table~\ref{tab:app_in1k_pres} measures distance-matched patch cosine similarity on $500$ held-out COCO test images disjoint from the $109.6\text{k}$ training split.
On \texttt{OpenVision-2-L} ($16{\times}16$ grid), $H_p$ separates within-instance from cross-instance patches ($+0.0227$ vs.\ $+0.0016$ in $H_s$; $\Delta = +0.0211$, $p{=}1.62{\times}10^{-10}$) and foreground from background ($+0.1363$ vs.\ $+0.1169$; $\Delta = +0.0195$, $p{=}1.10{\times}10^{-8}$).
On \texttt{DINOv3-L} ($14{\times}14$ grid), distance-matched within-instance minus between-instance cosine is slightly negative even for unmodified features ($-0.0162$), because semantic parts on adjacent same-class instances correlate strongly at equal Manhattan distance.
Instead, $\mathcal{L}_{\text{ssl}}$ keeps the mean pairwise cosine of \texttt{DINOv3-L} $H_p$ within $+0.0006$ of unmodified $\text{raw}_{Q_p}$ in each of the three patch-pair categories: $+0.0006$ within instance ($627\text{k}$ pairs), $+0.0003$ across instances of the same category ($184\text{k}$ pairs), and $+0.0002$ between foreground and background ($1.87\text{M}$ pairs).
$H_p$ also keeps foreground--background contrast ($H_p$ $+0.1325$ vs.\ $H_s$ $+0.1201$, $\Delta = +0.0124$, $p{=}.0019$), whereas $H_s$ loses $0.0310$ of this contrast during language alignment (difference-in-differences $+0.0318$).

\subsection{Joint Image--Video Alignment}
\label{app:joint122k_sft}

The LN model of Section~\ref{sec:vlm_sft}, called the video model below, aligns \texttt{V-JEPA~2.1-L} on $12\text{k}$ video clips only (MSR-VTT and VALOR, $4$ epochs).
We test whether adding images to the alignment data helps instruction tuning.
The joint model aligns \texttt{V-JEPA~2.1-L} with the same objective ($1{:}1{:}1$, $k{=}4$) on $109{,}596$ COCO images and $12{,}022$ MSR-VTT and VALOR videos ($121{,}618$ samples) for $3$ epochs ($6{,}261$ steps).
Image batches hold $64$ samples and video batches $32$, so an epoch has $1{,}712$ image steps and $375$ video steps.
Images thus make up $90.11\%$ of samples and $82.03\%$ of optimizer steps, and videos $9.89\%$ and $17.97\%$.
We then repeat the $200\text{M}$-token SFT of Section~\ref{sec:vlm_sft} on \texttt{K2-Horizon-3.7B} without change: $14{,}721$ steps, the same data order, a frozen encoder, a $9.18\text{M}$-parameter input MLP that takes as input the unrotated coordinates $H = [H_s, H_p] Q^\top$, and $135.66\text{M}$ low-rank adaptation (LoRA) parameters.
We evaluate the joint model only at $200\text{M}$ tokens, on the six image and video benchmarks ($37{,}706$ items); its $0\text{M}$, $10\text{M}$, and $50\text{M}$ checkpoints are not evaluated.

\begin{table}[!htb]
\centering
\caption{\textbf{Controlled $200\text{M}$-token VLM SFT comparison adding joint image--video pre-alignment (\texttt{K2-Horizon-3.7B} + frozen \texttt{V-JEPA~2.1-L}, $N{=}37{,}706$ visual items).}
\emph{Panel~A:} Aggregate visual metrics. $^\dagger$Visual share for \textbf{LN (videos)}, \texttt{LLaVA MLP}, and \texttt{LiT MLP} each uses its own $0\text{M}$ checkpoint reference ($32.78\% / 33.48\% / -0.70$\,pp, $32.77\% / 33.39\% / -0.63$\,pp, and $32.69\% / 32.67\% / +0.02$\,pp, respectively); \textbf{LN (images+videos)} was not evaluated at $0\text{M}$, so its visual share is omitted (``--'').
\emph{Panel~B:} Per-benchmark raw matched accuracy \% with visual improvement $\Delta_{\text{vis}} = \text{Matched} - \text{Blind}$ (pp) in parentheses.}
\label{tab:app_joint122k_sft}
\fontsize{8}{9.5}\selectfont
\renewcommand{\arraystretch}{1.04}
\setlength{\tabcolsep}{3.0pt}
\providecommand{\tabhead}[2][c]{\begin{tabular}[b]{@{}#1@{}}#2\end{tabular}}
\providecommand{\sftval}[2]{\begin{tabular}[c]{@{}r@{}}#1\\(#2)\end{tabular}}
\begin{tabularx}{\textwidth}{@{}>{\raggedright\arraybackslash}Xrrrr@{}}
\toprule
\multicolumn{5}{@{}l}{\emph{Panel A: Aggregate $200\text{M}$-Token SFT Metrics ($N{=}37{,}706$ Visual Items)}} \\
$200\text{M}$ SFT Visual Front End & \tabhead[r]{Visual\\Mean$\uparrow$} & \tabhead[r]{Weighted\\Visual$\uparrow$} & \tabhead[r]{Visual Improvement\\$\Delta_{\text{vis}}\uparrow$} & \tabhead[r]{Visual\\Share$^\dagger$} \\
\midrule
\rowcolor{oursbg} \textbf{LN (images+videos; $90.1\%$ samples / $82.0\%$ steps)} & \textbf{52.26} & 55.02 & +14.68 & -- \\
\rowcolor{oursbg} \textbf{LN (videos), main text} & 52.23 & \textbf{55.52} & \textbf{+17.60} & \textbf{94.1\%} \\
LLaVA MLP (Unmodified SSL) & 51.50 & 54.16 & +14.02 & 78.2\% \\
LiT MLP ($175\text{k}$ SigLIP) & 50.90 & 54.14 & +12.82 & 70.3\% \\
\bottomrule
\end{tabularx}

\vspace{6pt}
\begin{tabularx}{\textwidth}{@{}>{\raggedright\arraybackslash}Xrrrrrr@{}}
\toprule
\multicolumn{7}{@{}l}{\emph{Panel B: Per-Benchmark Accuracy \% and Visual Improvement ($\Delta_{\text{vis}}$ in pp) at $200\text{M}$ Tokens}} \\
$200\text{M}$ SFT Visual Front End & MMStar & POPE & MVBench & Video-MME & TempCompass & PerceptionTest \\
\midrule
\rowcolor{oursbg} \textbf{LN (images+videos)} & \sftval{\textbf{35.47}}{\textbf{+11.07}} & \sftval{83.88}{+33.88} & \sftval{\textbf{46.70}}{+10.12} & \sftval{\textbf{43.70}}{+7.67} & \sftval{57.85}{+18.42} & \sftval{45.98}{+6.94} \\
\rowcolor{oursbg} \textbf{LN (videos), main text} & \sftval{33.73}{+10.87} & \sftval{83.87}{+33.87} & \sftval{46.49}{\textbf{+12.10}} & \sftval{43.48}{\textbf{+12.37}} & \sftval{\textbf{58.67}}{\textbf{+23.29}} & \sftval{\textbf{47.13}}{\textbf{+13.09}} \\
LLaVA MLP (Unmodified SSL) & \sftval{33.73}{+7.33} & \sftval{\textbf{84.36}}{\textbf{+34.36}} & \sftval{45.56}{+10.70} & \sftval{43.63}{+9.15} & \sftval{57.22}{+17.22} & \sftval{44.50}{+5.35} \\
LiT MLP ($175\text{k}$ SigLIP) & \sftval{34.53}{+8.87} & \sftval{82.37}{+32.37} & \sftval{46.57}{+9.56} & \sftval{41.15}{+6.22} & \sftval{55.13}{+15.51} & \sftval{45.65}{+4.38} \\
\bottomrule
\end{tabularx}
\end{table}

The joint model reaches the highest unweighted visual mean, $52.26\%$ (Table~\ref{tab:app_joint122k_sft}). It outperforms \texttt{LLaVA MLP} on $5/6$ benchmarks (weighted visual mean $+0.85$\,pp, $p{=}.0189$) and \texttt{LiT MLP} on all six (weighted visual mean $+0.88$\,pp, $p{=}.0155$).
It also gives the highest scores on MMStar ($35.47\%$, $+1.73$\,pp over the video model, higher on $5/6$ subtasks), MVBench ($46.70\%$), and Video-MME ($43.70\%$).
The lower video share costs temporal grounding. Video falls from $100\%$ of the alignment data ($4$ epochs) to $9.89\%$ of samples and $17.97\%$ of optimizer steps ($3$ epochs). Image reasoning improves, but accuracy on long clips in PerceptionTest ($32$ frames) drops by $1.14$\,pp ($p{=}.0248$).
The blind mean of the joint model also rises by $+2.95$\,pp ($37.58\%$ vs.\ $34.63\%$), so the video model keeps the larger visual improvement ($\Delta_{\text{vis}} +17.60$\,pp, $94.1\%$ visual share) on this suite of four video and two image benchmarks.

\paragraph{Token efficiency of the video model.}
The video model reaches $\Delta_{\text{vis}}$ of $+9.03$\,pp at $10\text{M}$ tokens and $+14.07$\,pp at $50\text{M}$ tokens. At $50\text{M}$ tokens it already exceeds both baselines at $200\text{M}$ tokens (\texttt{LLaVA MLP} $+14.02$\,pp, \texttt{LiT MLP} $+12.82$\,pp), with $4\times$ fewer tokens.
Log-linear interpolation between $10\text{M}$ and $50\text{M}$ tokens matches \texttt{LLaVA MLP}'s $\Delta_{\text{vis}}$ at $49.22\text{M}$ tokens ($4.06\times$ fewer) and \texttt{LiT MLP}'s at $33.55\text{M}$ tokens ($5.96\times$ fewer). On the raw visual mean, log-linear interpolation between $50\text{M}$ and $200\text{M}$ tokens gives savings of $1.55\times$ and $2.22\times$.
On MMStar, the video model has the lowest blind score of the front ends ($22.87\%$). Without MMStar, the video model still leads on the five-benchmark visual mean ($55.93\%$ vs.\ $55.05\%$ for \texttt{LLaVA} and $54.17\%$ for \texttt{LiT}) and on $\Delta_{\text{vis}}$ ($+18.94$ vs.\ $+15.35$ and $+13.61$\,pp).

\section{Detailed Breakdowns}
\label{app:breakdowns}

This appendix gives the full tables behind Sections~\ref{sec:forward}--\ref{sec:related_conclusion}: judge-free metrics, per-model image, audio, and video results, diagnostics on three frontier models, per-subject 7T fMRI results, intrinsic geometry and reconstruction, per-benchmark image generation and VLM tuning, POPE calibration ($9{,}000$ questions), two objective ablations, and a comparison of related paradigms.

\subsection{Judge-Free Metrics}
\label{app:judge_free_metrics}

Table~\ref{tab:app_judge_free_metrics} tests open-ended transfer without LLM judges on vision, audio, video, and 7T human fMRI ($69{,}600$ aligned/mismatched pairs). Time series and frontier $\Delta\text{NLL}$ are omitted where not logged.
We recompute five judge-free metrics from the saved predictions and human references. The lexical metrics are CIDEr-D~\citep{vedantam2015cider} with our regex tokenizer instead of the PTB tokenizer ($\sigma{=}6.0$, as in our NoCaps and Flickr30k evaluator) and ROUGE-L~\citep{lin2004rouge} from \texttt{rouge-score}~$0.1.2$ (\texttt{use\_stemmer=False}, max F1 over references).
METEOR~\citep{banerjee2005meteor} comes from \texttt{nltk}~$3.10.4$ (exact, Porter-stem, and WordNet synonym matching with chunk penalty over \texttt{word\_tokenize}, max over references).
Semantic and likelihood checks use \texttt{bert-score}~$0.3.13$ (module \texttt{0.3.12}, hash \texttt{roberta-large\_L17\_no-idf\_version=0.3.12(hug\_trans=5.27.0)}, unrescaled)~\citep{zhang2020bertscore} and decoding-free teacher-forced $\Delta\text{NLL} = \text{NLL}_{\text{mismatched}} - \text{NLL}_{\text{aligned}}$ (nats/token).

On pooled COCO and Flickr30k ($N{=}3{,}600$, $600$ composite clusters), both trained vision encoders ($k{=}4$) exceed projectors trained on the frozen encoder ($k{=}0$) with the same $109.6\text{k}$ pairs on all five metrics ($p{\le}1.61{\times}10^{-3}$).
With the same $k{=}0$ projector, $512\text{px}$ \texttt{C-RADIOv3-L} exceeds $224\text{px}$ frozen \texttt{DINOv3-L} on all five metrics ($p{\le}.0057$).
Aligned \texttt{DINOv3-L} ($k{=}4$) closes this gap to a statistical tie on pooled CIDEr-D ($p{=}.45$; COCO $0.129$ vs.\ $0.126$), ROUGE-L ($p{=}.12$), and BERTScore F1 ($0.893$ vs.\ $0.893$, $p{=}.49$), while \texttt{SigLIP-2-L/16} ($k{=}0$) leads all lexical and likelihood metrics ($p{\le}1.88{\times}10^{-7}$).
The bottom block of Panel~A1 lists post-hoc two-hop BW maps fitted on $6\text{k}$ pairs.
On 7T human fMRI (\texttt{Qwen3-8B}, $300$ clusters), trained $k{=}4$ exceeds frozen $k{=}0$ across all five metrics at both $100\%$ and $10\%$ data. At $100\%$, Wilcoxon $p$ values are $7.07{\times}10^{-13}$ (BERTScore), $2.37{\times}10^{-7}$ (ROUGE-L), $2.67{\times}10^{-5}$ (METEOR), $2.43{\times}10^{-8}$ (CIDEr-D), and $8.64{\times}10^{-22}$ ($\Delta\text{NLL}$). At $10\%$, they are $7.09{\times}10^{-4}$, $3.68{\times}10^{-3}$, $7.62{\times}10^{-4}$, $5.63{\times}10^{-7}$, and $2.75{\times}10^{-12}$.
On audio (Clotho) and video (MSR-VTT), trained $k{=}4$ improves over frozen $k{=}0$ on METEOR ($p{=}.00160 / .0110$), BERTScore ($p{=}.00860 / .0304$), and $\Delta\text{NLL}$ ($p{=}5.17{\times}10^{-4} / 2.06{\times}10^{-5}$). Audio CIDEr-D decreases slightly ($-0.0002$, $p{=}.0111$), and audio and video ROUGE-L ($p{=}.140 / .418$) and video CIDEr-D ($p{=}.593$) do not reach $p{<}.05$.

\begin{table}[p]
\centering
\rotatebox{90}{\begin{minipage}{\textheight}
\caption{\textbf{Complete judge-free metrics across core vision, frontier, non-autoregressive, audio, video, and 7T human fMRI suites ($69{,}600$ pairs).}
Computed from saved raw predictions with regex-tokenized CIDEr-D ($\sigma{=}6.0$), ROUGE-L from \texttt{rouge-score}~$0.1.2$, METEOR from \texttt{nltk}~$3.10.4$, BERTScore from \texttt{bert-score}~$0.3.13$ (module \texttt{0.3.12}, \texttt{roberta-large} layer~17), and teacher-forced $\Delta\text{NLL}$.
Panel~A1 averages COCO and Flickr30k (CIDEr-D per dataset; mismatched two-dataset mean CIDEr-D $\le 0.039$, max single-dataset $0.059$ on Flickr30k with \texttt{Nemotron-3-Nano-4B}). Panel~A2 pairs \texttt{OpenVision-2-L} / \texttt{DINOv3-L} (all pooled aligned $>$ mismatched $p{\le}2.0{\times}10^{-34}$ on \texttt{OpenVision-2-L}). Panel~B reports aligned / mismatched (net $\Delta$) with one-sided clustered Wilcoxon $p$ for aligned $>$ mismatched on BERTScore F1.}
\label{tab:app_judge_free_metrics}
\fontsize{8}{9.0}\selectfont
\renewcommand{\arraystretch}{0.90}
\setlength{\tabcolsep}{3.0pt}
\providecommand{\tabhead}[2][c]{\begin{tabular}[b]{@{}#1@{}}#2\end{tabular}}
\begin{tabularx}{\linewidth}{@{}>{\raggedright\arraybackslash}Xrrrrrrr@{}}
\toprule
\multicolumn{8}{l}{\emph{Panel A1: Matched $109.6\text{k}$-Pair Vision Projectors and Separate $6\text{k}$-Pair Direct Post-hoc References (6-LLM Pooled COCO+Flickr30k, $N{=}3{,}600$)}} \\
Model / Configuration & $N$ & \tabhead[r]{COCO\\CIDEr-D} & \tabhead[r]{Flickr30k\\CIDEr-D} & \tabhead[r]{ROUGE-L\\(Aligned/Mismatched)} & \tabhead[r]{METEOR\\(Aligned/Mismatched)} & \tabhead[r]{BERTScore F1\\(Aligned/Mismatched, $\Delta$)} & $\Delta\text{NLL}$ \\
\midrule
\texttt{OpenVision-2-L}: Frozen $k{=}0$ ($109.6\text{k}$) & 3,600 & 0.168 & 0.228 & 0.279 / 0.171 & 0.332 / 0.182 & 0.898 / 0.872 (+0.025) & +0.88 \\
\rowcolor{oursbg} \textbf{\texttt{OpenVision-2-L}: Trained $k{=}4$ ($109.6\text{k}$)} & 3,600 & \textbf{0.193} & \textbf{0.234} & \textbf{0.286} / 0.171 & \textbf{0.339} / 0.180 & \textbf{0.899} / 0.873 (\textbf{+0.026}) & \textbf{+0.91} \\
\texttt{DINOv3-L}: Frozen $k{=}0$ ($109.6\text{k}$) & 3,600 & 0.117 & 0.146 & 0.253 / 0.173 & 0.299 / 0.183 & 0.892 / 0.871 (+0.021) & +0.71 \\
\rowcolor{oursbg} \textbf{\texttt{DINOv3-L}: Trained $k{=}4$ ($109.6\text{k}$)} & 3,600 & 0.129 & 0.157 & 0.257 / 0.171 & 0.304 / 0.182 & 0.893 / 0.871 (+0.021) & +0.73 \\
\texttt{C-RADIOv3-L}: Frozen $k{=}0$ ($109.6\text{k}$, $512\text{px}$) & 3,600 & 0.126 & 0.172 & 0.260 / 0.171 & 0.310 / 0.182 & 0.893 / 0.871 (+0.022) & +0.75 \\
\texttt{SigLIP-2-L/16}: Frozen $k{=}0$ ($109.6\text{k}$, $512\text{px}$) & 3,600 & 0.151 & 0.193 & 0.269 / 0.174 & 0.318 / 0.183 & 0.896 / 0.872 (+0.023) & +0.83 \\
\midrule
\multicolumn{8}{l}{\emph{Direct post-hoc ($6\text{k}$-pair, 2-hop BW) references:}} \\
\texttt{OpenVision-2-L}: Post-hoc ($6\text{k}$) & 3,600 & 0.099 & 0.138 & 0.250 / 0.180 & 0.290 / 0.190 & 0.891 / 0.875 (+0.017) & +0.59 \\
\texttt{DINOv3-L}: Post-hoc ($6\text{k}$) & 3,600 & 0.088 & 0.110 & 0.238 / 0.184 & 0.270 / 0.193 & 0.889 / 0.875 (+0.014) & +0.49 \\
\texttt{C-RADIOv3-L}: Post-hoc ($6\text{k}$) & 3,600 & 0.091 & 0.117 & 0.241 / 0.183 & 0.275 / 0.192 & 0.890 / 0.875 (+0.015) & +0.51 \\
\texttt{PE-Spatial-L/14}: Post-hoc ($6\text{k}$) & 3,600 & 0.071 & 0.105 & 0.235 / 0.182 & 0.276 / 0.195 & 0.889 / 0.875 (+0.014) & +0.51 \\
\texttt{TIPSv2-L/14}: Post-hoc ($6\text{k}$) & 3,600 & 0.088 & 0.125 & 0.242 / 0.183 & 0.278 / 0.193 & 0.890 / 0.875 (+0.015) & +0.52 \\
\texttt{SigLIP-2-L/16}: Post-hoc ($6\text{k}$) & 3,600 & 0.087 & 0.129 & 0.243 / 0.182 & 0.284 / 0.193 & 0.891 / 0.875 (+0.016) & +0.58 \\
\midrule
\multicolumn{8}{l}{\emph{Panel A2: Frontier $30\text{B}\text{--}284\text{B}$ and Non-Autoregressive Targets ($N{=}600$ per Encoder; Slash Format = \texttt{OpenVision-2-L} / \texttt{DINOv3-L} Aligned, BERTScore $\Delta$ vs.\ Mismatched)}} \\
Target LLM (Reference Models) & $N$ & COCO & Flickr30k & ROUGE-L & METEOR & BERTScore F1 & $\Delta\text{NLL}$ \\
\midrule
\texttt{Qwen3-32B} (Qwen3-14B layer 13) & 600 & 0.323 / 0.252 & 0.275 / 0.215 & 0.302 / 0.284 & \textbf{0.340} / 0.315 & 0.899 (+0.027) / 0.897 (+0.023) & -- \\
\texttt{DeepSeek-V4-Flash-0731} ($284\text{B}$) & 600 & 0.068 / 0.062 & 0.170 / 0.135 & 0.275 / 0.258 & \textbf{0.340} / 0.307 & 0.895 (+0.025) / 0.891 (+0.021) & -- \\
\texttt{Llama-3.3-70B-FP8} $K{=}64$ & 600 & 0.071 / 0.068 & 0.129 / 0.134 & 0.259 / 0.250 & 0.315 / 0.299 & 0.888 (+0.022) / 0.887 (+0.019) & -- \\
\emph{\texttt{Llama-3.3-70B-FP8} $K{=}256/196$} & 600 & \emph{0.021 / 0.015} & \emph{0.103 / 0.060} & \emph{0.243 / 0.230} & \emph{0.286 / 0.275} & \emph{0.883 (+0.017) / 0.880 (+0.017)} & -- \\
\texttt{Nemotron-3-Nano-30B-A3B} (Qwen3-14B layer 13) & 600 & 0.373 / 0.276 & \textbf{0.291} / 0.244 & \textbf{0.315} / 0.299 & 0.324 / 0.313 & 0.909 (+0.026) / 0.906 (+0.025) & -- \\
\texttt{Qwen4-35B-A3B} layer 6 Gated DeltaNet & 600 & 0.049 / 0.049 & 0.106 / 0.076 & 0.255 / 0.243 & 0.324 / 0.309 & 0.888 (+0.021) / 0.885 (+0.018) & -- \\
\rowcolor{oursbg} \textbf{\texttt{FLUNG-8B} layer 14 (Qwen3-14B layer 13 / Llama-3.2-3B-Instruct layer 9)} & 600 & \textbf{0.495 / 0.380} & 0.272 / 0.192 & 0.311 / 0.292 & 0.319 / 0.289 & \textbf{0.912} (+0.025) / 0.909 (+0.021) & -- \\
\texttt{LLaDA-8B} layer 6 (Qwen3-14B layer 13 / Llama-3.2-3B-Instruct layer 9) & 600 & 0.248 / 0.204 & 0.111 / 0.082 & 0.188 / 0.173 & 0.219 / 0.198 & 0.904 (+0.020) / 0.901 (+0.016) & -- \\
\midrule
\multicolumn{8}{l}{\emph{Panel B: Multi-Modal Audio (Clotho), Video (MSR-VTT), and 7T Human fMRI (NSD; $24{,}000$ Paired Judge-Free Items)}} \\
Suite & $N$ & \tabhead[r]{CIDEr-D\\(Aligned/Mismatched)} & \tabhead[r]{ROUGE-L\\(Aligned/Mismatched)} & \tabhead[r]{ROUGE-L\\$\Delta$} & \tabhead[r]{METEOR\\(Aligned/Mismatched, $\Delta$)} & \tabhead[r]{BERTScore F1\\(Aligned/Mismatched, $\Delta$, $p$)} & $\Delta\text{NLL}$ \\
\midrule
Audio Clotho $k{=}0$ (6-LLM) & 1,800 & 0.001 / 0.000 & 0.102 / 0.092 & +0.010 & 0.162 / 0.142 (+0.020) & 0.842 / 0.836 (+0.005, $4.1{\times}10^{-22}$) & +0.164 \\
\rowcolor{oursbg} \textbf{Audio Clotho $k{=}4$ (6-LLM)} & 1,800 & 0.001 / 0.001 & \textbf{0.103} / 0.092 & \textbf{+0.011} & \textbf{0.166} / 0.145 (\textbf{+0.021}) & \textbf{0.843} / 0.836 (\textbf{+0.006}, $1.3{\times}10^{-28}$) & \textbf{+0.192} \\
Video MSR-VTT $k{=}0$ (6-LLM) & 1,800 & 0.003 / 0.000 & 0.094 / 0.079 & +0.015 & 0.146 / 0.114 (+0.032) & 0.843 / 0.835 (+0.008, $5.0{\times}10^{-34}$) & +0.582 \\
\rowcolor{oursbg} \textbf{Video MSR-VTT $k{=}4$ (6-LLM)} & 1,800 & 0.003 / 0.001 & \textbf{0.095} / 0.077 & \textbf{+0.017} & \textbf{0.149} / 0.113 (\textbf{+0.037}) & \textbf{0.844} / 0.835 (\textbf{+0.008}, $2.8{\times}10^{-35}$) & \textbf{+0.611} \\
\rowcolor{oursbg} \textbf{7T fMRI: 3-LLM $k{=}4$ (24 settings)} & 7,200 & 0.016 / 0.007 & \textbf{0.171} / 0.145 & \textbf{+0.026} & \textbf{0.197} / 0.164 (\textbf{+0.034}) & \textbf{0.869} / 0.858 (\textbf{+0.010}, $3.7{\times}10^{-42}$) & \textbf{+0.386} \\
7T fMRI: Qwen3-8B Ridge & 2,400 & 0.020 / 0.014 & 0.182 / 0.175 & +0.008 & 0.186 / 0.177 (+0.008) & 0.871 / 0.869 (+0.003, $4.6{\times}10^{-14}$) & +0.132 \\
7T fMRI: Qwen3-8B $k{=}0$ & 2,400 & 0.021 / 0.016 & 0.183 / 0.175 & +0.008 & 0.186 / 0.175 (+0.011) & 0.870 / 0.866 (+0.003, $9.7{\times}10^{-16}$) & +0.177 \\
7T fMRI: Qwen3-8B $k{=}4$ ($10\%$) & 2,400 & 0.030 / 0.012 & 0.190 / 0.162 & +0.028 & 0.196 / 0.163 (+0.033) & 0.872 / 0.862 (+0.010, $2.2{\times}10^{-37}$) & +0.295 \\
\rowcolor{oursbg} \textbf{7T fMRI: Qwen3-8B $k{=}4$ ($100\%$)} & 2,400 & \textbf{0.039} / 0.014 & \textbf{0.201} / 0.165 & \textbf{+0.036} & \textbf{0.202} / 0.162 (\textbf{+0.039}) & \textbf{0.874} / 0.863 (\textbf{+0.011}, $5.0{\times}10^{-39}$) & \textbf{+0.401} \\
\bottomrule
\end{tabularx}
\end{minipage}}
\end{table}

\subsection{Per-Model Image, Audio, and Video Results}

\begin{table}[p]
\centering
\rotatebox{90}{\begin{minipage}{\textheight}
\caption{\textbf{Complete six-LLM Vision (COCO, Flickr30k, and Post-hoc), Audio (Clotho), and Video (MSR-VTT) breakdown under the ($1{:}1{:}1$) training objective ($K{=}256$ for \texttt{OpenVision-2-L}, Audio, and Video; native $K{=}196$ for \texttt{DINOv3-L/16}).}
Evaluated by calibrated \textbf{GLM-5.3-Flash} (GLM) and \textbf{DeepSeek-V4.1-Flash} (DeepSeek; $\ge 1 / =2$\%).
\emph{Panel~A:} Trained $k{=}4$ COCO Vision, Flickr30k CIDEr-D, and Audio/Video dual-reference breakdowns ($^\ddagger$\texttt{Llama-3.2-3B-Instruct} layer~9 is same-reference only for the \texttt{Llama-3.2-3B-Instruct} layer-9 reference. Rows over the five targets used as reference in neither alignment exclude it, $N{=}1{,}500$/setting).
\emph{Panel~B:} Matched per-LLM Flickr30k trained $k{=}4$ dual-judge scores, Post-hoc ($6\text{k}$ $2$-hop BW) COCO and Flickr30k baselines, and the cross-dataset two-judge share rated accurate ($=2$, \texttt{Raw}$\to k{=}4$).}
\label{tab:app_6llm_multimodal}
\fontsize{8}{9.5}\selectfont
\renewcommand{\arraystretch}{1.0}
\setlength{\tabcolsep}{2.4pt}
\providecommand{\tabhead}[2][c]{\begin{tabular}[b]{@{}#1@{}}#2\end{tabular}}
\begin{tabularx}{\linewidth}{@{}>{\raggedright\arraybackslash}Xrrrrrrrrrrrrr@{}}
\toprule
\multicolumn{14}{@{}l}{\emph{Panel A: Trained $k{=}4$ COCO Vision, Flickr30k CIDEr-D, Audio (Clotho), and Video (MSR-VTT) Per-LLM Breakdown}} \\
 & \multicolumn{2}{c}{\tabhead{\texttt{OpenVision-2-L}\\COCO}} & \multicolumn{2}{c}{\tabhead{\texttt{DINOv3-L}\\COCO}} & \tabhead[r]{Flickr30k CIDEr-D\\(\texttt{OpenVision-2-L}/\\\texttt{DINOv3-L})} & \multicolumn{2}{c}{\tabhead{Audio Qwen3-14B\\layer 13 $k{=}4$}} & \multicolumn{2}{c}{\tabhead{Audio Llama-3.2-3B-\\Instruct layer 9 $k{=}4$}} & \multicolumn{2}{c}{\tabhead{Video Qwen3-14B\\layer 13 $k{=}4$}} & \multicolumn{2}{c}{\tabhead{Video Llama-3.2-3B-\\Instruct layer 9 $k{=}4$}} \\
\cmidrule(lr){2-3}\cmidrule(lr){4-5}\cmidrule(lr){7-8}\cmidrule(lr){9-10}\cmidrule(lr){11-12}\cmidrule(lr){13-14}
Target Frozen LLM & GLM & DeepSeek & GLM & DeepSeek & & GLM & DeepSeek & GLM & DeepSeek & GLM & DeepSeek & GLM & DeepSeek \\
\midrule
OLMo-3-7B (layer 11) & 98.7/54.3 & 98.0/57.0 & 97.7/37.0 & 96.0/36.3 & 0.2636 / 0.1887 & 75.3/22.3 & 72.0/17.7 & 79.7/21.0 & 73.7/17.3 & 75.0/15.0 & 67.7/12.7 & 73.0/15.0 & 67.3/12.3 \\
Qwen3-8B (layer 12) & 97.0/54.3 & 98.0/54.3 & 92.3/36.3 & 95.0/33.0 & 0.2755 / 0.1640 & \textbf{80.3/23.0} & \textbf{77.0/19.3} & \textbf{82.0/22.3} & \textbf{76.0}/17.0 & 76.0/15.3 & 68.7/11.3 & \textbf{75.7}/15.7 & \textbf{69.0}/13.7 \\
Qwen3.5-27B (layer 21) & \textbf{99.7/70.7} & \textbf{99.3/69.7} & \textbf{98.7/52.7} & \textbf{98.7/49.3} & \textbf{0.3607 / 0.2096} & 79.0/19.0 & 72.3/18.7 & 79.0/18.7 & 72.3/\textbf{18.7} & \textbf{77.7/17.7} & \textbf{70.7/15.7} & 74.3/\textbf{16.3} & 68.7/\textbf{14.7} \\
Llama-3.2-3B-Instruct (layer 9)$^\ddagger$ & 94.0/42.0 & 94.0/46.7 & 87.3/27.3 & 85.7/26.3 & 0.1259 / 0.1041 & 60.0/10.0 & 49.0/8.3 & 73.3/15.0 & 66.7/13.0 & 47.0/6.3 & 37.7/5.0 & 56.7/9.7 & 44.0/5.3 \\
SmolLM3-3B (layer 12) & 98.3/45.7 & 96.3/44.7 & 92.7/27.3 & 93.3/26.7 & 0.0867 / 0.0815 & 75.7/17.0 & 68.3/11.7 & 79.7/19.0 & 71.0/14.0 & 65.7/11.3 & 55.0/6.7 & 67.0/12.3 & 56.7/10.7 \\
Nemotron-3-Nano-4B (layer 16) & 92.3/38.7 & 92.3/39.0 & 89.7/22.0 & 88.3/24.7 & 0.2929 / 0.1943 & 68.0/16.0 & 66.0/11.3 & 68.0/14.0 & 64.7/11.0 & 54.7/7.3 & 49.0/7.0 & 58.0/7.7 & 49.7/7.7 \\
\midrule
\rowcolor{oursbg} \textbf{6-LLM Trained Mean} & \textbf{96.7/50.9} & \textbf{96.3/51.9} & \textbf{93.1/33.8} & \textbf{92.8/32.7} & \textbf{0.2342 / 0.1570} & \textbf{73.1/17.9} & \textbf{67.4/14.5} & \textbf{76.9/18.3} & \textbf{70.7/15.2} & \textbf{66.0/12.2} & \textbf{58.1/9.7} & \textbf{67.4/12.8} & \textbf{59.2/10.7} \\
\rowcolor{oursbg} \textbf{Trained Mean, 5 Non-Reference LLMs} & \multicolumn{2}{c}{--} & \multicolumn{2}{c}{--} & -- & \textbf{75.7/19.5} & \textbf{71.1/15.7} & \textbf{77.7/19.0} & \textbf{71.5/15.6} & \textbf{69.8/13.3} & \textbf{62.2/10.7} & \textbf{69.6/13.4} & \textbf{62.3/11.8} \\
6-LLM Frozen $k{=}0$ & 96.0/46.8 & 95.5/49.0 & 92.3/31.9 & 91.9/30.5 & -- & 67.3/15.4 & 62.6/12.3 & 72.7/15.9 & 66.9/13.8 & 63.8/11.0 & 55.2/8.4 & 65.3/11.8 & 56.8/9.7 \\
Frozen $k{=}0$, 5 Non-Reference LLMs & \multicolumn{2}{c}{--} & \multicolumn{2}{c}{--} & -- & 71.3/16.8 & 66.9/13.3 & 73.5/16.8 & 68.9/14.3 & 67.2/12.4 & 59.3/9.5 & 68.2/12.8 & 60.3/10.1 \\
\bottomrule
\end{tabularx}

\vspace{6pt}
\begin{tabularx}{\linewidth}{@{}>{\raggedright\arraybackslash}Xrrrrrrrrrrrrr@{}}
\toprule
\multicolumn{14}{@{}l}{\emph{Panel B: Vision Flickr30k Trained $k{=}4$, Post-hoc ($6\text{k}$ 2-hop BW) COCO/Flickr30k, and Pooled Two-Judge $=2$ Per-LLM Breakdown}} \\
 & \multicolumn{2}{c}{\tabhead{\texttt{OpenVision-2-L}\\Flickr30k $k{=}4$}} & \multicolumn{2}{c}{\tabhead{\texttt{DINOv3-L}\\Flickr30k $k{=}4$}} & \multicolumn{2}{c}{\tabhead{\texttt{OpenVision-2-L}\\Raw COCO}} & \multicolumn{2}{c}{\tabhead{\texttt{OpenVision-2-L}\\Raw Flickr30k}} & \multicolumn{2}{c}{\tabhead{\texttt{DINOv3-L}\\Raw COCO}} & \multicolumn{2}{c}{\tabhead{\texttt{DINOv3-L}\\Raw Flickr30k}} & \tabhead[r]{Pooled two-judge\\mean $=2$ Raw$\to k{=}4$\\(\texttt{OpenVision-2-L} /\\\texttt{DINOv3-L})} \\
\cmidrule(lr){2-3}\cmidrule(lr){4-5}\cmidrule(lr){6-7}\cmidrule(lr){8-9}\cmidrule(lr){10-11}\cmidrule(lr){12-13}
Target Frozen LLM & GLM & DeepSeek & GLM & DeepSeek & GLM & DeepSeek & GLM & DeepSeek & GLM & DeepSeek & GLM & DeepSeek & \\
\midrule
OLMo-3-7B (layer 11) & 90.0/25.3 & 90.7/24.0 & 82.0/14.0 & 80.0/11.3 & 83.0/28.0 & 77.3/26.3 & 77.0/12.3 & 75.3/8.7 & 78.0/22.0 & 70.7/19.7 & 67.7/2.7 & 59.3/2.0 & 18.8$\to$40.2 / 11.6$\to$24.7 \\
Qwen3-8B (layer 12) & 89.7/27.3 & 91.0/21.3 & 83.7/9.3 & 78.7/9.7 & 88.3/24.3 & 82.7/24.7 & 71.3/3.3 & 62.0/4.7 & 81.7/19.0 & 78.7/18.3 & 54.7/2.7 & 52.0/1.3 & 14.3$\to$39.3 / 10.3$\to$22.1 \\
Qwen3.5-27B (layer 21) & \textbf{92.7/37.0} & \textbf{92.7/38.0} & \textbf{84.7/20.7} & \textbf{81.7/16.3} & \textbf{94.3/45.0} & \textbf{92.7/42.3} & \textbf{78.7/15.0} & \textbf{78.3/12.0} & \textbf{90.7/32.3} & \textbf{87.7/31.7} & \textbf{69.3/3.7} & \textbf{65.7/4.0} & \textbf{28.6$\to$53.8} / \textbf{17.9$\to$34.8} \\
Llama-3.2-3B-Instruct (layer 9) & 90.3/19.7 & 88.7/20.7 & 80.0/8.7 & 77.7/9.7 & 78.7/19.0 & 73.0/18.7 & 61.0/6.0 & 57.7/4.7 & 63.3/11.7 & 61.7/11.7 & 42.0/2.7 & 40.7/1.7 & 12.1$\to$32.3 / 6.9$\to$18.0 \\
SmolLM3-3B (layer 12) & 91.3/19.0 & 89.3/19.0 & 81.0/10.3 & 77.7/8.0 & 81.3/16.7 & 81.3/16.3 & 70.3/4.7 & 68.7/6.0 & 74.0/12.7 & 68.7/14.0 & 51.7/2.7 & 49.3/1.7 & 10.9$\to$32.1 / 7.8$\to$18.1 \\
Nemotron-3-Nano-4B (layer 16) & 88.7/17.3 & 88.3/18.3 & 70.7/7.3 & 72.7/7.3 & 61.7/9.0 & 59.0/6.3 & 46.3/3.7 & 47.0/3.7 & 57.3/11.0 & 54.3/10.3 & 43.0/1.7 & 41.0/1.0 & 5.7$\to$28.3 / 6.0$\to$15.3 \\
\midrule
\rowcolor{oursbg} \textbf{6-LLM Mean} & \textbf{90.4/24.3} & \textbf{90.1/23.6} & \textbf{80.3/11.7} & \textbf{78.1/10.4} & 81.2/23.7 & 77.7/22.4 & 67.4/7.5 & 64.8/6.6 & 74.2/18.1 & 70.3/17.6 & 54.7/2.7 & 51.3/1.9 & \textbf{15.1$\to$37.7 / 10.1$\to$22.2} \\
6-LLM Frozen $k{=}0$ Flickr30k & 89.2/22.6 & 89.0/21.9 & 77.9/10.4 & 74.9/8.9 & \multicolumn{4}{c}{\texttt{OpenVision-2-L} Raw Pooled: 74.3/15.6 $|$ 71.3/14.5} & \multicolumn{4}{c}{\texttt{DINOv3-L} Raw Pooled: 64.4/10.4 $|$ 60.8/9.8} & \begin{tabular}[t]{@{}r@{}}$k{=}0$ two-judge mean $=2$:\\35.1 / 20.4\end{tabular} \\
\bottomrule
\end{tabularx}
\end{minipage}}
\end{table}

Pooled across both vision encoders in Table~\ref{tab:app_6llm_multimodal}, trained $k{=}4$ improves over frozen $k{=}0$ on all six LLMs ($+1.29/{+}2.25$\,pp GLM, $p{\le}.0010$; mismatched control $p{=}.286$; per model, \texttt{OpenVision-2-L} dips by $0.50$\,pp on \texttt{Qwen3.5-27B} $\ge 1$).
On the five targets used as reference in neither alignment, the second reference model (\texttt{Llama-3.2-3B-Instruct} layer 9) matches the \texttt{Qwen3-14B} layer-13 reference on GLM ($p{\ge}.48$), with \texttt{DINOv3-L} on the layer-9 reference edging the layer-13 reference on DeepSeek $=2$ ($23.83\%$ vs.\ $22.27\%$, $p{=}.028$). On video, the layer-9 reference likewise matches the layer-13 reference on the five unseen models ($p{\ge}.086$).

\subsection{Frontier Model Diagnostics}

Tables~\ref{tab:app_llama70b_k64}, \ref{tab:app_ds284b_mmstar}, and~\ref{tab:app_qwen4_sweep} give diagnostics on \texttt{Llama-3.3-70B-FP8}, \texttt{DeepSeek-V4-Flash} ($284\text{B}$), and \texttt{Qwen4-35B-A3B}.

\begin{table}[!htb]
\centering
\caption{\textbf{Per-encoder matched-protocol \texttt{Llama-3.3-70B-FP8} token-compression ablation ($K{=}64$ vs.\ native unpooled grid; $N{=}600$ COCO+Flickr30k per encoder).}
Deterministic 2D adaptive average pooling to an $8{\times}8$ grid ($K{=}64$) versus each encoder's native grid (\texttt{OpenVision-2-L}: $K{=}256$; \texttt{DINOv3-L}: $K{=}196$; deltas in percentage points except two-judge mean score).
Exact integer-DP stimulus-clustered sign-flip tests ($^*p{<}.05$) confirm significant aligned improvements on both encoders, while per-encoder mismatched controls stay flat (\texttt{OpenVision-2-L} GLM $\ge 1$: $5.67\%$ vs.\ $6.17\%$, DeepSeek $\ge 1$: $5.00\%$ vs.\ $5.50\%$; \texttt{DINOv3-L} GLM $\ge 1$: $6.83\%$ vs.\ $5.83\%$, DeepSeek $\ge 1$: $5.67\%$ vs.\ $5.00\%$).}
\label{tab:app_llama70b_k64}
\fontsize{8}{9.5}\selectfont
\renewcommand{\arraystretch}{1.05}
\setlength{\tabcolsep}{2.4pt}
\providecommand{\tabhead}[2][c]{\begin{tabular}[b]{@{}#1@{}}#2\end{tabular}}
\begin{tabularx}{\textwidth}{@{}>{\raggedright\arraybackslash}Xrrrrrrrr@{}}
\toprule
Within-Encoder Contrast ($N{=}600$) & \tabhead[r]{DeepSeek\\$\ge 1$ (pp)} & \tabhead[r]{DeepSeek\\$=2$ (pp)} & \tabhead[r]{GLM\\$\ge 1$ (pp)} & \tabhead[r]{GLM\\$=2$ (pp)} & \tabhead[r]{Both judges\\$\ge 1$ (pp)} & \tabhead[r]{Both judges\\$=2$ (pp)} & \tabhead[r]{Two-Judge\\Mean Score} & \tabhead[r]{Exact\\Sign-Flip $p$} \\
\midrule
\rowcolor{oursbg} \textbf{\texttt{OpenVision-2-L}} ($K{=}64 - K{=}256$) & $+9.33^*$ & $+12.00^*$ & $+10.33^*$ & $+18.67^*$ & $+11.00^*$ & $+12.83^*$ & $+0.2517^*$ & $\le 5.09{\times}10^{-7*}$ (all 7) \\
\texttt{DINOv3-L} ($K{=}64 - K{=}196$) & $+2.17$ & $+4.67^*$ & $+5.67^*$ & $+4.83^*$ & $+3.83$ & $+5.33^*$ & $+0.0867^*$ & $1.97{\times}10^{-4*}$ (Score) \\
\bottomrule
\end{tabularx}
\end{table}

\begin{table}[!htb]
\centering
\caption{\textbf{\texttt{DeepSeek-V4-Flash} ($284\text{B}$, checkpoint \texttt{0731}; four-stream hyper-connected MoE, layer~14) six-category zero-pair MMStar breakdown ($N{=}1{,}500$; $250$/category).}
Probability mass on options A--D is $99.65\text{--}99.95\%$. Each panel tests one encoder at its native spatial token budget (Panel~A: \texttt{OpenVision-2-L} at $K{=}256$; Panel~B: \texttt{DINOv3-L} at $K{=}196$), compared against its encoder-specific mean transported embedding control (``Mean-Embedding (per-encoder)'') and fixed-point-free mismatched pairings. Overall pointwise mutual information (PMI) accuracy improvements over mismatched controls reach $+7.07$\,pp ($p{=}3.39{\times}10^{-7}$) on \texttt{OpenVision-2-L} and $+5.67$\,pp ($p{=}8.15{\times}10^{-5}$) on \texttt{DINOv3-L}.}
\label{tab:app_ds284b_mmstar}
\fontsize{8}{9.5}\selectfont
\renewcommand{\arraystretch}{1.04}
\setlength{\tabcolsep}{3.5pt}
\providecommand{\tabhead}[2][c]{\begin{tabular}[b]{@{}#1@{}}#2\end{tabular}}
\begin{tabularx}{\textwidth}{@{}>{\raggedright\arraybackslash}Xrrrr@{}}
\toprule
\multicolumn{5}{@{}l}{\emph{Panel A: \texttt{OpenVision-2-L} (\texttt{Qwen3-14B} layer~13, $K{=}256$)}} \\
MMStar Category ($n{=}250$ each) & \tabhead[r]{Mean-Embedding\\(per-encoder)} & \tabhead[r]{Raw matched /\\Mismatched} & \tabhead[r]{Raw $\Delta$\\($p$)} & \tabhead[r]{PMI matched /\\Mismatched ($\Delta$)} \\
\midrule
\rowcolor{oursbg} \textbf{Coarse Perception} & 26.4\% & 37.2 / 24.8 & \textbf{+12.4} ($3.3{\times}10^{-5}$) & \textbf{44.0 / 25.6 (+18.4$^*$)} \\
\rowcolor{oursbg} \textbf{Instance Reasoning} & 23.6\% & 31.6 / 20.8 & \textbf{+10.8} ($9.8{\times}10^{-5}$) & \textbf{38.4 / 25.6 (+12.8$^*$)} \\
\textbf{Fine-Grained Perception} & 23.2\% & 26.8 / 26.0 & $+0.8$ ($0.87$) & \textbf{32.0 / 24.0 (+8.0$^*$)} \\
Logical Reasoning & 31.2\% & 35.2 / 32.4 & $+2.8$ ($0.25$) & 31.6 / 29.2 ($+2.4$) \\
Math (text-solvable + OCR) & 47.6\% & 49.2 / 48.8 & $+0.4$ ($1.00$) & 29.2 / 28.8 ($+0.4$) \\
Science \& Technology (diagrams) & 24.8\% & 24.4 / 24.0 & $+0.4$ ($1.00$) & 23.6 / 23.2 ($+0.4$) \\
\midrule
\rowcolor{oursbg} \textbf{Overall MMStar ($N{=}1{,}500$)} & 29.5\% & \textbf{34.07} / 29.47 & \textbf{+4.60} ($1.29{\times}10^{-6}$) & \textbf{33.13 / 26.07 (+7.07$^*$)} \\
\bottomrule
\end{tabularx}

\vspace{6pt}
\begin{tabularx}{\textwidth}{@{}>{\raggedright\arraybackslash}Xrrrr@{}}
\toprule
\multicolumn{5}{@{}l}{\emph{Panel B: \texttt{DINOv3-L} (\texttt{Qwen3-14B} layer~13, $K{=}196$, Pure-SSL)}} \\
MMStar Category ($n{=}250$ each) & \tabhead[r]{Mean-Embedding\\(per-encoder)} & \tabhead[r]{Raw matched /\\Mismatched} & \tabhead[r]{Raw $\Delta$\\($p$)} & \tabhead[r]{PMI matched /\\Mismatched ($\Delta$)} \\
\midrule
\rowcolor{oursbg} \textbf{Coarse Perception} & 25.2\% & 35.2 / 24.0 & \textbf{+11.2} ($6.2{\times}10^{-5}$) & \textbf{40.8 / 24.8 (+16.0$^*$)} \\
\rowcolor{oursbg} \textbf{Instance Reasoning} & 16.8\% & 27.2 / 18.8 & \textbf{+8.4} ($1.5{\times}10^{-3}$) & \textbf{36.0 / 26.4 (+9.6$^*$)} \\
\textbf{Fine-Grained Perception} & 23.2\% & 28.4 / 23.6 & $+4.8$ ($0.073$) & 28.8 / 24.4 ($+4.4$) \\
Logical Reasoning & 35.6\% & 38.0 / 36.0 & $+2.0$ ($0.36$) & 26.0 / 22.0 ($+4.0$) \\
Math (text-solvable + OCR) & 47.2\% & 49.2 / 49.6 & $-0.4$ ($1.00$) & 28.8 / 27.2 ($+1.6$) \\
Science \& Technology (diagrams) & 26.0\% & 27.2 / 27.6 & $-0.4$ ($1.00$) & 19.2 / 20.8 ($-1.6$) \\
\midrule
\rowcolor{oursbg} \textbf{Overall MMStar ($N{=}1{,}500$)} & 29.0\% & \textbf{34.20} / 29.93 & \textbf{+4.27} ($1.38{\times}10^{-6}$) & \textbf{29.93 / 24.27 (+5.67$^*$)} \\
\bottomrule
\end{tabularx}
\end{table}

\begin{table}[!htb]
\centering
\caption{\textbf{\texttt{Qwen4-35B-A3B} controlled depth $\times$ boundary-token test (Panel~A, $N{=}50$ COCO) and \texttt{VALOR-AVQA} accuracy per subset (Panel~B, $N{=}2{,}194$).}
\emph{Panel~A:} Within the matched $N{=}50$ test (identical prefill reconstruction across all rows), isolated fixed-depth improvements in groundedness from native vision boundaries are $+16.0$, $+10.0$, and $+10.0$\,pp at layers 15, 11, and 7, and moving from layer-15 plain to layer-7 native raises groundedness $+26.0$\,pp ($p{=}2.35{\times}10^{-3}$). Within the matched full $n{=}600$ native-boundary evaluation on \texttt{OpenVision-2-L}, layer-6 Gated DeltaNet ($87.0\%$ GLM $\ge 1$, $35.5\%$ GLM $=2$) matches layer-7 self-attention ($86.2\%$ GLM $\ge 1$, $29.8\%$ GLM $=2$) on $\ge 1$ ($p{=}.65$) and improves by $+5.67$\,pp on GLM $=2$ ($78{:}44$, $p{=}2.66{\times}10^{-3}$).
\emph{Panel~B:} Disaggregated raw uncalibrated \texttt{VALOR-AVQA} accuracy across Audio ($412$), Audio-Visual ($455$), Visual ($1{,}327$), and Overall ($2{,}194$) subsets, with no accuracy drop on visual questions ($76.49\%$ vs.\ $76.19\%$ native). Answer-prior-corrected audio-visual accuracy is $68.57 / 63.30 / 65.27\%$ (video with matched audio / video with mismatched audio / video only), which gives the $+3.30$\,pp improvement in Section~\ref{sec:forward_frontier}.}
\label{tab:app_qwen4_sweep}
\fontsize{8}{9.5}\selectfont
\renewcommand{\arraystretch}{1.04}
\setlength{\tabcolsep}{3.0pt}
\providecommand{\tabhead}[2][c]{\begin{tabular}[b]{@{}#1@{}}#2\end{tabular}}
\begin{tabularx}{\textwidth}{@{}lccc>{\raggedright\arraybackslash}X@{}}
\toprule
\multicolumn{5}{@{}l}{\emph{Panel A: Depth $\times$ Boundary-Token Comparison on \texttt{Qwen4-35B-A3B} ($N{=}50$ COCO, \texttt{OpenVision-2-L}, GLM $\ge 1$ \%)}} \\
Insertion Layer (Depth) & \tabhead{Plain\\Delimiter} & \tabhead{Native Vision\\Boundary} & \tabhead{Improvement\\(Native $-$ Plain)} & Matched Verification Notes \\
\midrule
Layer 15 self-attention ($37.5\%$) & 64.0\% & 80.0\% & $+16.0$\,pp & Baseline; native visual boundaries add $+16.0$\,pp at fixed depth \\
Layer 11 self-attention ($27.5\%$) & 76.0\% & 86.0\% & $+10.0$\,pp & Intermediate depth improves both delimiters monotonically ($+10.0$\,pp fixed-depth improvement) \\
\rowcolor{oursbg} \textbf{Layer 7 self-attention ($17.5\%$)} & 80.0\% & \textbf{90.0\%} & $+10.0$\,pp & $50$-image COCO subset: layer 7 native vs.\ layer 15 plain $+26.0$\,pp ($p{=}2.35{\times}10^{-3}$). Matched $n{=}600$ native-boundary comparison: layer 6 Gated DeltaNet vs.\ layer 7 self-attention $+5.67$\,pp GLM $=2$ ($78{:}44$, $p{=}2.66{\times}10^{-3}$) \\
\bottomrule
\end{tabularx}

\vspace{6pt}
\begin{tabularx}{\textwidth}{@{}>{\raggedright\arraybackslash}Xlccccccc@{}}
\toprule
\multicolumn{9}{@{}l}{\emph{Panel B: Complete \texttt{VALOR-AVQA} Subset Breakdown ($N{=}2{,}194$, Uncalibrated Multiple-Choice Accuracy by Answer Letter, \%)}} \\
\tabhead[l]{Audio Reference\\(Model, Layer)} & Subset ($n$) & \tabhead{Video +\\matched audio} & \tabhead{Video\\only} & \tabhead{Video +\\mismatched audio} & \tabhead{$\Delta(\text{Matched}-$\\$\text{Mismatched})$} & \tabhead{Matched\\audio only} & \tabhead{Mismatched\\audio only} & \tabhead{Text\\only} \\
\midrule
\texttt{Qwen3-14B} layer 13 & Overall (2,194) & \textbf{70.78} & 70.19 & 68.87 & $+1.91^*$ & 50.50 & 48.63 & 48.54 \\
 & Audio (412) & 57.52 & 56.80 & 54.13 & $+3.40^*$ & \textbf{55.83} & 47.82 & 41.99 \\
 & Audio-Visual (455) & 66.15 & 64.84 & 62.64 & $+3.52^*$ & 56.48 & 52.75 & 52.09 \\
 & Visual (1,327) & \textbf{76.49} & 76.19 & 75.58 & $+0.90$ & 46.80 & 47.48 & 49.36 \\
\midrule
\texttt{Llama-3.2-3B-Instruct} layer 9 & Overall (2,194) & \textbf{70.37} & 70.19 & 68.82 & $+1.55^*$ & 50.64 & 48.09 & 48.54 \\
 & Audio (412) & \textbf{58.50} & 56.80 & 54.37 & $+4.13^*$ & \textbf{54.13} & 44.17 & 41.99 \\
 & Audio-Visual (455) & 65.49 & 64.84 & 62.86 & $+2.64$ & 57.36 & 56.04 & 52.09 \\
 & Visual (1,327) & 75.73 & 76.19 & 75.36 & $+0.38$ & 47.25 & 46.57 & 49.36 \\
\bottomrule
\end{tabularx}
\end{table}

In Table~\ref{tab:app_qwen4_sweep}B, \texttt{Dasheng-0.6B} audio attached without pairs to native-vision \texttt{Qwen4-35B-A3B} reaches $70.78\%$ overall \texttt{VALOR-AVQA} accuracy on the \texttt{Qwen3-14B} layer-13 reference ($+1.91$\,pp vs.\ video with mismatched audio, $p{=}.000760$) and $70.37\%$ on the \texttt{Llama-3.2-3B-Instruct} layer-9 reference ($+1.55$\,pp, $p{=}.00887$). On the $455$-item Audio-Visual subset, the layer-13 reference reaches $66.15\%$ raw ($+3.52$\,pp vs.\ mismatched audio, $p{=}.0166$) and $68.57\%$ answer-prior-corrected ($+5.27$\,pp vs.\ video with mismatched audio, $p{=}.000182$; $+3.30$\,pp vs.\ video only, $65.27\%$, $p{=}.0444$).
On standalone \texttt{Qwen4-35B-A3B}, the layer-9 reference also reaches $75.25\%$ video and $82.50\%$ audio groundedness.
On unfiltered \texttt{VALOR-32K Caption} ($N{=}290$ clips, \texttt{Qwen3-14B} layer-13 reference), audio-only transfer outperforms mismatched audio by $+37.24$\,pp on both DeepSeek $\ge 1$ ($61.72\%$ vs.\ $24.48\%$, $p{=}8.43{\times}10^{-21}$; DeepSeek $=2$: $12.41\%$ vs.\ $2.41\%$, $p{=}4.87{\times}10^{-6}$) and GLM $\ge 1$ ($66.90\%$ vs.\ $29.66\%$, $p{=}7.58{\times}10^{-20}$; GLM $=2$: $12.76\%$ vs.\ $2.07\%$, $p{=}3.35{\times}10^{-7}$). When the video is also given, aligned audio raises the DeepSeek share rated accurate ($=2$) to $37.59\%$, against $27.59\%$ with mismatched audio ($+10.0$\,pp) and $30.00\%$ with video alone (Figure~\ref{fig:forward_frontier}c).
On unfiltered audio--visual captioning of the same clips ($N{=}290$), video with matched audio raises DeepSeek $=2$ over video with mismatched audio by $+10.00$\,pp on the layer-13 reference ($37.59\%$ vs.\ $27.59\%$, $p{=}.0028$; GLM $=2$: $45.17\%$ vs.\ $39.66\%$, $p{=}.117$) and by $+10.00$\,pp on the \texttt{Llama-3.2-3B-Instruct} layer-9 reference ($36.21\%$ vs.\ $26.21\%$, $p{=}.0031$).

\paragraph{Zero-pair audio--video reference-space retrieval and four-LLM multi-stream fusion.}
\texttt{V-JEPA~2.1-L} (silent video captions) and \texttt{Dasheng-0.6B} (AudioCaps audio captions) align independently to \texttt{Qwen3-14B} layer~13 with zero paired audio--video training examples.
Table~\ref{tab:app_av_multistream} shows cross-modal retrieval in the text space of the reference model (Panel~A) and simultaneous two-stream injection into four frozen text-only language models (Panel~B) on $N{=}300$ held-out \texttt{VALOR-32K} clips.
In the $5{,}120\text{D}$ reference space, zero-pair retrieval reaches $6.17\%$ bidirectional $\text{R@1}$ ($18.5{\times}$ chance, permutation $p{=}1.0{\times}10^{-4}$ over $10{,}000$ permutations), $31.17\%$ $\text{R@10}$, and $0.1695$ FOSCTTM.
The matched-minus-unmatched cosine gap is $+0.2340$ ($p{=}1.0{\times}10^{-4}$) and linear CKA is $0.2783$.
We then pass both streams through the same text-only linear map into \texttt{Qwen3-8B}, \texttt{Llama-3.2-3B-Instruct}, \texttt{SmolLM3-3B}, and \texttt{Qwen3-32B} across two token budgets ($256{:}64$ and $64{:}64$) with Proposition~\ref{prop:mass_bias} enabled or disabled ($16$ settings total).
Matched audio--video fusion outperforms both single-stream shuffled controls in $16/16$ settings on token NLL ($0.036\text{--}0.098$\,nats/token below audio-shuffled and $0.088\text{--}0.232$\,nats/token below video-shuffled) and in $16/16$ settings on ROUGE-L.
Matched fusion also outperforms audio-only in $16/16$ settings on ROUGE-L and outperforms video-only in $14/16$ settings overall: $8/8$ with Proposition~\ref{prop:mass_bias} enabled, $8/8$ at the balanced $64{:}64$ budget, and $4/4$ on \texttt{Qwen3-32B}.
The only two cases where ROUGE-L scores fall below video-only occur at the unbalanced $256{:}64$ budget with Proposition~\ref{prop:mass_bias} turned off, matching the prediction from attention-mass dilution.
On token NLL, adding audio improves over video-only in $4/16$ settings ($3/4$ on \texttt{Llama-3.2-3B-Instruct} and $1/4$ on \texttt{Qwen3-8B}) while sharply reducing refusals.
On \texttt{Qwen3-32B}, video-only refuses $7.3\text{--}12.7\%$ of clips whereas matched audio--video drops refusals to $0.0\%$ in all four settings; on \texttt{Llama-3.2-3B-Instruct}, refusals fall from $43.3\text{--}50.7\%$ to $16.0\text{--}18.3\%$.

\begin{table}[!htb]
\centering
\caption{\textbf{Zero-pair audio--video reference-space retrieval (Panel~A) and four-LLM multi-stream fusion on \texttt{VALOR-32K} ($N{=}300$ clips, Panel~B).}
\texttt{V-JEPA~2.1-L} (video) and \texttt{Dasheng-0.6B} (audio) are aligned independently to \texttt{Qwen3-14B} layer~13 with zero paired audio--video training examples.
\emph{Panel~A:} Cosine retrieval in the $5{,}120\text{D}$ reference space ($10{,}000$-permutation $p{=}1.0{\times}10^{-4}$ for $\text{R@1}$ and the cosine-similarity gap, matched minus unmatched, $+0.2340$; linear CKA $0.2783$).
\emph{Panel~B:} Simultaneous two-stream injection into four text-only LLMs via a text-only linear map ($6{,}000$ COCO sentences, $80\text{k}$ tokens; greedy decoding with prefill ``The clip shows''). Columns compare matched video and audio, video only, audio only, video with shuffled audio, and audio with shuffled video. The shuffled controls keep the token budget of matched video and audio and change only which clip one stream comes from, so they isolate cross-stream agreement; video only also removes the audio tokens. Matched video and audio outperform both shuffled controls in $16/16$ settings on both token NLL and ROUGE-L, and outperform video only on ROUGE-L in $8/8$ settings with Proposition~\ref{prop:mass_bias} enabled (``On'').}
\label{tab:app_av_multistream}
\fontsize{8}{9.5}\selectfont
\renewcommand{\arraystretch}{1.04}
\setlength{\tabcolsep}{2.4pt}
\providecommand{\tabhead}[2][c]{\begin{tabular}[b]{@{}#1@{}}#2\end{tabular}}
\begin{tabularx}{\textwidth}{@{}>{\raggedright\arraybackslash}Xrrrrrrr@{}}
\toprule
\multicolumn{8}{@{}l}{\emph{Panel A: Zero-Pair Cross-Modal Retrieval in the \texttt{Qwen3-14B} Layer-13 Reference Space ($N{=}300$ Clips, $d_{\text{ref}}{=}5{,}120$)}} \\
Direction / Baseline & \tabhead[r]{R@1\\(\%)} & \tabhead[r]{R@5\\(\%)} & \tabhead[r]{R@10\\(\%)} & \tabhead[r]{Median\\Rank$\downarrow$} & \tabhead[r]{Mean\\Rank$\downarrow$} & \tabhead[r]{FOSCTTM$\downarrow$} & \tabhead[r]{Cosine-sim.\ gap /\\CKA} \\
\midrule
Audio $\to$ Video (\texttt{Dasheng-0.6B} $\to$ \texttt{V-JEPA~2.1-L}) & 7.33 & 18.33 & 29.67 & 26.0 & 51.74 & -- & -- \\
Video $\to$ Audio (\texttt{V-JEPA~2.1-L} $\to$ \texttt{Dasheng-0.6B}) & 5.00 & 19.33 & 32.67 & 26.0 & 51.64 & -- & -- \\
\rowcolor{oursbg} \textbf{Bidirectional Zero-Pair Mean} & \textbf{6.17} & \textbf{18.83} & \textbf{31.17} & \textbf{26.0} & \textbf{51.69} & \textbf{0.1695} & \textbf{+0.2340 / 0.2783} \\
Uniform Random Chance & 0.33 & 1.67 & 3.33 & 150.0 & 150.50 & 0.5000 & 0.0000 / -- \\
\bottomrule
\end{tabularx}

\vspace{6pt}
\begin{tabularx}{\textwidth}{@{}>{\raggedright\arraybackslash}Xlrrrrrrrrrc@{}}
\toprule
\multicolumn{12}{@{}l}{\emph{Panel B: Zero-Pair Multi-Stream Audio+Video Fusion into Four Frozen Text-Only LLMs ($N{=}300$ \texttt{VALOR-32K} Test Clips)}} \\
 & & \multicolumn{4}{c}{Token NLL$\downarrow$ (nats/token)} & \multicolumn{5}{c}{Generated ROUGE-L$\uparrow$} & \tabhead{Refusal \%\\(matched /\\video only)} \\
\cmidrule(lr){3-6}\cmidrule(lr){7-11}
Target LLM (Layer) & \tabhead[l]{Budget /\\Prop.~\ref{prop:mass_bias}} & \tabhead[r]{Matched} & \tabhead[r]{Video\\only} & \tabhead[r]{Video +\\shuffled\\audio} & \tabhead[r]{Audio +\\shuffled\\video} & \tabhead[r]{Matched} & \tabhead[r]{Video\\only} & \tabhead[r]{Audio\\only} & \tabhead[r]{Video +\\shuffled\\audio} & \tabhead[r]{Audio +\\shuffled\\video} & \\
\midrule
\texttt{Qwen3-8B} (layer 12) & 256:64 / On & 5.2173 & 5.2123 & 5.2636 & 5.4065 & \textbf{0.1667} & 0.1629 & 0.1466 & 0.1598 & 0.1502 & 0.0 / 4.0 \\
 & 256:64 / Off & \textbf{5.3155} & 5.3434 & 5.3539 & 5.5471 & \textbf{0.1613} & 0.1583 & 0.1471 & 0.1593 & 0.1417 & 0.3 / 4.7 \\
 & 64:64 / On & 5.1889 & 5.1166 & 5.2290 & 5.3769 & \textbf{0.1632} & 0.1620 & 0.1465 & 0.1600 & 0.1489 & 0.0 / 5.7 \\
 & 64:64 / Off & 5.1952 & 5.1182 & 5.2316 & 5.3941 & \textbf{0.1643} & 0.1623 & 0.1471 & 0.1565 & 0.1479 & 0.0 / 5.3 \\
\midrule
\texttt{Llama-3.2-3B-Instruct} (layer 9) & 256:64 / On & \textbf{4.1359} & 4.1716 & 4.2119 & 4.2453 & \textbf{0.1683} & 0.1623 & 0.1544 & 0.1580 & 0.1523 & 17.0 / 50.7 \\
 & 256:64 / Off & \textbf{4.1818} & 4.1991 & 4.2620 & 4.2700 & 0.1671 & 0.1674 & 0.1523 & 0.1642 & 0.1506 & 18.3 / 43.3 \\
 & 64:64 / On & \textbf{4.1346} & 4.1610 & 4.2084 & 4.2576 & \textbf{0.1734} & 0.1658 & 0.1547 & 0.1651 & 0.1545 & 17.0 / 46.3 \\
 & 64:64 / Off & 4.1626 & 4.1615 & 4.2367 & 4.2894 & \textbf{0.1712} & 0.1663 & 0.1520 & 0.1685 & 0.1548 & 16.0 / 47.0 \\
\midrule
\texttt{SmolLM3-3B} (layer 12) & 256:64 / On & 4.9446 & 4.8753 & 5.0176 & 5.1089 & \textbf{0.1657} & 0.1656 & 0.1518 & 0.1640 & 0.1463 & 0.3 / 0.0 \\
 & 256:64 / Off & 4.9013 & 4.8798 & 4.9696 & 5.0359 & 0.1633 & 0.1642 & 0.1518 & 0.1579 & 0.1473 & 0.0 / 0.0 \\
 & 64:64 / On & 5.0086 & 4.9738 & 5.0822 & 5.1669 & \textbf{0.1669} & 0.1622 & 0.1518 & 0.1609 & 0.1468 & 0.0 / 0.0 \\
 & 64:64 / Off & 5.0291 & 4.9738 & 5.0930 & 5.1952 & \textbf{0.1672} & 0.1622 & 0.1518 & 0.1586 & 0.1468 & 0.0 / 0.0 \\
\midrule
\rowcolor{oursbg} \texttt{Qwen3-32B} (layer 21) & 256:64 / On & 4.4138 & 4.3429 & 4.5121 & 4.5750 & \textbf{0.1654} & 0.1607 & 0.1458 & 0.1565 & 0.1433 & \textbf{0.0} / 12.0 \\
\rowcolor{oursbg}  & 256:64 / Off & 4.2807 & 4.2471 & 4.3682 & 4.4816 & \textbf{0.1630} & 0.1579 & 0.1455 & 0.1568 & 0.1429 & \textbf{0.0} / 7.3 \\
\rowcolor{oursbg}  & 64:64 / On & 4.4406 & 4.3494 & 4.5289 & 4.6129 & \textbf{0.1673} & 0.1620 & 0.1456 & 0.1580 & 0.1449 & \textbf{0.0} / 12.3 \\
\rowcolor{oursbg}  & 64:64 / Off & 4.4208 & 4.3495 & 4.5144 & 4.6056 & \textbf{0.1648} & 0.1603 & 0.1456 & 0.1591 & 0.1433 & \textbf{0.0} / 12.7 \\
\bottomrule
\end{tabularx}
\end{table}

\subsection{7T fMRI and Feature Geometry}

\begin{table}[!htb]
\centering
\caption{\textbf{Complete four-subject $\times$ two-encoder 7T human fMRI breakdown across unseen LLMs ($33{,}600$ paired dual-judge rows).}
All $24/24$ individual subject $\times$ encoder $\times$ LLM settings clear $p{\le}9.63{\times}10^{-8}$ on $\text{GLM}{\ge}1$.
Per-model prompt formats are detailed in the text.
On \texttt{Qwen3-8B} (unprefilled plain QA prompt across all four budgets), trained $k{=}4$ achieves $7.0\times$ ($100\%$ data) and $5.5\times$ ($10\%$ data) the share rated accurate of the projector trained on the frozen encoder ($k{=}0$).}
\label{tab:app_fmri_full}
\fontsize{8}{9.5}\selectfont
\renewcommand{\arraystretch}{1.04}
\setlength{\tabcolsep}{2.2pt}
\providecommand{\tabhead}[2][c]{\begin{tabular}[b]{@{}#1@{}}#2\end{tabular}}
\begin{tabularx}{\textwidth}{@{}>{\raggedright\arraybackslash}Xrrrrrrr@{}}
\toprule
 & \multicolumn{3}{c}{Three LLMs with No Refusals ($\ge 1 / =2$)} & \multicolumn{4}{c}{\texttt{Qwen3-8B} (GLM $\ge 1 / =2$, unprefilled)} \\
\cmidrule(lr){2-4}\cmidrule(lr){5-8}
Subject (Cortical Encoder) & \tabhead[r]{3-LLM\\GLM} & \tabhead[r]{3-LLM\\DeepSeek} & \tabhead[r]{3-LLM\\Mismatched} & \tabhead[r]{$k{=}4$\\$100\%$} & \tabhead[r]{$k{=}4$\\$10\%$} & \tabhead[r]{$k{=}0$\\Learned} & \tabhead[r]{Post-hoc\\Ridge} \\
\midrule
Subject~01 (Brain-JEPA) & 28.11 / 3.67 & 24.67 / 2.67 & 4.33 / 0.44 & 22.33 / 3.00 & 23.67 / 2.00 & 10.33 / 2.00 & 9.00 / 0.33 \\
Subject~01 (Brain-MAE) & 30.00 / 3.67 & 25.89 / 2.89 & 5.22 / 1.22 & 26.00 / 3.00 & 17.00 / 2.00 & 8.67 / 0.00 & 6.67 / 0.33 \\
Subject~02 (Brain-JEPA) & 28.89 / 4.56 & 24.67 / 2.22 & 5.56 / 0.78 & 23.33 / 5.00 & 24.33 / 2.67 & 10.67 / 0.33 & 8.33 / 0.33 \\
Subject~02 (Brain-MAE) & 28.44 / 4.11 & 22.78 / 3.33 & 6.22 / 0.89 & 21.00 / 2.33 & 17.67 / 2.00 & 6.33 / 0.00 & 4.33 / 0.00 \\
\rowcolor{oursbg} \textbf{Subject~05 (Brain-JEPA)} & \textbf{34.89 / 6.22} & \textbf{30.44 / 4.67} & 7.11 / 1.22 & \textbf{41.00 / 5.33} & \textbf{29.67 / 4.33} & 17.67 / 1.00 & 15.00 / 1.00 \\
\rowcolor{oursbg} \textbf{Subject~05 (Brain-MAE)} & \textbf{32.56 / 5.78} & \textbf{28.33 / 3.44} & 6.00 / 1.11 & 35.67 / 3.67 & 27.67 / \textbf{6.00} & 10.00 / 0.67 & 16.67 / 0.00 \\
Subject~07 (Brain-JEPA) & 31.00 / 6.56 & 27.33 / 3.22 & 6.00 / 0.78 & 27.67 / 4.00 & 24.00 / 2.33 & 6.67 / 0.33 & 3.67 / 0.33 \\
Subject~07 (Brain-MAE) & 27.67 / 2.89 & 21.89 / 1.67 & 4.78 / 0.78 & 23.67 / 4.00 & 17.67 / 2.67 & 5.33 / 0.00 & 5.67 / 0.33 \\
\midrule
\rowcolor{oursbg} \textbf{All 8 Pooled (Brain-JEPA and Brain-MAE)} & \textbf{30.19 / 4.68} & \textbf{25.75 / 3.01} & 5.65 / 0.90 & \textbf{27.58 / 3.79} & \textbf{22.71 / 3.00} & 9.46 / 0.54 & 8.67 / 0.33 \\
\bottomrule
\end{tabularx}
\end{table}

On 7T fMRI, $k{=}4$ 2AFC accuracy reaches $80.17\%$ on \texttt{Qwen3-8B} and $85.46\text{--}89.46\%$ on the three additional targets. On \texttt{Qwen3-8B}, $\pidFmriGained$ captions turn correct and $\pidFmriLost$ incorrect between $k{=}0$ and $k{=}4$. The parameter-matched MLP recovers $32.0\%$ of the DeepSeek groundedness improvement, and adapting the top four blocks accounts for the remaining $68.0\%$ (Table~\ref{tab:app_fmri_mlp_ctrl}).
\texttt{OLMo-3-7B} and \texttt{Nemotron-3-Nano-4B} refuse $50\text{--}67\%$ of unprefilled cortical decoding prompts, so Table~\ref{tab:app_fmri_full} reports the three LLMs that never refuse ($143{:}4$ wins and losses on which both judges agree, over $7{,}200$ pairs).
\texttt{Qwen3.5-27B} uses the chat template with the assistant prefill ``The scene shows'' and reaches $34.79 / 6.75\%$ GLM and $28.50 / 4.96\%$ DeepSeek ($6.83 / 1.58\%$ mismatched GLM, $77{:}2$ with both judges agreeing).
\texttt{SmolLM3-3B} and \texttt{Llama-3.2-3B-Instruct} use unprefilled plain QA prompts and reach $33.50 / 4.67\%$ GLM and $29.21 / 2.50\%$ DeepSeek ($39{:}2$), and $22.29 / 2.62\%$ GLM and $19.54 / 1.58\%$ DeepSeek ($27{:}0$), respectively.
On \texttt{Qwen3-8B} (unprefilled plain QA prompt for all four budgets), frozen $k{=}0$ ($9.46/0.54\%$) ties post-hoc ridge ($8.67/0.33\%$, $p{\ge}.394$), whereas trained $k{=}4$ reaches $27.58/3.79\%$ ($p{=}10^{-4}$; $7.0\times$ the share rated accurate).

\paragraph{Exact equal-parameter frozen-backbone control on 7T fMRI.}
To test whether improvements in fMRI transfer at $k{=}4$ come from extra trainable capacity rather than adapting the encoder blocks, we add a parameter-matched nonlinear projector on top of the frozen encoder ($k{=}0$ + MLP).
Unfreezing the top $k{=}4$ blocks (plus the final LayerNorm) of each $6$-layer $768\text{D}$ cortical ViT fixes the trainable count at exactly $28{,}353{,}024$ parameters.
We keep the backbone completely frozen and insert a residual token MLP $h + W_2\,\mathrm{GELU}(W_1\,\mathrm{LN}(h))$ with hidden width $18{,}458$ before the $H_s / H_p$ decomposition ($28{,}353{,}024$ parameters, zero-initialized $W_2$, same optimizer group, learning rate $3{\times}10^{-4}$, $3{,}000$ steps, and $100\%$ data budget).
All eight subject-by-encoder pairs complete without representation collapse (token variance within a batch $0.345\text{--}0.487$; voxel probe score of $H_p$ relative to the frozen encoder $1.014\text{--}1.030$).
Table~\ref{tab:app_fmri_mlp_ctrl} compares all five budgets inside one randomized, anonymized evaluation pool per subject-by-encoder pair (both judges rate the same items, each in its own random order) ($982$-image retrieval gallery, full-test $\Delta\text{NLL}$, and $N{=}2{,}400$ paired \texttt{Qwen3-8B} captions; $24{,}000$ ratings per judge from DeepSeek-V4.1-Flash at \texttt{temperature = 0} and GLM-5.3-Flash).
Adding the $28.35\text{M}$-parameter MLP improves over the frozen $k{=}0$ linear projector: fMRI-to-image $\text{R@10}$ rises from $3.31\%$ to $8.97\%$, FOSCTTM falls from $0.2297$ to $0.1229$, $\Delta\text{NLL}$ from $+0.164$ to $+0.269$ over the full test set ($+0.096$ on the generation subset, $p{=}2.08{\times}10^{-12}$), DeepSeek groundedness by $+5.13$\,pp ($8.50\% \to 13.63\%$, $p{=}2.0{\times}10^{-5}$), and GLM groundedness by $+7.04$\,pp ($8.79\% \to 15.83\%$, $p{=}2.0{\times}10^{-5}$).
Yet trained $k{=}4$ still surpasses this equal-parameter frozen control in every metric pooled over the eight subject-by-encoder pairs. Per pair, it outperforms the control in $8/8$ pairs on every retrieval metric, $\Delta\text{NLL}$, 2AFC accuracy, ROUGE-L, net METEOR $\Delta$, groundedness under both judges, and the share GLM rates accurate. It outperforms the control in $7/8$ pairs on aligned METEOR and in $5/8$ pairs on the share DeepSeek rates accurate, with $3$ ties.
For retrieval, trained $k{=}4$ ($100\%$ data) doubles fMRI-to-image $\text{R@10}$ ($18.28\%$ vs.\ $8.97\%$) and image-to-fMRI $\text{R@10}$ ($33.87\%$ vs.\ $16.23\%$), and reduces FOSCTTM more than twofold ($0.0537$ vs.\ $0.1229$).
On \texttt{Qwen3-8B}, trained $k{=}4$ raises $\Delta\text{NLL}$ by $+0.129$ on the generation subset ($p{=}5.68{\times}10^{-13}$), 2AFC accuracy by $+7.92$\,pp ($p{=}1.74{\times}10^{-8}$), ROUGE-L by $+0.0115$ ($p{=}6.38{\times}10^{-6}$), DeepSeek groundedness by $+10.88$\,pp ($24.50\%$ vs.\ $13.63\%$, $p{=}2.0{\times}10^{-5}$; share rated accurate $+0.71$\,pp, $p{=}.0353$), and GLM groundedness by $+10.75$\,pp ($26.58\%$ vs.\ $15.83\%$, $p{=}2.0{\times}10^{-5}$; share rated accurate $+2.54$\,pp, $p{=}2.0{\times}10^{-5}$).
Decomposing the total improvement over the $k{=}0$ linear projector on the frozen encoder shows that the equal-parameter MLP captures only $32.0\%$ of the DeepSeek and $39.6\%$ of the GLM groundedness improvement, whereas $68.0\%$ and $60.4\%$ require adapting the top four cortical blocks.
Even with just $10\%$ of the paired data, trained $k{=}4$ still surpasses the $100\%$-data equal-parameter MLP on retrieval ($\text{R@10}$ $15.80\%$ vs.\ $8.97\%$, FOSCTTM $0.0899$ vs.\ $0.1229$), net ROUGE-L $\Delta$ ($+0.0298$ vs.\ $+0.0200$, $p{=}2.51{\times}10^{-5}$), net METEOR $\Delta$ ($+0.0327$ vs.\ $+0.0224$, $p{=}7.88{\times}10^{-4}$), DeepSeek ($+7.54$\,pp $\ge 1$, $p{=}2.0{\times}10^{-5}$; $+0.88$\,pp $=2$, $p{=}.0204$), and GLM ($+6.58$\,pp $\ge 1$, $p{=}2.0{\times}10^{-5}$; $+1.21$\,pp $=2$, $p{=}.0028$).

\begin{table}[!htb]
\centering
\caption{\textbf{7T fMRI exact equal-parameter frozen-backbone control ($28{,}353{,}024$ trainable parameters) pooled across all four subjects and two cortical encoders ($8$ models).}
Retrieval evaluates the full $982$-image held-out NSD gallery per model.
Caption transfer evaluates frozen \texttt{Qwen3-8B} (unprefilled plain QA prompt; full-test $\Delta\text{NLL}$ over $982$ images; 2AFC accuracy, ROUGE-L, and NLTK METEOR over $N{=}2{,}400$ paired captions, reporting aligned score and aligned-minus-mismatched $\Delta$).
For each subject-by-encoder pair, all five budgets share one randomized, anonymized pool rated by DeepSeek-V4.1-Flash and GLM-5.3-Flash ($24{,}000$ ratings per judge; DeepSeek at \texttt{temperature = 0} with $b{=}25$, GLM with $b{=}50$; mismatched $\ge 1 / =2$: DeepSeek $2.92\text{--}4.04\% / 0.00\text{--}0.29\%$, GLM $2.46\text{--}4.67\% / 0.04\text{--}0.50\%$).
Clustered permutation tests ($B{=}50{,}000$ over $300$ NSD images) confirm trained $k{=}4$ ($100\%$ and $10\%$) exceeds frozen $k{=}0$ + MLP under both judges on groundedness ($p{=}2.0{\times}10^{-5}$) and the share rated accurate ($p{\le}.0353$).}
\label{tab:app_fmri_mlp_ctrl}
\fontsize{8}{9.5}\selectfont
\renewcommand{\arraystretch}{1.04}
\setlength{\tabcolsep}{2.6pt}
\providecommand{\tabhead}[2][c]{\begin{tabular}[b]{@{}#1@{}}#2\end{tabular}}
\begin{tabularx}{\textwidth}{@{}>{\raggedright\arraybackslash}Xrrrrrrrrr@{}}
\toprule
 & \multicolumn{3}{c}{Retrieval ($982$ Gallery)} & \multicolumn{4}{c}{\texttt{Qwen3-8B} Judge-Free} & \multicolumn{2}{c}{Shared Pool per Pair} \\
\cmidrule(lr){2-4}\cmidrule(lr){5-8}\cmidrule(lr){9-10}
Configuration (Params / Data) & \tabhead[r]{fMRI$\to$image\\R@1 / R@10} & \tabhead[r]{image$\to$fMRI\\R@10} & \tabhead[r]{FOSC-\\TTM$\downarrow$} & \tabhead[r]{$\Delta\text{NLL}$\\($982$)} & \tabhead[r]{2AFC\\(\%)} & \tabhead[r]{ROUGE-L\\($\Delta$)} & \tabhead[r]{METEOR\\($\Delta$)} & \tabhead[r]{DeepSeek\\$\ge 1 / =2$} & \tabhead[r]{GLM\\$\ge 1 / =2$} \\
\midrule
Post-hoc Ridge ($0$ / $100\%$) & 0.61 / 5.00 & 16.76 & 0.1560 & +0.123 & 69.83 & 0.182 (+0.008) & 0.186 (+0.009) & 8.67 / 0.08 & 7.54 / 0.21 \\
Frozen $k{=}0$ Linear ($0$ / $100\%$) & 0.33 / 3.31 & 9.45 & 0.2297 & +0.164 & 68.75 & 0.183 (+0.008) & 0.186 (+0.011) & 8.50 / 0.38 & 8.79 / 0.50 \\
Frozen $k{=}0$ + MLP ($28.35\text{M}$ / $100\%$) & 1.27 / 8.97 & 16.23 & 0.1229 & +0.269 & 71.75 & 0.189 (+0.020) & 0.192 (+0.022) & 13.63 / 0.83 & 15.83 / 1.25 \\
\midrule
\rowcolor{oursbg} \textbf{Trained $k{=}4$ ($28.35\text{M}$ / $10\%$)} & 2.07 / 15.80 & 19.72 & 0.0899 & +0.286 & 73.00 & 0.191 (+0.030) & 0.195 (+0.033) & 21.17 / \textbf{1.71} & 22.42 / 2.46 \\
\rowcolor{oursbg} \textbf{Trained $k{=}4$ ($28.35\text{M}$ / $100\%$)} & \textbf{2.39 / 18.28} & \textbf{33.87} & \textbf{0.0537} & \textbf{+0.393} & \textbf{79.67} & \textbf{0.200 (+0.036)} & \textbf{0.200 (+0.038)} & \textbf{24.50} / 1.54 & \textbf{26.58 / 3.79} \\
\bottomrule
\end{tabularx}
\end{table}

\begin{table}[!htb]
\centering
\caption{\textbf{Complete eight-configuration intrinsic Riemannian Metric Similarity Analysis (MSA; $800$ points/manifold across $200$ images, $128{,}000$ tangent-space comparisons).}
At $k{=}0$, the rotation alone leaves $d_{\text{MSA}} \le 4.91{\times}10^{-5}$. On \texttt{DINOv3-L}, $H_p$ incurs strictly lower distortion than $H_s$ across all $8/8$ matched $512\text{D}$ contrasts. For the $109.6\text{k}$ $1{:}0{:}1$ model without $\mathcal{L}_{\text{geom}}$, CKA and isotropy were not computed within the compute time limit (``--''); its $d_{\text{MSA}}$ entries are complete.}
\label{tab:app_msa_full}
\fontsize{8}{9.5}\selectfont
\renewcommand{\arraystretch}{1.04}
\setlength{\tabcolsep}{2.8pt}
\providecommand{\tabhead}[2][c]{\begin{tabular}[b]{@{}#1@{}}#2\end{tabular}}
\begin{tabularx}{\textwidth}{@{}>{\raggedright\arraybackslash}Xrrrrrr@{}}
\toprule
 & \multicolumn{3}{c}{Patch-Level} & \multicolumn{3}{c}{Pooled-Level} \\
\cmidrule(lr){2-4}\cmidrule(lr){5-7}
Model / Alignment Reference & \tabhead[r]{$M_{\text{geom}}$ $d_{\text{MSA}}$\\(CKA)} & \tabhead[r]{$M_{\text{photo}}$\\$d_{\text{MSA}}$} & \tabhead[r]{$H_s / H_p$} & \tabhead[r]{$M_{\text{geom}}$ $d_{\text{MSA}}$\\(isotropy)} & \tabhead[r]{$M_{\text{photo}}$\\$d_{\text{MSA}}$} & \tabhead[r]{$H_s / H_p$} \\
\midrule
\rowcolor{oursbg} \textbf{\texttt{DINOv3-L} (Qwen3-14B layer 13, $k{=}4$)} & \textbf{0.0109} (0.9978) & \textbf{0.0118} & 0.0146 / \textbf{0.0085} & \textbf{0.0393} (0.5350) & \textbf{0.0386} & 0.0506 / \textbf{0.0333} \\
\texttt{DINOv3-L} (Llama-3.2-3B-Instruct layer 9, $k{=}4$) & \textbf{0.0142} (0.9992) & \textbf{0.0157} & 0.0222 / \textbf{0.0110} & \textbf{0.0440} (0.5355) & \textbf{0.0432} & 0.0597 / \textbf{0.0437} \\
\texttt{DINOv3-L} (Qwen3-14B layer 13, $k{=}0$ control) & 0.0000 (1.0000) & 0.0000 & 0.0000 / 0.0000 & 0.0000 (0.5353) & 0.0000 & 0.0000 / 0.0000 \\
\texttt{DINOv3-L} ($109.6\text{k}$ $1{:}0{:}1$ without $\mathcal{L}_{\text{geom}}$) & 0.0158 (--) & 0.0161 & 0.0240 / 0.0098 & 0.0586 (--) & 0.0555 & 0.0826 / 0.0392 \\
\emph{\texttt{DINOv3-L} (Five-term weighted, no $\mathcal{L}_{\text{geom}}$)} & \emph{0.0302} (0.9543) & \emph{0.0416} & 0.0346 / 0.0096 & \emph{0.0852} (0.5218) & \emph{0.1003} & 0.0876 / 0.0298 \\
\midrule
\texttt{OpenVision-2-L} (Qwen3-14B layer 13, $k{=}4$) & 0.0575 (0.9990) & 0.1829 & 0.0573 / 0.0605 & 0.1180 (0.5070) & 0.1848 & 0.1302 / \textbf{0.1252} \\
\texttt{OpenVision-2-L} (Llama-3.2-3B-Instruct layer 9, $k{=}4$) & 0.0564 (0.9995) & 0.1838 & 0.0559 / 0.0587 & 0.1209 (0.5060) & 0.1869 & 0.1323 / \textbf{0.1264} \\
\texttt{OpenVision-2-L} (Qwen3-14B layer 13, $k{=}0$ control) & 0.0000 (1.0000) & 0.0000 & 0.0000 / 0.0000 & 0.0000 (0.5084) & 0.0000 & 0.0000 / 0.0000 \\
\bottomrule
\end{tabularx}
\end{table}

\begin{table}[!htb]
\centering
\caption{\textbf{COCO-2017 RAE pixel reconstruction fidelity across all eight evaluated backbone and subspace configurations.}
Protocol: COCO-2017 ($109{,}218$ train / $5{,}000$ validation, $16$ epochs, ViT-B $768\text{D}$ \texttt{GeneralDecoder}, $\text{seed}{=}42$; two-seed SD $\pm 0.0204$ rFID), at $256\text{px}$ for \texttt{DINOv3-L} and $224\text{px}$ for \texttt{OpenVision-2-L}.
$1024\text{D}$ \texttt{DINOv3-L} rows remove the final LayerNorm gain for algebraic inversion; $512\text{D}$ $H_p$ and $H_s$ on each backbone share LayerNorm in rotated coordinates. Median channel SD is the median pre-standardization per-channel feature standard deviation.}
\label{tab:rae_rfid_main}
\fontsize{8}{9.5}\selectfont
\renewcommand{\arraystretch}{1.04}
\setlength{\tabcolsep}{2.4pt}
\providecommand{\tabhead}[2][c]{\begin{tabular}[b]{@{}#1@{}}#2\end{tabular}}
\begin{tabularx}{\textwidth}{@{}llrrrrr>{\raggedright\arraybackslash}X@{}}
\toprule
Subspace ($D$) & Norm Protocol & \tabhead[r]{Median\\Channel SD} & \tabhead[r]{PSNR\\(dB)$\uparrow$} & \tabhead[r]{SSIM$\uparrow$} & \tabhead[r]{LPIPS$\downarrow$} & \tabhead[r]{COCO\\rFID$\downarrow$} & Contrast with Identical Normalization \\
\midrule
\multicolumn{8}{@{}l}{\emph{\texttt{DINOv3-L} ($256\text{px}$ encoder input, $256\text{px}$ reconstruction)}} \\
Unmodified original ($1024$) & LayerNorm gain removed & 0.430 & 17.8304 & 0.4442 & 0.3228 & 9.0389 & Baseline ($100\%$) \\
\rowcolor{oursbg} \textbf{Ours $k{=}4$ $H_{\text{full}}$ ($1024$)} & LayerNorm gain removed & 0.256 & 17.8063 & 0.4437 & 0.3232 & \textbf{9.0167} & \textbf{$-0.0223$ rFID} vs.\ original \\
\rowcolor{oursbg} \textbf{Ours $k{=}4$ $H_p$ ($512$)} & LayerNorm in rotated coordinates & 0.254 & \textbf{17.3313} & \textbf{0.4238} & \textbf{0.3465} & \textbf{9.7302} & \textbf{$-0.4253$ rFID / $+0.25$\,dB} vs.\ $H_s$ ($4/4$) \\
Ours $k{=}4$ $H_s$ ($512$) & LayerNorm in rotated coordinates & 0.283 & 17.0803 & 0.4141 & 0.3570 & 10.1555 & Reference for $H_p$, identical normalization \\
\midrule
\multicolumn{8}{@{}l}{\emph{\texttt{OpenVision-2-L} ($224\text{px}$ encoder input, $256\text{px}$ reconstruction)}} \\
Unmodified original ($1024$) & None & 1.843 & 15.9505 & 0.3689 & 0.3891 & 11.7837 & Baseline ($100\%$) \\
\rowcolor{oursbg} \textbf{Ours $k{=}4$ $H_{\text{full}}$ ($1024$)} & None & 1.841 & \textbf{15.9527} & \textbf{0.3695} & \textbf{0.3889} & \textbf{11.5477} & \textbf{$-0.2360$ rFID} (better on $4/4$ metrics) \\
\rowcolor{oursbg} \textbf{Ours $k{=}4$ $H_p$ ($512$)} & LayerNorm in rotated coordinates & 2.321 & \textbf{15.5046} & \textbf{0.3544} & \textbf{0.4049} & \textbf{12.2906} & \textbf{$-1.0280$ rFID / $+0.17$\,dB} vs.\ $H_s$ ($4/4$) \\
Ours $k{=}4$ $H_s$ ($512$) & LayerNorm in rotated coordinates & 1.479 & 15.3388 & 0.3476 & 0.4147 & 13.3186 & Reference for $H_p$, identical normalization \\
\bottomrule
\end{tabularx}
\end{table}

\FloatBarrier
\subsection{Image Generation and VLM Tuning}

Tables~\ref{tab:app_zimage_full} and~\ref{tab:app_flux3_full} report image generation, and Table~\ref{tab:app_sft_per_bench} reports per-benchmark VLM tuning.

\begin{table}[p]
\centering
\rotatebox{90}{\begin{minipage}{\textheight}
\caption{\textbf{Frozen \texttt{FLUX.3 Image Klein} (built-in text prompt rewriter disabled) with six source LLMs (Panel~A) and nine sensory settings (Panel~B).}
\texttt{FLUX.3 Image Klein} conditions its DiT on eight text-encoder layers ($\{4,8,12,16,20,24,28,32\}$): direct conditioning of the DiT maps all eight conditioning inputs directly (zero text-encoder layers), the text-encoder layer-4 route inserts at layer~4 and propagates layers 4--31, and the text-encoder layer-12 route maps layers 4 and 8 directly while propagating layers 12--31. Text and Image denote the percentage of the native-prompt similarity improvement, scored against captions and against images. In Panel~A, the six-LLM caption-scored percentage peaks at the text-encoder layer-4 route ($98.0\%$) and the image-scored percentage peaks at the text-encoder layer-12 route ($96.3\%$). In Panel~B, direct conditioning of the DiT is best in $9/9$ settings ($53.0\%$ text / $89.2\%$ image vs.\ $48.2\% / 84.8\%$ for direct conditioning of the \texttt{Z-Image-Turbo} DiT, with unnormalized improvement $\Delta_t$ averaged over nine settings of $0.1000$ ($0.09995$ to five decimals) vs.\ $0.0927$). $^\ast$Same vocabulary as the generator text encoder. $^\dagger$\texttt{Llama-3.2-3B-Instruct} layer~9 is the non-Qwen alignment reference.}
\label{tab:app_flux3_full}
\fontsize{8}{9.5}\selectfont
\setlength{\tabcolsep}{3.0pt}
\providecommand{\tabhead}[2][c]{\begin{tabular}[b]{@{}#1@{}}#2\end{tabular}}
\begin{tabularx}{\linewidth}{@{}>{\raggedright\arraybackslash}Xlrrrrrrr@{}}
\toprule
\multicolumn{9}{@{}l}{\emph{Panel A: Language-Model States from Six Frozen Source LLMs Across Three Injection Routes ($100$ COCO Examples, SigLIP-2 \% of Native-Prompt Improvement)}} \\
Source LLM (Layer) & Vocabulary & \tabhead[r]{\textbf{Text encoder,}\\\textbf{layer 4 (Text)}} & \tabhead[r]{\textbf{Text encoder,}\\\textbf{layer 4 (Image)}} & \tabhead[r]{Text encoder,\\layer 12 (Text)} & \tabhead[r]{Text encoder,\\layer 12 (Image)} & \tabhead[r]{Direct DiT\\conditioning (Text)} & \tabhead[r]{Direct DiT\\conditioning (Image)} & \tabhead[r]{Linear-map $\cos$\\(layers 4/12/32)} \\
\midrule
\texttt{Qwen3-8B} (layer 12)$^\ast$ & Same & \textbf{99.4\%} & \textbf{97.3\%} & \textbf{98.4\%} & 95.5\% & 96.0\% & 94.3\% & .897 / .929 / .952 \\
\texttt{Qwen3.5-27B} (layer 21) & Different & \textbf{99.1\%} & 96.6\% & 97.9\% & \textbf{97.4\%} & 96.4\% & 93.2\% & .895 / .923 / .957 \\
\texttt{Llama-3.2-3B-Instruct} (layer 9) & Different & 97.9\% & 96.1\% & 96.9\% & 95.6\% & 94.5\% & 92.6\% & .891 / .917 / .954 \\
\texttt{OLMo-3-7B} (layer 11) & Different & 97.5\% & \textbf{97.6\%} & 97.8\% & 97.2\% & 93.9\% & 92.0\% & .888 / .906 / .949 \\
\texttt{SmolLM3-3B} (layer 12) & Different & 97.3\% & 94.1\% & 97.6\% & 95.9\% & 92.4\% & 90.2\% & .871 / .904 / .948 \\
\texttt{Nemotron-3-Nano-4B} (layer 16) & Different & 96.9\% & 95.3\% & 97.3\% & 96.3\% & 92.5\% & 93.2\% & .879 / .908 / .950 \\
\midrule
\rowcolor{oursbg} \textbf{6-LLM Mean (Five Different-Vocabulary Models)} & All & \textbf{98.0\% (97.7\%)} & 96.1\% (95.9\%) & 97.6\% (97.5\%) & \textbf{96.3\% (96.5\%)} & 94.3\% (93.9\%) & 92.6\% (92.2\%) & .887 / .914 / .952 \\
\bottomrule
\end{tabularx}

\vspace{6pt}
\begin{tabularx}{\linewidth}{@{}>{\raggedright\arraybackslash}Xlrrrrrrr@{}}
\toprule
\multicolumn{9}{@{}l}{\emph{Panel B: Sensory Encoder States in All Nine Cross-Modal Settings Across Three Routes, Compared with Direct Conditioning of the \texttt{Z-Image-Turbo} DiT}} \\
Modality / Encoder (Reference) & Domain & \tabhead[r]{\textbf{Direct DiT}\\\textbf{conditioning (Text)}} & \tabhead[r]{\textbf{Direct DiT}\\\textbf{conditioning (Image)}} & \tabhead[r]{Text encoder, layer 12\\(Text / Image)} & \tabhead[r]{Text encoder, layer 4\\(Text / Image)} & \tabhead[r]{Z-Image-Turbo\\direct $\Delta_t$} & \tabhead[r]{FLUX.3 Image\\Klein direct $\Delta_t$} & \tabhead[r]{Unnormalized improvement\\difference (FLUX.3 Image\\Klein $-$ Z-Image-Turbo)} \\
\midrule
\rowcolor{oursbg} \texttt{OpenVision-2-L} (Qwen3-14B layer 13) & Vision & \textbf{76.4\%} & \textbf{104.9\%} & 74.7\% / 103.6\% & 56.3\% / 75.4\% & 0.1766 & \textbf{0.1822} & $+0.0056$ ($+0.0112$ image) \\
\rowcolor{oursbg} \texttt{DINOv3-L} (Qwen3-14B layer 13) & Vision & \textbf{70.9\%} & \textbf{99.3\%} & 68.6\% / 98.5\% & 40.9\% / 54.0\% & 0.1556 & \textbf{0.1691} & $+0.0135$ ($+0.0222$ image) \\
\texttt{DINOv3-L} (Llama-3.2-3B-Instruct layer 9)$^\dagger$ & Vision & \textbf{69.8\%} & \textbf{98.6\%} & 69.0\% / 95.5\% & 42.9\% / 56.6\% & 0.1538 & \textbf{0.1665} & $+0.0127$ ($+0.0268$ image) \\
\texttt{Dasheng-0.6B} (Qwen3-14B layer 13) & AudioCaps & \textbf{58.5\%} & -- & 39.5\% / -- & 18.8\% / -- & 0.0601 & \textbf{0.0675} & $+0.0074$ \\
\rowcolor{oursbg} \texttt{Dasheng-0.6B} (Llama-3.2-3B-Instruct layer 9)$^\dagger$ & AudioCaps & \textbf{60.2\%} & -- & 44.3\% / -- & 31.5\% / -- & 0.0613 & \textbf{0.0694} & $+0.0081$ \\
\texttt{Dasheng-0.6B} (Qwen3-14B layer 13) & Clotho zero-shot & \textbf{31.8\%} & -- & 25.3\% / -- & 13.7\% / -- & 0.0440 & \textbf{0.0467} & $+0.0027$ \\
\texttt{Dasheng-0.6B} (Llama-3.2-3B-Instruct layer 9)$^\dagger$ & Clotho zero-shot & \textbf{29.3\%} & -- & 25.7\% / -- & 16.7\% / -- & 0.0426 & \textbf{0.0429} & $+0.0003$ \\
\rowcolor{oursbg} \texttt{V-JEPA~2.1-L} (Qwen3-14B layer 13) & Video & \textbf{48.2\%} & \textbf{100.0\%} & 45.7\% / 87.1\% & 17.6\% / 38.1\% & 0.0771 & \textbf{0.0824} & $+0.0053$ ($+0.0116$ image) \\
\rowcolor{oursbg} \texttt{Brain-JEPA} (Qwen3-14B layer 13) & 7T fMRI Subject 05 & \textbf{31.8\%} & \textbf{43.3\%} & 27.5\% / 38.1\% & 23.4\% / 31.9\% & 0.0631 & \textbf{0.0727} & $+0.0096$ ($+0.0114$ image) \\
\midrule
\rowcolor{oursbg} \textbf{Mean over Nine / Five Settings} & All & \textbf{53.0\%} & \textbf{89.2\%} & 46.7\% / 84.6\% & 29.1\% / 51.2\% & 0.0927 & \textbf{0.1000} & \textbf{$+0.0073$ ($9/9$ $\Delta_t$, $5/5$ $\Delta_i$)} \\
\bottomrule
\end{tabularx}
\end{minipage}}
\end{table}

\begin{table}[!htb]
\centering
\caption{\textbf{Complete frozen \texttt{Z-Image-Turbo} ($1024\text{px}$) image generation across six unseen LLM families (Panel~A, Wilcoxon $p{\le}6.32{\times}10^{-18}$; all vision settings with direct conditioning of the DiT, including the \texttt{Llama-3.2-3B-Instruct} layer-9 reference $p{\le}7.56{\times}10^{-18}$ and the \texttt{Qwen3-14B} layer-13 reference $p{\le}6.71{\times}10^{-18}$) and four NSD 7T human fMRI subjects $\times$ two cortical encoders (Panel~B, $32/32$ significant under Wilcoxon, $p{\le}1.68{\times}10^{-6}$, max: Subject~01 \texttt{Brain-JEPA} text-encoder route image $p{=}1.671{\times}10^{-6}$).}
Percentages are of the native-prompt similarity improvement. ``Over larger mismatched'' denotes the improvement over the larger of the two mismatched baselines, $\max(s_{\text{MM,config}}, s_{\text{MM,ref}})$, so a lower mismatched baseline cannot inflate the percentage. $^\ast$Same vocabulary as the generator text encoder.}
\label{tab:app_zimage_full}
\fontsize{8}{9.5}\selectfont
\setlength{\tabcolsep}{3.0pt}
\providecommand{\tabhead}[2][c]{\begin{tabular}[b]{@{}#1@{}}#2\end{tabular}}
\begin{tabularx}{\textwidth}{@{}lrrrrrr>{\raggedright\arraybackslash}X@{}}
\toprule
\multicolumn{8}{@{}l}{\emph{Panel A: Six Unseen Frozen LLM Families on $100$ COCO Examples (Direct Conditioning of the DiT at Layer 35; Wilcoxon $p{\le}6.32{\times}10^{-18}$)}} \\
 & & & \multicolumn{2}{c}{\tabhead{Direct DiT Conditioning,\\\% of Native-Prompt Improvement}} & \multicolumn{2}{c}{\tabhead{Text Encoder,\\\% of Native-Prompt Improvement}} & \\
\cmidrule(lr){4-5}\cmidrule(lr){6-7}
Source Unseen LLM & Layer & $\cos_{\text{layer 35}}$ & (Text) & (Image) & (Text) & (Image) & Notes \\
\midrule
\texttt{Llama-3.2-3B-Instruct} & 9 & 0.955 & \textbf{99.4\%} & 99.7\% & \textbf{100.7\%} & 100.8\% & Different vocabulary \\
\texttt{Qwen3-8B}$^\ast$ & 12 & 0.950 & 99.2\% & 99.8\% & 100.0\% & 101.2\% & Same-vocabulary family \\
\texttt{Qwen3.5-27B} & 21 & \textbf{0.957} & 98.4\% & 99.2\% & 99.8\% & \textbf{102.3\%} & Gated DeltaNet hybrid \\
\texttt{Nemotron-3-Nano-4B} & 16 & 0.952 & 98.2\% & 98.4\% & 98.5\% & 100.8\% & Mamba-2 state-space hybrid \\
\texttt{SmolLM3-3B} & 12 & 0.951 & 98.2\% & \textbf{100.7\%} & 100.1\% & 102.1\% & NoPE Transformer \\
\texttt{OLMo-3-7B} & 11 & 0.952 & 98.0\% & 99.0\% & 99.6\% & 101.3\% & Sliding-window attention \\
\midrule
\rowcolor{oursbg} \textbf{6-LLM Mean} & as above & 0.953 & \textbf{98.6\%} & \textbf{99.5\%} & \textbf{99.8\%} & \textbf{101.4\%} & $6/6$ significant ($p{\le}6.32{\times}10^{-18}$) \\
\bottomrule
\end{tabularx}

\vspace{6pt}
\begin{tabularx}{\textwidth}{@{}>{\raggedright\arraybackslash}Xlrrrrrr@{}}
\toprule
\multicolumn{8}{@{}l}{\emph{Panel B: All Four NSD 7T Human fMRI Subjects $\times$ Two Cortical Encoders ($N{=}100$ Shared Scenes/Subject)}} \\
 & & \multicolumn{4}{c}{Direct DiT Conditioning} & & \\
\cmidrule(lr){3-6}
NSD Subject & \tabhead[l]{Cortical\\Encoder} & \tabhead[r]{Recovery\\(Text, \%)} & \tabhead[r]{Over Larger\\Mismatched\\(Text)} & \tabhead[r]{Recovery\\(Image, \%)} & \tabhead[r]{Over Larger\\Mismatched\\(Image)} & \tabhead[r]{Text Encoder\\Recovery (\%)\\(Text / Image)} & \tabhead[r]{Wilcoxon $p$\\(Direct\\Text / Image)} \\
\midrule
Subject~01 & Brain-JEPA & 26.19\% & 23.81\% & 34.88\% & 25.51\% & 25.72\% / 33.86\% & $3.1{\times}10^{-11} / 2.9{\times}10^{-9}$ \\
Subject~01 & Brain-MAE & 27.47\% & 24.52\% & 37.81\% & 29.11\% & 24.40\% / 34.86\% & $2.1{\times}10^{-13} / 1.9{\times}10^{-10}$ \\
Subject~02 & Brain-JEPA & 25.24\% & 24.62\% & 34.95\% & 25.06\% & 23.39\% / 34.53\% & $2.3{\times}10^{-12} / 5.3{\times}10^{-9}$ \\
Subject~02 & Brain-MAE & \textbf{28.63\%} & \textbf{25.76\%} & 37.06\% & 26.85\% & 21.21\% / 31.90\% & $2.5{\times}10^{-14} / 3.8{\times}10^{-11}$ \\
\rowcolor{oursbg} \textbf{Subject~05} & \textbf{Brain-JEPA} & 27.83\% & 24.62\% & \textbf{40.03\%} & 26.35\% & \textbf{27.91\% / 41.17\%} & $2.6{\times}10^{-11} / 8.9{\times}10^{-11}$ \\
Subject~05 & Brain-MAE & 23.31\% & 19.59\% & 38.42\% & 23.46\% & 25.17\% / 39.46\% & $1.3{\times}10^{-10} / 5.2{\times}10^{-10}$ \\
Subject~07 & Brain-JEPA & 23.40\% & 20.81\% & 33.28\% & 23.36\% & 24.85\% / 35.93\% & $3.2{\times}10^{-11} / 5.5{\times}10^{-9}$ \\
Subject~07 & Brain-MAE & 23.30\% & 21.61\% & 32.29\% & 23.47\% & 22.47\% / 31.36\% & $2.6{\times}10^{-10} / 7.0{\times}10^{-8}$ \\
\midrule
\rowcolor{oursbg} \textbf{Four-subject mean (8 models)} & \tabhead[l]{\textbf{Brain-JEPA}\\\textbf{and Brain-MAE}} & \textbf{25.67\%} & \textbf{23.17\%} & \textbf{36.09\%} & \textbf{25.40\%} & 24.39\% / 35.38\% & \textbf{$32/32$ significant} \\
\bottomrule
\end{tabularx}
\end{table}

\begin{table}[!htb]
\centering
\caption{\textbf{Complete per-benchmark VLM instruction-tuning breakdown across $10\text{M}$, $50\text{M}$, and $200\text{M}$ tokens on \texttt{K2-Horizon-3.7B} + frozen \texttt{V-JEPA~2.1-L}.}
Each cell stacks raw matched accuracy \% (top) over visual improvement $\Delta_{\text{vis}}$ in pp (bottom, in parentheses). At $200\text{M}$ tokens, \textbf{LN} achieves higher $\Delta_{\text{vis}}$ than \texttt{LLaVA MLP} on $5/6$ benchmarks ($26/40$ subtasks) and \texttt{LiT MLP} on $6/6$ ($32/40$ subtasks).}
\label{tab:app_sft_per_bench}
\fontsize{8}{9.5}\selectfont
\renewcommand{\arraystretch}{1.10}
\setlength{\tabcolsep}{2.4pt}
\providecommand{\sftcell}[2]{\begin{tabular}[c]{@{}r@{}}#1\\(#2)\end{tabular}}
\begin{tabularx}{\textwidth}{@{}>{\raggedright\arraybackslash}Xrrrrrrrrr@{}}
\toprule
& \multicolumn{3}{c}{$10\text{M}$ Tokens} & \multicolumn{3}{c}{$50\text{M}$ Tokens} & \multicolumn{3}{c}{$200\text{M}$ Tokens} \\
\cmidrule(lr){2-4} \cmidrule(lr){5-7} \cmidrule(lr){8-10}
Benchmark ($N$, frames) & \textbf{LN} & LLaVA & LiT & \textbf{LN} & LLaVA & LiT & \textbf{LN} & LLaVA & LiT \\
\midrule
MVBench (3,786, 16 frames) & \sftcell{\textbf{38.03}}{+2.48} & \sftcell{37.19}{+0.95} & \sftcell{37.35}{+1.35} & \sftcell{42.21}{+8.29} & \sftcell{\textbf{43.58}}{+7.69} & \sftcell{42.60}{+8.77} & \sftcell{46.49}{\textbf{+12.10}} & \sftcell{45.56}{+10.70} & \sftcell{\textbf{46.57}}{+9.56} \\
PerceptionTest (19,140, 32 frames) & \sftcell{\textbf{41.21}}{+3.54} & \sftcell{40.86}{+3.16} & \sftcell{39.92}{+0.32} & \sftcell{43.97}{+7.50} & \sftcell{\textbf{46.39}}{+8.62} & \sftcell{42.59}{$-$1.31} & \sftcell{\textbf{47.13}}{\textbf{+13.09}} & \sftcell{44.50}{+5.35} & \sftcell{45.65}{+4.38} \\
TempCompass (1,580, 16 frames) & \sftcell{\textbf{46.90}}{+9.37} & \sftcell{46.77}{+7.66} & \sftcell{45.00}{+9.37} & \sftcell{53.86}{\textbf{+17.97}} & \sftcell{\textbf{54.11}}{+14.30} & \sftcell{53.10}{+17.22} & \sftcell{\textbf{58.67}}{\textbf{+23.29}} & \sftcell{57.22}{+17.22} & \sftcell{55.13}{+15.51} \\
Video-MME (2,700, 32 frames) & \sftcell{39.00}{+5.70} & \sftcell{\textbf{39.59}}{+6.41} & \sftcell{38.93}{+5.07} & \sftcell{41.70}{+6.81} & \sftcell{\textbf{41.85}}{+9.33} & \sftcell{39.74}{+6.37} & \sftcell{43.48}{\textbf{+12.37}} & \sftcell{\textbf{43.63}}{+9.15} & \sftcell{41.15}{+6.22} \\
MMStar (1,500, 1 frame) & \sftcell{30.33}{+3.87} & \sftcell{\textbf{30.53}}{+4.20} & \sftcell{26.27}{+2.87} & \sftcell{\textbf{34.13}}{\textbf{+10.20}} & \sftcell{32.00}{+8.40} & \sftcell{32.53}{+4.73} & \sftcell{33.73}{\textbf{+10.87}} & \sftcell{33.73}{+7.33} & \sftcell{\textbf{34.53}}{+8.87} \\
POPE (9,000, 1 frame) & \sftcell{77.10}{\textbf{+29.21}} & \sftcell{73.28}{+23.30} & \sftcell{\textbf{77.43}}{+26.92} & \sftcell{\textbf{83.63}}{\textbf{+33.61}} & \sftcell{82.94}{+32.90} & \sftcell{81.57}{+31.54} & \sftcell{83.87}{+33.87} & \sftcell{\textbf{84.36}}{+34.36} & \sftcell{82.37}{+32.37} \\
\midrule
\rowcolor{oursbg} \textbf{Macro visual mean ($\Delta_{\text{vis}}$)} & \sftcell{\textbf{45.43}}{\textbf{+9.03}} & \sftcell{44.70}{+7.61} & \sftcell{44.15}{+7.65} & \sftcell{49.92}{\textbf{+14.07}} & \sftcell{\textbf{50.15}}{+13.54} & \sftcell{48.69}{+11.22} & \sftcell{\textbf{52.23}}{\textbf{+17.60}} & \sftcell{51.50}{+14.02} & \sftcell{50.90}{+12.82} \\
\bottomrule
\end{tabularx}
\end{table}

\subsection{POPE Calibration ($9{,}000$ Questions)}
\label{app:pope_calibration}

Table~\ref{tab:app_pope_splits} tests object hallucination on all $9{,}000$ POPE questions ($3{,}000$ each for the Random, Popular, and Adversarial splits) with \texttt{Qwen3.5-27B} without its native vision encoder at layer~21, under five control conditions and three linear-map text corpora.
Let $m(x) = \log P(\text{Yes} \mid x, q) - \log P(\text{No} \mid x, q)$ be the yes-no log-odds, $m_{\text{text}}$ its value at the pure-text centroid, and $m_{\text{vis}}$ its value at the transported visual centroid. We report the yes-no log-odds relative to the text centroid, $m(x) - m_{\text{text}}$, and relative to the visual centroid, $m(x) - m_{\text{vis}}$.
Moving the linear-map corpus from $6{,}000$ COCO captions to $6{,}000$ Wikipedia sentences shifts $\E[m_{\text{text}}]$ by $+1.46\text{ to }+1.89$ logits, while aligned expectations stay within $[-3.02, -2.82]$, depressing the uncalibrated threshold-zero F1 of the log-odds relative to the text centroid.
However, the threshold-free AUROC of the log-odds relative to the text centroid ($89.30\text{--}90.68\%$ on non-visual generic corpora vs.\ $91.05\text{--}91.62\%$ on COCO captions) and label-free calibration (with mismatched inputs and with the median) remove this additive shift without touching test labels, so linear maps fitted on non-visual web and encyclopedic corpora keep $97.8\text{--}99.4\%$ of the COCO-caption linear map's score.

\begin{table}[!htb]
\centering
\caption{\textbf{Complete label-free POPE calibration ($9{,}000$ questions) and split-level breakdown on \texttt{Qwen3.5-27B} without its native vision encoder (layer~21, $K{=}64$).}
All aligned rows exceed mismatched controls (margin McNemar $p{\le}1.2{\times}10^{-123}$; greedy $p{\le}5.73{\times}10^{-107}$). Both encoder blocks evaluate the three linear-map text corpora ($6{,}000$ sentences each) at $K{=}64$ (\texttt{Qwen3-14B} layer~13 reference for \texttt{OpenVision-2-L}; \texttt{Llama-3.2-3B-Instruct} layer~9 reference for \texttt{DINOv3-L}). Log-odds are yes-no log-odds relative to the stated centroid. $^\dagger$Uncalibrated F1 relative to the text centroid drops solely from a constant $+1.46\text{--}1.89$ logit shift in $\E[m_{\text{text}}]$.}
\label{tab:app_pope_splits}
\fontsize{8}{9.5}\selectfont
\renewcommand{\arraystretch}{1.04}
\setlength{\tabcolsep}{2.4pt}
\providecommand{\tabhead}[2][c]{\begin{tabular}[b]{@{}#1@{}}#2\end{tabular}}
\begin{tabularx}{\textwidth}{@{}>{\raggedright\arraybackslash}Xrrrrrrr@{}}
\toprule
Linear-Map Corpus & \tabhead[r]{Raw\\AUC} & \tabhead[r]{Log-Odds vs.\\Text Centroid\\AUC (Mismatched)} & \tabhead[r]{Log-Odds vs.\\Text Centroid\\F1} & \tabhead[r]{Log-Odds vs.\\Visual Centroid\\F1} & \tabhead[r]{Calibrated with\\Mismatched Inputs\\F1 (Mismatched)} & \tabhead[r]{Calibrated with\\the Median\\(Mismatched)} & \tabhead[r]{Random / Popular /\\Adversarial (Calibrated\\with the Median)} \\
\midrule
\multicolumn{8}{@{}l}{\emph{\texttt{OpenVision-2-L} (\texttt{Qwen3-14B} layer~13 reference)}} \\
COCO captions & 90.77 & \textbf{91.62} (55.85) & \textbf{80.70} & \textbf{77.91} & \textbf{81.29} (49.15) & \textbf{82.90} (53.71) & 87.73 / 85.07 / 77.87 \\
\rowcolor{oursbg} \textbf{FineWeb web text} & \textbf{90.17} & \textbf{90.68} (55.27) & 64.24$^\dagger$ & 72.74 & \textbf{79.89} (50.30) & \textbf{82.00} (53.62) & 86.53 / 83.60 / 76.93 \\
Wikipedia articles & 89.51 & 89.84 (55.67) & 53.55$^\dagger$ & 68.74 & 79.73 (51.44) & 81.24 (53.78) & 85.20 / 82.93 / 76.33 \\
\midrule
\multicolumn{8}{@{}l}{\emph{\texttt{DINOv3-L} (\texttt{Llama-3.2-3B-Instruct} layer~9 reference)}} \\
COCO captions & 90.13 & \textbf{91.05} (55.72) & \textbf{79.72} & \textbf{77.92} & \textbf{80.75} (49.57) & \textbf{82.62} (53.36) & 87.07 / 84.33 / 77.00 \\
\rowcolor{oursbg} \textbf{FineWeb web text} & \textbf{88.66} & \textbf{89.41} (54.88) & 59.64$^\dagger$ & 73.06 & \textbf{79.51} (50.73) & \textbf{81.00} (53.04) & 85.53 / 82.80 / 75.20 \\
Wikipedia articles & 88.65 & 89.30 (55.00) & 49.22$^\dagger$ & 70.88 & 79.01 (51.50) & 80.78 (53.27) & 85.80 / 82.40 / 74.87 \\
\bottomrule
\end{tabularx}
\end{table}

\subsection{Token Transport and Negative Bank}
\label{app:ot_neg_factorial}

Table~\ref{tab:app_ot_neg_2x2} gives the $2{\times}2$ ablation of App.~\ref{app:detailed_main}, which crosses token-level unbalanced Sinkhorn optimal transport ($\mathcal{L}_{\text{tok}}$) with the size of an external text-negative bank ($K_{\text{neg}} \in \{0, 256\}$).
All four configurations align \texttt{DINOv3-B/16} on $6\text{k}$ pairs with the five-term weighted objective without $\mathcal{L}_{\text{geom}}$ (full pairing, $k{=}4$).
One randomized, anonymized pool scores them on \texttt{OLMo-3-7B} layer~11 and \texttt{Qwen3-8B} layer~12 ($N{=}1{,}200$ aligned items over $600$ unique image clusters).
Token optimal transport has a significant main effect on DeepSeek groundedness ($\ge 1$: $+1.50$\,pp, $p{=}.0376$; mean score: $+0.0258$ [$+0.026$], $p{=}.0095$), whereas external negatives alone have a null main effect ($-0.42$\,pp, $p{=}.493$) and the $\text{OT}\times K_{\text{neg}}$ interaction is null ($\text{DiD} = -0.83$\,pp, $p{=}.471$).

\begin{table}[!htb]
\centering
\caption{\textbf{Balanced $2{\times}2$ factorial ablation ($\text{Token OT} \times K_{\text{neg}}$) on \texttt{DINOv3-B/16} ($6\text{k}$ pairs, $N{=}1{,}200$ pooled across \texttt{OLMo-3-7B} + \texttt{Qwen3-8B}, \textbf{DeepSeek-V4.1-Flash} blind judge).}
Image-ID clustered $p$-values ($600$ clusters, $B{=}10{,}000$) confirm a significant main effect of token-level unbalanced OT (Sinkhorn) and a null interaction ($\text{DiD}$).}
\label{tab:app_ot_neg_2x2}
\fontsize{8}{9.5}\selectfont
\renewcommand{\arraystretch}{1.04}
\setlength{\tabcolsep}{2.8pt}
\providecommand{\tabhead}[2][c]{\begin{tabular}[b]{@{}#1@{}}#2\end{tabular}}
\begin{tabularx}{\textwidth}{@{}l>{\hsize=1.18\hsize\raggedright\arraybackslash}Xrrr>{\hsize=0.82\hsize\raggedright\arraybackslash}X@{}}
\toprule
Factor / Contrast & Configuration & \tabhead[r]{DeepSeek\\$\ge 1$ (\%)} & \tabhead[r]{DeepSeek\\$=2$ (\%)} & \tabhead[r]{DeepSeek\\Mean Score} & \tabhead[l]{Clustered\\$p$-Value} \\
\midrule
No token OT, $K_{\text{neg}}{=}0$ & Global loss alone ($\mathcal{L}_{\text{glob}}$) & 79.75 & 18.17 & 0.9792 & -- \\
No token OT, $K_{\text{neg}}{=}256$ & Global loss alone ($\mathcal{L}_{\text{glob}}$) & 79.75 & 17.17 & 0.9692 & -- \\
\rowcolor{oursbg} Token OT, $K_{\text{neg}}{=}0$ & \textbf{Global + token-level unbalanced OT (Sinkhorn, $+\mathcal{L}_{\text{tok}}$)} & \textbf{81.67} & \textbf{18.92} & \textbf{1.0058} & -- \\
Token OT, $K_{\text{neg}}{=}256$ & Global + token-level unbalanced OT (Sinkhorn, $+\mathcal{L}_{\text{tok}}$) & 80.83 & 18.58 & 0.9942 & -- \\
\midrule
\rowcolor{oursbg} \textbf{Main Effect (OT)} & $\tfrac{1}{2}[(\text{OT},0{-}\text{No},0)+(\text{OT},256{-}\text{No},256)]$ & \textbf{$+1.50$\,pp} & $+1.08$\,pp & \textbf{$+0.0258$} ($+0.026$) & \textbf{$.0376^*$ ($\ge 1$) / $.0095^*$ (mean)} \\
Main Effect ($K_{\text{neg}}$) & $\tfrac{1}{2}[(\text{No},256{-}\text{No},0)+(\text{OT},256{-}\text{OT},0)]$ & $-0.42$\,pp & $-0.67$\,pp & $-0.0108$ & $.493$ ($\ge 1$) / $.174$ (mean) \\
Interaction ($\text{DiD}$) & $(\text{OT},256{-}\text{OT},0)-(\text{No},256{-}\text{No},0)$ & $-0.83$\,pp & $+0.67$\,pp & $-0.0017$ & $.471$ ($\ge 1$) / $.911$ (mean) \\
\bottomrule
\end{tabularx}
\end{table}

\subsection{Five-Term Weighted Objective}
\label{app:weighted_five_term}

We compare the ($1{:}1{:}1$) training objective of Eq.~\eqref{eq:total_objective} (with the Gaussian KL divergence between covariances) with a five-term weighted heuristic. It replaces $\mathcal{L}_{\text{geom}}$ with penalties that push the shared subspace toward a high variance share ($\eta_{\text{target}}{=}0.95$):
\begin{align}
\mathcal{L}_\eta &= \bigl(\hat{\eta} - \eta_{\text{target}}\bigr)^2,
\qquad
\mathcal{L}_{\text{decorr}} = \frac{1}{d_s d_p}\Bigl\|\frac{Z_s^\top Z_p}{BK}\Bigr\|_F^2
+ \frac{1}{d_s}\sum_{j=1}^{d_s}\max\bigl(0,\, 1 - \mathrm{std}(H_{s,:,j})\bigr)
+ \frac{1}{d_s}\sum_{i \neq j}\bigl[\Cov(H_s)\bigr]_{ij}^2, \\
\mathcal{L}_{\text{iso-bet}} &= \Bigl\|L - \frac{1}{\sqrt{r}} R\Bigr\|_F^2,
\qquad
\mathcal{L}_{\text{cap}} = \left[\frac{\max(0,\, v - v^*)}{v^*}\right]^2, \\
\mathcal{L}_{\text{dir}} &= \frac{1}{BK}\sum_{b,k}\bigl(1 - \cos(H_{b,k}\,\sg(Q_{:,:d_s}),\, H^{(0)}_{b,k}\,\sg(Q_{:,:d_s}))\bigr),
\end{align}
where $\hat{\eta} = e_s / (e_s + e_p + 10^{-8})$ is the shared variance fraction, $L L^\top$ the regularized Helmert batch Gram matrix with polar factor $R$, and $v^* = 0.4653$ the empirical threshold of the patch angular-diversity penalty.
Table~\ref{tab:recipe_ablation_weighted} compares the training objectives on \texttt{DINOv3-L/16} with the \texttt{Qwen3-14B} layer-13 reference; its Panel~B evaluates all dense probes on the rotated basis $[H_s, H_p]$ for all three objectives.
The ($1{:}1{:}1$) objective outperforms the five-term objective on all six LLMs ($+2.08/{+}1.81$\,pp GLM, $p{\le}.0023$).
It lowers the condition number $\kappa$ from $418{,}007$ to $308.9$ ($1{,}353\times$) and prevents the collapse of the variance fraction in $H_p$, which falls to $6.4\%$ under $\eta_{\text{target}}{=}0.95$.
It is also better on $5/5$ ProbeBench tasks on $H_p$ and reduces the zero-shot correspondence loss $19\times$ on SPair-71k and $109\times$ on NAVI~3D ($109.2\times$ before rounding).
Removing $\mathcal{L}_{\text{geom}}$ at the full $109.6\text{k}$ scale ($1{:}0{:}1$ vs.\ $1{:}1{:}1$ on \texttt{DINOv3-L/16}, Table~\ref{tab:app_loss_2x2}) keeps unrotated $[H_s, H_p] Q^\top$ near parity on NYUv2 normals ($19.63^\circ$) and depth ($0.3637$\,m), with $\kappa{=}403$ vs.\ $309$ and effective rank $320.1$ vs.\ $348.5$. It still inflates the covariance KL divergence $13.9\times$, full MSE $1.52\times$ ($0.0725{\to}0.1099$), private $H_p$ MSE $1.62\times$ ($0.00136{\to}0.00221$), and metric distortion $d_{\text{MSA}}$ $1.37\text{--}1.49\times$ ($0.0158$ patch, $0.0586$ pooled).
In one randomized, anonymized pool per language model for both judges ($36{,}000$ paired rows, $\text{QWK}{=}0.867$), omitting $\mathcal{L}_{\text{geom}}$ changes neither judge significantly on aligned inputs (GLM $87.39/23.44$ vs.\ $86.92/22.78$, $p{=}.353/.204$; DeepSeek $86.11/18.14$ vs.\ $85.47/18.50$, $p{=}.148/.475$), and Section~\ref{sec:ablations} uses this pool for its dual-judge $\mathcal{L}_{\text{geom}}$ claim.
A separate judge pool also scored the same two \texttt{DINOv3-L} models ($3{,}600$ aligned--mismatched pairs, or $7{,}200$ rows per judge, $\text{QWK}{=}0.865$; Table~\ref{tab:app_full_inventory}). In that pool, omitting $\mathcal{L}_{\text{geom}}$ raises aligned $\ge 1$ by $+1.03$\,pp GLM ($p{=}.065$) and $+1.19$\,pp DeepSeek ($p{=}.015$), while it raises mismatched-input $\ge 1$ drift by $+1.33$\,pp GLM ($p{=}.0002$) and $+0.94$\,pp DeepSeek ($p{=}.0022$), leaving net $\text{matched}{-}\text{mismatched}$ $\ge 1$ tied ($p{=}.661/.668$). On $=2$, pooled GLM rises $+2.19$\,pp ($p{=}.0024$) while DeepSeek ties at $-0.31$\,pp ($p{=}.581$), and \texttt{Qwen3.5-27B} drops by $3.67$\,pp GLM $=2$ ($p{=}.0322$).

\begin{table}[!htb]
\centering
\caption{\textbf{Controlled training-objective ablation on \texttt{DINOv3-L/16} (reference: \texttt{Qwen3-14B} layer~13, $\text{seed}{=}42$): ($1{:}1{:}1$) training objective with covariance KL divergence versus five-term weighted auxiliary regularization.}
\emph{Panel~A:} Six-LLM vision grounding ($N{=}3{,}600$ aligned items/configuration) and held-out spectral conditioning ($\hat{\eta}$, condition number $\kappa$, effective rank). The $1{:}1{:}1$ objective outperforms five-term weighted regularization across all $6/6$ LLMs ($+2.08/{+}1.81$\,pp GLM, $p{\le}.0023$) while reducing $\kappa$ by $1{,}353\times$.
\emph{Panel~B:} Five-task ProbeBench comparison across $H_{\text{full}}$, $H_p$, and $H_s$. All Panel~B dense probes are evaluated on the matched rotated basis $[H_s, H_p]$ across all three objectives (distinct from unrotated $[H_s, H_p] Q^\top$ NYUv2 coordinates in Table~\ref{tab:vitl_pareto}). Concentrating $93.6\%$ of variance in $H_s$ collapses private-subspace $H_p$ probes across all $5/5$ tasks and severely degrades zero-shot correspondence ($-4.49$\,pp SPair-71k, $-1.69$\,pp NAVI~3D). Here $^\dagger$denotes unnormalized four-layer convolutional decoder probes benefiting from variance concentration in $H_s$.}
\label{tab:recipe_ablation_weighted}
\fontsize{8}{9.5}\selectfont
\renewcommand{\arraystretch}{1.04}
\setlength{\tabcolsep}{2.4pt}
\providecommand{\tabhead}[2][c]{\begin{tabular}[b]{@{}#1@{}}#2\end{tabular}}
\begin{tabularx}{\textwidth}{@{}>{\hsize=1.12\hsize\raggedright\arraybackslash}Xrrrrrr>{\hsize=0.88\hsize\raggedright\arraybackslash}X@{}}
\toprule
\multicolumn{8}{@{}l}{\emph{Panel A: Six-LLM Vision Grounding ($N{=}3{,}600$ matched) and Held-Out Spectral Conditioning (\texttt{DINOv3-L/16}, reference layer~13)}} \\
Training Objective ($k$) & \tabhead[r]{Variance Fraction\\in $H_s$, $\hat{\eta}$} & \tabhead[r]{Condition\\$\kappa\downarrow$} & \tabhead[r]{Effective\\Rank$\uparrow$} & \tabhead[r]{GLM\\($\ge 1/{=}2$)} & \tabhead[r]{DeepSeek\\($\ge 1/{=}2$)} & \tabhead[r]{Two-Judge\\Mean} & Contrast vs.\ Frozen $k{=}0$ \\
\midrule
\rowcolor{oursbg} \textbf{$1{:}1{:}1$ ($k{=}4$, Ours)} & \textbf{0.574} & \textbf{308.9} & \textbf{217.6} & \textbf{86.69 / 22.75} & \textbf{85.44 / 21.56} & \textbf{86.07 / 22.15} & $+1.61/{+}1.61$\,pp$^*$ ($6/6$ LLMs$+$) \\
\emph{Five-Term Weighted ($k{=}4$)} & \emph{0.936} & \emph{418,007} & \emph{88.1} & \emph{84.61 / 20.94} & \emph{83.11 / 19.78} & \emph{83.86 / 20.36} & Ties $k{=}0$ ($-0.47$\,pp, $p{=}.49$) \\
Frozen Linear-Map Reference ($k{=}0$) & 0.554 & 463.9 & 235.9 & 85.08 / 21.14 & 83.42 / 19.72 & 84.25 / 20.43 & Baseline reference \\
\bottomrule
\end{tabularx}

\vspace{6pt}
\begin{tabularx}{\textwidth}{@{}>{\hsize=1.05\hsize\raggedright\arraybackslash}Xlrrrrr>{\hsize=0.95\hsize\raggedright\arraybackslash}X@{}}
\toprule
\multicolumn{8}{@{}l}{\emph{Panel B: Five-Task ProbeBench Comparison on Matched Rotated Basis $[H_s, H_p]$ (\texttt{DINOv3-L/16}, reference layer~13)}} \\
Training Objective & \tabhead[l]{Subspace\\($D$)} & \tabhead[r]{SPair-71k\\@0.10$\uparrow$} & \tabhead[r]{NAVI\\R@25$\uparrow$} & \tabhead[r]{ADE20K\\mIoU$\uparrow$} & \tabhead[r]{NYUv2 Depth\\RMSE$\downarrow$ ($\delta_1\uparrow$)} & \tabhead[r]{NYUv2 Normals\\Error$^\circ\downarrow$ ($<22.5^\circ$)} & Key Diagnostic \\
\midrule
\rowcolor{oursbg} \textbf{$1{:}1{:}1$ ($k{=}4$, Ours)} & $H_{\text{full}}$ ($1024$) & \textbf{56.77} & \textbf{54.02} & \textbf{53.54} & 0.3642 (93.00\%) & 19.99$^\circ$ (67.24\%) & $19\times$/$109\times$ less correspondence loss \\
\rowcolor{oursbg} \textbf{$1{:}1{:}1$ ($k{=}4$, Ours)} & $H_p$ ($512$) & \textbf{56.78} & \textbf{54.54} & \textbf{51.45} & \textbf{0.3988} (\textbf{90.26\%}) & \textbf{19.41$^\circ$} (\textbf{68.85\%}) & Outperforms 5-Term $H_p$ ($5/5$) \\
$1{:}1{:}1$ ($k{=}4$, Ours) & $H_s$ ($512$) & 51.88 & 51.97 & 52.60 & 0.3909 (91.50\%) & 21.63$^\circ$ (62.90\%) & Balanced $H_s/H_p$ spectrum \\
\midrule
\emph{Five-Term Weighted ($k{=}4$)} & $H_{\text{full}}$ ($1024$) & \emph{52.29} & \emph{52.33} & 53.48 & 0.3589 (93.27\%)$^\dagger$ & 19.54$^\circ$ (68.52\%)$^\dagger$ & $-4.49$\,pp SPair-71k, $-1.69$\,pp NAVI \\
\emph{Five-Term Weighted ($k{=}4$)} & $H_p$ ($512$) & \emph{50.58} & 54.15 & \emph{47.38} & \emph{0.4797 (83.82\%)} & \emph{20.43$^\circ$ (66.15\%)} & \textbf{Severe $H_p$ collapse} ($6.4\%$ variance fraction) \\
\emph{Five-Term Weighted ($k{=}4$)} & $H_s$ ($512$) & 51.35 & 51.32 & 52.44 & 0.3775 (92.47\%)$^\dagger$ & 20.87$^\circ$ (64.94\%)$^\dagger$ & $93.6\%$ variance fraction in $H_s$ \\
\bottomrule
\end{tabularx}
\end{table}

\subsection{Comparison of Paradigms}

Table~\ref{tab:related_comparison} compares the paradigms discussed in Section~\ref{sec:related}.
\label{app:related_table}

\begin{table}[p]
\centering
\rotatebox{90}{\begin{minipage}{\textheight}
\caption{\textbf{Structured capability comparison across multimodal representation alignment, unified encoders, and brain-decoding paradigms.}
Language-Native representation learning uniquely combines zero-pair pure-text transport across $3\text{B}\text{--}284\text{B}$, looped-MoE, and non-autoregressive language models with $1024\text{px}$ caption and image generation without decoded text. It also pairs orthogonal private-subspace geometry preservation with coverage across vision, audio, video, 7T human fMRI, and continuous time series.}
\label{tab:related_comparison}
\fontsize{8}{9.5}\selectfont
\renewcommand{\arraystretch}{1.08}
\setlength{\tabcolsep}{3.0pt}
\providecommand{\tabhead}[2][c]{\begin{tabular}[b]{@{}#1@{}}#2\end{tabular}}
\begin{tabularx}{\linewidth}{@{}%
  >{\hsize=1.35\hsize\raggedright\arraybackslash}X%
  >{\hsize=0.95\hsize\raggedright\arraybackslash}X%
  >{\hsize=1.00\hsize\raggedright\arraybackslash}X%
  >{\hsize=0.95\hsize\raggedright\arraybackslash}X%
  >{\hsize=0.95\hsize\raggedright\arraybackslash}X%
  >{\hsize=0.90\hsize\raggedright\arraybackslash}X%
  >{\hsize=0.90\hsize\raggedright\arraybackslash}X@{}}
\toprule
Method / Paradigm & Modality Encoder & Target-LLM Pairs & \tabhead[l]{Transfer to Unseen\\Architectures} & \tabhead[l]{Caption and Image\\Generation} & \tabhead[l]{Geometry\\Preservation} & Modalities \\
\midrule
PORTAL~\citep{portal2026} & Frozen & Zero-pair pretraining + $665\text{k}$ SFT & No & No & Frozen & Vision \\
LangBridge~\citep{liao2025langbridge} & Frozen & Per-LLM adapter (transfer) & Cross-LLM transfer & No & Frozen & Vision \\
SAVERA~\citep{savera2026} & Frozen & Yes (per LLM) & No & No & Frozen & Vision \\
GeoWarP~\citep{schnaus2026geowarp} & Frozen & No (unpaired OT) & No (retrieval) & Separate generator & Frozen & Vision, Audio \\
U-JEPA~\citep{belekar2026ujepa} & Dual-tower JEPA & N/A (retrieval) & No & No & End-to-end EMA & Vision \\
Unimodal SSL$\to$CKA~\citep{mashiah2026unimodal} & Frozen & N/A (analysis) & No & No & Frozen & Vision, Audio \\
DEAL~\citep{mantri2026deal} & Frozen + steering transformer & Dense soft segmentation & No & No & High (frozen) & Vision, 3D \\
Platonic Reasoning~\citep{balestriero2026platonicreasoning} & Frozen anchor & Few-pair rotation; text-trained decoder & Via fine-tuned decoder / RAG & No & Frozen & Vision, EEG, Audio, IMU \\
Plato's Key~\citep{platoskey2026} and Master Key~\citep{balasubramanian2026masterkey} & N/A (LLM$\leftrightarrow$LLM) & Linear subspace & Yes (LLM-only) & No & N/A & Text \\
SdLIP~\citep{hou2026sdlip} & Token-axis decomposition & Yes (per LLM) & No & No & High (vision-only) & Vision \\
OmniDeBERTa~\citep{shtopko2026omnideberta} & Shared encoder ($<1\text{B}$) & End-to-end joint & Restricted to its jointly trained backbone & No & Joint retokenized & Text, Image, Speech \\
Universal Brain Model~\citep{banville2026universal} & Multi-device MAE & Linear decoding & No & No & Pretrained & 5 Brain Devices \\
Brain Perception Decoder~\citep{careil2026brainperceptiondecoder} & fMRI + modality decoders & Paired fMRI + audio--visual & No & Via modality decoders & Pretrained & fMRI $\to$ Vision, Audio, Text \\
4M-21 / OmniDiMM~\citep{bachmann2024fourm21,toskov2026omnidimm} & Discrete VQ & N/A (restricted to its jointly trained $1\text{B}$ backbone) & No & Any-to-any (from scratch) & Retokenized & 1D, 2D, 3D \\
OpenTSLM~\citep{langer2025opentslm} & Encoder + soft prompt or cross-attention & Yes (per LLM) & No & No & Unfrozen / LoRA & Time Series \\
\rowcolor{oursbg} \textbf{Language-Native (Ours)} & \textbf{Orthogonal $HQ{=}[H_s \mid H_p]$} & \textbf{Zero (pure-text $W_{\text{BW}}$)} & \textbf{Yes ($3\text{B}\text{--}284\text{B}$, looped-MoE, non-autoregressive)} & \textbf{Yes ($1024\text{px}$, without decoded text)} & \textbf{98.9\% MSA; 99.8\% time-series WQL} & \textbf{Vision, Audio, Video, fMRI, Time Series} \\
\bottomrule
\end{tabularx}
\end{minipage}}
\end{table}

\section{Layer Correspondence Across Language Models}
\label{app:layer_coupling}

To test whether the best injection depth reflects text geometry rather than encoder alignment, we fit $252$ directed text-only Bures--Wasserstein linear maps, each from one layer of \texttt{Qwen3-14B} ($40$ layers) to one layer of a frozen target language model.
The five targets come from five families: \texttt{Qwen3-8B} (dense with rotary position embedding, RoPE), \texttt{Llama-3.2-3B-Instruct} (RoPE with a different tokenizer), \texttt{SmolLM3-3B} (no position embedding, NoPE), \texttt{OLMo-3-7B} (sliding-window attention), and \texttt{Nemotron-3-Nano-4B} (Mamba-2 hybrid).
Each linear map is fitted on $6{,}000$ plain sentences with no multimodal pairs and evaluated on a held-out set for cosine similarity, centered $R^2$, and relative Frobenius covariance error $\mathrm{err}_\Sigma = \|W_{\text{BW}}^\top \Sigma_x W_{\text{BW}} - \Sigma_y\|_F / \|\Sigma_y\|_F$.

\begin{figure}[p]
  \centering
  \includegraphics[width=0.94\textwidth]{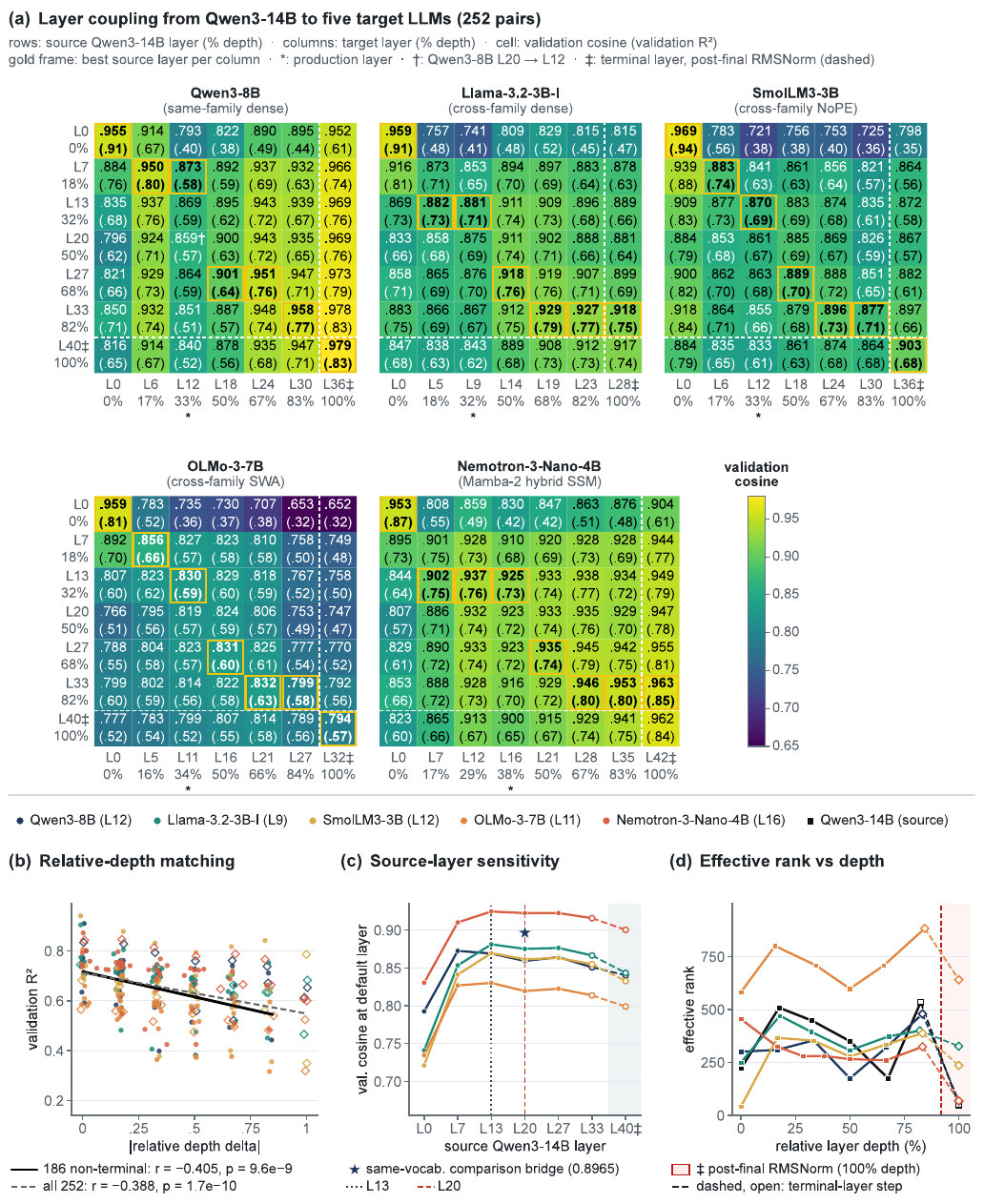}
  \caption{\textbf{Static 252-pair pure-text layer-correspondence matrix from \texttt{Qwen3-14B} across five target LLM families.}
  Held-out transport ($80/20$ split across five families) tracks the relative-depth diagonal (non-terminal $n{=}186$: $R^2_{\text{val}}$ $r{=}-0.4052$, $\rho{=}-0.3981$, $p{=}9.61{\times}10^{-9}$; $\cos_{\text{val}}$ $r{=}-0.3587$), with \texttt{Qwen3-14B} layer~13 ($\ell / L \approx 1/3$) achieving the highest mean $R^2$ ($0.6625$) across the five pre-selected target layers ($^\ast$) before terminal post-RMSNorm layers ($^\ddagger$). Panel~(a) marks the word-end-aligned \texttt{Qwen3-14B} layer~20$\to$\texttt{Qwen3-8B} layer~12 cell ($^\dagger$, $0.8592$, $n{=}62{,}327$). Panel~(c) marks the same-vocabulary comparison linear map for this pair ($\star$, $0.8965$, $n{=}70{,}325$).}
  \label{fig:app_layer_coupling}
\end{figure}

Figure~\ref{fig:app_layer_coupling} shows the depth sweep ($80/20$ split), and Table~\ref{tab:app_layer_coupling_summary} reports the six linear maps used in all experiments ($90/10$ random split, $\text{seed}{=}42$, $\lambda_{\text{rel}}{=}1.0$).
Excluding the $66$ terminal post-RMSNorm pairs ($n{=}186$) in the depth sweep, transport fidelity tracks relative depth in all five families ($r \in [-0.56, -0.32]$ per family; pooled $r = -0.4052$, $p = 9.61{\times}10^{-9}$). Across the five pre-selected target layers, source layer~13 ($\ell/L \approx 1/3$) achieves the highest mean $R^2$ ($0.6625$), while across all $186$ non-terminal pairs layer~33 averages $0.6925$ due to matched late-to-late transport.
Cross-tokenizer word-end character-offset alignment ($0.8592$, $n{=}62{,}327$) stays close to same-vocabulary alignment ($0.8965$, $n{=}70{,}325$).

For these six linear maps (Table~\ref{tab:app_layer_coupling_summary}), $\mathrm{err}_\Sigma$ lies in $[0.092, 0.155]$ on five of the six targets.
On \texttt{Qwen3-8B} under fixed $\lambda_{\text{rel}}{=}1.0$, extreme activation outliers raise $\mathrm{err}_\Sigma$ to $0.894$ per Theorem~\ref{thm:bw_transport}(a), while directional cosine ($0.8626$), centered cosine ($0.7970$), and COCO GLM groundedness ($94.7\%$) remain high.
At the five selected layers, source layer~0 reaches held-out $R^2$ $0.36$--$0.42$, layer~40 (the final post-RMSNorm input to the unembedding layer) reaches $0.52$--$0.65$, and layer~13 reaches $0.59$--$0.73$.
Among the source layers in Figure~\ref{fig:method_arch}b, layer~13 gives the highest held-out $R^2$ on each of the five targets individually, and layers~0 and~40 fall below layer~13 on every target.
The L2-normalized token effective rank of \texttt{Qwen3-14B} layer~13 is $448.0$, whereas layer~40 collapses to $50.1$; the same terminal collapse appears in \texttt{Qwen3-8B} ($67.4$ at layer~36) and \texttt{Nemotron-3-Nano-4B} ($68.5$ at layer~42) but not in \texttt{Llama-3.2-3B-Instruct}, \texttt{SmolLM3-3B}, or \texttt{OLMo-3-7B}.
On \texttt{FLUNG-8B} (App.~\ref{app:protocols}), injecting at layer~14 outperforms layer~0 by $+22.67$\,pp groundedness and $+30.00$\,pp in the share rated accurate.

\begin{table}[!htb]
\centering
\caption{\textbf{Pure-text Bures--Wasserstein linear maps used in all experiments, from the \texttt{Qwen3-14B} layer-13 reference to the six target language models ($90/10$ random token split, $\text{seed}{=}42$, $\lambda_{\text{rel}}{=}1.0$).}
$^\dagger$\texttt{Qwen3-8B} (layer~12, same-vocabulary token alignment, $n{=}70{,}325$) exhibits outlier-elevated $\mathrm{err}_\Sigma{=}0.894$ under fixed $\lambda_{\text{rel}}{=}1.0$ while keeping directional alignment high; the remaining five targets use cross-tokenizer word-end alignment ($n{=}62{,}305\text{--}62{,}327$).}
\label{tab:app_layer_coupling_summary}
\fontsize{8}{9.5}\selectfont
\renewcommand{\arraystretch}{1.05}
\setlength{\tabcolsep}{3.0pt}
\providecommand{\tabhead}[2][c]{\begin{tabular}[b]{@{}#1@{}}#2\end{tabular}}
\begin{tabularx}{\textwidth}{@{}l>{\raggedright\arraybackslash}Xclrrrr@{}}
\toprule
 & & & & \multicolumn{4}{c}{Linear Map from \texttt{Qwen3-14B} Layer 13} \\
\cmidrule(lr){5-8}
Target Frozen LLM & Architecture & \tabhead[c]{Target\\Layer} & \tabhead[l]{Token Alignment\\($n$ tokens)} & $\cos_{\text{val}}$ & $c_{\cos}$ & $R^2_{\text{val}}$ & $\mathrm{err}_\Sigma$ \\
\midrule
\texttt{Qwen3-8B}$^\dagger$ & Dense RoPE & layer 12 & Same vocabulary (70,325) & 0.8626 & 0.7970 & 0.5934 & 0.894 \\
\texttt{Llama-3.2-3B-Instruct} & Dense RoPE & layer 9 & Word-end (62,327) & 0.8798 & 0.8355 & 0.7025 & 0.105 \\
\texttt{SmolLM3-3B} & NoPE Transformer & layer 12 & Word-end (62,327) & 0.8692 & 0.8247 & 0.6895 & 0.092 \\
\texttt{OLMo-3-7B} & Sliding-window attention & layer 11 & Word-end (62,327) & 0.8313 & 0.7686 & 0.5888 & 0.155 \\
\texttt{Nemotron-3-Nano-4B} & Mamba-2 SSM hybrid & layer 16 & Word-end (62,305) & 0.9248 & 0.8574 & 0.7301 & 0.098 \\
\texttt{Qwen3.5-27B} & Gated DeltaNet hybrid & layer 21 & Word-end (62,327) & 0.9354 & 0.8180 & 0.6761 & 0.127 \\
\midrule
\rowcolor{oursbg} \textbf{Six-LLM Mean} & All six families & \tabhead[c]{Selected\\layers} & $62.3\text{k}\text{--}70.3\text{k}$ tokens & \textbf{0.8839} & \textbf{0.8168} & \textbf{0.6634} & 0.245 \\
\bottomrule
\end{tabularx}
\end{table}

\begin{table}[!htb]
\centering
\caption{\textbf{Two-hop linear probing diagnostic across four frozen frontier \texttt{ViT-L} baselines and unmodified \texttt{DINOv3-L} (mean over six target LLMs on $6{,}000$ COCO image--caption pairs, $90/10$ held-out split; $N{=}6{,}000$ image-level mean-pooled vectors, $600$ held-out images).}
Each cell stacks held-out cosine similarity / centered cosine ($\cos_{\text{val}} / c_{\cos}$, top) over centered $R^2$ / relative Frobenius covariance error ($R^2 / \mathrm{err}_\Sigma$, bottom), where $\mathrm{err}_\Sigma = \|W^\top \Sigma_x W - \Sigma_y\|_F / \|\Sigma_y\|_F$.
Hop~1 ($H^{(0)} \to T_{\text{ref}}$) and direct paired maps ($H^{(0)} \to T_{\text{tgt}}$) use $N{=}6{,}000$ image-level mean-pooled vectors ($1{,}024$ patches at $448/512\text{px}$ for the four frontier \texttt{ViT-L} rows; $196$ patches at $224\text{px}$ for \texttt{DINOv3-L}).
Pure-text Hop~2 ($W_{\text{BW}} \colon T_{\text{ref}} \to T_{\text{tgt}}$, Table~\ref{tab:app_layer_coupling_summary}) is fitted and evaluated on $62{,}305\text{--}70{,}325$ individual token-level hidden states.}
\label{tab:app_twohop_vision}
\fontsize{8}{9.5}\selectfont
\renewcommand{\arraystretch}{1.12}
\setlength{\tabcolsep}{3.0pt}
\providecommand{\tabhead}[2][c]{\begin{tabular}[b]{@{}#1@{}}#2\end{tabular}}
\providecommand{\twohopcell}[2]{\begin{tabular}[c]{@{}c@{}}#1\\#2\end{tabular}}
\begin{tabularx}{\textwidth}{@{}>{\raggedright\arraybackslash}Xcccc@{}}
\toprule
Frozen Vision Encoder & \tabhead{Hop~1 $H^{(0)}{\to}T_{\text{ref}}$ BW\\($\cos_{\text{val}} / c_{\cos}$)\\($R^2 / \mathrm{err}_\Sigma$)} & \tabhead{Hop~1 $H^{(0)}{\to}T_{\text{ref}}$ Ridge\\($\cos_{\text{val}} / c_{\cos}$)\\($R^2 / \mathrm{err}_\Sigma$)} & \tabhead{Direct $H^{(0)}{\to}T_{\text{tgt}}$ BW\\($\cos_{\text{val}} / c_{\cos}$)\\($R^2 / \mathrm{err}_\Sigma$)} & \tabhead{Direct $H^{(0)}{\to}T_{\text{tgt}}$ Ridge\\($\cos_{\text{val}} / c_{\cos}$)\\($R^2 / \mathrm{err}_\Sigma$)} \\
\midrule
\texttt{TIPSv2-L/14} ($448\text{px}$) & \twohopcell{0.8841 / 0.4438}{0.1191 / 1.1037} & \twohopcell{0.8869 / 0.4586}{0.1840 / 0.7706} & \twohopcell{0.8874 / 0.4495}{0.1856 / 0.7235} & \twohopcell{0.8914 / 0.4666}{0.2143 / 0.7350} \\
\texttt{PE-Spatial-L/14-448} ($448\text{px}$) & \twohopcell{0.8820 / 0.4247}{0.1460 / 0.8158} & \twohopcell{0.8842 / 0.4388}{0.1827 / 0.7159} & \twohopcell{0.8859 / 0.4355}{0.1755 / 0.7371} & \twohopcell{0.8894 / 0.4502}{0.2003 / 0.7395} \\
\texttt{SigLIP-2-L/16-512} ($512\text{px}$) & \twohopcell{0.8859 / 0.4547}{0.1617 / 0.8984} & \twohopcell{0.8892 / 0.4740}{0.2128 / 0.7090} & \twohopcell{0.8888 / 0.4611}{0.1915 / 0.7640} & \twohopcell{0.8933 / 0.4804}{0.2267 / 0.7309} \\
\texttt{C-RADIOv3-L} ($512\text{px}$) & \twohopcell{0.8855 / 0.4537}{0.1471 / 0.9592} & \twohopcell{0.8880 / 0.4668}{0.1973 / 0.7273} & \twohopcell{0.8897 / 0.4613}{0.2011 / 0.7111} & \twohopcell{0.8927 / 0.4736}{0.2228 / 0.7220} \\
Unmodified \texttt{DINOv3-L} ($224\text{px}$) & \twohopcell{0.8811 / 0.4234}{0.1030 / 1.1039} & \twohopcell{0.8838 / 0.4354}{0.1528 / 0.8418} & \twohopcell{0.8850 / 0.4312}{0.1664 / 0.7758} & \twohopcell{0.8894 / 0.4481}{0.2001 / 0.7371} \\
\midrule
\rowcolor{oursbg} \textbf{Token-level reference: Pure-Text Hop~2 ($W_{\text{BW}}$)} & \multicolumn{4}{p{0.64\textwidth}}{\raggedright Six-LLM mean over $62.3\text{k}\text{--}70.3\text{k}$ individual tokens (Table~\ref{tab:app_layer_coupling_summary}; different statistical unit from the $N{=}6{,}000$ image-level means above): $\cos_{\text{val}}{=}0.8839$, $c_{\cos}{=}0.8168$, $R^2{=}0.6634$, $\mathrm{err}_\Sigma{=}0.2452$ ($0.092\text{--}0.155$ on $5/6$ LLMs; $0.894$ on \texttt{Qwen3-8B} layer~12).} \\
\bottomrule
\end{tabularx}
\end{table}

\section{Extended Results}
\label{app:extended_results}

\subsection{Two-Alternative Forced-Choice Accuracy}
\label{app:pid}

Table~\ref{tab:app_pid} reports two-alternative forced-choice (2AFC) accuracy for every configuration with logged teacher-forced likelihoods.
The measure uses the same per-caption $\Delta\text{NLL}$ values as Table~\ref{tab:app_judge_free_metrics}, so it adds no new model evaluation.
On 7T fMRI, training with $k{=}4$ raises 2AFC accuracy by $\pidFmriDelta$\,pp over the projector trained on the frozen encoder ($k{=}0$) with full data and by $\pidFmriTenDelta$\,pp with $10\%$ of the data. Across the three additional target models, trained fMRI alignment reaches $86.04\%$ (\texttt{Qwen3.5-27B}), $85.46\%$ (\texttt{SmolLM3-3B}), and $89.46\%$ (\texttt{Llama-3.2-3B-Instruct}).
On audio and video, 2AFC accuracy changes by $-0.22$\,pp and $+0.11$\,pp between $k{=}0$ and $k{=}4$ ($p{=}.86$ and $p{=}.93$), while the mean $\Delta\text{NLL}$ increases.
Specifically, DeepSeek groundedness rises from $62.6\%$ to $67.4\%$ on audio and from $55.2\%$ to $58.1\%$ on video; audio 2AFC stays at $68.7\%$ vs.\ $68.4\%$ (n.s.) and video near $81\%$, with teacher-forced $\Delta\text{NLL}$ increasing from $+0.16$ to $+0.19$ and $+0.58$ to $+0.61$ nats/token.
For both modalities, captions that both configurations discriminate correctly carry the increase in mean $\Delta\text{NLL}$ ($+0.0342$ of $+0.0286$ nats per token on audio and $+0.0252$ of $+0.0288$ on video), and captions that change from incorrect to correct or from correct to incorrect nearly cancel.
On matched $109.6\text{k}$-pair vision evaluations, trained $k{=}4$ changes 2AFC accuracy by less than $1$\,pp relative to $k{=}0$, and aligned \texttt{DINOv3-L} ($224\text{px}$, $196$ tokens) matches \texttt{C-RADIOv3-L} ($512\text{px}$, $256$ tokens, same $k{=}0$ projector) within $0.7\text{--}1.4$\,pp ($p{\ge}.057$), while \texttt{SigLIP-2-L/16} ($k{=}0$) leads on Flickr30k ($92.22\%$ vs.\ $89.06\%$, $p{=}5.0{\times}10^{-5}$).
Frontier targets do not log teacher-forced likelihoods, so Table~\ref{tab:app_pid} covers the six target language models and the fMRI panel.

\begin{table}[!htb]
\centering
\caption{\textbf{Two-alternative forced-choice (2AFC) accuracy from teacher-forced likelihoods.}
For each reference caption, the frozen target LLM scores the caption under its matched input and under a mismatched input.
2AFC accuracy is the percentage of captions with a higher likelihood under the matched input ($\Delta\text{NLL}{>}0$).
Incorrect$\to$correct / correct$\to$incorrect count paired rows that change in each direction.
$p$: two-sided sign-flip permutation over stimuli on exact integer cluster totals ($B{=}100{,}000$, seed $42$).
Last column: mean $\Delta\text{NLL}$ (nats/token), baseline $\to$ comparison configuration. All vision rows compare matched $109.6\text{k}$-pair projectors ($k{=}0$ or $k{=}4$).}
\label{tab:app_pid}
\fontsize{8}{9.5}\selectfont
\setlength{\tabcolsep}{3.0pt}
\providecommand{\tabhead}[2][c]{\begin{tabular}[b]{@{}#1@{}}#2\end{tabular}}
\begin{tabularx}{\textwidth}{@{}>{\raggedright\arraybackslash}Xrrrrrr@{}}
\toprule
Contrast & \tabhead[r]{Baseline\\2AFC (\%)} & \tabhead[r]{2AFC\\(\%)} & \tabhead[r]{$\Delta$\\(pp)} & \tabhead[r]{Incorrect$\to$correct /\\correct$\to$incorrect} & \tabhead[r]{$p$} & \tabhead[r]{Mean $\Delta\text{NLL}$\\(baseline $\to$ comparison)} \\
\midrule
\multicolumn{7}{@{}l@{}}{\emph{7T fMRI (\texttt{Qwen3-8B}, 4 subjects $\times$ 2 encoders)}} \\
\quad $k{=}0$ vs.\ post-hoc ridge & 69.83 & 68.75 & $-1.08$ & 338/364 & $.465$ & $0.132{\to}0.177$ \\
\quad $k{=}4$ vs.\ $k{=}0$ & 68.75 & 80.17 & $+11.42$ & 487/213 & $1.0{\times}10^{-5}$ & $0.177{\to}0.401$ \\
\quad $k{=}4$ ($10\%$ data) vs.\ $k{=}0$ & 68.75 & 72.92 & $+4.17$ & 468/368 & $.014$ & $0.177{\to}0.295$ \\
7T fMRI (\texttt{Qwen3.5-27B}, 8 pairs): $k{=}4$ & -- & 86.04 & -- & -- & -- & $0.356$ \\
7T fMRI (\texttt{SmolLM3-3B} / \texttt{Llama-3.2-3B-Instruct}): $k{=}4$ & -- & 85.46 / 89.46 & -- & -- & -- & $0.463$ / $0.338$ \\
Audio (Clotho, 6 LLMs): $k{=}4$ vs.\ $k{=}0$ & 68.67 & 68.44 & $-0.22$ & 124/128 & $.861$ & $0.164{\to}0.192$ \\
Video (MSR-VTT, 6 LLMs): $k{=}4$ vs.\ $k{=}0$ & 81.44 & 81.56 & $+0.11$ & 67/65 & $.932$ & $0.582{\to}0.611$ \\
\midrule
\multicolumn{7}{@{}l@{}}{\emph{Matched $109.6\text{k}$ Vision: $k{=}4$ vs.\ $k{=}0$ (6 LLMs)}} \\
\quad \texttt{OpenVision-2-L} COCO: $k{=}4$ vs.\ $k{=}0$ & 97.06 & 97.61 & $+0.56$ & 21/11 & $.122$ & $1.141{\to}1.189$ \\
\quad \texttt{OpenVision-2-L} Flickr30k: $k{=}4$ vs.\ $k{=}0$ & 93.50 & 93.61 & $+0.11$ & 26/24 & $.884$ & $0.621{\to}0.628$ \\
\quad \texttt{DINOv3-L} COCO: $k{=}4$ vs.\ $k{=}0$ & 95.17 & 95.83 & $+0.67$ & 22/10 & $.063$ & $0.946{\to}0.976$ \\
\quad \texttt{DINOv3-L} Flickr30k: $k{=}4$ vs.\ $k{=}0$ & 89.50 & 89.06 & $-0.44$ & 41/49 & $.508$ & $0.473{\to}0.482$ \\
\midrule
\multicolumn{7}{@{}l@{}}{\emph{Aligned \texttt{DINOv3-L} ($k{=}4$, $196$ tokens) vs.\ matched $109.6\text{k}$-pair $k{=}0$ \texttt{ViT-L} projectors ($256$ tokens, 6 LLMs)}} \\
\quad COCO: vs.\ \texttt{C-RADIOv3-L} ($k{=}0$) & 95.17 & 95.83 & $+0.67$ & 34/22 & $.127$ & $0.989{\to}0.976$ \\
\quad COCO: vs.\ \texttt{SigLIP-2-L/16} ($k{=}0$) & 96.50 & 95.83 & $-0.67$ & 26/38 & $.162$ & $1.095{\to}0.976$ \\
\quad Flickr30k: vs.\ \texttt{C-RADIOv3-L} ($k{=}0$) & 90.44 & 89.06 & $-1.39$ & 53/78 & $.057$ & $0.509{\to}0.482$ \\
\quad Flickr30k: vs.\ \texttt{SigLIP-2-L/16} ($k{=}0$) & 92.22 & 89.06 & $-3.17$ & 49/106 & $5.0{\times}10^{-5}$ & $0.565{\to}0.482$ \\
\bottomrule
\end{tabularx}
\end{table}

\subsection{Extended Forward-Transfer Table}
\label{app:forward_extended}

Table~\ref{tab:app_forward_extended} repeats Table~\ref{tab:forward_main} with per-target settings, additional judge-free metrics, and key frontier contrasts for each row.

\begin{table*}[!htb]
\centering
\caption{\textbf{Extended zero-pair forward transfer with per-target settings and additional judge-free metrics.}
Matched $k{=}0$ vs.\ $k{=}4$ ($1{:}1{:}1$, budget $K$; reference models: \texttt{Qwen3-14B} layer~13 and \texttt{Llama-3.2-3B-Instruct} layer~9; audio encoder: \texttt{Dasheng-0.6B}; video encoder: \texttt{V-JEPA~2.1-L}).
GLM-5.3-Flash (GLM) and DeepSeek-V4.1-Flash (DeepSeek) report groundedness / rated accurate ($\ge 1/{=}2$, \%); CIDEr-D (COCO / Flickr30k), ROUGE-L, METEOR, aligned minus mismatched BERTScore F1 (BERTScore $\Delta$), and $\Delta\text{NLL}{=}\text{NLL}_{\text{mismatched}}{-}\text{NLL}_{\text{aligned}}$ (Table~\ref{tab:app_judge_free_metrics}).
Both-judge counts (\texttt{OpenVision-2-L} / \texttt{DINOv3-L}): both judges $=2$ on aligned and $=0$ on mismatched vs.\ the reverse. Panel~B: each target is tested against its own matched mismatched-input control (\texttt{OpenVision-2-L} pooled judge-free $p{\le}2.0{\times}10^{-34}$). Panel~C: matched $109.6\text{k}$-pair projectors, mismatched CIDEr-D $\le .010/.040$; $^\dagger$\texttt{DINOv3-L} ($196$ tokens; \texttt{Llama-3.2-3B-Instruct} layer~9 reference for non-autoregressive targets; Tables~\ref{tab:vitl_pareto},~\ref{tab:app_judge_free_metrics}). \texttt{Llama-3.2-3B-Instruct} layer-9 reference on the five unseen models: $93.73/38.50$, $87.27/24.30$ ($p{\ge}.48$). \texttt{DeepSeek-V4-Flash} writes long captions: they average $25.5$ words on COCO, all open with ``The scene shows'', and CIDEr-D penalizes length mismatch ($\sigma{=}6$). Aligned and mismatched captions have the same mean length ($25.51$ vs.\ $25.51$ words).}
\label{tab:app_forward_extended}
\fontsize{8}{9.5}\selectfont
\setlength{\tabcolsep}{2.6pt}
\providecommand{\tabhead}[2][c]{\begin{tabular}[b]{@{}#1@{}}#2\end{tabular}}
\begin{tabularx}{\textwidth}{@{}>{\raggedright\arraybackslash}Xrrrrr@{}}
\toprule
\multicolumn{6}{@{}l@{}}{\emph{Panel A: Modalities where frozen encoders are weak (similarity $\Delta{=}\text{Aligned}{-}\text{Mismatched}$; $\Delta\text{NLL}{=}\text{Mismatched}{-}\text{Aligned}$)}} \\
Modality and Regime ($k{=}0$ Frozen vs.\ $k{=}4$ Trained) & \tabhead[r]{GLM\\($\ge 1/{=}2$)} & \tabhead[r]{DeepSeek\\($\ge 1/{=}2$)} & \tabhead[r]{ROUGE-L\\$\Delta$} & \tabhead[r]{METEOR\\$\Delta$} & \tabhead[r]{BERTScore $\Delta$\\/ $\Delta\text{NLL}$} \\
\midrule
7T fMRI (\texttt{Qwen3-8B}, 4 subjects $\times$ 2 encoders): Ridge & 8.67 / 0.33 & 7.42 / 0.12 & $+0.008$ & $+0.008$ & $+0.003$ / $+0.13$ \\
7T fMRI (\texttt{Qwen3-8B}): Frozen ($k{=}0$) & 9.46 / 0.54 & 7.83 / 0.42 & $+0.008$ & $+0.011$ & $+0.003$ / $+0.18$ \\
\rowcolor{oursbg} \textbf{7T fMRI (\texttt{Qwen3-8B}): Trained ($k{=}4$; $10\%$: $22.7/3.0$)} & \textbf{27.58 / 3.79} & \textbf{24.12 / 2.00} & \textbf{$+0.036$} & \textbf{$+0.039$} & \textbf{$+0.011$ / $+0.40$} \\
\rowcolor{oursbg} \textbf{7T fMRI (\texttt{Qwen3.5-27B}, 8 pairs, chat prefill): Trained ($k{=}4$)} & \textbf{34.79 / 6.75} & \textbf{28.50 / 4.96} & -- & $+0.030$ & -- / $+0.36$ \\
Audio (Clotho, 6 LLMs): Frozen ($k{=}0$) & 67.33 / 15.44 & 62.61 / 12.33 & $+0.010$ & $+0.020$ & $+0.005$ / $+0.16$ \\
\rowcolor{oursbg} \textbf{Audio (Clotho, 6 LLMs): Trained ($k{=}4$)} & \textbf{73.06 / 17.89} & \textbf{67.44 / 14.50} & \textbf{$+0.011$} & \textbf{$+0.021$} & \textbf{$+0.006$ / $+0.19$} \\
Video (MSR-VTT, 6 LLMs): Frozen ($k{=}0$) & 63.78 / 11.00 & 55.22 / 8.39 & $+0.015$ & $+0.032$ & $+0.008$ / $+0.58$ \\
\rowcolor{oursbg} \textbf{Video (MSR-VTT, 6 LLMs): Trained ($k{=}4$)} & \textbf{66.00 / 12.17} & \textbf{58.11 / 9.72} & \textbf{$+0.017$} & \textbf{$+0.037$} & \textbf{$+0.008$ / $+0.61$} \\
\bottomrule
\end{tabularx}

\vspace{6pt}
\begin{tabularx}{\textwidth}{@{}>{\hsize=1.05\hsize\raggedright\arraybackslash}Xrrrr>{\hsize=0.95\hsize\raggedright\arraybackslash}X@{}}
\toprule
\multicolumn{6}{@{}p{\textwidth}@{}}{\emph{Panel B: Frontier $30\text{B}\text{--}284\text{B}$, \texttt{Qwen4-35B-A3B} (Native Vision), and Non-Autoregressive Targets ($N{=}600$; \texttt{OpenVision-2-L} columns; vs.\ mismatched $p{\le}1.1{\times}10^{-19}$)}} \\
Frozen Target Backbone (Architecture) & \tabhead[r]{GLM\\($\ge 1/{=}2$)} & \tabhead[r]{DeepSeek\\($\ge 1/{=}2$)} & \tabhead[r]{CIDEr-D\\(COCO/Flickr30k)} & \tabhead[r]{ROUGE-L /\\BERTScore $\Delta$} & \tabhead[l]{\texttt{DINOv3-L}$^\dagger$ GLM ($\ge 1/{=}2$)\\and Key Result} \\
\midrule
\rowcolor{oursbg} \textbf{\texttt{Qwen3-32B} (Dense RoPE)} & \textbf{95.17 / 47.00} & \textbf{96.17 / 44.33} & 0.323 / 0.275 & 0.302 / $+0.027$ & 89.0/32.7; both-judge counts 204:0 / 132:0 \\
\rowcolor{oursbg} \textbf{\texttt{DeepSeek-V4-Flash} (284B mixture of experts)} & \textbf{94.00 / 44.67} & 93.67 / 41.67 & 0.068 / 0.170 & 0.275 / $+0.025$ & 84.7/26.0; MMStar coarse $+18.4$\,pp \\
\texttt{Llama-3.3-70B-FP8} (Dense, $K{=}64$) & 87.67 / 39.17 & 86.83 / 31.50 & 0.071 / 0.129 & 0.259 / $+0.022$ & 82.2/27.2; $K{=}64$ improves both encoders \\
\texttt{Nemotron-3-Nano-30B-A3B} (Mamba-2 MoE) & 87.83 / 29.33 & 84.67 / 25.33 & 0.373 / 0.291 & \textbf{0.315} / $+0.026$ & \textbf{89.2}/23.2; NoCaps $.235/.158$ \\
\texttt{Qwen4-35B-A3B} (Layer 6 DeltaNet) & 87.00 / 35.50 & 86.17 / 29.33 & 0.049 / 0.106 & 0.255 / $+0.021$ & 81.5/26.5; layer 6 $>$ 7 $+5.7$; VALOR-AVQA $70.8\%$ \\
\rowcolor{oursbg} \textbf{\texttt{FLUNG-8B} (Flow, Layer 14, $K{=}64$)} & \textbf{94.50 / 41.50} & \textbf{94.33 / 35.00} & \textbf{0.495 / 0.272} & 0.311 / $+0.025$ & 86.7/27.8; web-text linear map keeps $98.4\%$ of COCO-caption groundedness \\
\texttt{LLaDA-8B} (Diffusion, Layer 6, $K{=}64$) & 94.50 / 30.00 & 86.33 / 15.67 & 0.248 / 0.111 & 0.188 / $+0.020$ & 87.8/21.0; web-text linear map keeps $97.0\%$ of COCO-caption groundedness \\
\bottomrule
\end{tabularx}

\vspace{6pt}
\begin{tabularx}{\textwidth}{@{}>{\raggedright\arraybackslash}Xrrrrr@{}}
\toprule
\multicolumn{6}{@{}l@{}}{\emph{Panel C: Clean Natural Images, Matched $109.6\text{k}$-Pair Projectors (6-LLM Mean, $N{=}3{,}600$; $K{=}256$, $^\dagger 196$ tokens)}} \\
Vision Encoder and Regime & \tabhead[r]{GLM\\($\ge 1/{=}2$)} & \tabhead[r]{DeepSeek\\($\ge 1/{=}2$)} & \tabhead[r]{CIDEr-D\\(COCO/Flickr30k)} & \tabhead[r]{ROUGE-L /\\METEOR} & \tabhead[r]{BERTScore $\Delta$\\/ $\Delta\text{NLL}$} \\
\midrule
\texttt{OpenVision-2-L}: Frozen ($k{=}0$) & 92.58 / 34.72 & 92.25 / 35.44 & 0.168 / 0.228 & 0.279 / 0.332 & $+0.025$ / $+0.88$ \\
\rowcolor{oursbg} \textbf{\texttt{OpenVision-2-L}: Trained ($k{=}4$)} & \textbf{93.56 / 37.61} & \textbf{93.22 / 37.72} & \textbf{0.193 / 0.234} & \textbf{0.286 / 0.339} & \textbf{$+0.026$ / $+0.91$} \\
\texttt{DINOv3-L}: Frozen ($k{=}0$)$^\dagger$ & 85.08 / 21.14 & 83.42 / 19.72 & 0.117 / 0.146 & 0.253 / 0.299 & $+0.020$ / $+0.71$ \\
\rowcolor{oursbg} \textbf{\texttt{DINOv3-L}: Trained ($k{=}4$)$^\dagger$} & \textbf{86.69 / 22.75} & \textbf{85.44 / 21.56} & \textbf{0.129 / 0.157} & \textbf{0.257 / 0.304} & \textbf{$+0.021$ / $+0.73$} \\
\bottomrule
\end{tabularx}
\end{table*}

Table~\ref{tab:app_reverse_sft_extended} gives the image generation and VLM tuning results behind Figure~\ref{fig:reverse_sft}. Table~\ref{tab:app_bridge_ablation_extended} gives the \texttt{DINOv3-B} ablations on $6{,}000$ pairs and the dual-judge $109.6\text{k}$ rows with per-row effects.

\begin{table*}[!htb]
\centering
\caption{\textbf{$1024\text{px}$ image generation without decoded text (A) and $200\text{M}$ VLM SFT (B).}
\emph{A:} SigLIP-2 percentage of the native-prompt similarity improvement (aligned minus mismatched $\Delta$ over native $\Delta$), scored against captions (Text) and images (Image), on \texttt{Z-Image-Turbo} and \texttt{FLUX.3 Image Klein} (rewriter off; direct DiT conditioning: no text-encoder layers; text-encoder routes: injection at layer~4 or~12 on \texttt{FLUX.3 Image Klein}; reference models \texttt{Qwen3-14B} layer~13 and \texttt{Llama-3.2-3B-Instruct} layer~9; Tables~\ref{tab:app_flux3_full}--\ref{tab:app_zimage_full}; parentheses: Subject~05 text-encoder route, five different-vocabulary models). Each generator is evaluated against its own native and mismatched controls.
\emph{B:} \texttt{K2-Horizon-3.7B} + frozen \texttt{V-JEPA~2.1-L} (LoRA: low-rank adaptation; $37.7\text{k}$ items per checkpoint; visual mean / weighted visual mean: unweighted / item-weighted; blind mean: black-frame input; $\Delta_{\text{vis}}{=}\text{visual mean}{-}\text{blind mean}$; Share $=(\Delta_{\text{vis},t}{-}\Delta_{\text{vis},0})/(\text{visual mean}_t{-}\text{visual mean}_0)$ from each $0\text{M}$ checkpoint, \textbf{LN} $0\text{M}$: $32.8\%/{-}0.7$\,pp; five-benchmark: excluding MMStar; App.~\ref{app:vlms_in1k_joint}).}
\label{tab:app_reverse_sft_extended}
\fontsize{8}{9.5}\selectfont
\setlength{\tabcolsep}{2.4pt}
\providecommand{\tabhead}[2][c]{\begin{tabular}[b]{@{}#1@{}}#2\end{tabular}}
\begin{tabularx}{\textwidth}{@{}>{\hsize=1.05\hsize\raggedright\arraybackslash}X >{\hsize=0.65\hsize\raggedright\arraybackslash}X r r c >{\hsize=1.30\hsize\raggedright\arraybackslash}X@{}}
\toprule
\multicolumn{6}{@{}>{\raggedright\arraybackslash}p{\textwidth}@{}}{\emph{Panel A: $1024{\times}1024$ Image Generation Without Decoded Text (\texttt{Z-Image-Turbo}: $80/80$ Significant; \texttt{FLUX.3 Image Klein}: Best Entry Depth Differs by Input)}} \\
Generator / Conditioning & Route & \tabhead[r]{Text\\(\%)} & \tabhead[r]{Image\\(\%)} & \tabhead[c]{Wilcoxon $p$ /\\Text-Encoder Layers} & Key Finding \\
\midrule
\rowcolor{oursbg} \textbf{\texttt{Z-Image-Turbo}: 6 LLMs ($6/6$ significant)} & Direct DiT conditioning & \textbf{98.0--99.4} & \textbf{98.4--100.7} & $p{\le}6.32{\times}10^{-18}$ & Mean over $100$ COCO examples $98.6/99.5\%$ ($\cos_{\text{layer 35}}{\ge}0.950$) \\
\texttt{Z-Image-Turbo}: Vision (\texttt{OpenVision-2-L}/\texttt{DINOv3-L}) & Direct DiT conditioning & \textbf{77.6} / 68.4 & \textbf{107.6} / 96.5 & $p{\le}6.71{\times}10^{-18}$ & \texttt{OpenVision-2-L} exceeds the improvement of the native short-caption prompt (image) \\
\texttt{Z-Image-Turbo}: Video / Audio & Text encoder / Direct DiT conditioning & 46.4 / \textbf{46.5} & \textbf{94.4} / -- & $p{\le}4.6{\times}10^{-14}$ & MSR-VTT video (direct DiT conditioning $86.2\%$); AudioCaps \\
\texttt{Z-Image-Turbo}: 7T fMRI Mean (Subject 05) & Direct DiT conditioning (text encoder) & \textbf{25.7} (27.9) & \textbf{36.1} (\textbf{41.2}) & $p{\le}1.68{\times}10^{-6}$ & All $32/32$ NSD pairs significant; no degenerate outputs \\
\midrule
\rowcolor{oursbg} \textbf{\texttt{FLUX.3 Image Klein} A: 6 LLMs (5 Different-Vocabulary)} & \textbf{Text encoder, layer 4} & \textbf{98.0} (97.7) & 96.1 (95.9) & Text-encoder layers 4--31 & Text peak ($p{\le}1.1{\times}10^{-17}$); layer-12 route image $96.3$ \\
\rowcolor{oursbg} \textbf{\texttt{FLUX.3 Image Klein} B: 9 Sensory Cases} & \textbf{Direct DiT conditioning (8 inputs)} & \textbf{53.0} & \textbf{89.2} & \textbf{0 text-encoder layers} & \textbf{$0/54$ degenerate outputs}; best route in all sensory cases \\
\emph{\texttt{FLUX.3 Image Klein} B: 9 Sensory Cases} & \emph{Text encoder, layer 4} & \emph{29.1} & \emph{51.2} & \emph{Text-encoder layers 4--31} & \emph{Artifacts} (layer-12 route [layers 4/8 direct, 12--31] $46.7/84.6$) \\
\bottomrule
\end{tabularx}

\vspace{6pt}
{\setlength{\tabcolsep}{2.0pt}
\begin{tabularx}{\textwidth}{@{}>{\hsize=1.05\hsize\raggedright\arraybackslash}Xlrrrrr>{\hsize=0.95\hsize\raggedright\arraybackslash}X@{}}
\toprule
\multicolumn{8}{@{}l@{}}{\emph{Panel B: Downstream VLM SFT on \texttt{K2-Horizon-3.7B} + Matched Frozen \texttt{V-JEPA~2.1-L} ($N{=}37{,}706$ items per checkpoint)}} \\
Visual Front End (Input MLP + LoRA) & Budget & \tabhead[r]{Visual\\mean$\uparrow$} & \tabhead[r]{Weighted\\visual$\uparrow$} & \tabhead[r]{Blind\\mean} & \tabhead[r]{Visual\\improvement\\$\Delta_{\text{vis}}\uparrow$} & \tabhead[r]{Share$\uparrow$} & Key Contrast \\
\midrule
\rowcolor{oursbg} \textbf{LN (ours, $12\text{k}$, unrotated $H$)} & \textbf{10M} & \textbf{45.43\%} & \textbf{49.11\%} & 36.40\% & \textbf{$+9.03$\,pp} & \textbf{76.9\%} & LLaVA / LiT $+7.61/{+}7.65$\,pp \\
\rowcolor{oursbg} \textbf{LN (ours, $12\text{k}$, unrotated $H$)} & \textbf{50M} & 49.92\% & 53.12\% & \textbf{35.85\%} & \textbf{$+14.07$\,pp} & \textbf{86.2\%} & Exceeds both $200\text{M}$ baselines \\
LLaVA / LiT ($175\text{k}$ SigLIP) & 50M & \textbf{50.15}/48.69\% & \textbf{54.26}/51.73\% & 36.61/37.47\% & $+13.54/{+}11.22$ & 81.5/70.0\% & Improvements slow after $50\text{M}$ \\
\rowcolor{oursbg} \textbf{LN (ours, $12\text{k}$, unrotated $H$)} & \textbf{200M} & \textbf{52.23\%} & \textbf{55.52\%} & \textbf{34.63\%} & \textbf{$+17.60$\,pp} & \textbf{94.1\%} & \textbf{Five-benchmark $+18.94$}\,pp \\
LLaVA MLP (Raw SSL) & 200M & 51.50\% & 54.16\% & 37.48\% & $+14.02$\,pp & 78.2\% & $+4.09$\,pp black-frame drift \\
LiT MLP ($175\text{k}$ SigLIP, $14{\times}$) & 200M & 50.90\% & 54.14\% & 38.08\% & $+12.82$\,pp & 70.3\% & $+5.41$\,pp black-frame drift \\
\bottomrule
\end{tabularx}}
\end{table*}

\begin{table*}[!htb]
\centering
\caption{\textbf{Linear-map corpus generality (A) and objective ablations with $\text{CKA}^*$ (B).}
\emph{A:} \texttt{Qwen3.5-27B} layer~21 ($62.3\text{k}$ tokens, $N{=}600$; GLM/DeepSeek: GLM-5.3-Flash / DeepSeek-V4.1-Flash $\ge 1/{=}2$\,\%; POPE ($9{,}000$ questions) uses $K{=}64$ pooled tokens; each linear-map corpus has $6{,}000$ sentences, Table~\ref{tab:app_pope_splits}).
\emph{B:} Top sub-panel: $6\text{k}$ \texttt{DINOv3-B} $K_{\text{neg}}{=}0$ ablation ($1{,}200$ DeepSeek ratings in one pooled evaluation; validation KL; $H_s$ effective rank $\exp(\text{spectral entropy})$). Middle sub-panel: $6\text{k}$ \texttt{DINOv3-B} spherical centered kernel alignment ($\text{CKA}^*$, $r_y{=}0.4918$) diagnostics (judged in a separate pool). Bottom sub-panel: $109.6\text{k}$ \texttt{DINOv3-L} $1{:}1{:}1$ vs.\ $1{:}0{:}1$ (without $\mathcal{L}_{\text{geom}}$; $\kappa$: condition number; patch Metric Similarity Analysis distortion $d_{\text{MSA}}$; App.~\ref{app:weighted_five_term}).}
\label{tab:app_bridge_ablation_extended}
\fontsize{8}{9.5}\selectfont
\setlength{\tabcolsep}{3.0pt}
\providecommand{\tabhead}[2][c]{\begin{tabular}[b]{@{}#1@{}}#2\end{tabular}}
\begin{tabularx}{\textwidth}{@{}>{\raggedright\arraybackslash}Xrrrrrr@{}}
\toprule
\multicolumn{7}{@{}>{\raggedright\arraybackslash}p{\textwidth}@{}}{\emph{Panel A: Generic Text Corpora for the Linear Map on \texttt{Qwen3.5-27B} Layer 21 ($N{=}600$ + POPE AUROC on $9{,}000$ Questions; \texttt{OpenVision-2-L} with Qwen3-14B Layer 13, \texttt{DINOv3-L} with Llama-3.2-3B-Instruct Layer 9)}} \\
Linear-Map Corpus & \tabhead[r]{\texttt{OpenVision-2-L}\\GLM} & \tabhead[r]{\texttt{OpenVision-2-L}\\DeepSeek} & \tabhead[r]{\texttt{OpenVision-2-L}\\POPE} & \tabhead[r]{\texttt{DINOv3-L}\\GLM} & \tabhead[r]{\texttt{DINOv3-L}\\DeepSeek} & \tabhead[r]{\texttt{DINOv3-L}\\POPE AUROC} \\
\midrule
COCO captions & 96.17 / 52.50 & 96.17 / 53.67 & \textbf{91.62} & 92.00 / 34.17 & 90.17 / 32.83 & \textbf{91.05} \\
\rowcolor{oursbg} \textbf{FineWeb web text} & \textbf{96.17 / 52.17} & \textbf{95.83 / 51.50} & 90.68 & \textbf{89.33 / 33.50} & \textbf{88.83 / 31.50} & 89.41 \\
Wikipedia articles & 95.00 / 50.17 & 94.17 / 49.33 & 89.84 & 87.50 / 33.33 & 88.17 / 30.33 & 89.30 \\
\bottomrule
\end{tabularx}

\vspace{6pt}
\begin{tabularx}{\textwidth}{@{}lrrrrr>{\raggedright\arraybackslash}X@{}}
\toprule
\multicolumn{7}{@{}l@{}}{\emph{Panel B: Objective Ablations and Subspace Diagnostics ($6\text{k}$-Pair \texttt{DINOv3-B} and $109.6\text{k}$ \texttt{DINOv3-L})}} \\
Configuration & \tabhead[r]{$H_s$ Effective\\Rank} & \tabhead[r]{Validation\\KL} & \tabhead[r]{$H_p$\\MSE} & \tabhead[r]{DeepSeek\\($\ge 1/{=}2$)} & \tabhead[r]{$\text{CKA}^*$\\($H_s/H_p$)} & Key Effect \\
\midrule
\multicolumn{7}{@{}l@{}}{\emph{$6\text{k}$ \texttt{DINOv3-B} ($K_{\text{neg}}{=}0$, single pooled evaluation)}} \\
\rowcolor{oursbg} \textbf{Ours ($1{:}1{:}1$, $K_{\text{neg}}{=}0$)} & \textbf{130.5} & \textbf{0.0080} & \textbf{0.0055} & \textbf{81.1 / 18.6} & -- & Best trade-off; CIDEr-D $0.143$ \\
without $\mathcal{L}_{\text{geom}}$ ($1{:}0{:}1$, $K_{\text{neg}}{=}0$) & 103.1 & 0.0691 & 0.0084 & 78.5 / 18.5 & -- & $-2.58$\,pp DeepSeek ($p{=}.0082$), $8.6{\times}$ KL \\
\midrule
\multicolumn{7}{@{}l@{}}{\emph{$6\text{k}$ \texttt{DINOv3-B}, spherical $\text{CKA}^*$ diagnostics}} \\
$1{:}1{:}1$, $K_{\text{neg}}{=}256$ & 131.7 & 0.0075 & 0.0056 & -- & \textbf{.711 / .138} & $5.15{\times}$ $\text{CKA}^*$ ratio ($H_s$ vs.\ $H_p$) \\
$1{:}1{:}1{:}1$ (no $\tfrac{1}{2}$), $K_{\text{neg}}{=}256$ & 117.9 & 0.0176 & 0.0111 & -- & .756 / .153 & $2.0{\times}$ MSE, $2.3{\times}$ KL vs.\ $1{:}1{:}1$ \\
Patch-OT (5-term, $K_{\text{neg}}{=}0$) & 21.0 & 0.1416 & 0.0199 & -- & .688 / .084 & Rank collapse ($21.0$ vs.\ $131.7$) \\
Frozen ($k{=}0$) & 172.4 & 0.0000 & 0.0000 & -- & .633 / .104 & Full $\text{CKA}^*$ $0.6168$ \\
\midrule
\multicolumn{7}{@{}l@{}}{\emph{$109.6\text{k}$ \texttt{DINOv3-L}, single-variable $\mathcal{L}_{\text{geom}}$ ablation (one randomized, anonymized pool per language model for both judges)}} \\
\rowcolor{oursbg} \textbf{Ours ($1{:}1{:}1$, effective rank $348.5$)} & \textbf{217.6} & \textbf{0.0029} & \textbf{0.0014} & 85.5 / \textbf{18.5} & -- & $\kappa{=}309$; patch $d_{\text{MSA}}{=}0.0109$; GLM $86.9/22.8$ \\
without $\mathcal{L}_{\text{geom}}$ ($1{:}0{:}1$, effective rank $320.1$) & 198.1 & 0.0396 & 0.0022 & 86.1 / 18.1 & -- & $13.9{\times}$ KL, $1.52/1.62{\times}$ full/$H_p$ MSE, $1.45{\times}$ $d_{\text{MSA}}$; GLM $87.4/23.4$ ($p{\ge}.20$) \\
\bottomrule
\end{tabularx}
\end{table*}

\paragraph{Sensitivity to $k$ and $d_s$.}
We vary one setting at a time around the default settings ($k{=}4$, $d_s{=}d/2$) with $6\text{k}$ \texttt{DINOv3-B} pairs and seed~$42$: $k{\in}\{1,2,4,8\}$ at $d_s/d{=}0.50$, and $d_s/d{\in}\{0.25,0.50,0.75\}$ at $k{=}4$.
Table~\ref{tab:app_k_ds_sensitivity} reports pooled zero-pair CIDEr-D on \texttt{OLMo-3-7B} layer~11 and \texttt{Qwen3-8B} layer~12 together with held-out geometry (covariance KL divergence, $H_p$ relative MSE, normalized $H_s$ effective rank) and full-feature / subspace SPair-71k correspondence accuracy (unmodified \texttt{DINOv3-B}: $52.31\%$).
Across $k{\in}\{1,2,4,8\}$, all CIDEr-D confidence intervals overlap.
Geometry separates the settings: $H_p$ relative MSE remains small through $k{=}4$ ($0.0018 \to 0.0030 \to 0.0054$) and rises $2.3{\times}$ at $k{=}8$ ($0.0125$).
Across $d_s/d{\in}\{0.25,0.50,0.75\}$, full-feature SPair-71k peaks at the default $d_s/d{=}0.50$ ($51.59\%$ vs.\ $50.83\%$ at $0.25$ and $50.78\%$ at $0.75$): allocating $75\%$ to $H_s$ starves $H_p$ ($41.38\%$ vs.\ $44.29\%$), whereas allocating $25\%$ collapses $H_s$ ($38.20\%$ vs.\ $50.56\%$).
At the default $d_s/d{=}0.50$, this $6\text{k}$-pair \texttt{DINOv3-B} model ranks $H_s$ above $H_p$ on SPair-71k ($50.56\%$ vs.\ $44.29\%$, with $H_s{=}HQ_{:,:d_s}$ and $H_p{=}HQ_{:,d_s:}$), the reverse of the $109.6\text{k}$ \texttt{DINOv3-L} models in Table~\ref{tab:vitl_pareto} ($56.78\%$ vs.\ $51.88\%$).
The default $(k{=}4, d_s{=}d/2)$ thus keeps zero-pair captioning stable and gives the best full-feature correspondence without private-subspace drift.

\begin{table*}[!htb]
\centering
\caption{\textbf{Sensitivity to the number of fine-tuned blocks $k$ and the shared-subspace fraction $d_s/d$ on $6\text{k}$ \texttt{DINOv3-B}.}
Pooled zero-pair CIDEr-D ($\times 100$, COCO $+$ Flickr30k, $N{=}600$) with $95\%$ bootstrap intervals (mismatched controls: $2.79\text{--}3.10$ on \texttt{OLMo-3-7B}, $2.19\text{--}2.75$ on \texttt{Qwen3-8B}), held-out covariance KL divergence ($N{=}1{,}000$), private-subspace $H_p$ relative MSE, normalized effective rank $r_{\text{eff}}(H_s)/d_s$, and SPair-71k PCK@0.10 (unmodified \texttt{DINOv3-B}: $52.31\%$). Each sweep includes its own independent default run ($k{=}4, d_s/d{=}0.50$, shaded).}
\label{tab:app_k_ds_sensitivity}
\fontsize{8}{9.5}\selectfont
\setlength{\tabcolsep}{2.6pt}
\providecommand{\tabhead}[2][c]{\begin{tabular}[b]{@{}#1@{}}#2\end{tabular}}
\begin{tabularx}{\textwidth}{@{}>{\raggedright\arraybackslash}Xccrrrrrr@{}}
\toprule
Setting & \tabhead[c]{\texttt{OLMo-3-7B}\\CIDEr-D ($\times 100$)} & \tabhead[c]{\texttt{Qwen3-8B}\\CIDEr-D ($\times 100$)} & \tabhead[r]{Covariance\\KL} & \tabhead[r]{$H_p$\\MSE} & \tabhead[r]{Effective\\rank$/d_s$} & \tabhead[r]{SPair-71k\\Full$\uparrow$} & \tabhead[r]{SPair-71k\\$H_p$} & \tabhead[r]{SPair-71k\\$H_s$} \\
\midrule
\multicolumn{9}{@{}l@{}}{\emph{Number of fine-tuned blocks ($k{\in}\{1,2,4,8\}$ at $d_s/d{=}0.50$)}} \\
$k{=}1$, $d_s/d{=}0.50$ & 16.75 [14.88, 18.68] & 11.65 [10.24, 13.12] & 0.0057 & 0.0018 & 0.375 & 51.61 & 43.36 & 50.31 \\
$k{=}2$, $d_s/d{=}0.50$ & 16.85 [14.91, 18.82] & 11.24 [9.84, 12.68] & 0.0062 & 0.0030 & 0.370 & 51.51 & 43.56 & 50.70 \\
\rowcolor{oursbg} \textbf{$k{=}4$, $d_s/d{=}0.50$} & 16.72 [14.83, 18.66] & 11.37 [9.95, 12.84] & 0.0064 & 0.0054 & 0.367 & 51.55 & 44.25 & 50.56 \\
$k{=}8$, $d_s/d{=}0.50$ & 17.16 [15.34, 19.04] & 11.21 [9.84, 12.66] & 0.0073 & 0.0125 & 0.360 & 51.74 & 44.95 & 50.34 \\
\midrule
\multicolumn{9}{@{}l@{}}{\emph{Shared-subspace fraction ($d_s/d{\in}\{0.25,0.50,0.75\}$ at $k{=}4$)}} \\
$k{=}4$, $d_s/d{=}0.25$ & 16.56 [14.81, 18.36] & 11.99 [10.55, 13.53] & 0.0056 & 0.0051 & 0.403 & 50.83 & 52.80 & 38.20 \\
\rowcolor{oursbg} \textbf{$k{=}4$, $d_s/d{=}0.50$} & 16.82 [14.94, 18.79] & 11.27 [9.83, 12.78] & 0.0064 & 0.0055 & 0.367 & \textbf{51.59} & 44.29 & 50.56 \\
$k{=}4$, $d_s/d{=}0.75$ & 16.61 [14.78, 18.59] & 12.99 [11.34, 14.76] & 0.0070 & 0.0058 & 0.352 & 50.78 & 41.38 & 50.53 \\
\bottomrule
\end{tabularx}
\end{table*}

\subsection{Detailed Results Summarized in the Main Text}
\label{app:detailed_main}

The paragraphs below give the full statistics behind the summaries in Sections~\ref{sec:forward}--\ref{sec:perception}.

\paragraph{Second reference model on audio and video.}
On the five target models used as reference in neither alignment (excluding \texttt{Llama-3.2-3B-Instruct} so neither reference model serves as its own target), the second reference model, \texttt{Llama-3.2-3B-Instruct} layer~9, with $k{=}4$ raises GLM groundedness over $k{=}0$ by $+4.13$\,pp on Clotho audio ($73.53\% \to 77.67\%$; DeepSeek $+2.60$\,pp) and by $+1.40$\,pp on MSR-VTT video ($68.20\% \to 69.60\%$; DeepSeek $+2.00$\,pp).
With the \texttt{Qwen3-14B} layer-13 reference across all six unseen target models, the corresponding GLM groundedness improvements are $+5.72$\,pp and $+2.22$\,pp.
On these five target models, layer~13 $k{=}4$ and layer~9 $k{=}4$ do not differ significantly (audio $p{=}.086$, video $p{=}.916$).

\paragraph{Frontier interface settings.}
On \texttt{Llama-3.3-70B-FP8}~\citep{grattafiori2024llama3}, attention-mass dilution (Prop.~\ref{prop:mass_bias}) motivates $8{\times}8$ pooling to $K{=}64$ tokens.
Evaluated per encoder against its own unpooled baseline ($K{=}256$ for \texttt{OpenVision-2-L}, $K{=}196$ for \texttt{DINOv3-L}), pooling significantly increases outputs that both judges rate accurate (exact sign-flip $p{\le}2.05{\times}10^{-4}$, Table~\ref{tab:app_llama70b_k64}) and multiplies COCO CIDEr-D by $3.4\text{--}4.4\times$, while adding $+9.6$ and $+10.4$\,pp coarse PMI accuracy ($+10.8$ and $+9.6$\,pp net of the mismatched control).

On the Gated DeltaNet MoE \texttt{Qwen4-35B-A3B}~\citep{qwen2026qwen4}, injecting $K{=}64$ tokens inside the native \texttt{<|vision\_start|>} / \texttt{<|vision\_end|>} tokens at the DeltaNet layer~6 exceeds the adjacent self-attention layer~7 by $+5.67$\,pp in the share rated accurate ($p{=}2.66{\times}10^{-3}$, Table~\ref{tab:app_forward_extended}B), and a matched $50$-item test isolates fixed-depth improvements in groundedness of $+10\text{--}16$\,pp from the boundary tokens (Table~\ref{tab:app_qwen4_sweep}).

\paragraph{Non-autoregressive targets and generic linear maps.}
Mid-depth injection with $K{=}64$ tokens also serves non-autoregressive targets, the looped MoE, and linear maps fitted on generic web text (Table~\ref{tab:frontier}, App.~\ref{app:looped_moe}, Table~\ref{tab:ablations_bridge}A).
\texttt{FLUNG-8B}~\citep{abdessaied2026flung} ($34$ layers) generates with up to $32$ early-stopped flow steps and receives tokens at layer~14, and \texttt{LLaDA-8B}~\citep{nie2025llada} uses masked diffusion and receives tokens at layer~6.
With a linear map fitted on $6{,}000$ COCO captions, \texttt{OpenVision-2-L} reaches $94.50\%$ GLM groundedness on both, and \texttt{FLUNG-8B} reaches a COCO CIDEr-D of $0.495$.
On \texttt{FLUNG-8B} with \texttt{OpenVision-2-L} (\texttt{Qwen3-14B} layer~13 reference), injection at layer~14 exceeds injection at layer~0 by $+22.67$ and $+30.00$\,pp in GLM groundedness and in the share rated accurate (App.~\ref{app:protocols}).
A linear map fitted on $6{,}000$ FineWeb sentences retains $97.0\text{--}101.9\%$ of COCO groundedness at the middle layer, against $65.8\text{--}67.7\%$ at layer~0 of \texttt{FLUNG-8B}.

On \texttt{Qwen3.5-27B} layer~21, linear maps fitted on $6{,}000$ FineWeb or Wikipedia sentences retain $95.1\text{--}100.0\%$ of GLM groundedness within each encoder sub-panel.
With $K{=}64$ pooled tokens, the POPE~\citep{li2023pope} AUROC on $9{,}000$ questions stays at $89.30\text{--}90.68\%$, against $91.05\text{--}91.62\%$ for the COCO-caption linear map (Table~\ref{tab:app_pope_splits}).
App.~\ref{app:looped_moe} extends transfer to the looped MoE \texttt{Inkling-2-Mini}~\citep{inkling2026}, where pooled GLM groundedness reaches $97.2\%$ for images ($N{=}600$), $91.5\%$ for audio ($N{=}600$), and $83.2\%$ for video ($N{=}590$).

\paragraph{Same-scale \texttt{ViT-L} comparison and direct linear probing.}
\label{sec:perception_pareto}
In Table~\ref{tab:vitl_pareto}, \texttt{DINOv3-L} runs at $224\text{px}$ ($196$ tokens) and \texttt{OpenVision-2-L} at $224\text{px}$ ($256$ tokens), whereas \texttt{C-RADIOv3-L} and \texttt{SigLIP-2-L/16} run at their native $512\text{px}$ ($256$ pooled tokens) and \texttt{PE-Spatial-L/14} and \texttt{TIPSv2-L/14} at $448\text{px}$.
Under the matched $109.6\text{k}$-pair $k{=}0$ projector protocol and one randomized, anonymized pool per language model for both judges ($36{,}000$ rows, inter-judge $\text{QWK}{=}0.867$), both \texttt{C-RADIOv3-L} and \texttt{SigLIP-2-L/16} improve strongly in zero-pair transfer (Table~\ref{tab:vitl_pareto}): at $k{=}0$, \texttt{C-RADIOv3-L} leads \texttt{DINOv3-L} significantly on both judges ($+2.14$\,pp GLM, $p{=}.0027$; $+2.89$\,pp DeepSeek, $p{=}.00024$) and all five judge-free metrics ($p{\le}.0057$).
Trained $k{=}4$ raises pure self-supervised \texttt{DINOv3-L} ($+1.86$\,pp GLM $p{=}.0010$, $+1.92$\,pp DeepSeek $p{=}.00066$) to a statistical tie with \texttt{C-RADIOv3-L} on both judges ($86.92\%$ vs.\ $87.19\%$ GLM, $p{=}.72$; $85.47\%$ vs.\ $86.44\%$ DeepSeek, $p{=}.18$) as well as on pooled CIDEr-D ($p{=}.45$), ROUGE-L ($p{=}.12$), and BERTScore F1 ($p{=}.49$). It also keeps the strongest dense perception on the frontier: it outperforms \texttt{C-RADIOv3-L} on SPair-71k ($56.77\%$ vs.\ $54.72\%$), ADE20K ($53.54\%$ vs.\ $51.38\%$), and NYUv2 depth ($0.3628$\,m vs.\ $0.3643$\,m), underperforms it only on surface normals ($19.54^\circ$ vs.\ $19.27^\circ$), and leads \texttt{SigLIP-2-L/16} on all four dense tasks.
App.~\ref{app:vlms_in1k_joint} gives per-category SPair-71k breakdowns and reports $85.84\%$ ImageNet-1k CLS linear-probe accuracy.

Direct linear probing on $6\text{k}$ image--caption pairs shows why frozen vision encoders bottleneck post-hoc maps (App.~\ref{app:layer_coupling}, Table~\ref{tab:app_twohop_vision}).
Across the five frozen \texttt{ViT-L} encoders in Table~\ref{tab:app_twohop_vision}, direct ridge maps $H^{(0)} \to T_{\text{tgt}}$ explain only $R^2{=}0.200\text{--}0.227$ of mean-pooled target text states ($\mathrm{err}_\Sigma{=}0.722\text{--}0.740$), and the first hop into the reference space is weaker still ($R^2{=}0.103\text{--}0.162$ for BW, $0.153\text{--}0.213$ for ridge).
Pure-text linear maps $W_{\text{BW}} \colon T_{\text{ref}} \to T_{\text{tgt}}$ operate on matched subword tokens ($62.3\text{k}\text{--}70.3\text{k}$ tokens, a different statistical unit; Table~\ref{tab:app_layer_coupling_summary}) and achieve held-out cosine similarity $0.8313\text{--}0.9354$ across all six target models.

\paragraph{Inverse rotation and private-subspace geometry.}
The exact inverse rotation removes rotation-induced error on dense probes (Table~\ref{tab:vitl_pareto}, NAVI~3D~\citep{jampani2023navi} in Table~\ref{tab:recipe_ablation_weighted}).
Aligned \texttt{DINOv3-L} keeps $99.56\%$ of its SPair-71k accuracy and $99.97\%$ of its NAVI~3D accuracy.
On the full rotated feature, ADE20K improves by $+0.42$\,pp per-image mean ($p{=}4.99{\times}10^{-8}$) and by $+0.05$\,pp mIoU, to $53.54\%$.
Probes trained on the rotated coordinates $[H_s, H_p]$ show optimizer drift on NYUv2 normals, from $19.01^\circ$ to $19.62^\circ$ at $k{=}0$ and to $19.99^\circ$ at $k{=}4$.
Applying $H{=}[H_s \mid H_p] Q^\top$ (Figure~\ref{fig:vitl_pareto}b) removes $100\%$ of this drift at $k{=}0$ and $45.6\%$ at $k{=}4$, which reaches $19.54^\circ$.
Depth does not change detectably ($0.3628$ vs.\ $0.3616$\,m, $p{=}.444$).

The two $512\text{D}$ subspaces separate geometry from semantics (Table~\ref{tab:vitl_pareto}).
The private subspace $H_p$ exceeds $H_s$ by $+4.90$\,pp on SPair-71k.
On NAVI~3D, it leads $H_s$ by $+2.57$\,pp and reaches $54.54\%$, above the unmodified encoder at $54.04\%$ ($p{=}2.8{\times}10^{-7}$).
On normals, $H_p$ lowers the error by $2.22^\circ$, to $19.41^\circ$ against $21.63^\circ$.
The shared subspace $H_s$ leads on ImageNet-1k $20$-NN (App.~\ref{app:in1k_hphs}), ADE20K, and depth.
For MSA (Table~\ref{tab:app_msa_full}), $k{=}0$ gives $d_{\text{MSA}}{\le}4.91{\times}10^{-5}$, and aligned \texttt{DINOv3-L} keeps $98.91\%$ similarity.
$H_p$ is less distorted than $H_s$ in $8/8$ \texttt{DINOv3-L} contrasts.
For COCO RAE-rFID (Table~\ref{tab:rae_rfid_main}), $H_{\text{full}}$ matches unmodified \texttt{DINOv3-L} at $9.02$ against $9.04$ ($256\text{px}$) and improves \texttt{OpenVision-2-L} from $11.78$ to $11.55$ ($224\text{px}$), while $H_p$ lowers rFID relative to $H_s$ by $0.43$ on \texttt{DINOv3-L} and $1.03$ on \texttt{OpenVision-2-L}.

\paragraph{Image generation.}
Fitting Eq.~\eqref{eq:wbw_operator} in reverse, as $W_{\text{BW}}^{(Y\to X)}$, steers frozen $1024\text{px}$ DiTs from language models and sensory encoders without decoded text (Table~\ref{tab:app_reverse_sft_extended}A, Figure~\ref{fig:reverse_sft}a, App.~\ref{app:galleries}).
We fit the linear maps on $4\text{k}$ sentences and test $100$ items per domain.
We compare direct conditioning of the DiT with injection into the text encoder (the text-encoder route).
The metric is the SigLIP-2 percentage of the native-prompt similarity improvement: the aligned-minus-mismatched improvement as a share of the native improvement, scored against captions or images.
The generators are \texttt{Z-Image-Turbo}~\citep{zimage2025} ($9$ steps, \texttt{Qwen3-4B} text encoder) and \texttt{FLUX.3 Image Klein}~\citep{bfl2026flux3klein} ($16$ steps, \texttt{Qwen3-VL-4B} text encoder, prompt rewriter off), each evaluated against its own native and mismatched controls.

On \texttt{Z-Image-Turbo}, $80/80$ settings are significant under paired Wilcoxon tests ($p{\le}1.68{\times}10^{-6}$), and $0/164$ galleries have degenerate outputs.
Under direct DiT conditioning, six language models recover $98.0\text{--}99.4\%$ of the text improvement and $98.4\text{--}100.7\%$ of the image improvement ($\cos_{\text{layer 35}}{\ge}0.950$).
Sensory tokens reach $107.6\%$ of the image-scored improvement for \texttt{OpenVision-2-L} and $96.5\%$ for \texttt{DINOv3-L}.
Video reaches $94.4\%$ under the text-encoder route, against $86.2\%$ under direct DiT conditioning.
AudioCaps reaches $46.5\%$ of the caption-scored improvement, and 7T fMRI across all four subjects and two encoders reaches $36.1\%$ of the image-scored improvement ($41.2\%$ for Subject~05 under the text-encoder route).

On \texttt{FLUX.3 Image Klein}, text and sensory tokens prefer opposite depths across the eight conditioning inputs for text-encoder layers $\{4,8,\dots,32\}$ (Figure~\ref{fig:reverse_sft}a).
Six language models peak at $98.0\%$ of the caption-scored improvement ($97.7\%$ across the five different-vocabulary models) at the text-encoder layer-4 route ($p{\le}1.1{\times}10^{-17}$) and at $96.3\%$ of the image-scored improvement at the text-encoder layer-12 route.
Sensory tokens fall to $29.1\%$ and $51.2\%$ at the text-encoder layer-4 route.
Direct DiT conditioning, with no text-encoder layers, is best in all $9$ sensory cases at $53.0\%$ and $89.2\%$, and $0/54$ galleries have degenerate outputs.

\paragraph{VLM tuning.}
An encoder aligned before it is frozen for SFT matches the $200\text{M}$-token $\Delta_{\text{vis}}$ of the baselines with $4\times$ fewer tokens, or $4.06\times$--$5.96\times$ by interpolation, and it reduces black-frame drift (Table~\ref{tab:app_reverse_sft_extended}B, Figure~\ref{fig:reverse_sft}b--c).
We fix \texttt{K2-Horizon-3.7B}~\citep{ifm2026k2horizon} and its $200\text{M}$-token schedule, with a $9.18\text{M}$-parameter input MLP, $135.66\text{M}$ LoRA parameters, and $12.5\%$ text replay outside the token budget.
Only the frozen \texttt{V-JEPA~2.1-L} front end varies.
LN uses our aligned encoder ($12{,}022$ video clips, $1{,}504$ alignment steps, unrotated $H{=}[H_s, H_p]Q^\top$), \texttt{LLaVA} the self-supervised encoder, and \texttt{LiT} an encoder tuned on $175\text{k}$ SigLIP pairs, more than $14\times$ our pair count.
The six suites are POPE, MMStar, MVBench, PerceptionTest, TempCompass, and Video-MME, with $37{,}706$ items.
The visual improvement is $\Delta_{\text{vis}}{=}\text{visual mean}{-}\text{blind mean}$, where the blind mean uses black frames as the input.

At $50\text{M}$ tokens, LN reaches $+14.07$\,pp $\Delta_{\text{vis}}$.
This exceeds \texttt{LLaVA} and \texttt{LiT} at $200\text{M}$ tokens ($+14.02$ and $+12.82$\,pp).
Interpolation gives savings of $4.06{\times}$ and $5.96{\times}$ (App.~\ref{app:vlms_in1k_joint}).
LN limits black-frame drift to $+1.15$\,pp, against $+4.09$ and $+5.41$\,pp for the baselines.
At $200\text{M}$ tokens, it leads with $52.23\%$ visual mean and $55.52\%$ weighted visual mean ($p{\le}1.8{\times}10^{-4}$ against both baselines).
Its $\Delta_{\text{vis}}$ reaches $+17.60$\,pp, and vision supplies $\icmlSftVisualShare$ of its score improvement from $0\text{M}$ to $200\text{M}$.
Excluding MMStar, LN still leads in $\Delta_{\text{vis}}$. At $200\text{M}$ tokens, an encoder aligned jointly on $122\text{k}$ image and video pairs reaches $52.26\%$ visual mean (App.~\ref{app:vlms_in1k_joint}).

\paragraph{Objective ablations and subspace diagnostics.}
Ablations on $6\text{k}$ \texttt{DINOv3-B/16} pairs and $109.6\text{k}$ \texttt{DINOv3-L/16} pairs show that omitting $\mathcal{L}_{\text{geom}}$ degrades the spectrum and the geometry (Tables~\ref{tab:app_bridge_ablation_extended} and~\ref{tab:app_loss_2x2}).
In the matched $6\text{k}$-pair ablation without external negatives ($K_{\text{neg}}{=}0$), removing $\mathcal{L}_{\text{geom}}$ lowers the spectral rank $\exp(H_{\text{spec}})$ of $H_s$ from $130.5$ to $103.1$, raises the covariance KL divergence $8.6\times$, raises the $H_p$ MSE by $52\%$ ($0.0055 \to 0.0084$), and lowers DeepSeek groundedness by $2.58$\,pp ($p{=}.0082$).
At $109.6\text{k}$ pairs with weights $1{:}0{:}1$, omitting $\mathcal{L}_{\text{geom}}$ raises the KL $13.9\times$, the teacher MSE $1.52\times$ on the full feature ($1.62\times$ on $H_p$), and patch $d_{\text{MSA}}$ $1.45\times$.
A five-term weighting with $\eta_{\text{target}}{=}0.95$ raises the condition number $\kappa$ to $418\text{k}$ and places SPair-71k $4.74$\,pp below the unmodified encoder and $4.49$\,pp below the ($1{:}1{:}1$) model (App.~\ref{app:weighted_five_term}).
In a $2{\times}2$ test without $\mathcal{L}_{\text{geom}}$, Sinkhorn optimal transport adds $+1.50$\,pp DeepSeek groundedness ($p{=}.038$, App.~\ref{app:ot_neg_factorial}).
On the $6\text{k}$-pair diagnostic suite with $K_{\text{neg}}{=}256$, the four-term $1{:}1{:}1{:}1$ weighting doubles the $H_p$ MSE ($0.0056 \to 0.0111$) and raises the KL $2.3\times$.

We measure spherical $\text{CKA}^*$~\citep{kutlu2026ckastar} (random baseline $r_y{=}0.4918$) and top-$r$ principal component analysis (PCA)~\citep{herbst2026prh} on the same $6\text{k}$-pair \texttt{DINOv3-B} suite (Table~\ref{tab:app_bridge_ablation_extended}).
Training raises the full $\text{CKA}^*$ from $0.6168$ to $0.6993$ and concentrates language $5.15\times$ in $H_s$ ($0.7105$ vs.\ $0.1380$).
The five-term objective without $\mathcal{L}_{\text{geom}}$ but with patch transport ($K_{\text{neg}}{=}0$) collapses the validation effective rank of $H_s$ to $21.0$ (patch-level $20.8$), while inflating naive CKA to $0.597$~\citep[cf.][]{wang2026alignmentillusion}.
Top-$r$ PCA saturates at $r{=}8$ ($0.6857$ vs.\ $0.6993$).

\paragraph{Complete $2{\times}2$ loss ablation at full scale ($109.6\text{k}$ \texttt{DINOv3-L}).}
Table~\ref{tab:app_loss_2x2} covers all four combinations on $109.6\text{k}$ \texttt{DINOv3-L/16} pairs ($k{=}4$, $K_{\text{neg}}{=}0$, $3{,}424$ steps). Three configurations keep the orthogonal decomposition fixed ($d_s{=}d/2$) and test each regularizer separately. The fourth removes both regularizers and assigns all dimensions to alignment.
For each of the six language models, all four models share one randomized, anonymized evaluation pool (both judges rate the same items, each in its own random order) ($N{=}3{,}600$ aligned and $3{,}600$ mismatched captions per row; $28{,}800$ ratings per judge from DeepSeek-V4.1-Flash at \texttt{temperature = 0} and GLM-5.3-Flash).
Each regularizer prevents a distinct failure mode.
Omitting $\mathcal{L}_{\text{geom}}$ alone ($1{:}0{:}1$) keeps $H_p$ close to the teacher (cosine $0.999$), but inflates the covariance KL divergence $13.9{\times}$ ($0.0029 \to 0.0396$) and lowers effective rank ($348.5 \to 320.1$) with no significant improvement in groundedness under either judge (DeepSeek $p{=}.25$, GLM $p{=}1.00$). Both judges rate more captions as accurate without $\mathcal{L}_{\text{geom}}$, significantly only under GLM ($+1.22$\,pp, $p{=}.023$; DeepSeek $+0.47$\,pp, $p{=}.34$).
Omitting $\mathcal{L}_{\text{ssl}}$ alone ($1{:}1{:}0$) shows that $\mathcal{L}_{\text{geom}}$ preserves the global spectrum (effective rank $342.9$, $\kappa{=}352$).
However, without the teacher anchor on $H_p$, the private subspace diverges: relative MSE increases $329{\times}$ ($0.0014 \to 0.4479$, cosine $0.805$), full-feature MSE rises $10.7{\times}$ ($0.0725 \to 0.7730$, cosine $0.726$), within-image patch diversity drops from $0.383$ to $0.227$, and zero-shot SPair-71k falls by $2.21$\,pp ($56.77 \to 54.56$, paired bootstrap $95\%$ CI $[-2.43, -2.00]$).
Omitting both regularizers and the decomposition ($1{:}0{:}0$, $d_s{=}d$) traces the unconstrained alignment trade-off: captioning rises to $92.6 / 31.6\%$ DeepSeek and $92.6 / 34.1\%$ GLM ($0.181$ COCO CIDEr-D, $+0.872$ $\Delta\text{NLL}$), at the cost of overwriting the pretrained backbone.
The covariance KL divergence explodes $654{\times}$ to $1.867$, effective rank drops by $58.2\%$ ($348.5 \to 145.6$), the feature covariance becomes numerically singular ($\kappa{=}1.75{\times}10^{13}$), full teacher MSE increases $37.5{\times}$ to $2.715$ (cosine $0.290$), and SPair-71k falls to $26.12\%$ and NAVI to $35.26\%$.
Combining all three terms weighted ($1{:}1{:}1$) with the orthogonal decomposition preserves $98.5\%$ of the teacher's effective rank ($348.5$ of $353.8$), $0.999$ private cosine, and $0.970$ full cosine while keeping $84.9\%$ DeepSeek and $86.4\%$ GLM groundedness and $92.4\%$ 2AFC accuracy across six unseen language models and $56.77\%$ SPair-71k against $57.03\%$ for the unmodified encoder.

\begin{table*}[!htb]
\centering
\caption{\textbf{Complete $2{\times}2$ loss ablation on $109.6\text{k}$ \texttt{DINOv3-L/16} (\texttt{Qwen3-14B} layer-13 reference, $k{=}4$, $K_{\text{neg}}{=}0$).}
Held-out feature geometry is measured against the frozen pretrained teacher (effective rank $353.8$).
Zero-pair captioning pools COCO and Flickr30k across the six target language models ($N{=}3{,}600$ aligned + $3{,}600$ mismatched items per row; BERTScore F1 is $0.893, 0.893, 0.894, 0.897$ from top to bottom).
For each language model, all four configurations are rated inside one randomized, anonymized pool by DeepSeek-V4.1-Flash and GLM-5.3-Flash ($28{,}800$ ratings per judge; DeepSeek at \texttt{temperature = 0}; mismatched control $\ge 1 / =2$: DeepSeek $5.19\text{--}5.72\% / 0.22\text{--}0.25\%$, GLM $6.25\text{--}7.06\% / 0.22\text{--}0.31\%$).
SPair~/~NAVI give zero-shot SPair-71k PCK@0.10 and NAVI recall at $25$\,px of the rotated full feature under the ProbeBench protocol of Table~\ref{tab:recipe_ablation_weighted} (unmodified \texttt{DINOv3-L}: $57.03~/~54.04$).
For $1{:}0{:}0$ ($d_s{=}d$), $H_p$ is empty (``--'').}
\label{tab:app_loss_2x2}
\fontsize{8}{9.5}\selectfont
\renewcommand{\arraystretch}{1.04}
\setlength{\tabcolsep}{1.8pt}
\providecommand{\tabhead}[2][c]{\begin{tabular}[b]{@{}#1@{}}#2\end{tabular}}
\begin{tabularx}{\textwidth}{@{}>{\raggedright\arraybackslash}Xrrrrrrcccc@{}}
\toprule
 & \multicolumn{6}{c}{Held-Out Feature Geometry (Teacher Effective Rank $353.8$)} & \multicolumn{4}{c}{6-LLM Zero-Pair Captioning ($N{=}3{,}600$)} \\
\cmidrule(lr){2-7}\cmidrule(lr){8-11}
Objective ($d_s/d$) & \tabhead[r]{Effective\\Rank\\$H_s$/Full} & \tabhead[r]{Validation\\KL$\downarrow$} & \tabhead[r]{$H_p$ MSE\\(cos)} & \tabhead[r]{Full MSE\\(cos)} & \tabhead[r]{Condition\\Number\\$\kappa\downarrow$} & \tabhead[r]{SPair /\\NAVI} & \tabhead{COCO /\\Flickr30k\\CIDEr-D} & \tabhead{ROUGE-L /\\METEOR} & \tabhead{$\Delta\text{NLL}$\\(2AFC\%)} & \tabhead{DeepSeek~/\\GLM\\$\ge 1 / =2$} \\
\midrule
\rowcolor{oursbg} \textbf{Full $1{:}1{:}1$ ($0.5$)} & \textbf{217.6 / 348.5} & \textbf{0.0029} & \textbf{0.0014 (0.999)} & \textbf{0.0725 (0.970)} & \textbf{309} & \textbf{56.77 / 54.02} & 0.129 / 0.157 & 0.257 / 0.304 & +0.729 (92.4) & \begin{tabular}[t]{@{}c@{}}84.9 / 18.4\\86.4 / 21.2\end{tabular} \\
w/o $\mathcal{L}_{\text{geom}}$ $1{:}0{:}1$ ($0.5$) & 198.1 / 320.1 & 0.0396 & 0.0022 (0.999) & 0.1099 (0.958) & 403 & 56.61 / 53.88 & 0.134 / 0.163 & 0.259 / 0.306 & +0.732 (92.6) & \begin{tabular}[t]{@{}c@{}}85.4 / 18.9\\86.3 / 22.4\end{tabular} \\
w/o $\mathcal{L}_{\text{ssl}}$ $1{:}1{:}0$ ($0.5$) & 203.0 / 342.9 & 0.0100 & 0.4479 (0.805) & 0.7730 (0.726) & 352 & 54.56 / 53.91 & 0.145 / 0.180 & 0.266 / 0.316 & +0.778 (93.2) & \begin{tabular}[t]{@{}c@{}}88.8 / 23.2\\88.6 / 26.5\end{tabular} \\
$\mathcal{L}_{\text{align}}$ only $1{:}0{:}0$ ($1.0$) & 145.6 / 145.6 & 1.8672 & -- & 2.7153 (0.290) & $1.75{\times}10^{13}$ & 26.12 / 35.26 & 0.181 / 0.206 & 0.281 / 0.334 & +0.872 (93.7) & \begin{tabular}[t]{@{}c@{}}92.6 / 31.6\\92.6 / 34.1\end{tabular} \\
\bottomrule
\end{tabularx}
\end{table*}

\FloatBarrier

\subsection{Held-Out Categories}
\label{app:holdout8}
All six language models identify held-out categories or their broader classes more often with aligned images than with mismatched images.

\paragraph{Protocol.}
We repeat the full $1{:}1{:}1$ \texttt{DINOv3-L} experiment of Table~\ref{tab:app_loss_2x2} ($k{=}4$, seed $42$) with one change: the $20{,}798$ of $109{,}596$ training rows whose captions mention \texttt{zebra}, \texttt{giraffe}, \texttt{elephant}, \texttt{pizza}, \texttt{skateboard}, \texttt{tennis}, \texttt{umbrella}, or \texttt{bus} leave $\mathcal{L}_{\text{align}}$ ($0$ keyword hits in the remaining $88{,}798$ paired rows). These images stay in $\mathcal{L}_{\text{ssl}}$ and $\mathcal{L}_{\text{geom}}$, so every step sees the same images as the reference run. Each batch therefore has on average $25.9$ instead of $32$ paired images for $\mathcal{L}_{\text{align}}$.
We evaluate the $68$ COCO test images whose human reference captions mention the keywords ($6$ language models, $408$ descriptions). \texttt{DINOv3-L} emits $196$ visual tokens under the $256$-token budget. DeepSeek-V4.1-Flash (\texttt{temperature = 0}) scores groundedness and, given the target category, its supercategory and the references, category recognition. It does not see the input condition or the language model. The preregistered strict criterion accepts a correct category name or a correct broader term without an incorrect specific name.

\paragraph{Results.}
$169/408{=}41.42\%$ of descriptions are judged grounded, $97/408{=}23.77\%$ meet the strict criterion, and $53/408{=}12.99\%$ name the category, against $0/408$ for mismatched inputs in each metric. Because every nonzero difference favors aligned inputs, we report exact two-sided sign-flip probabilities across images ($p{=}8.9{\times}10^{-16}$, $3.6{\times}10^{-12}$, and $9.5{\times}10^{-7}$). All six language models improve on the strict criterion (exact two-sided McNemar $p{\le}.002$). The reference run, which aligned these pairs, reaches $91.67\%$, $90.44\%$, and $87.25\%$.
Most remaining errors name a wrong member of the right supercategory (``horses'' for zebras, ``a large truck'' for a bus). Counting these, $84.80\%$ of aligned and $7.60\%$ of mismatched descriptions match the supercategory.
We observe no decrease on seen categories: on the $232$ seen-category COCO images, groundedness is $93.68\%$ against $93.03\%$ for the reference run ($p{=}.244$), and on Flickr30k (including $6$ keyword-matching images) $77.50\%$ against $77.11\%$ ($p{=}.691$).

\paragraph{Leakage and limits.}
The filter is lexical. Images that show a held-out category but whose captions omit the keywords stay paired (e.g., a bus in the background). Among the $88{,}798$ paired rows, $111$ contain words beginning with \texttt{skat}, $15$ \texttt{double-decker}, $13$ \texttt{racket} or \texttt{racquet}, $6$ \texttt{parasol}, and $1$ \texttt{pepperoni}. Skateboard images account for $30$ of the $53$ correct category names. Without the $8$ skateboard images, $36.67\%$ of descriptions are judged grounded, $18.33\%$ meet the strict criterion, and $6.39\%$ name the category, all against $0\%$ for mismatched inputs. The text-only linear map is fitted on the same unfiltered $6{,}000$ COCO captions as in the reference run and contains no image. \texttt{DINOv3} pretraining and the frozen language models are not filtered. We report one seed.

\clearpage
\section{Qualitative Galleries}
\label{app:galleries}

\begin{figure}[!htb]
  \centering
  \includegraphics[height=0.62\textheight,width=\textwidth,keepaspectratio]{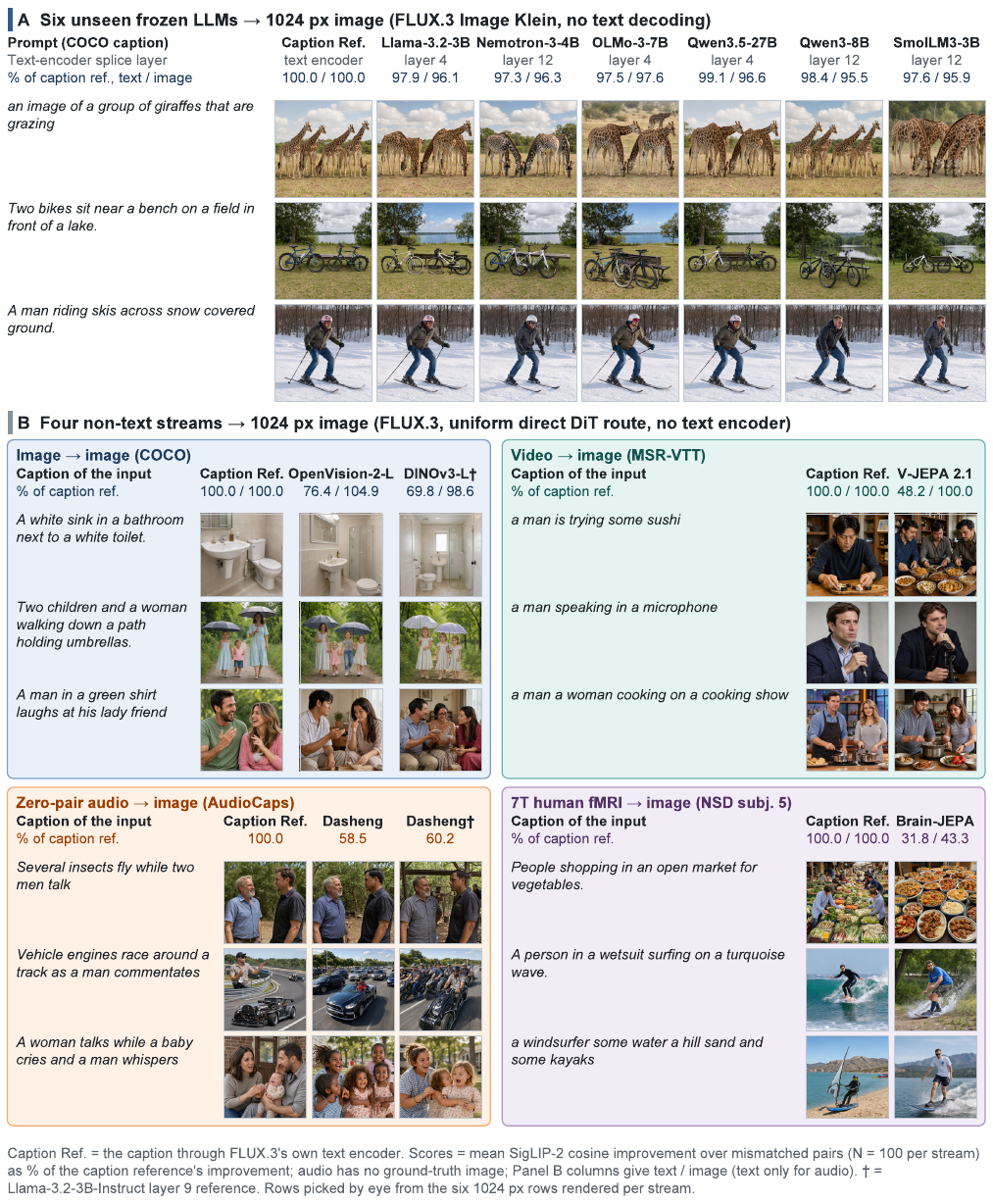}
  \caption{\textbf{Direct continuous $1024\text{px}$ synthesis from six unseen frozen language models and four non-text modalities without decoded text (\texttt{FLUX.3 Image Klein}, built-in text prompt rewriter disabled).}
  \emph{Panel~A:} Six unseen frozen LLMs spanning five tokenizer families transported via closed-form pure-text $W_{\text{BW}}$. Per-panel entry layers follow each column header: \textbf{text-encoder layer~4} for \texttt{Llama-3.2-3B-Instruct} ($97.9\% / 96.1\%$), \texttt{OLMo-3-7B} ($97.5\% / 97.6\%$), and \texttt{Qwen3.5-27B} ($99.1\% / 96.6\%$), and \textbf{text-encoder layer~12} for \texttt{Nemotron-3-Nano-4B} ($97.3\% / 96.3\%$), \texttt{Qwen3-8B} ($98.4\% / 95.5\%$), and \texttt{SmolLM3-3B} ($97.6\% / 95.9\%$); for a comparison with the same conditioning inputs for all six models under text-encoder layer~4 ($96.9\text{--}99.4\%$ and $94.1\text{--}97.6\%$ of the native-prompt improvement, scored against captions and images), text-encoder layer~12, and direct DiT conditioning, see Appendix Table~\ref{tab:app_flux3_full}.
  \emph{Panel~B:} Aligned continuous representations from image (\texttt{OpenVision-2-L}, \texttt{DINOv3-L}$\dagger$), video (\texttt{V-JEPA~2.1-L}), zero-pair audio (\texttt{Dasheng-0.6B}, \texttt{Dasheng-0.6B}$\dagger$), and 7T human fMRI (NSD Subject~05 \texttt{Brain-JEPA}) driving $1024\text{px}$ image generation through \textbf{direct DiT conditioning} (all eight conditioning inputs, zero text-encoder layers). $\dagger$With \texttt{Llama-3.2-3B-Instruct} layer~9 as the reference.}
  \label{fig:hero_reverse_1024}
\end{figure}

\begin{figure}[p]
  \centering
  \includegraphics[height=0.80\textheight,width=\textwidth,keepaspectratio]{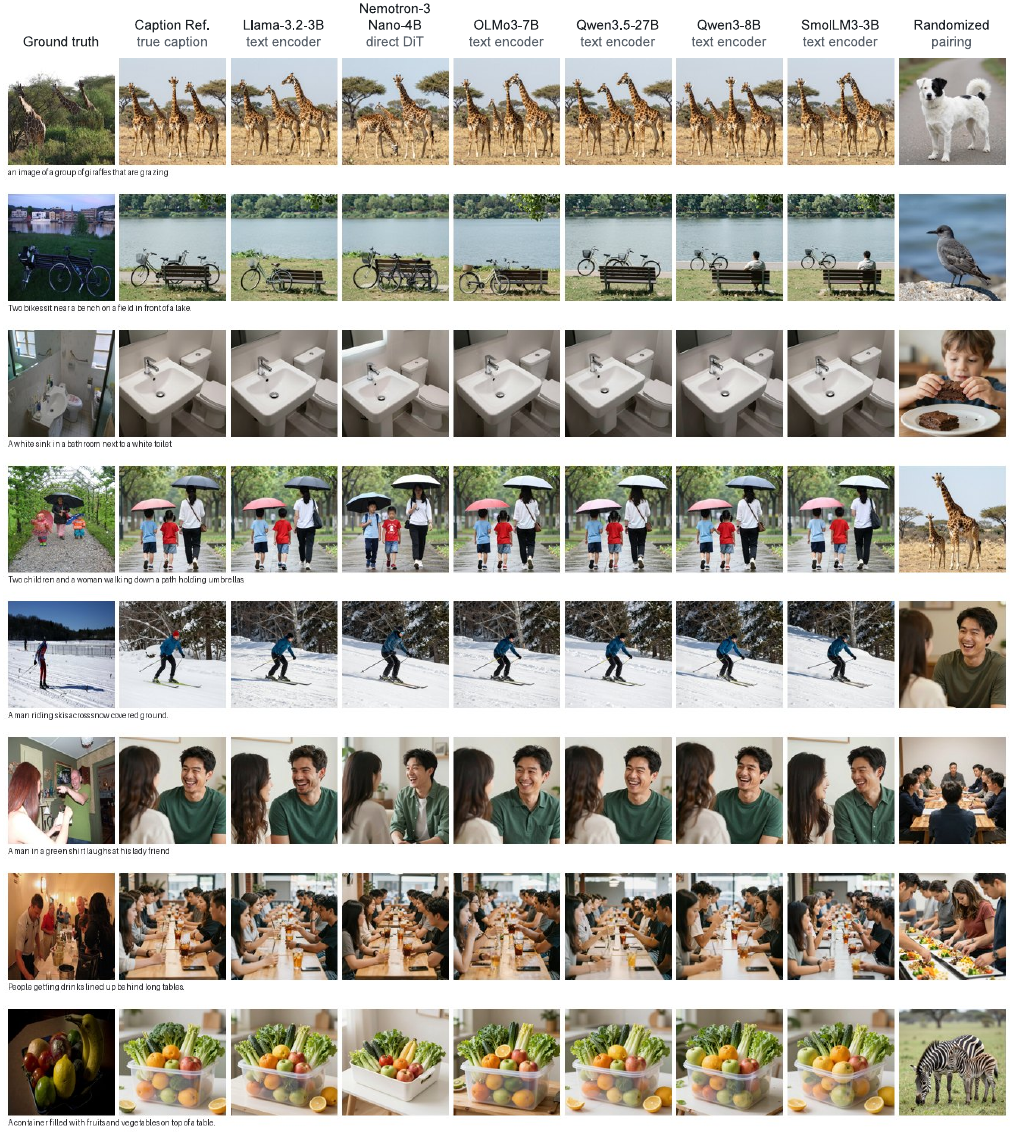}
  \caption{\textbf{Frozen \texttt{Z-Image-Turbo} ($1024\text{px}$): Six unseen frozen LLM families on COCO (uncurated indices $0..7$, without decoded text).}
  Per-column entry layers follow each header: \textbf{text-encoder layer~12} for \texttt{Llama-3.2-3B-Instruct}, \texttt{OLMo-3-7B}, \texttt{Qwen3.5-27B}, \texttt{Qwen3-8B}, and \texttt{SmolLM3-3B}, versus \textbf{direct DiT conditioning} (layer~35) for \texttt{Nemotron-3-Nano-4B}. With direct DiT conditioning for all six families, the mean is $98.6\%$ / $99.5\%$ of the native-prompt improvement, scored against captions / images ($\cos_{\text{layer 35}} \ge 0.950$; Table~\ref{tab:app_zimage_full}A).}
  \label{fig:app_gal_zimage_6llm}
\end{figure}

\begin{figure}[p]
  \centering
  \includegraphics[height=0.80\textheight,width=\textwidth,keepaspectratio]{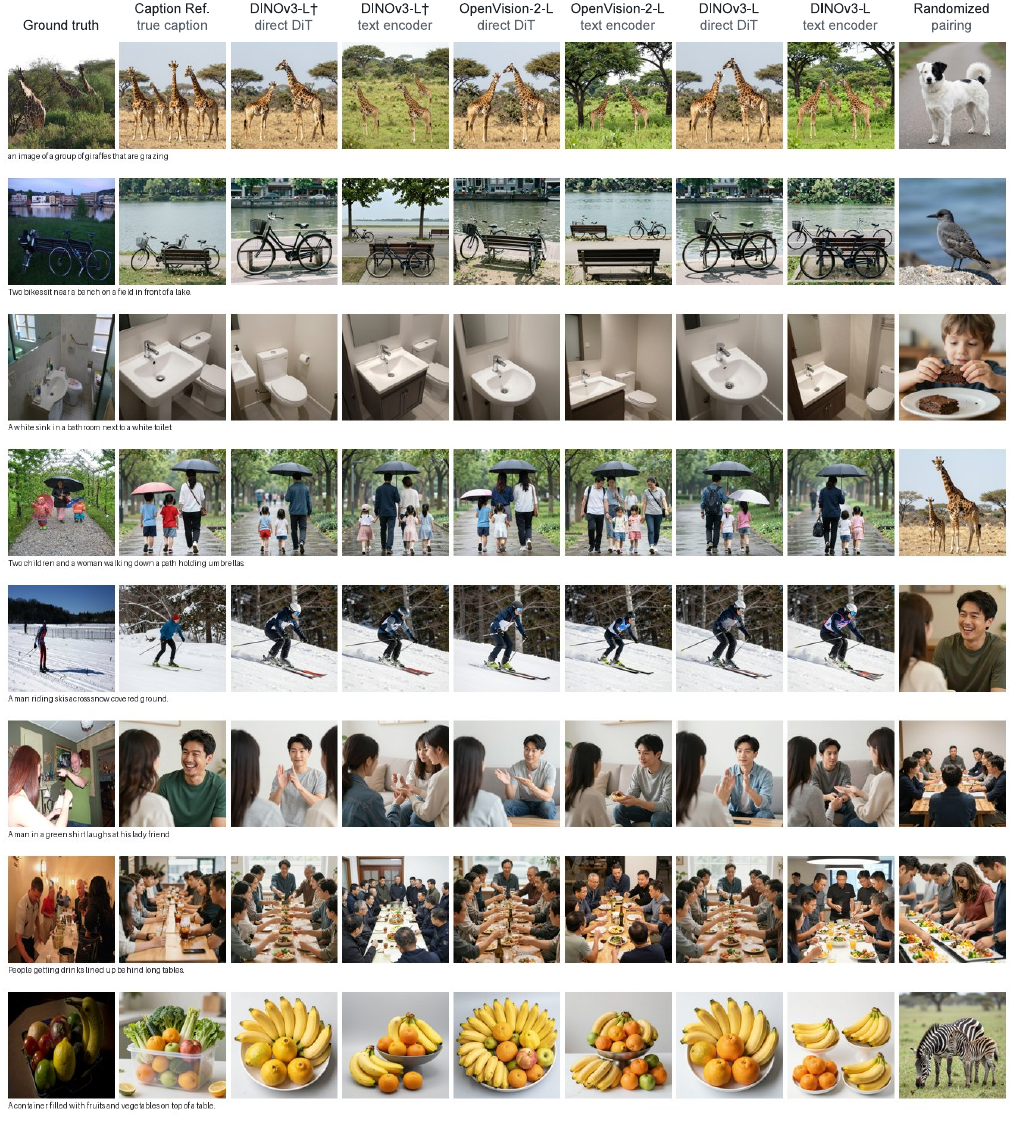}
  \caption{\textbf{Frozen \texttt{Z-Image-Turbo} ($1024\text{px}$): Direct vision-to-image synthesis (direct DiT conditioning at layer~35 and text-encoder layer~12 columns, uncurated indices $0..7$, without decoded text).}
  Pairs direct DiT conditioning (layer~35) and text-encoder layer~12 renders for self-supervised \texttt{DINOv3-L} on the non-Qwen \texttt{Llama-3.2-3B-Instruct} layer-9 reference ($\dagger$, $93.7\% / 96.7\%$), Language-Native \texttt{OpenVision-2-L} ($107.6\%$ of the native-prompt improvement, scored against images), and \texttt{DINOv3-L} on the \texttt{Qwen3-14B} layer-13 reference ($96.5\%$) against the Caption Reference and randomized-pairing controls.}
  \label{fig:app_gal_zimage_img}
\end{figure}

\begin{figure}[p]
  \centering
  \includegraphics[height=0.80\textheight,width=\textwidth,keepaspectratio]{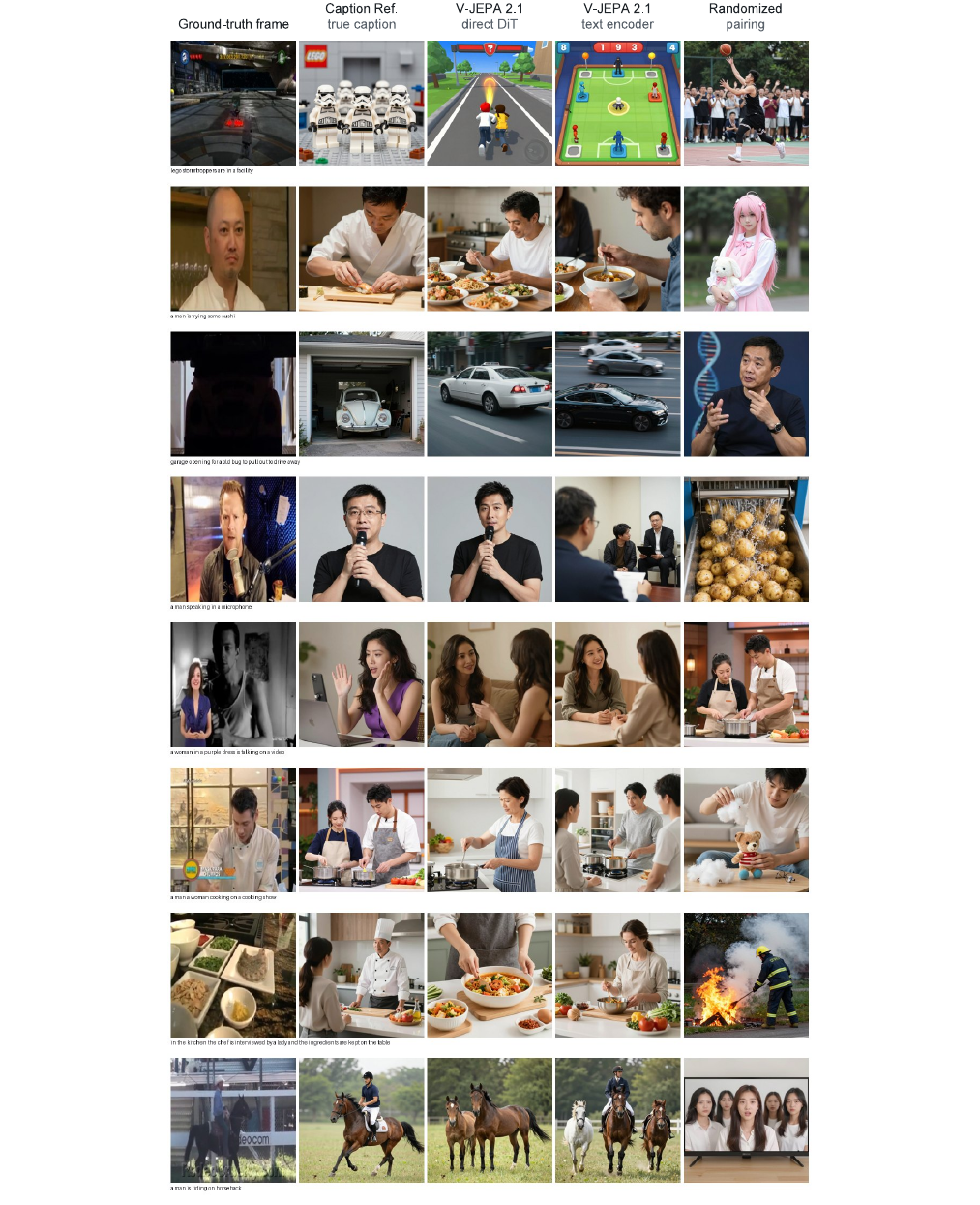}
  \caption{\textbf{Frozen \texttt{Z-Image-Turbo} ($1024\text{px}$): Direct video-to-image synthesis from \texttt{V-JEPA~2.1-L} on MSR-VTT (direct DiT conditioning at layer~35 and text-encoder layer~12 columns, uncurated indices $0..7$, without decoded text).}
  Recovers $86.2\%$ (direct DiT conditioning, layer~35) and $94.4\%$ (text-encoder layer~12) of the native-prompt improvement, scored against images, across dynamic video scenes without generating text.}
  \label{fig:app_gal_zimage_vid}
\end{figure}

\begin{figure}[p]
  \centering
  \includegraphics[height=0.80\textheight,width=\textwidth,keepaspectratio]{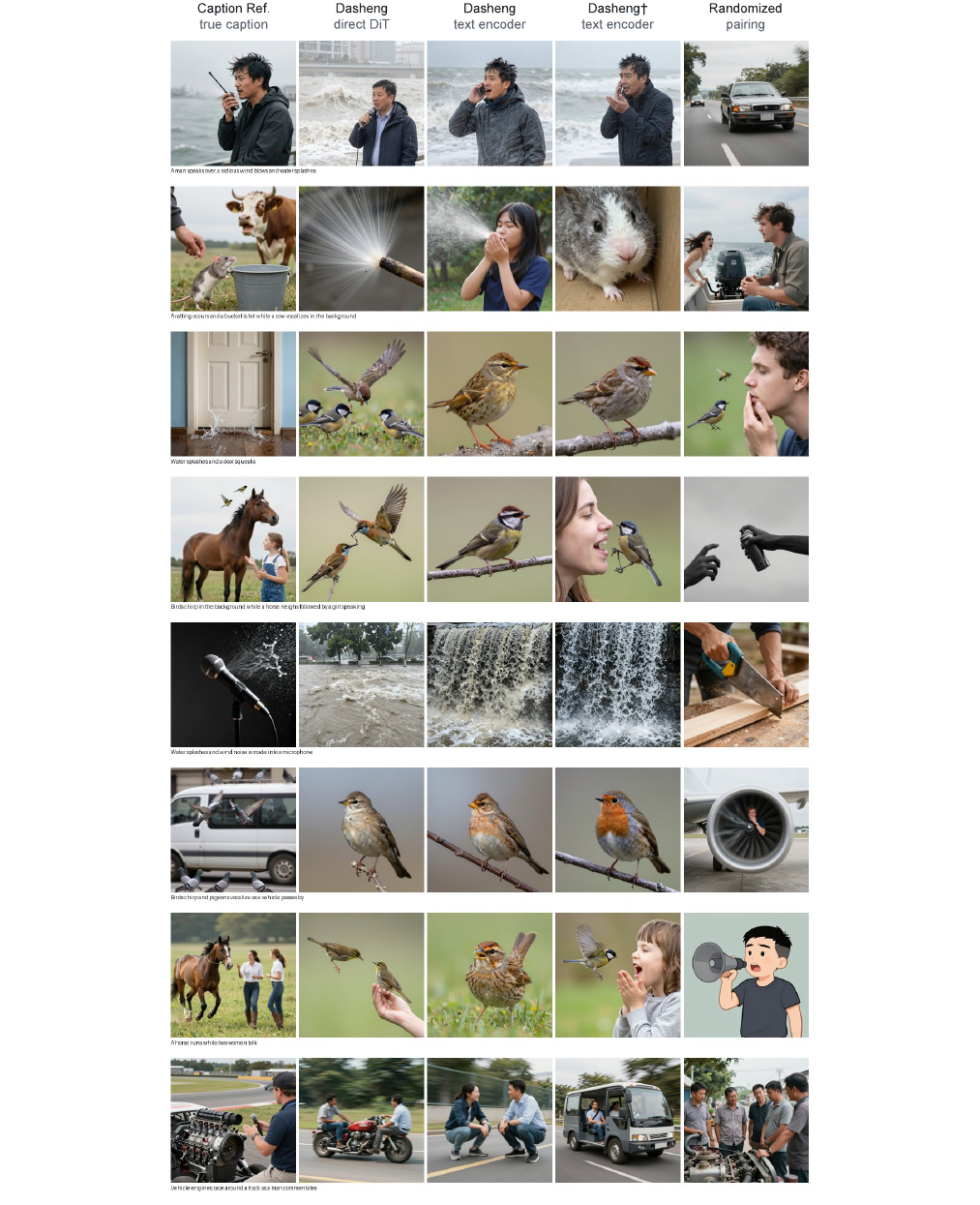}
  \caption{\textbf{Frozen \texttt{Z-Image-Turbo} ($1024\text{px}$): Zero-pair audio-to-image synthesis from \texttt{Dasheng-0.6B} on AudioCaps (top-$8$ Caption Reference clips, zero audio--image pairs).}
  Displays \texttt{Dasheng-0.6B} on the \texttt{Qwen3-14B} layer-13 reference under direct DiT conditioning (layer~35) and text-encoder layer~12 ($45.6\%$ of the native-prompt improvement, scored against captions) alongside the cross-family \texttt{Llama-3.2-3B-Instruct} layer-9 reference ($\dagger$, text-encoder layer~12; $46.5\%$), generating scenes directly from environmental sound.}
  \label{fig:app_gal_zimage_aud}
\end{figure}

\begin{figure}[p]
  \centering
  \includegraphics[height=0.80\textheight,width=\textwidth,keepaspectratio]{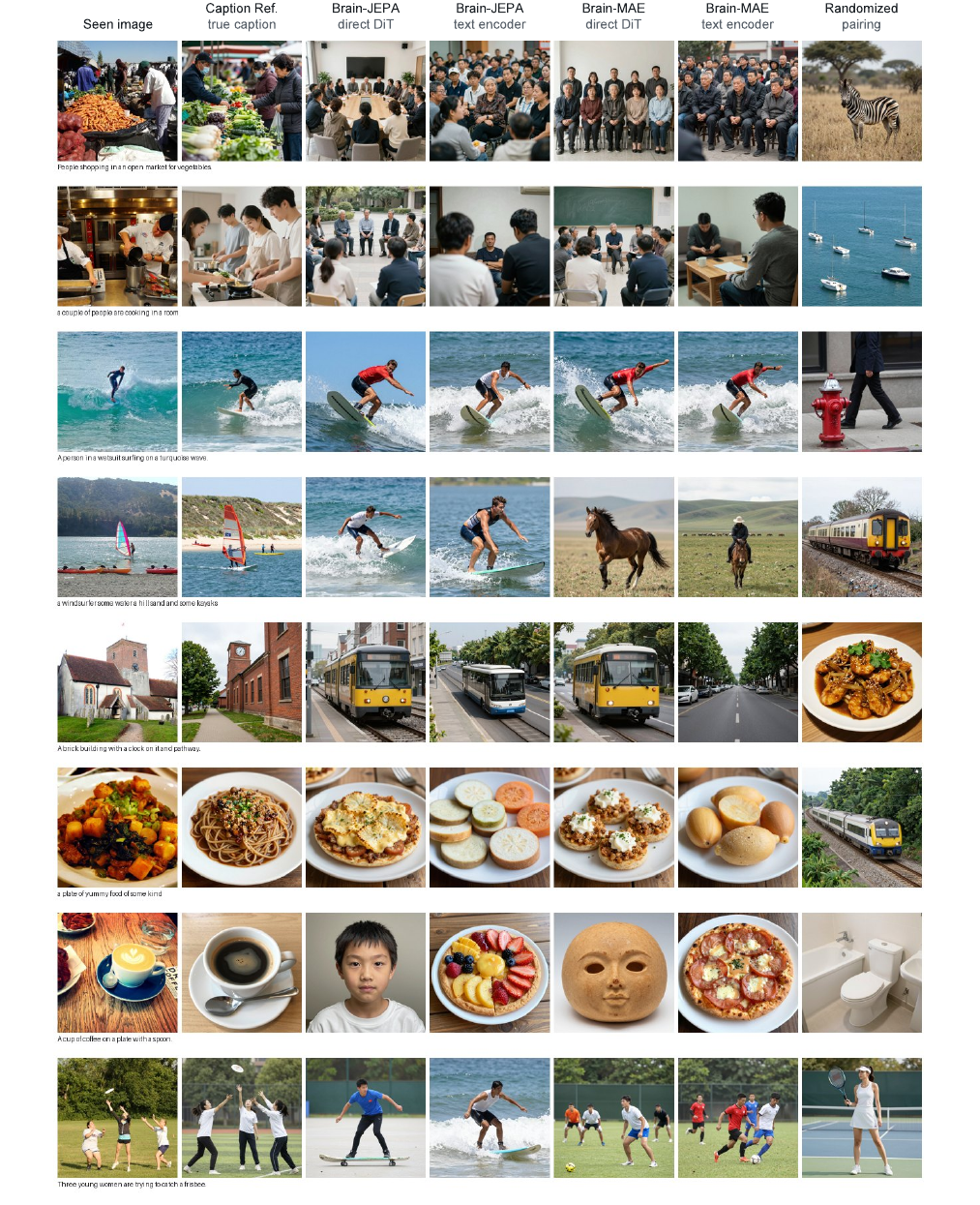}
  \caption{\textbf{Frozen \texttt{Z-Image-Turbo} ($1024\text{px}$): Direct 7T human fMRI-to-image synthesis on NSD Subject~02 (\texttt{Brain-JEPA} and \texttt{Brain-MAE}, direct DiT conditioning at layer~35 and text-encoder layer~12 columns, uncurated indices $0..7$, without decoded text).}
  Direct DiT conditioning (layer~35) and text-encoder layer~12 reach $34.95\%$ and $34.53\%$ of the native-prompt improvement, scored against images, on \texttt{Brain-JEPA}, respectively.}
  \label{fig:app_gal_zimage_fmri_s02}
\end{figure}

\begin{figure}[p]
  \centering
  \includegraphics[height=0.80\textheight,width=\textwidth,keepaspectratio]{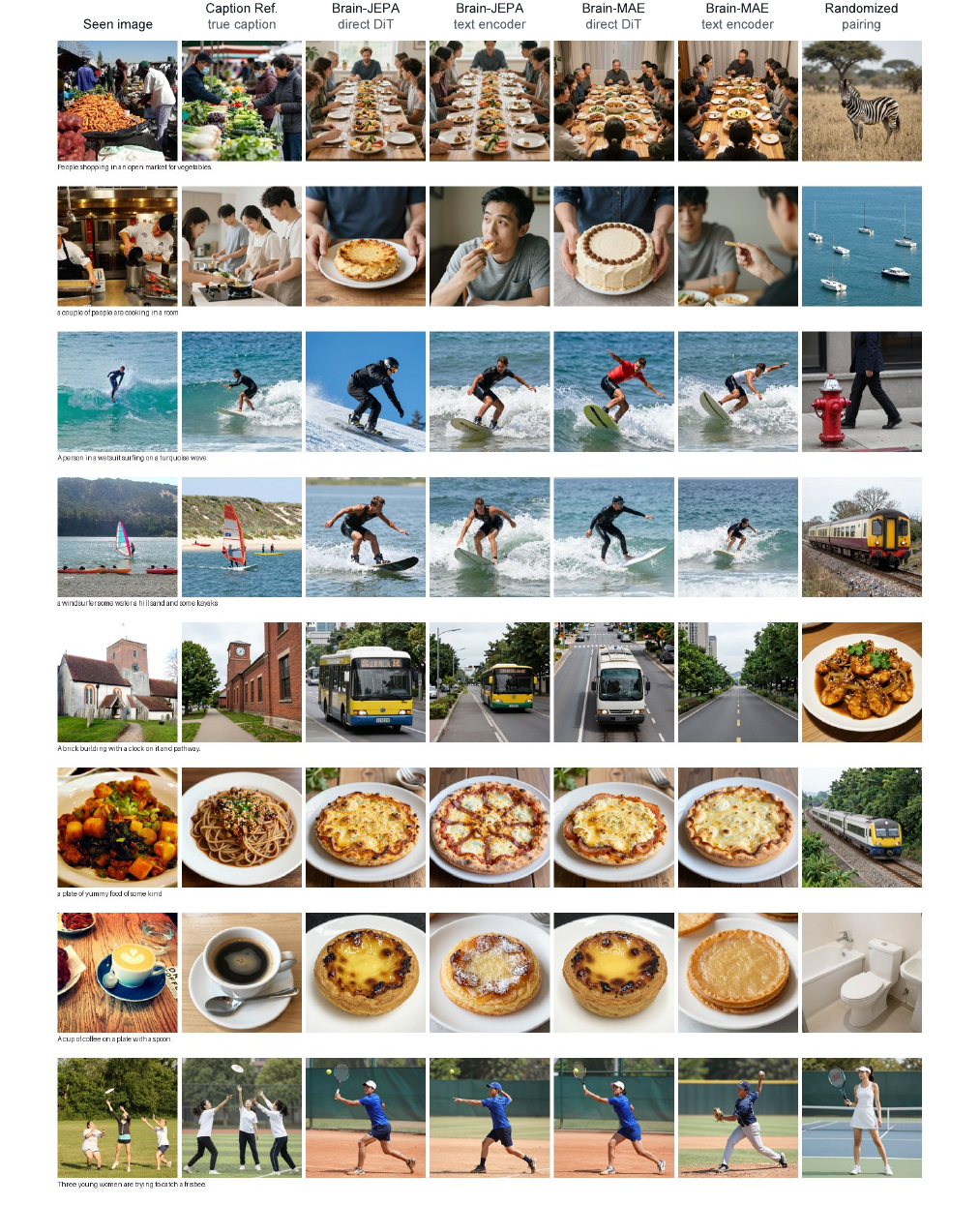}
  \caption{\textbf{Frozen \texttt{Z-Image-Turbo} ($1024\text{px}$): Direct 7T human fMRI-to-image synthesis on NSD Subject~05 (\texttt{Brain-JEPA} and \texttt{Brain-MAE}, direct DiT conditioning at layer~35 and text-encoder layer~12 columns, uncurated indices $0..7$, without decoded text).}
  Both direct DiT conditioning (layer~35, $40.03\%$ of the native-prompt improvement scored against images on \texttt{Brain-JEPA}) and text-encoder layer~12 ($41.17\%$) generate natural scenes without mode collapse.}
  \label{fig:app_gal_zimage_fmri}
\end{figure}

\begin{figure}[p]
  \centering
  \includegraphics[height=0.80\textheight,width=\textwidth,keepaspectratio]{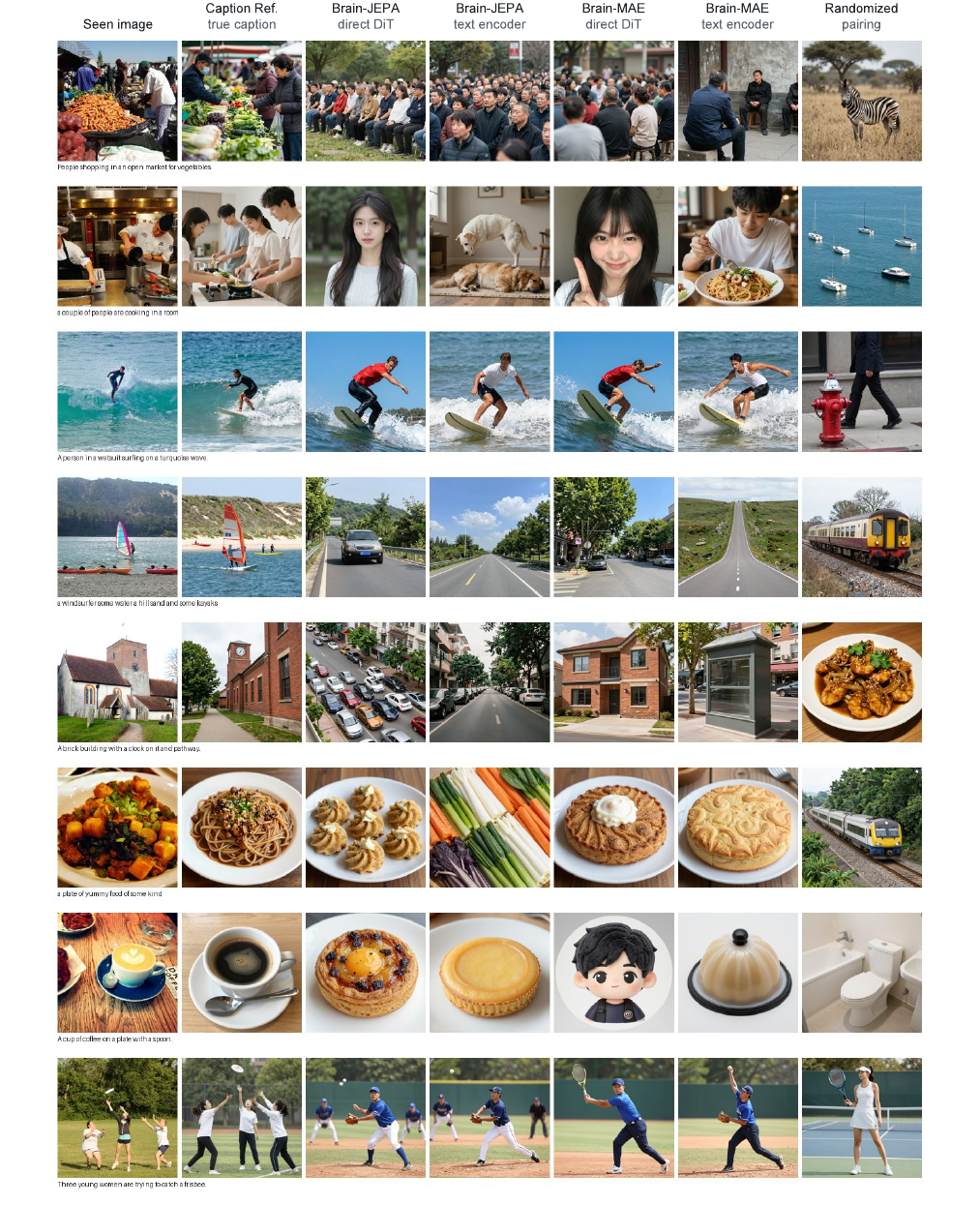}
  \caption{\textbf{Frozen \texttt{Z-Image-Turbo} ($1024\text{px}$): Direct 7T human fMRI-to-image synthesis on NSD Subject~07 (\texttt{Brain-JEPA} and \texttt{Brain-MAE}, direct DiT conditioning at layer~35 and text-encoder layer~12 columns, uncurated indices $0..7$, without decoded text).}
  Direct DiT conditioning (layer~35) and text-encoder layer~12 reach $33.28\%$ and $35.93\%$ of the native-prompt improvement, scored against images, on \texttt{Brain-JEPA}, respectively.}
  \label{fig:app_gal_zimage_fmri_s07}
\end{figure}

\begin{figure}[p]
  \centering
  \includegraphics[height=0.80\textheight,width=\textwidth,keepaspectratio]{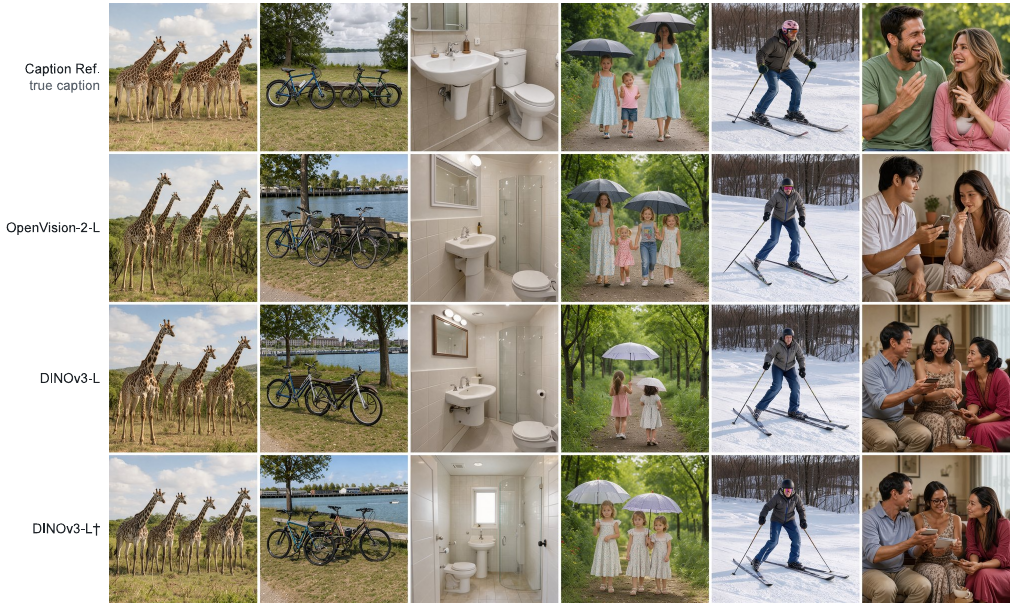}
  \caption{\textbf{Frozen \texttt{FLUX.3 Image Klein} ($1024\text{px}$, built-in text prompt rewriter disabled): Vision-to-image synthesis under direct DiT conditioning (all eight conditioning inputs, zero text-encoder layers; uncurated indices $0..5$).}
  Zero text-encoder passes yield $76.4\% / 104.9\%$ of the native-prompt improvement (scored against captions / images) on \texttt{OpenVision-2-L} and $70.9\% / 99.3\%$ on self-supervised \texttt{DINOv3-L} ($69.8\% / 98.6\%$ on the \texttt{Llama-3.2-3B-Instruct} layer-9 reference$\dagger$) with no degenerate outputs.}
  \label{fig:app_gal_flux3_img}
\end{figure}

\begin{figure}[p]
  \centering
  \includegraphics[height=0.80\textheight,width=\textwidth,keepaspectratio]{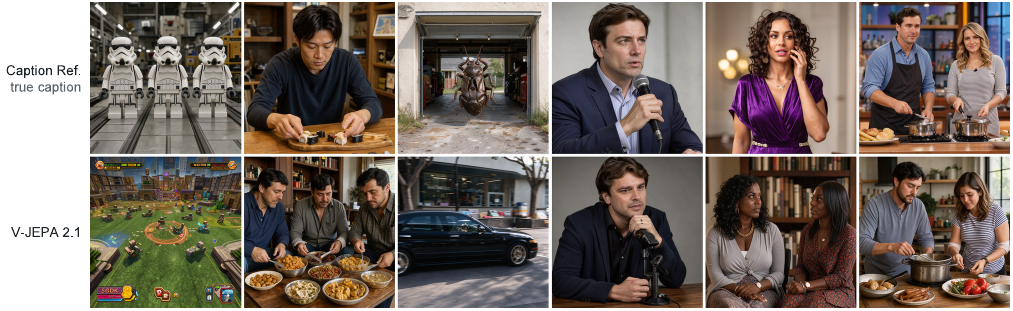}
  \caption{\textbf{Frozen \texttt{FLUX.3 Image Klein} ($1024\text{px}$, built-in text prompt rewriter disabled): Video-to-image synthesis from \texttt{V-JEPA~2.1-L} on MSR-VTT under direct DiT conditioning (all eight conditioning inputs, zero text-encoder layers; uncurated indices $0..5$).}
  Recovers $48.2\%$ and $100.0\%$ of the native-prompt improvement, scored against captions and images, directly from continuous video tokens.}
  \label{fig:app_gal_flux3_vid}
\end{figure}

\begin{figure}[p]
  \centering
  \includegraphics[height=0.80\textheight,width=\textwidth,keepaspectratio]{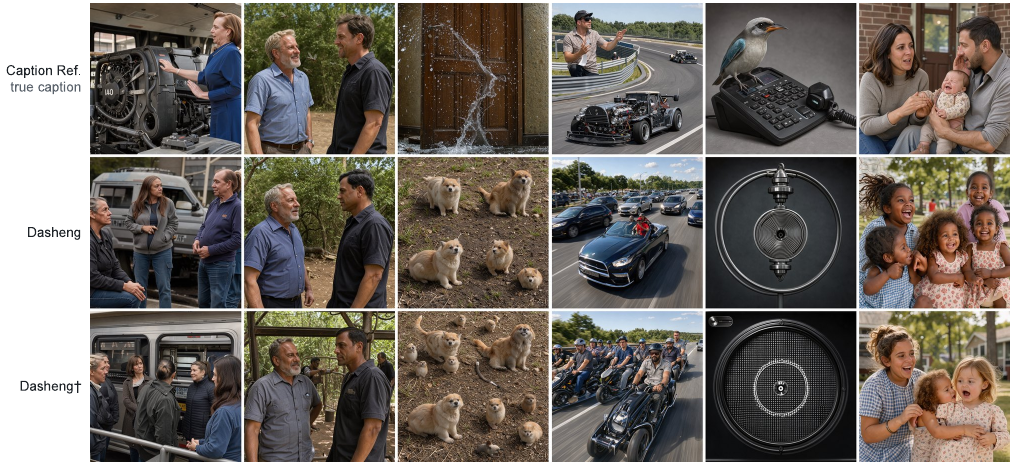}
  \caption{\textbf{Frozen \texttt{FLUX.3 Image Klein} ($1024\text{px}$, built-in text prompt rewriter disabled): Audio-to-image synthesis from \texttt{Dasheng-0.6B} on AudioCaps under direct DiT conditioning (all eight conditioning inputs, zero text-encoder layers; top-$6$ Caption Reference clips).}
  Recovers $58.5\%$ (\texttt{Qwen3-14B} layer~13) and $60.2\%$ (\texttt{Llama-3.2-3B-Instruct} layer~9$\dagger$) of the native-prompt improvement, scored against captions, with zero audio--image training pairs and no degenerate chart-like images.}
  \label{fig:app_gal_flux3_aud}
\end{figure}

\begin{figure}[p]
  \centering
  \includegraphics[height=0.80\textheight,width=\textwidth,keepaspectratio]{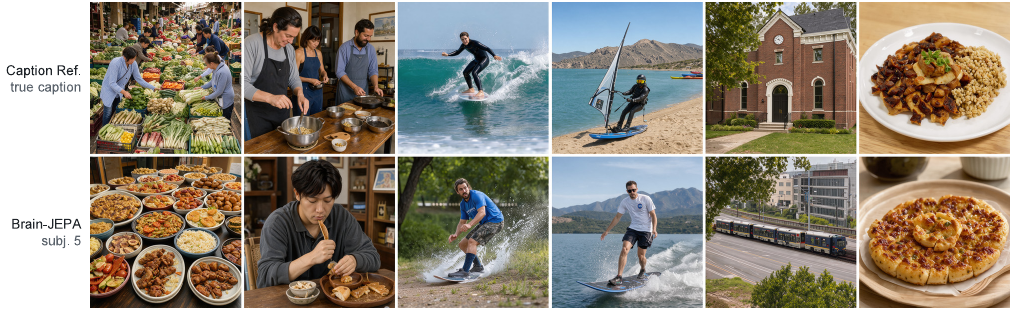}
  \caption{\textbf{Frozen \texttt{FLUX.3 Image Klein} ($1024\text{px}$, built-in text prompt rewriter disabled): 7T human fMRI-to-image synthesis on NSD Subject~05 \texttt{Brain-JEPA} under direct DiT conditioning (all eight conditioning inputs, zero text-encoder layers; uncurated indices $0..5$).}
  Achieves $31.8\%$ / $43.3\%$ of the native-prompt improvement (scored against captions / images) and removes the typographic artifacts that insertion at shallow text-encoder layer~4 produces.}
  \label{fig:app_gal_flux3_fmri}
\end{figure}

Figure~\ref{fig:hero_reverse_1024} shows $1024{\times}1024$ image generation without decoded text. Figures~\ref{fig:app_gal_zimage_6llm}--\ref{fig:app_gal_flux3_fmri} show the galleries from frozen \texttt{Z-Image-Turbo} ($9$ scheduler steps, $8$ DiT function evaluations) and frozen \texttt{FLUX.3 Image Klein} from Black Forest Labs, with its built-in prompt rewriter disabled so that no text is generated.
Neither generator decodes text autoregressively or is fine-tuned.
The LLM, vision, video, and 7T fMRI galleries show uncurated consecutive evaluation indices ($0..7$ on \texttt{Z-Image-Turbo}, $0..5$ on \texttt{FLUX.3 Image Klein}).
The AudioCaps galleries show the top Caption Reference clips (top-$8$ / top-$6$), because many raw clips contain abstract ambient noise.
All four \texttt{FLUX.3 Image Klein} cross-modal galleries use direct DiT conditioning (all eight conditioning inputs for text-encoder layers $4, 8, \dots, 32$; no text-encoder layers), with $0/54$ degenerate outputs.

\end{document}